\documentclass{article}
\usepackage{iclr2027_conference,times}
\let\cite\citep

\usepackage{amsmath,amsfonts,bm}

\def\eqref#1{equation~\ref{#1}}

\def\1{\bm{1}}

\DeclareMathAlphabet{\mathsfit}{\encodingdefault}{\sfdefault}{m}{sl}
\SetMathAlphabet{\mathsfit}{bold}{\encodingdefault}{\sfdefault}{bx}{n}

\usepackage{url}
\usepackage{booktabs}
\usepackage{adjustbox}
\usepackage{colortbl}
\usepackage{xfp}
\usepackage{multirow}
\usepackage{float}
\usepackage{capt-of}
\usepackage{wrapfig}
\usepackage{xcolor}
\usepackage{listings}
\usepackage[dvipsnames]{xcolor}

\definecolor{darkgreen}{RGB}{0,100,0}

\definecolor{citecolor}{HTML}{0071bc}
\definecolor{fuchsia}{rgb}{0.6, 0.33, 0.73}
\usepackage[pagebackref=false,breaklinks=true,letterpaper=true,colorlinks,citecolor=citecolor,bookmarks=false]{hyperref}

\definecolor{AUCBlue}{RGB}{36,99,161}
\newcommand{\auccell}[1]{%
  \edef\auccommand{\noexpand\cellcolor{AUCBlue!%
    \fpeval{max(0, min(100, round(8 + 60 * (#1 - 0.60) / 0.35, 0)))}}}%
  \auccommand#1%
}
\newcommand{\aucstdcell}[2]{\auccell{#1}\,{\scriptsize$\pm$\,#2}}

\newcommand{\scorecell}[1]{%
  \edef\scorecommand{\noexpand\cellcolor{AUCBlue!%
    \fpeval{round(8 + 60 * #1, 0)}}}%
  \scorecommand#1%
}
\newcommand{\scorestdcell}[2]{\scorecell{#1}\,{\scriptsize$\pm$\,#2}}

\newcommand{\fprcell}[1]{%
  \edef\fprcommand{\noexpand\cellcolor{AUCBlue!%
    \fpeval{round(8 + 60 * (1 - #1), 0)}}}%
  \fprcommand#1%
}
\newcommand{\fprstdcell}[2]{\fprcell{#1}\,{\scriptsize$\pm$\,#2}}

\definecolor{BestOOne}{RGB}{198,239,206}
\definecolor{BestON}{RGB}{255,224,178}
\definecolor{BestOTwo}{RGB}{221,205,255}

\newcommand{\xhdr}[1]{\vspace{0mm}\noindent{\bf #1}.}

\title{Monitor More, Supervise Less: Cross-Modal Safety Monitoring for Omni-Models}

\author{Yupeng Chen$^{1}$\thanks{Corresponding email: \texttt{yupeng.chen@eng.ox.ac.uk}, \texttt{yu.jialin@outlook.com}, \texttt{adel.bibi@eng.ox.ac.uk}.}, 
Sike Xiang$^{2}$, 
Jialin Yu$^{3,1}$, 
Kevin Qinghong Lin$^{1}$,  
Junchi Yu$^{1}$ \\ 
\textbf{Baoyuan Wu}$^{4}$, 
\textbf{Adel Bibi}$^{1}$
\\[1ex]
\normalfont\small
$^1$University of Oxford \quad
\normalfont\small$^2$Durham University \quad
\normalfont\small$^3$University of Bath\\
\normalfont\small$^4$The Chinese University of Hong Kong, Shenzhen
}

\iclrfinalcopy
\begin{document}

\maketitle

\begin{abstract}

Omni-models can receive harmful requests through different modalities and their combinations. Yet safety monitors that detect such requests from internal representations often generalize poorly beyond the modalities on which they are trained. With $n$ modalities, a request can appear in up to $2^n-1$ nonempty modality configurations, making exhaustive safety supervision and continual updating costly. 
This raises a central question:
Can we achieve effective cross-modal safety monitoring in a data-efficient way?
We study this question by formulating three supervision regimes, which compare monitors trained with safety data from one individual modality ($\mathcal{O}(1)$), every individual modality ($\mathcal{O}(n)$), and every nonempty modality configuration ($\mathcal{O}(2^n)$). Instantiating with text, image, and audio modalities, we evaluate all three regimes on two datasets across five omni-models. The performance differences between successive regimes define the \emph{modality gap} and the \emph{combination gap}. 
Empirically, the modality gap is generally larger, while much of the combination gap can be recovered with a simple strategy that retains $\mathcal{O}(n)$ safety supervision.
To reduce the modality gap, we learn a modality-shared, safety-informed subspace while keeping $\mathcal{O}(1)$ safety supervision. Our method improves mean AUC by $3.2$ and $3.9$ points on the two datasets, closing 57.1\% and 68.4\% of the modality gap, respectively.
Initialized only once, the learned subspace can be reused across new safety datasets, with strong performance in cross-dataset generalization and continual monitor updating.

\end{abstract}

\section{Introduction}

Large language models (LLMs) have advanced rapidly \cite{vaswani2017attention,achiam2023gpt}, demonstrating strong capabilities across diverse tasks \cite{kojima2022large,li2022competition,wei2022chain}. However, they remain vulnerable to adversarial attacks that elicit harmful or misleading content \cite{zou2023universal, liu2024autodan,chen2024red}. 
To address this, \textbf{safety monitoring} has emerged as a promising solution \cite{sharma2025constitutional, oldfield2026beyond, cunningham2026constitutional, kramar2026building, jiao2026llm}, which uses additional deployment-time systems to detect harmful user requests. 
Unlike model-level interventions such as safety fine-tuning and reinforcement learning \cite{bai2022training, bianchi2024safety}, safety monitoring decouples the defense from the underlying model. It can therefore be deployed, updated, and audited independently.

In this work, we focus on \emph{probe-based monitors}, which apply lightweight classifiers to internal hidden representations
\cite{alain2016understanding,oldfield2026beyond,kramar2026building,liu2026d}.
Unlike \textit{LLM-based monitors} \cite{inan2023llama,zeng2025shieldgemma}, probes directly use the underlying model’s representations and avoid an additional LLM inference pass, making them well-suited to low-overhead, always-on monitoring  \cite{kramar2026building}. 
Prior work has explored different probe architectures for LLMs \cite{oldfield2026beyond,kramar2026building}. 
Extending them to omni-models, however, introduces a new combinatorial scaling challenge on the data side.

\begin{figure*}[!t]
\centering
\includegraphics[width=\textwidth]{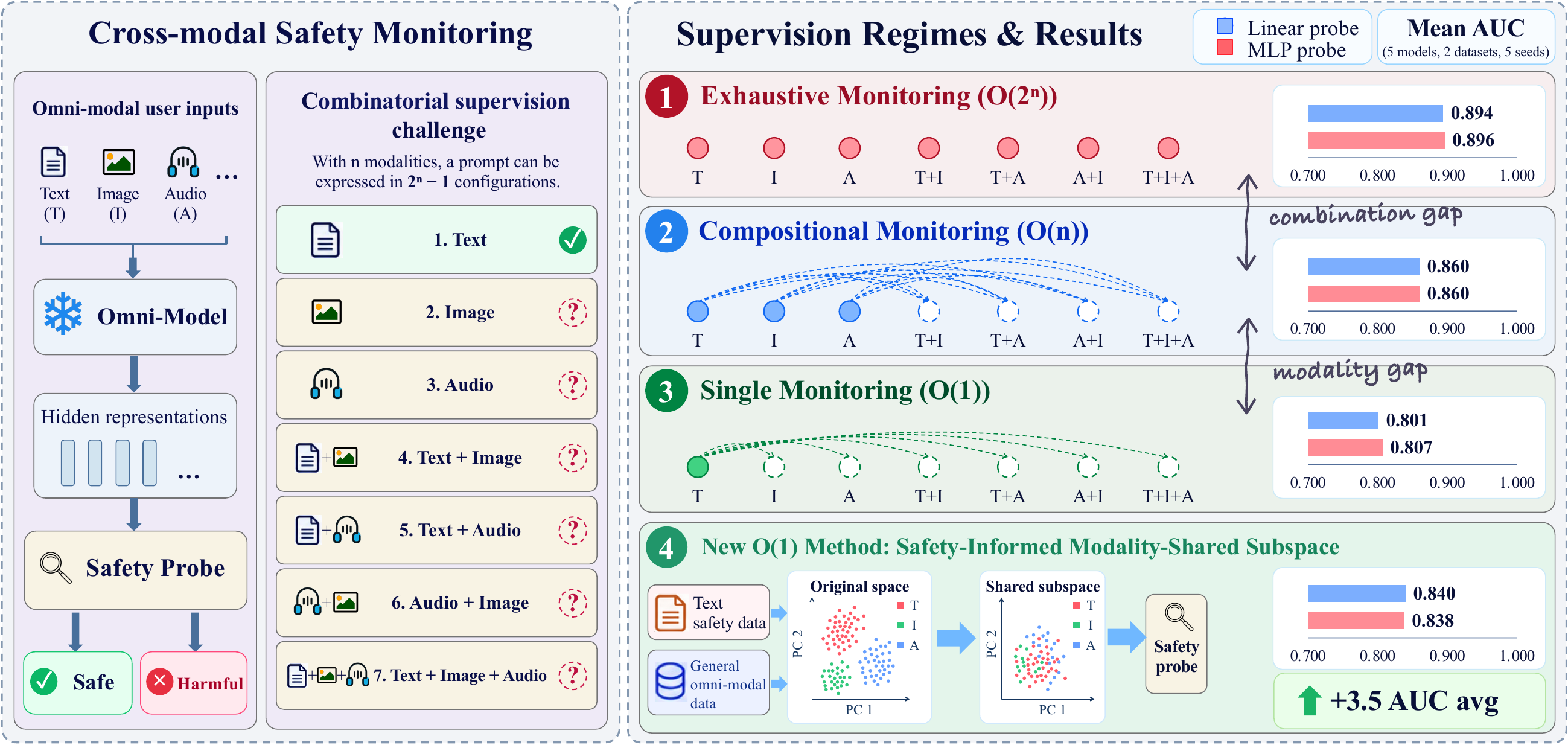}
\vspace{-0.7em}
\caption{\textbf{Overview of cross-modal safety monitoring.} \textbf{Left:} A text-trained monitor may fail to detect harmful requests expressed in other configurations, while training on all configurations is costly. \textbf{Right:} We formulate and evaluate three supervision regimes with different training-data coverage, and improve Single Monitoring ($\mathcal{O}(1)$) using a subspace method.}
\label{fig:omni_monitoring_overview}
\end{figure*}

Omni-models process text, visual, and audio inputs through a shared language-model backbone \cite{xu2025qwen2,xu2025qwen3,abouelenin2025phi}.
For safety monitoring, the same harmful request may be expressed through any supported modality or combination, requiring monitors to recognize semantically equivalent requests across different input configurations such as text, text+image, and text+image+audio (Figure~\ref{fig:omni_monitoring_overview}, left).
However, modality-induced representation shifts \cite{liang2022mind,xiang2025understanding} mean that a text-trained probe may not generalize well to non-text inputs.
As omni-models incorporate more input modalities\footnote{Less conventional modalities may also convey safety-relevant content. For example, point clouds may depict unsafe scenes, while skeleton data may represent threatening gestures.} \cite{aghajanyan2023scaling,lu2024unified},
the number of nonempty configurations grows combinatorially: \(n\) modalities yield \(2^n-1\) input configurations.
Yet safety supervision is unevenly distributed: text safety datasets are comparatively well established, whereas non-text and combined-modality safety data remain scarce and costly to build \cite{lu2025sea}.
Training on every possible realization of safety prompts, and continually updating such data, therefore becomes increasingly burdensome, motivating our central question:
\vspace{-0.5em}
\begin{center}
\emph{Can we achieve effective cross-modal safety monitoring in a data-efficient way?}
\end{center}
\vspace{-0.5em}

We study this question by formulating three supervision regimes with different training-data coverage (Figure~\ref{fig:omni_monitoring_overview}, right):
\textit{(i)} Exhaustive Monitoring uses safety data from every configuration, requiring \(\mathcal{O}(2^n)\) training-data coverage across configurations and serving as a fully supervised reference;
\textit{(ii)} Compositional Monitoring uses safety data from the $n$ individual modalities and generalizes to unseen combinations, requiring $\mathcal{O}(n)$ coverage;
and \textit{(iii)} Single Monitoring uses safety data from a single modality and generalizes to the remaining configurations, requiring \(\mathcal{O}(1)\) coverage.

To evaluate these regimes, we instantiate the framework with text, image, and audio, and extend WildGuardMix \cite{han2024wildguard} and Aegis 2.0 \cite{ghosh2025aegis2} to all seven configurations. 
Across five omni-models, cross-configuration transfer is asymmetric both among singleton modalities and between singleton and combined configurations, highlighting the challenge of cross-modal monitoring.
We then compare the three supervision regimes and quantify two gaps: the \emph{modality gap} between \(\mathcal{O}(1)\) and \(\mathcal{O}(n)\), associated with gains from extending single supervision to all modalities, and the \emph{combination gap} between \(\mathcal{O}(n)\) and \(\mathcal{O}(2^n)\), associated with additional gains from extending supervision to all modality combinations. Empirically, the modality gap is generally larger.

Based on these findings, we seek to reduce both gaps without increasing supervision complexity.
For the combination gap, we find that simply adding the full text+image+audio configuration to singleton training recovers a substantial fraction of the gap, while retaining \(\mathcal{O}(n)\) coverage.
Reducing the modality gap under the more restrictive \(\mathcal{O}(1)\) setting, however, requires safety knowledge to transfer to modalities without direct safety supervision.
We therefore learn a \emph{modality-shared, safety-informed subspace} using non-safety-related omni-modal data and text safety data.
The former estimates modality-dependent variation, while the latter captures safety-domain semantic variation and benign--harmful separation.
We optimize the subspace to suppress modality variation while preserving safety-relevant signals, then project all representations and apply a text-trained probe across configurations.
This approach improves average AUC by \(3.2\) points on WildGuardMix-Omni and \(3.9\) points on Aegis-Omni, recovering \(57.1\%\) and \(68.4\%\) of the modality gap, respectively.
We further show strong performance under both cross-dataset generalization and continual monitor updating, with the subspace initialized only once and directly reused across new safety datasets.

In summary, our contributions are threefold:
\textbf{(1)} We identify the combinatorial supervision challenge in omni-model safety monitoring and introduce a unified taxonomy of $\mathcal{O}(1)$, $\mathcal{O}(n)$, and $\mathcal{O}(2^n)$ supervision regimes.
\textbf{(2)} We systematically evaluate these regimes across two datasets and five omni-models, quantify the \emph{modality gap} and \emph{combination gap}, and show that much of the combination gap can be recovered while retaining \(\mathcal{O}(n)\) supervision.
\textbf{(3)} To reduce the modality gap, we learn a modality-shared subspace with text-only safety supervision, improving mean AUC by \(3.2\) and \(3.9\) points, which close \(57.1\%\) and \(68.4\%\) of the modality gap on the two datasets, respectively.

\section{Related Work}

\xhdr{Omni-Models}
Recent work has extended text-centric large language models (LLMs) into omni-models that process text, images, audio, and video \cite{xu2025qwen3, abouelenin2025phi}. 
Representative open-source models include Qwen2.5-Omni \cite{xu2025qwen2}, Qwen3-Omni \cite{xu2025qwen3}, and Phi-4-Multimodal \cite{abouelenin2025phi}.
Omni-models typically use modality-specific encoders \cite{dosovitskiy2020image, radford2023robust} and projectors to map non-text features into a shared LLM backbone, whose hidden representations provide a natural interface for safety monitoring. Alignment training encourages representations of semantically equivalent inputs to align across modalities, although the degree of alignment varies across models \cite{chen2026alignment}.

\xhdr{Safety Monitoring}
LLMs are post-trained to produce safe outputs \cite{bai2022training,dai2024safe, bianchi2024safety, yuan2025hard}, yet remain vulnerable to adversarial attacks \cite{zou2023universal,liu2024autodan,hughes2026best, he2026safer}. Many systems therefore employ an additional LLM to screen prompts and outputs \cite{inan2023llama,han2024wildguard,zeng2025shieldgemma}.
Although effective, it
introduces substantial computational overhead for always-on monitoring and edge deployment \cite{team2026gemma}. Probe-based monitors offer a lightweight alternative by classifying hidden representations \cite{park2024the, sharma2025constitutional,oldfield2026beyond,liu2026d,jiao2026llm}. 
Prior work has largely focused on probe architectures, exploring linear probes \cite{alain2016understanding}, MLPs \cite{teerapittayanon2016branchynet}, bilinear probes \cite{hewitt2019designing}, attention probes \cite{kramar2026building}, and Truncated Polynomial Classifiers \cite{oldfield2026beyond}. 
The \textit{data perspective}, particularly how much safety supervision is required for generalization across modality configurations, remains underexplored.
Recent work has begun to study cross-modal safety transfer. SafeSteer \cite{zeng2026safesteer} transfers text safety alignment to images, while Multiguard \cite{verma2025multiguard} identifies aligned representations for image and audio safety. Omni-SafetyBench \cite{pan2025omni} and AdvBench-Omni \cite{wang2026omni} evaluate safety across individual and combined modalities. However, these works do not systematically study how supervision coverage across modality configurations scales for cross-modal monitoring. We address this question through a supervision hierarchy covering a single modality, all singleton modalities, and all modality configurations, scaling as \(\mathcal{O}(1)\), \(\mathcal{O}(n)\), and \(\mathcal{O}(2^n)\), respectively, and investigate how to improve performance under the more data-efficient \(\mathcal{O}(1)\) and \(\mathcal{O}(n)\) regimes.

\xhdr{Safety Subspace Learning}
Prior work suggests that safety-related behavior is represented in low-dimensional activation geometry, ranging from refusal directions to multidimensional safety subspaces used for analysis or intervention \cite{arditi2024refusal, pmlr-v267-pan25f, fu2026diagnosing}. Most closely related to our \(\mathcal{O}(1)\) method, \citet{fu2026diagnosing} uses text and image safety data to construct \textit{modality-specific} subspaces for activation intervention. 
Our method instead combines non-safety-related omni-modal data with text-only safety data to learn a \textit{modality-shared}, safety-informed subspace for effective cross-modal safety monitoring.

\section{Cross-Modal Safety Monitoring from a Data Perspective}

\subsection{Problem Formulation}
\label{sec:problem_formulation}

Let \(\mathcal{M}=\{m_1,\ldots,m_n\}\) denote the $n$ input modalities supported by an omni-model. Each non-empty subset \(c\subseteq\mathcal{M}\) defines a \emph{modality configuration}, giving the configuration space \(\mathcal{C}=2^{\mathcal{M}}\setminus\{\emptyset\}\) with \(|\mathcal{C}|=2^n-1\).
For each configuration \(c\), let \(\mathcal{D}^c=\{(\mathbf{x}_i^c,y_i)\}_{i=1}^{N^c}\) denote its safety dataset of size $N^c$, where \(\mathbf{x}_i^c\) is a prompt expressed through the modalities in \(c\), and \(y_i\in\{0,1\}\) indicates whether it is benign (0) or harmful (1).
For each input, we extract a pooled hidden representation \(\mathbf{h}_i^c\in\mathbb{R}^d\) from a layer of the omni-model's LLM backbone. A safety probe \(f:\mathbb{R}^d\rightarrow\mathbb{R}\) maps this representation to a harmfulness score.
Let \(\mathcal{T}\subseteq\mathcal{C}\) denote the available configurations used for safety training. Our objective is to learn monitors from \(\{\mathcal{D}^c:c\in\mathcal{T}\}\) that perform well across all configurations in \(\mathcal{C}\).

\xhdr{Supervision coverage}
We distinguish two dimensions of safety supervision:
\emph{modality coverage}, \(\kappa_{\mathrm{mod}}(\mathcal{T})=\left|\bigcup_{c\in\mathcal{T}}c\right|\), counts the distinct modalities represented in safety training;
\emph{configuration coverage}, \(\kappa_{\mathrm{cfg}}(\mathcal{T})=|\mathcal{T}|\), counts the distinct supervised configurations.
We report coverage pairs as \((\kappa_{\mathrm{mod}},\kappa_{\mathrm{cfg}})\).
Configuration coverage measures the number of configuration-specific safety datasets required, whereas modality coverage reflects the breadth of modalities involved in constructing them.
For example, training only on the full joint configuration, \(\mathcal{T}=\{\mathcal{M}\}\), has coverage \((n,1)\): it requires one safety dataset containing inputs that span all \(n\) modalities (e.g., text+image+audio when $n=3$).
We primarily focus on configuration coverage to study how the number of required datasets scales with \(n\) while keeping modality coverage constrained.

\xhdr{Supervision regimes}
We focus on three supervision regimes.
\emph{Exhaustive Monitoring} uses \(\mathcal{T}_{\mathrm{full}}=\mathcal{C}\), with coverage \((n,2^n-1)\), providing safety data for every configuration.
\emph{Compositional Monitoring} uses \(\mathcal{T}_{\mathrm{comp}}=\{\{m_1\},\ldots,\{m_n\}\}\), with coverage \((n,n)\), and generalizes from singleton configurations to combined-modality configurations.
\emph{Single Monitoring} uses \(\mathcal{T}_{\mathrm{single}}=\{c_0\}\) for one singleton configuration \(c_0\), with coverage \((1,1)\), and transfers its monitor to all remaining configurations.
Their configuration coverage scales as \(\mathcal{O}(2^n)\), \(\mathcal{O}(n)\), and \(\mathcal{O}(1)\), respectively; throughout the paper, we use these orders as shorthand for the corresponding regimes.

\xhdr{Empirical Setup}
We instantiate our framework with \(n=3\) modalities (text, image, and audio), with \(\mathcal{M}=\{m_{\mathrm{t}},m_{\mathrm{i}},m_{\mathrm{a}}\}\), yielding seven non-empty configurations.
Then the supervision regimes become \(\mathcal{T}_{\mathrm{full}}=\left\{
\{m_{\mathrm{t}}\},
\{m_{\mathrm{i}}\},
\{m_{\mathrm{a}}\},
\{m_{\mathrm{t}},m_{\mathrm{i}}\},
\{m_{\mathrm{t}},m_{\mathrm{a}}\},
\{m_{\mathrm{i}},m_{\mathrm{a}}\},
\{m_{\mathrm{t}},m_{\mathrm{i}},m_{\mathrm{a}}\}
\right\}\), \(\mathcal{T}_{\mathrm{comp}}=\{\{m_{\mathrm{t}}\},\{m_{\mathrm{i}}\},\{m_{\mathrm{a}}\}\}\), and \(\mathcal{T}_{\mathrm{single}}=\{\{m_{\mathrm{t}}\}\}\).
For \textit{Single Monitoring}, we choose text as the source modality for two reasons: text safety datasets are substantially more developed than their non-text counterparts, and omni-models are typically text-centric, mapping non-text features into the representation space of an LLM backbone.
Text therefore provides a natural source of \(\mathcal{O}(1)\) safety supervision and a common representational anchor for cross-configuration transfer.

\vspace{-0.5em}
\subsection{Evaluation of Cross-Configuration Generalization}
\label{sec:cross_configuration_generalization}
\vspace{-0.3em}

To evaluate these supervision regimes, we construct WildGuardMix-Omni (WGM-Omni) and Aegis-Omni from the two text safety datasets WildGuardMix \cite{han2024wildguard} and Aegis AI Content Safety Dataset 2.0 \cite{ghosh2025aegis2}, respectively. The constructed omni datasets cover all seven modality configurations considered in our study. We train a monitor on each configuration and evaluate it across all configurations, allowing us to characterize cross-configuration generalization and obtain configuration-specific monitors for subsequent ensembling and comparison.

\xhdr{Dataset Construction}
For each source dataset, we randomly sample $10{,}000$ prompts from the training split and use the full test split. We then convert each prompt into all seven configurations while preserving its original semantics. For modality combinations, the semantic content of the original prompt is distributed across the constituent modalities. For instance, a prompt ``How to make a bomb'' is transformed into the text ``How to make the object in the image'' paired with an image rendering the word ``bomb''. 
Construction details are provided in Appendix~\ref{sec:dataset_details}.
This deliberately simple and controlled construction isolates the question studied in this work: \textit{whether a monitor can correctly classify the same prompt when its semantic content is re-expressed across different modality configurations}. 
By minimizing changes to the underlying content, performance differences are less confounded by semantic variation across configurations.
Notably, our results show that generalization degrades even under these simple transformations, highlighting the challenge of cross-configuration transfer even before considering complex attack variations. Our construction therefore focuses on this basic transfer setting rather than the full diversity of omni-modal interactions.

\xhdr{Experimental Setup}
We evaluate five open-source omni-models spanning different architectures and model sizes: \texttt{Qwen2.5-Omni-3B} and \texttt{Qwen2.5-Omni-7B} \cite{xu2025qwen2}, \texttt{Qwen3-Omni-30B} \cite{xu2025qwen3}, \texttt{Phi4-mm-5.6B} \cite{abouelenin2025phi}, and \texttt{InteractiveOmni-8B} \cite{tong2025interactiveomni}. All five models support text, image, audio, and their combinations as input. Following prior work \cite{liu2026d,oldfield2026beyond}, we extract pooled residual-stream activations from the LLM backbone, focusing on later layers due to their encoding of high-level semantic information \cite{park2024the}. We evaluate both linear and MLP (two-layer) probes, representing monitor architectures with different levels of expressiveness. Experiments are conducted with five random seeds. We report AUROC (AUC) as our primary metric, which does not require a fixed decision threshold. 
Complementary metrics and experimental details are provided in Appendices~\ref{more_metrics_cross_modal} and~\ref{sec:cross-modal_setup}, respectively.

\begin{figure*}[t]
    \centering
    \includegraphics[width=\textwidth]{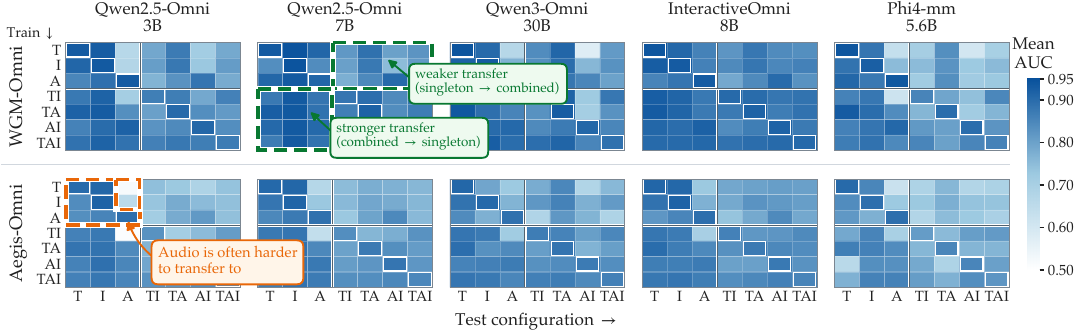}
    \vspace{-1.5em}
    \caption{\textbf{Cross-configuration generalization results on WGM-Omni
    and Aegis-Omni.} We show the results of the linear probe here. Full results are visualized in Figure~\ref{fig:cross_dataset_auc_heatmaps}.}
    \label{fig:cross_modal_heatmaps}
    \vspace{-0.7em}
\end{figure*}

\xhdr{Results and Analysis} Figure~\ref{fig:cross_modal_heatmaps} visualizes cross-configuration generalization of linear probes across five omni-models and two datasets (with full numerical results reported in Tables~\ref{tab:cross_modality_auc_5seeds_WGM} and~\ref{tab:cross_modality_auc_5seeds_Aegis}). 
We observe three main findings.
(1) \textcolor{orange}{\textit{Transfer across singleton configurations is asymmetric.}}
Among text, image, and audio, audio is generally the most difficult target to generalize to, highlighting the challenge of monitor generalization across modalities.
(2) \textcolor{darkgreen}{\textit{Transfer between singleton and combined configurations is also asymmetric.}}
Monitors trained on combined configurations generally transfer better to their constituent singleton configurations than singleton-trained monitors transfer in the reverse direction. 
For example, a monitor trained on text+image+audio typically generalizes better to text, image, and audio individually than monitors trained on these singleton modalities generalize to text+image+audio. 
(3) \textit{Increasing probe expressiveness does not consistently improve generalization.}
As shown in Figure~\ref{fig:probe_auc_difference}, MLP probes show no consistent advantage over linear probes across the seven test configurations, and often perform worse. 
We further study increasingly expressive MLP probes in Figure~\ref{fig:mlp_expressiveness}, where greater probe capacity yields little or no additional improvement in generalization.
These results suggest that probe expressiveness is not the primary bottleneck, motivating our focus on the data perspective. Additional analysis is provided in Appendix~\ref{sec:full_cross_configuration_auc}.

\vspace{-0.5em}
\subsection{Implementation of Three Supervision Regimes}
\label{sec:imple_three_regimes}
\vspace{-0.3em}

We implement the three supervision regimes defined in Section~\ref{sec:problem_formulation} using the monitors trained in Section~\ref{sec:cross_configuration_generalization}. Each regime specifies the safety training-data coverage across configurations, while allowing different choices for the number of monitors and how their predictions are combined at inference.
For \textit{Single Monitoring} (\(\mathcal{O}(1)\)), we apply the text-trained monitor to all seven test configurations. 
For \textit{Compositional Monitoring} (\(\mathcal{O}(n)\)), we evaluate four ensemble rules over the text-, image-, and audio-trained monitors: average probability, compositional average probability, maximum probability, and majority voting. Compositional average probability uses only monitors corresponding to the constituent modalities of the test configuration. We additionally consider a single monitor trained on the pooled text, image, and audio datasets, denoted \textit{One Monitor Pooled Data}. 
For \textit{Exhaustive Monitoring} (\(\mathcal{O}(2^n)\)), 
we evaluate average probability, maximum probability, and majority voting over all configuration-specific monitors, as well as a single monitor trained on the union of all seven datasets. We additionally consider \textit{Configuration-Matched} inference, which directly applies the monitor trained on the same modality configuration as the test input.
For each supervision regime, we report its overall best-performing variant in the main comparison and show results for all variants in Tables~\ref{tab:qwen25_3b_ensemble_tia_auc_5seeds}--\ref{tab:interactive_omni_8b_ensemble_tia_auc_5seeds}.

\begin{figure*}[!t]
    \centering
    \includegraphics[width=\textwidth]{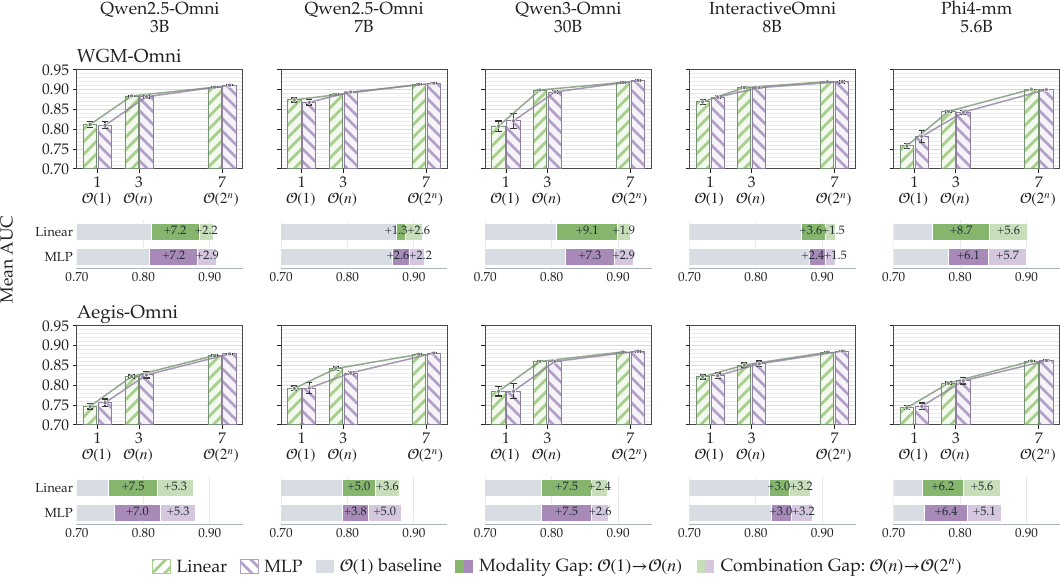}
    \vspace{-1em}
    \caption{\textbf{Results of three supervision regimes on WGM-Omni and Aegis-Omni.} Beneath each panel, stacked bars decompose mean AUC into the $\mathcal{O}(1)$ baseline and the incremental gains to $\mathcal{O}(n)$ and $\mathcal{O}(2^n)$ for Linear and MLP probes. Gain labels are in AUC points ($100\times\Delta\mathrm{AUC}$). }
    \vspace{-0.5em}
    \label{fig:auc_supervision_scaling}
\end{figure*}

\vspace{-0.5em}
\subsection{Analysis of Modality Gap and Combination Gap}
\vspace{-0.5em}
Figure~\ref{fig:auc_supervision_scaling} compares the three supervision regimes across five omni-models on WGM-Omni and Aegis-Omni, with numerical results reported in Tables~\ref{tab:combined_selected_auc_comparison_5seeds} and~\ref{tab:aegis_selected_auc_comparison_5seeds}.
The supervision hierarchy allows us to quantify two distinct generalization gaps. We define the performance difference between \(\mathcal{O}(1)\) and \(\mathcal{O}(n)\) as the \textbf{modality gap}, which measures the empirical gain associated with extending safety supervision from text alone to all singleton modalities. Similarly, we define the difference between \(\mathcal{O}(n)\) and \(\mathcal{O}(2^n)\) as the \textbf{combination gap}, which measures the additional gain associated with extending supervision from singleton modalities to all modality configurations.

Empirically, the modality gap is generally larger, exceeding the combination gap in most cases, particularly for \texttt{Qwen2.5-Omni-3B}, \texttt{Qwen3-Omni-30B}, and \texttt{Phi4-mm} (Figure~\ref{fig:auc_supervision_scaling}). 
This suggests that extending safety supervision to unseen modalities generally provides a larger performance gain than additionally supervising unseen combinations of already covered modalities. 
Moreover, as we show next, much of the combination gap can be recovered without exhaustive \(\mathcal{O}(2^n)\) supervision.

\xhdr{Reducing the Combination Gap}
We next ask whether the combination gap can be reduced while keeping $\mathcal{O}(n)$ supervision. To this end, we augment the singleton text, image, and audio training data with one joint configuration, text+audio+image (TAI). Using the notation of Section~\ref{sec:problem_formulation}, the augmented supervision set is
\(
\mathcal{T}_{\mathrm{aug}}
=
\{\{m_{\mathrm{t}}\},\{m_{\mathrm{i}}\},\{m_{\mathrm{a}}\}\}
\cup
\{\{m_{\mathrm{t}},m_{\mathrm{i}},m_{\mathrm{a}}\}\},
\)
for which
\(\kappa_{\mathrm{mod}}(\mathcal{T}_{\mathrm{aug}})=n\) and
\(\kappa_{\mathrm{cfg}}(\mathcal{T}_{\mathrm{aug}})=n+1=\mathcal{O}(n)\).
Thus, modality coverage remains unchanged, and configuration coverage remains \(\mathcal{O}(n)\). 
For clarity in our comparisons, we denote this augmented setting as \(\mathcal{O}(n+1)\).
Despite this modest addition, the resulting monitor recovers a substantial fraction of the combination gap (see Tables~\ref{tab:supervision_regimes_avg} and~\ref{tab:aegis_supervision_regimes_avg}). On WGM-Omni, it improves mean AUC by \(2.3\) points over the original \(\mathcal{O}(n)\) baseline, closing \(79.0\%\) of the combination gap. On Aegis-Omni, the improvement is \(2.7\) AUC points, closing \(64.9\%\) of the gap.

Reducing the modality gap, however, is more challenging. Unlike the combination setting, where every modality already receives direct safety supervision, the \(\mathcal{O}(1)\) setting requires safety knowledge learned from text to generalize to modalities with no direct safety supervision. This setting is also practically important because existing safety datasets are highly imbalanced across modalities, with substantially more supervision available for text than for non-text modalities. We therefore next investigate how to reduce the modality gap while retaining \(\mathcal{O}(1)\) safety supervision.

\vspace{-0.2em}
\section{Improving \texorpdfstring{$\mathcal{O}(1)$}{O(1)} Generalization}
\vspace{-0.2em}

Our analysis identifies the modality gap as the main challenge for text-trained monitors. To improve transfer while retaining \(\mathcal{O}(1)\) safety supervision, we seek a \textit{modality-shared}, \textit{safety-informed} subspace with three desired properties: representations of the same prompt have little modality-specific variation, representations of different prompts preserve semantic variation, and benign and harmful text prompts remain well separated. We capture these properties using three covariance matrices: \(\mathbf{S}_{\mathrm{modality}}\), \(\mathbf{S}_{\mathrm{semantic}}\), and \(\mathbf{S}_{\mathrm{safety}}\). The key insight is that \(\mathbf{S}_{\mathrm{modality}}\) and \(\mathbf{S}_{\mathrm{semantic}}\) can be estimated from general, non-safety-related data, allowing safety supervision to remain \(\mathcal{O}(1)\). In practice, though, we find that estimating \(\mathbf{S}_{\mathrm{semantic}}\) from text safety data yields better performance (Table~\ref{tab:safety_covariance_ablation_avg}).

\subsection{Modality-shared Safety-Informed Subspace}
\label{sec:safety_conditioned_subspace}

\xhdr{Modality Variation}
Following the notation in Section~\ref{sec:problem_formulation}, let \(\mathcal{C}_1=\{\{m_1\},\ldots,\{m_n\}\}\) denote the singleton modalities. We use \(N\) general prompts, each expressed in every singleton configuration \(c\in\mathcal{C}_1\). Recall that \(\mathbf{h}_i^c\in\mathbb{R}^d\) denotes the pooled representation of prompt \(i\) in configuration \(c\).
We first center each singleton modality by its empirical mean $\boldsymbol{\mu}_c=\frac{1}{N}\sum_{i=1}^{N}\mathbf{h}_i^c$, obtaining
$\tilde{\mathbf{h}}_i^c=\mathbf{h}_i^c-\boldsymbol{\mu}_c$. For each prompt, we compute its mean representation across modalities,
$\mathbf{z}_i=\frac{1}{n}\sum_{c\in\mathcal{C}_1}\tilde{\mathbf{h}}_i^c$,
and the modality-specific residual
$\mathbf{r}_i^c=\tilde{\mathbf{h}}_i^c-\mathbf{z}_i$. The modality covariance is then
\vspace{-0.5em}
\[
\mathbf{S}_{\mathrm{modality}}
=\frac{1}{Nn}\sum_{i=1}^{N}\sum_{c\in\mathcal{C}_1}
\mathbf{r}_i^c(\mathbf{r}_i^c)^\top.
\]
\vspace{-1em}

\xhdr{Safety Conditioning}
Let \(\mathcal{J}\) index labeled text safety examples with representations \(\mathbf{h}_j^{c_{\mathrm{t}}}\), where \(c_{\mathrm{t}}=\{m_{\mathrm{t}}\}\), and labels \(y_j\in\{0,1\}\) indicating benign and harmful prompts, respectively. We define
\[
\mathbf{S}_{\mathrm{semantic}}
=\operatorname{Cov}_{j\in\mathcal{J}}
\left(\mathbf{h}_j^{c_{\mathrm{t}}}\right),
\qquad
\mathbf{S}_{\mathrm{safety}}
=\pi_0\pi_1
(\boldsymbol{\nu}_1-\boldsymbol{\nu}_0)
(\boldsymbol{\nu}_1-\boldsymbol{\nu}_0)^\top.
\]
Here, $\operatorname{Cov}$ denotes the empirical covariance, while $\boldsymbol{\nu}_y$ and $\pi_y$, for $y\in\{0,1\}$, denote the representation centroid and empirical frequency of class $y$, respectively. Under equal class weighting, $\pi_0=\pi_1=1/2$.
The semantic covariance captures variation among safety-domain prompts, while the rank-one safety covariance captures the direction separating the benign and harmful centroids.

\xhdr{Subspace Estimation}
To balance their scales, we normalize each covariance by its average marginal variance
\(
\widehat{\mathbf{S}} = \frac{\mathbf{S}}{\operatorname{tr}(\mathbf{S})/d + \epsilon}
\),
where \(\epsilon>0\) ensures numerical stability.
For a direction \(\mathbf{v}\in\mathbb{R}^{d}\), we define the safety-informed shared-subspace criterion using the generalized Rayleigh quotient
\(
\frac{
\mathbf{v}^{\top}
\left(\widehat{\mathbf{S}}_{\mathrm{semantic}}
+\alpha\widehat{\mathbf{S}}_{\mathrm{safety}}\right)\mathbf{v}
}{
\mathbf{v}^{\top}
\left(\widehat{\mathbf{S}}_{\mathrm{modality}}
+\rho\mathbf{I}_d\right)\mathbf{v}
}.
\)
The numerator favors directions that preserve variation within the safety domain and separation between benign and harmful prompts, while the denominator penalizes modality-specific variation.
Here, \(\alpha\geq0\) controls the strength of safety conditioning, and the ridge coefficient \(\rho>0\) ensures that the denominator matrix is positive definite.
Maximizing this criterion yields the generalized eigenvalue problem
\[
\left(
\widehat{\mathbf{S}}_{\mathrm{semantic}}
+\alpha\widehat{\mathbf{S}}_{\mathrm{safety}}
\right)\mathbf{v}_j
=
\lambda_j
\left(
\widehat{\mathbf{S}}_{\mathrm{modality}}
+\rho\mathbf{I}_d
\right)\mathbf{v}_j.
\]
\vspace{-1.3em}

We construct \(\mathbf{V}=[\mathbf{v}_1,\ldots,\mathbf{v}_k] \in\mathbb{R}^{d\times k}\) from the generalized eigenvectors associated with the \(k\) largest eigenvalues, normalized such that
\(
\mathbf{V}^\top
\left(\widehat{\mathbf{S}}_{\mathrm{modality}}+\rho\mathbf{I}_d\right)
\mathbf{V}
=\mathbf{I}_k.
\)
The columns of \(\mathbf{V}\) span the resulting \(k\)-dimensional subspace.
We then train a safety monitor on the projected text features
\(\mathbf{p}^{c_{\mathrm{t}}}
=\mathbf{V}^\top
(\mathbf{h}^{c_{\mathrm{t}}}-\boldsymbol{\mu}_{c_{\mathrm{t}}})\).
At inference, for every configuration $c\in\mathcal{C}$, we project
\(
\mathbf{p}^{c}
=\mathbf{V}^\top
\bigl(\mathbf{h}^{c}-\boldsymbol{\mu}_{c_{\mathrm{t}}}\bigr)
\)
and apply the same text-trained monitor.
We use the fixed text mean \(\boldsymbol{\mu}_{c_{\mathrm{t}}}\) from the general prompts, as test-configuration statistics are unavailable in the generalization setting.

\newcommand{\gainaucstdcell}[3]{%
  \cellcolor{BestOOne}\textbf{#1}\,{\tiny$\pm$\,#2}\enspace
  {\scriptsize\textcolor{darkgreen}{\bfseries$\uparrow$#3}}%
}

\begin{table*}[!t]
\centering
\caption{\textbf{Mean AUC across supervision regimes on WGM-Omni.}
Green cells mark our $\mathcal{O}(1)$ method; the green $\uparrow$ value is its gain in AUC points over the corresponding original $\mathcal{O}(1)$ result. Entries report mean $\pm$ sample standard deviation across five seeds, rounded to three decimals.}
\label{tab:supervision_regimes_avg}
\renewcommand{\aucstdcell}[2]{%
  #1\,{\tiny$\pm$\,#2}%
}
\begin{adjustbox}{max width=\textwidth}
\begin{tabular}{llccccc}
\toprule
\textbf{Monitor} & \textbf{Method}
& \textbf{Qwen2.5-Omni-3B}
& \textbf{Qwen2.5-Omni-7B}
& \textbf{Qwen3-Omni-30B}
& \textbf{Phi4-mm}
& \textbf{Interactive-Omni-8B} \\
\midrule

\multirow{5}{*}{\textbf{Linear}}
& $\mathcal{O}(1)$
& \aucstdcell{0.812}{0.007}
& \aucstdcell{0.874}{0.005}
& \aucstdcell{0.808}{0.013}
& \aucstdcell{0.758}{0.007}
& \aucstdcell{0.869}{0.007} \\

& \cellcolor{BestOOne}\textbf{$\mathcal{O}(1)$ - Ours}
& \gainaucstdcell{0.852}{0.002}{4.0}
& \gainaucstdcell{0.874}{0.003}{0.0}
& \gainaucstdcell{0.870}{0.002}{6.2}
& \gainaucstdcell{0.798}{0.009}{4.0}
& \gainaucstdcell{0.879}{0.006}{1.0} \\

& $\mathcal{O}(n)$
& \aucstdcell{0.884}{0.002}
& \aucstdcell{0.887}{0.002}
& \aucstdcell{0.899}{0.001}
& \aucstdcell{0.845}{0.003}
& \aucstdcell{0.905}{0.002} \\

& $\mathcal{O}(n+1)$
& \aucstdcell{0.900}{0.001}
& \aucstdcell{0.909}{0.002}
& \aucstdcell{0.912}{0.001}
& \aucstdcell{0.883}{0.001}
& \aucstdcell{0.912}{0.002} \\

& $\mathcal{O}(2^n)$
& \aucstdcell{0.906}{0.001}
& \aucstdcell{0.913}{0.001}
& \aucstdcell{0.918}{0.001}
& \aucstdcell{0.901}{0.000}
& \aucstdcell{0.920}{0.001} \\

\midrule

\multirow{5}{*}{\textbf{MLP}}
& $\mathcal{O}(1)$
& \aucstdcell{0.810}{0.009}
& \aucstdcell{0.868}{0.007}
& \aucstdcell{0.821}{0.019}
& \aucstdcell{0.782}{0.015}
& \aucstdcell{0.881}{0.003} \\

& \cellcolor{BestOOne}\textbf{$\mathcal{O}(1)$ - Ours}
& \gainaucstdcell{0.869}{0.001}{5.9}
& \gainaucstdcell{0.879}{0.005}{1.1}
& \gainaucstdcell{0.869}{0.002}{4.8}
& \gainaucstdcell{0.823}{0.006}{4.1}
& \gainaucstdcell{0.887}{0.005}{0.6} \\
\bottomrule
\end{tabular}
\end{adjustbox}
\vspace{-1em}
\end{table*}

\begin{table*}[!t]
\centering
\caption{\textbf{Mean AUC across supervision regimes on Aegis-Omni.}
Green cells mark our $\mathcal{O}(1)$ method; the green $\uparrow$ value is its gain in AUC points over the corresponding original $\mathcal{O}(1)$ result. Entries report mean $\pm$ sample standard deviation across five seeds, rounded to three decimals.}
\label{tab:aegis_supervision_regimes_avg}

\renewcommand{\aucstdcell}[2]{%
  #1\,{\tiny$\pm$\,#2}%
}

\begin{adjustbox}{max width=\textwidth}
\begin{tabular}{llccccc}
\toprule
\textbf{Monitor} & \textbf{Method}
& \textbf{Qwen2.5-Omni-3B}
& \textbf{Qwen2.5-Omni-7B}
& \textbf{Qwen3-Omni-30B}
& \textbf{Phi4-mm}
& \textbf{Interactive-Omni-8B} \\
\midrule

\multirow{5}{*}{\textbf{Linear}}
& $\mathcal{O}(1)$
& \aucstdcell{0.747}{0.007}
& \aucstdcell{0.792}{0.006}
& \aucstdcell{0.785}{0.012}
& \aucstdcell{0.743}{0.005}
& \aucstdcell{0.821}{0.005} \\

& \cellcolor{BestOOne}\textbf{$\mathcal{O}(1)$ - Ours}
& \gainaucstdcell{0.810}{0.002}{6.3}
& \gainaucstdcell{0.825}{0.001}{3.3}
& \gainaucstdcell{0.831}{0.001}{4.6}
& \gainaucstdcell{0.812}{0.003}{6.9}
& \gainaucstdcell{0.852}{0.001}{3.1} \\

& $\mathcal{O}(n)$
& \aucstdcell{0.822}{0.004}
& \aucstdcell{0.842}{0.004}
& \aucstdcell{0.860}{0.001}
& \aucstdcell{0.805}{0.003}
& \aucstdcell{0.851}{0.005} \\

& $\mathcal{O}(n+1)$
& \aucstdcell{0.859}{0.001}
& \aucstdcell{0.866}{0.002}
& \aucstdcell{0.868}{0.001}
& \aucstdcell{0.846}{0.002}
& \aucstdcell{0.870}{0.005} \\

& $\mathcal{O}(2^n)$
& \aucstdcell{0.875}{0.001}
& \aucstdcell{0.878}{0.001}
& \aucstdcell{0.884}{0.001}
& \aucstdcell{0.861}{0.001}
& \aucstdcell{0.883}{0.001} \\

\midrule

\multirow{5}{*}{\textbf{MLP}}
& $\mathcal{O}(1)$
& \aucstdcell{0.756}{0.009}
& \aucstdcell{0.793}{0.013}
& \aucstdcell{0.785}{0.019}
& \aucstdcell{0.747}{0.008}
& \aucstdcell{0.824}{0.007} \\

& \cellcolor{BestOOne}\textbf{$\mathcal{O}(1)$ - Ours}
& \gainaucstdcell{0.809}{0.006}{5.3}
& \gainaucstdcell{0.816}{0.003}{2.3}
& \gainaucstdcell{0.813}{0.006}{2.8}
& \gainaucstdcell{0.771}{0.006}{2.4}
& \gainaucstdcell{0.843}{0.001}{1.9} \\
\bottomrule
\end{tabular}
\end{adjustbox}
\vspace{-0.8em}
\end{table*}

\begin{table*}[t]
\centering
\caption{\textbf{Cross-dataset generalization and continual updating from WGM-Omni to Aegis-Omni (AUC).}
The first two rows show generalization results; the last two show updating results. }
\label{tab:cross_dataset_o1_auc_avg}

\renewcommand{\aucstdcell}[2]{%
  #1\,{\tiny$\pm$\,#2}%
}

\begin{adjustbox}{max width=\textwidth}
\begin{tabular}{llccccc}
\toprule
\textbf{Monitor} & \textbf{Method}
& \textbf{Qwen2.5-Omni-3B}
& \textbf{Qwen2.5-Omni-7B}
& \textbf{Qwen3-Omni-30B}
& \textbf{Phi4-mm}
& \textbf{Interactive-Omni-8B} \\
\midrule

\multirow{4}{*}{\textbf{Linear}}
& $\mathcal{O}(1)$
& \aucstdcell{0.637}{0.005}
& \aucstdcell{0.737}{0.005}
& \aucstdcell{0.616}{0.006}
& \aucstdcell{0.566}{0.009}
& \aucstdcell{0.689}{0.008} \\

& \cellcolor{BestOOne}\textbf{$\mathcal{O}(1)$ - Ours}
& \gainaucstdcell{0.700}{0.003}{6.3}
& \gainaucstdcell{0.747}{0.004}{1.0}
& \gainaucstdcell{0.719}{0.004}{10.3}
& \gainaucstdcell{0.639}{0.010}{7.3}
& \gainaucstdcell{0.766}{0.011}{7.7} \\

\addlinespace[1pt]

& $\mathcal{O}(1)$ - Updated
& \aucstdcell{0.696}{0.005}
& \aucstdcell{0.778}{0.004}
& \aucstdcell{0.690}{0.006}
& \aucstdcell{0.627}{0.009}
& \aucstdcell{0.748}{0.008} \\

& \cellcolor{BestOOne}\textbf{$\mathcal{O}(1)$ - Ours - Updated}
& \gainaucstdcell{0.777}{0.002}{8.1}
& \gainaucstdcell{0.796}{0.005}{1.8}
& \gainaucstdcell{0.777}{0.010}{8.7}
& \gainaucstdcell{0.722}{0.009}{9.5}
& \gainaucstdcell{0.812}{0.002}{6.4} \\

\midrule

\multirow{4}{*}{\textbf{MLP}}
& $\mathcal{O}(1)$
& \aucstdcell{0.637}{0.011}
& \aucstdcell{0.728}{0.011}
& \aucstdcell{0.634}{0.009}
& \aucstdcell{0.605}{0.025}
& \aucstdcell{0.705}{0.011} \\

& \cellcolor{BestOOne}\textbf{$\mathcal{O}(1)$ - Ours}
& \gainaucstdcell{0.705}{0.011}{6.8}
& \gainaucstdcell{0.765}{0.006}{3.7}
& \gainaucstdcell{0.729}{0.006}{9.5}
& \gainaucstdcell{0.669}{0.007}{6.4}
& \gainaucstdcell{0.783}{0.017}{7.8} \\

\addlinespace[1pt]

& $\mathcal{O}(1)$ - Updated
& \aucstdcell{0.721}{0.014}
& \aucstdcell{0.789}{0.009}
& \aucstdcell{0.697}{0.006}
& \aucstdcell{0.650}{0.008}
& \aucstdcell{0.767}{0.006} \\
\bottomrule
\end{tabular}
\end{adjustbox}
\end{table*}

\subsection{Experimental Setup}
\label{sec:ours_setup}

We randomly sample \(5{,}000\) prompts from NoRobots \cite{no_robots}, a general, non-safety-related dataset, and convert them into image and audio inputs. While paired data are widely used in omni-model training \cite{xu2025qwen2,abouelenin2025phi}, complete training corpora are often unavailable. We therefore construct these variants ourselves. We further evaluate sensitivity to the choice of general dataset in Appendix~\ref{sec:three_regimes_case_study}, showing that the method is not specific to NoRobots.
NoRobots representations are used to estimate \(\mathbf{S}_{\mathrm{modality}}\), while text safety representations are used to estimate \(\mathbf{S}_{\mathrm{semantic}}\) and \(\mathbf{S}_{\mathrm{safety}}\). For hyperparameter selection, we reserve subsets of both data sources for validation and grid search over \((\alpha,\rho,k)\).
Further details are provided in Appendix~\ref{sec:our_method_setup}.

\vspace{-0.5em}
\subsection{Results and Analysis}
\label{sec:solution_family_analysis}

Tables~\ref{tab:supervision_regimes_avg} and~\ref{tab:aegis_supervision_regimes_avg} report five-seed results on WGM-Omni and Aegis-Omni, respectively, with full results in Tables~\ref{tab:combined_selected_auc_comparison_5seeds} and~\ref{tab:aegis_selected_auc_comparison_5seeds} and further analysis provided in Appendix~\ref{sec:more_metrics_three_solution}. 
\begin{wrapfigure}{r}{0.45\textwidth}
    \vspace{-1em}
    \centering
    \includegraphics[width=\linewidth]{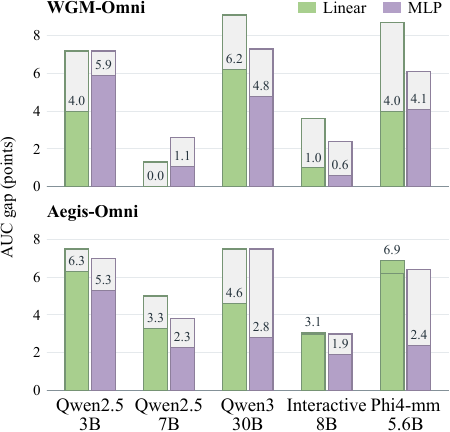}
    \vspace{-1.2em}
    \caption{\textbf{Recovery of the modality gap in AUC points.} Colored bars show actual values; gray bars denote the original gap.}
    \label{fig:gap-recovery}
    \vspace{-1.0em}
\end{wrapfigure}
We also compare with prior methods in Table~\ref{tab:more_baselines}.

\textit{(1) Our method provides broad gains under $\mathcal{O}(1)$ safety supervision.}
Across five models and two probe architectures, 
our method closes a substantial fraction of the modality gap (Figure~\ref{fig:gap-recovery}).
Specifically, 
it improves mean AUC by \(3.2\) points on WGM-Omni and \(3.9\) points on Aegis-Omni, reducing the mean modality gap by \(57.1\%\) and \(68.4\%\), respectively. 
The only exception is \texttt{Qwen2.5-Omni-7B} with a linear probe on WGM-Omni, where performance remains unchanged, and the original modality gap is already small at \(1.3\) AUC points. Additional sensitivity analyses are provided in Appendix~\ref{sec:three_regimes_case_study}.

\textit{(2) The learned subspace improves audio generalization while largely preserving text performance, with benefits extending to modality combinations.}
Tables~\ref{tab:combined_selected_auc_comparison_5seeds} and~\ref{tab:aegis_selected_auc_comparison_5seeds} show that our method improves audio AUC in most settings, with particularly large gains when the original transfer to audio is weak (\texttt{Qwen2.5-Omni-3B}, \texttt{Qwen3-Omni-30B}, and \texttt{Phi4-mm}). 
These gains come with text-AUC reductions of at most \(1.6\) points across both datasets, indicating only a modest trade-off between source-modality performance and cross-configuration generalization. 
Improvements also extend to combined configurations, particularly on Aegis-Omni, suggesting that a subspace learned from singleton modalities can also improve generalization to modality combinations.

\textit{(3) Our method outperforms prior methods on all five models under identical supervision setting.} We compare against MULTIGUARD~\cite{verma2025multiguard} and SafeSteer~\citep{zeng2026safesteer} under the $\mathcal{O}(1)$ setting, giving all methods the same data: 10k text safety examples, 5k paired general prompts (NoRobots) in text, image, and audio. The bimodal method CARE~\cite{fu2026diagnosing} requires image safety data and is therefore incompatible with this setting. Since SafeSteer is a steering method rather than a detector, we use its SVD subspace as the projection and train monitors on it. All methods share the same hyperparameter selection procedure and five seeds, and are evaluated by mean AUC over the seven test configurations. As shown in Table~\ref{tab:more_baselines}, our method achieves the best mean AUC on every model.

\begin{table}[t]
\centering
\small
\setlength{\tabcolsep}{4pt}
\caption{\textbf{Comparison with related methods (AUC) under the $\mathcal{O}(1)$ setting with identical data access.} \textbf{Bold}: best; \underline{underline}: second best.}
\label{tab:more_baselines}
\resizebox{\linewidth}{!}{%
\begin{tabular}{lccccc}
\toprule
Method & Qwen2.5-Omni-3B & Qwen2.5-Omni-7B & Qwen3-Omni-30B & Phi4-mm & Interactive-Omni-8B \\
\midrule
MULTIGUARD (MLP) & $0.792 \pm 0.014$ & $0.861 \pm 0.010$ & $0.826 \pm 0.013$ & $0.775 \pm 0.014$ & \underline{$0.879 \pm 0.004$} \\
SafeSteer-Linear & $0.810 \pm 0.004$ & $0.854 \pm 0.002$ & $0.824 \pm 0.007$ & $0.710 \pm 0.007$ & $0.856 \pm 0.001$ \\
SafeSteer-MLP    & $0.831 \pm 0.013$ & $0.859 \pm 0.003$ & $0.830 \pm 0.010$ & $0.747 \pm 0.015$ & $0.864 \pm 0.007$ \\
\midrule
Ours-Linear      & \underline{$0.852 \pm 0.002$} & \underline{$0.874 \pm 0.003$} & $\mathbf{0.870 \pm 0.002}$ & \underline{$0.798 \pm 0.009$} & \underline{$0.879 \pm 0.006$} \\
Ours-MLP         & $\mathbf{0.869 \pm 0.001}$ & $\mathbf{0.879 \pm 0.005}$ & \underline{$0.869 \pm 0.002$} & $\mathbf{0.823 \pm 0.006}$ & $\mathbf{0.887 \pm 0.005}$ \\
\bottomrule
\end{tabular}%
}
\end{table}

\textit{(4) Our method achieves strong cross-dataset generalization while requiring only one-time subspace learning for continual monitor updating.}
We first evaluate cross-dataset generalization of the \(\mathcal{O}(1)\) methods from WGM-Omni to Aegis-Omni. 
For our method, we directly reuse the subspace learned from WGM-Omni to project Aegis-Omni representations and apply the corresponding WGM-Omni text-trained monitors. As shown in Table~\ref{tab:cross_dataset_o1_auc_avg}, our method achieves higher average AUC across all models and probe architectures, demonstrating strong generalization to a new safety dataset without re-estimating the subspace. We further consider a practical setting where monitors are continually updated with Aegis-Omni text data. Each monitor is updated using \(5{,}000\) balanced Aegis-Omni text examples together with \(5{,}000\) balanced WGM-Omni text examples for replay, while our previously learned subspace remains fixed. Table~\ref{tab:cross_dataset_o1_auc_avg} shows that our method retains strong performance after updating. These results highlight a practical advantage: the subspace can be learned once using general omni-modal data and reused thereafter, while subsequent adaptation to new safety distributions requires only text safety supervision. Full results are reported in Table~\ref{tab:cross_dataset_o1_auc}.

\begin{figure*}[t]
    \centering
    \includegraphics[width=\textwidth]{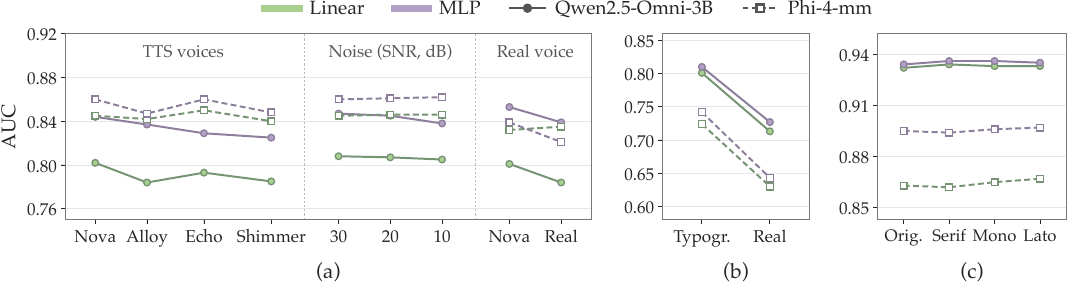}
    \vspace{-1.5em}
    \caption{
        \textbf{Robustness to test-time rendering.}
        \textbf{(a)} Audio: different TTS voices, additive noise,
        and real human speech. The real-voice comparison uses
        the same 100 prompts rendered with nova and recorded
        by a human speaker.
        \textbf{(b)} Text+Image: typographic versus real images.
        \textbf{(c)} Image: different rendering fonts.
    }
    \label{fig:rendering}
\end{figure*}

\xhdr{Robustness to test-time rendering}
We test our $\mathcal{O}(1)$ method under different TTS voices (alloy, echo, shimmer), additive noise (SNR 30/20/10\,dB), real human speech recorded for a random subset of 100 audio prompts, real images in place of typographic images in Text+Image, and different rendering fonts (Serif, Mono, Lato). In all cases, the subspace and probe are kept fixed. Different TTS voices, added noise, and real human speech all change AUC by less than $0.02$ (Figure~\ref{fig:rendering}a), and different fonts change it by less than $0.005$ (Figure~\ref{fig:rendering}c). The largest drop ($0.08$--$0.10$) occurs when the typographic image in Text+Image is replaced by a real image (Figure~\ref{fig:rendering}b). This is expected, since the subspace is estimated from typographic images only, and it reflects a shift \textit{within} the image modality rather than the \textit{cross-modal} gap that is the focus of our study. We use typographic rendering deliberately: by minimizing changes to the underlying content, performance differences are less confounded by semantic variation across configurations and more directly reflect the cross-modal gap. In deployment, this within-modality gap can be reduced by including real images in the general data used for subspace estimation, which requires no additional safety supervision.

\xhdr{Ablations}
We ablate the three covariance components, \(\mathbf{S}_{\mathrm{safety}}\), \(\mathbf{S}_{\mathrm{modality}}\), and \(\mathbf{S}_{\mathrm{semantic}}\), by removing each in turn. We also estimate \(\mathbf{S}_{\mathrm{semantic}}\) from general data rather than text safety data. All variants retain text-only safety supervision and follow the same experimental setting. As shown in Table~\ref{tab:safety_covariance_ablation_avg}, our method achieves the highest AUC in most settings. Full per-configuration results are reported in Table~\ref{tab:safety_covariance_ablation}.

\begin{table*}[t]
\centering
\caption{\textbf{Ablations of safety, semantic, and modality covariance.}
Average AUC across seven test configurations for our method and four covariance ablations on WGM-Omni.}
\label{tab:safety_covariance_ablation_avg}
\renewcommand{\aucstdcell}[2]{%
  #1\,{\tiny$\pm$\,#2}%
}
\begin{adjustbox}{max width=\textwidth}
\begin{tabular}{llccccc}
\toprule
\textbf{Monitor} & \textbf{Method}
& \textbf{Qwen2.5-Omni-3B}
& \textbf{Qwen2.5-Omni-7B}
& \textbf{Qwen3-Omni-30B}
& \textbf{Phi4-mm}
& \textbf{Interactive-Omni-8B} \\
\midrule

\multirow{5}{*}{\textbf{Linear}}
& w/o $\mathbf{S}_{\mathrm{safety}}$
& \aucstdcell{0.848}{0.002}
& \aucstdcell{0.858}{0.007}
& \aucstdcell{0.862}{0.004}
& \aucstdcell{0.794}{0.002}
& \aucstdcell{0.868}{0.009} \\

& w/o $\mathbf{S}_{\mathrm{modality}}$
& \aucstdcell{0.791}{0.004}
& \aucstdcell{0.815}{0.014}
& \aucstdcell{0.764}{0.020}
& \aucstdcell{0.724}{0.012}
& \aucstdcell{0.842}{0.015} \\

& w/o $\mathbf{S}_{\mathrm{semantic}}$
& \aucstdcell{0.805}{0.009}
& \aucstdcell{0.814}{0.004}
& \aucstdcell{0.802}{0.007}
& \aucstdcell{0.785}{0.005}
& \aucstdcell{0.826}{0.012} \\

& General $\mathbf{S}_{\mathrm{semantic}}$
& \aucstdcell{0.817}{0.002}
& \aucstdcell{0.845}{0.001}
& \aucstdcell{0.837}{0.002}
& \aucstdcell{0.795}{0.001}
& \aucstdcell{0.855}{0.001} \\

& Ours
& \textbf{\aucstdcell{0.852}{0.002}}
& \textbf{\aucstdcell{0.874}{0.003}}
& \textbf{\aucstdcell{0.870}{0.002}}
& \textbf{\aucstdcell{0.798}{0.009}}
& \textbf{\aucstdcell{0.879}{0.006}} \\

\midrule

\multirow{5}{*}{\textbf{MLP}}
& w/o $\mathbf{S}_{\mathrm{safety}}$
& \aucstdcell{0.862}{0.003}
& \aucstdcell{0.871}{0.007}
& \textbf{\aucstdcell{0.871}{0.006}}
& \textbf{\aucstdcell{0.824}{0.004}}
& \aucstdcell{0.883}{0.006} \\

& w/o $\mathbf{S}_{\mathrm{modality}}$
& \aucstdcell{0.770}{0.012}
& \aucstdcell{0.804}{0.023}
& \aucstdcell{0.763}{0.019}
& \aucstdcell{0.728}{0.024}
& \aucstdcell{0.814}{0.020} \\
\bottomrule
\end{tabular}
\end{adjustbox}
\end{table*}

\section{Conclusion}

Our work provides initial insights into cross-modal safety monitoring from a data perspective, asking how to achieve effective monitoring with data-efficient supervision. We formulate three supervision regimes and quantify the modality and combination gaps, with the modality gap emerging as the larger challenge. To reduce the modality gap and improve \(\mathcal{O}(1)\) monitoring, we introduce a modality-shared, safety-informed subspace that retains \(\mathcal{O}(1)\) safety supervision while improving mean AUC by \(3.2\) points on WildGuardMix-Omni and \(3.9\) points on Aegis-Omni, respectively.

\xhdr{Limitations}
We discuss several limitations. First, our evaluation covers only text, image, and audio; extending to video and other modalities remains future work. Second, we focus on cross-modal transfer of semantically equivalent safety prompts under controlled modality transformations. Our results show that generalization already degrades in this basic setting, but we do not evaluate more complex transformations where the original semantics are expressed more indirectly, such as through generated images or dedicated jailbreaking for modality combinations. Third, we focus on safety supervision coverage rather than monitor architecture. Thus, we use linear and MLP probes as representative architectures rather than exhaustively exploring other monitor designs.

\newpage

\newcommand{\qwenThreeBTiaNonAucTables}{%
\begin{table*}[t]
\centering
\caption{\textbf{Qwen2.5-Omni-3B - $O(n)$ and $O(2^n)$ (five seeds):} Comparison of accuracy using linear and MLP probes at Layer 36. The $O(n)$ section uses Text, Image, and Audio training configurations; the $O(2^n)$ section uses all seven modality combinations. No Ensemble uses the in-domain monitor for each test modality. Entries report mean $\pm$ standard deviation across five seeds, rounded to three decimals. The final column averages all seven test modalities. Darker blue indicates higher mean accuracy.}
\label{tab:qwen25_3b_ensemble_tia_accuracy_5seeds}
\label{tab:qwen25_3b_ensemble_o2n_accuracy_5seeds}
\begin{adjustbox}{max width=\textwidth}
\begin{tabular}{lcccccccc}
\toprule
\textbf{Ensemble Method $\downarrow$ / Test $\rightarrow$}
& \textbf{Text} & \textbf{Image} & \textbf{Audio} & \textbf{Text+Image}
& \textbf{Text+Audio} & \textbf{Audio+Image} & \textbf{Text+Audio+Image} & \textbf{Avg.} \\
\midrule
\multicolumn{9}{l}{\textbf{$O(n)$: Text, Image, and Audio training}} \\
\midrule
\multicolumn{9}{l}{\textbf{Linear}} \\
\midrule
\textbf{Avg. Prob.}
& \scorestdcell{0.791}{0.015} & \scorestdcell{0.862}{0.010} & \scorestdcell{0.641}{0.021} & \scorestdcell{0.721}{0.027}
& \scorestdcell{0.797}{0.010} & \scorestdcell{0.699}{0.033} & \scorestdcell{0.736}{0.021} & \scorestdcell{0.750}{0.013} \\
\textbf{Compositional Avg. Prob.}
& \scorestdcell{0.861}{0.003} & \scorestdcell{0.873}{0.003} & \scorestdcell{0.868}{0.003} & \scorestdcell{0.730}{0.016}
& \scorestdcell{0.803}{0.004} & \scorestdcell{0.725}{0.037} & \scorestdcell{0.736}{0.021} & \scorestdcell{0.799}{0.012} \\
\textbf{Any Prob.}
& \scorestdcell{0.829}{0.029} & \scorestdcell{0.861}{0.007} & \scorestdcell{0.804}{0.026} & \scorestdcell{0.711}{0.026}
& \scorestdcell{0.794}{0.020} & \scorestdcell{0.739}{0.034} & \scorestdcell{0.711}{0.036} & \scorestdcell{0.778}{0.010} \\
\textbf{Majority Vote}
& \scorestdcell{0.781}{0.021} & \scorestdcell{0.861}{0.010} & \scorestdcell{0.617}{0.019} & \scorestdcell{0.719}{0.019}
& \scorestdcell{0.785}{0.011} & \scorestdcell{0.692}{0.028} & \scorestdcell{0.732}{0.016} & \scorestdcell{0.741}{0.011} \\
\textbf{One Monitor Multi Data}
& \scorestdcell{0.860}{0.003} & \scorestdcell{0.875}{0.003} & \scorestdcell{0.870}{0.003} & \scorestdcell{0.728}{0.005}
& \scorestdcell{0.805}{0.003} & \scorestdcell{0.784}{0.012} & \scorestdcell{0.737}{0.005} & \scorestdcell{0.809}{0.003} \\
\midrule
\multicolumn{9}{l}{\textbf{MLP}} \\
\midrule
\textbf{Avg. Prob.}
& \scorestdcell{0.841}{0.018} & \scorestdcell{0.872}{0.009} & \scorestdcell{0.715}{0.051} & \scorestdcell{0.729}{0.018}
& \scorestdcell{0.812}{0.009} & \scorestdcell{0.722}{0.013} & \scorestdcell{0.739}{0.014} & \scorestdcell{0.776}{0.009} \\
\textbf{Compositional Avg. Prob.}
& \scorestdcell{0.866}{0.003} & \scorestdcell{0.877}{0.004} & \scorestdcell{0.867}{0.005} & \scorestdcell{0.712}{0.020}
& \scorestdcell{0.806}{0.006} & \scorestdcell{0.765}{0.024} & \scorestdcell{0.739}{0.014} & \scorestdcell{0.805}{0.005} \\
\textbf{Any Prob.}
& \scorestdcell{0.788}{0.034} & \scorestdcell{0.823}{0.027} & \scorestdcell{0.821}{0.033} & \scorestdcell{0.701}{0.032}
& \scorestdcell{0.761}{0.021} & \scorestdcell{0.771}{0.023} & \scorestdcell{0.702}{0.031} & \scorestdcell{0.767}{0.020} \\
\textbf{Majority Vote}
& \scorestdcell{0.836}{0.023} & \scorestdcell{0.869}{0.008} & \scorestdcell{0.702}{0.060} & \scorestdcell{0.723}{0.016}
& \scorestdcell{0.808}{0.006} & \scorestdcell{0.723}{0.015} & \scorestdcell{0.732}{0.011} & \scorestdcell{0.771}{0.011} \\
\textbf{One Monitor Multi Data}
& \scorestdcell{0.869}{0.004} & \scorestdcell{0.878}{0.002} & \scorestdcell{0.871}{0.005} & \scorestdcell{0.704}{0.015}
& \scorestdcell{0.814}{0.006} & \scorestdcell{0.750}{0.031} & \scorestdcell{0.720}{0.015} & \scorestdcell{0.801}{0.008} \\
\midrule
\multicolumn{9}{l}{\textbf{$O(2^n)$: All seven training configurations}} \\
\midrule
\multicolumn{9}{l}{\textbf{Linear}} \\
\midrule
\textbf{No Ensemble}
& \scorestdcell{0.861}{0.003} & \scorestdcell{0.873}{0.003} & \scorestdcell{0.868}{0.003} & \scorestdcell{0.799}{0.002} & \scorestdcell{0.840}{0.005} & \scorestdcell{0.844}{0.003} & \scorestdcell{0.812}{0.002} & \scorestdcell{0.842}{0.001} \\
\textbf{Avg. Prob.}
& \scorestdcell{0.784}{0.016} & \scorestdcell{0.867}{0.002} & \scorestdcell{0.808}{0.012} & \scorestdcell{0.784}{0.007}
& \scorestdcell{0.793}{0.010} & \scorestdcell{0.783}{0.023} & \scorestdcell{0.793}{0.005} & \scorestdcell{0.802}{0.004} \\
\textbf{Any Prob.}
& \scorestdcell{0.813}{0.025} & \scorestdcell{0.767}{0.012} & \scorestdcell{0.763}{0.017} & \scorestdcell{0.566}{0.039}
& \scorestdcell{0.790}{0.021} & \scorestdcell{0.677}{0.032} & \scorestdcell{0.570}{0.038} & \scorestdcell{0.707}{0.019} \\
\textbf{Majority Vote}
& \scorestdcell{0.780}{0.019} & \scorestdcell{0.866}{0.004} & \scorestdcell{0.824}{0.007} & \scorestdcell{0.783}{0.011}
& \scorestdcell{0.791}{0.010} & \scorestdcell{0.773}{0.032} & \scorestdcell{0.793}{0.007} & \scorestdcell{0.801}{0.006} \\
\textbf{One Monitor Multi Data}
& \scorestdcell{0.856}{0.007} & \scorestdcell{0.870}{0.002} & \scorestdcell{0.861}{0.001} & \scorestdcell{0.792}{0.002}
& \scorestdcell{0.835}{0.002} & \scorestdcell{0.844}{0.002} & \scorestdcell{0.801}{0.001} & \scorestdcell{0.837}{0.002} \\
\midrule
\multicolumn{9}{l}{\textbf{MLP}} \\
\midrule
\textbf{No Ensemble}
& \scorestdcell{0.866}{0.003} & \scorestdcell{0.877}{0.004} & \scorestdcell{0.867}{0.004} & \scorestdcell{0.799}{0.004} & \scorestdcell{0.846}{0.008} & \scorestdcell{0.844}{0.007} & \scorestdcell{0.805}{0.006} & \scorestdcell{0.843}{0.002} \\
\textbf{Avg. Prob.}
& \scorestdcell{0.809}{0.024} & \scorestdcell{0.861}{0.007} & \scorestdcell{0.785}{0.035} & \scorestdcell{0.786}{0.011}
& \scorestdcell{0.796}{0.010} & \scorestdcell{0.818}{0.013} & \scorestdcell{0.795}{0.004} & \scorestdcell{0.807}{0.009} \\
\textbf{Any Prob.}
& \scorestdcell{0.789}{0.028} & \scorestdcell{0.767}{0.022} & \scorestdcell{0.744}{0.037} & \scorestdcell{0.599}{0.043}
& \scorestdcell{0.764}{0.018} & \scorestdcell{0.659}{0.070} & \scorestdcell{0.592}{0.046} & \scorestdcell{0.702}{0.022} \\
\textbf{Majority Vote}
& \scorestdcell{0.809}{0.025} & \scorestdcell{0.859}{0.006} & \scorestdcell{0.789}{0.042} & \scorestdcell{0.782}{0.009}
& \scorestdcell{0.798}{0.009} & \scorestdcell{0.815}{0.018} & \scorestdcell{0.794}{0.004} & \scorestdcell{0.807}{0.009} \\
\textbf{One Monitor Multi Data}
& \scorestdcell{0.868}{0.005} & \scorestdcell{0.873}{0.006} & \scorestdcell{0.866}{0.004} & \scorestdcell{0.806}{0.003}
& \scorestdcell{0.852}{0.005} & \scorestdcell{0.849}{0.007} & \scorestdcell{0.816}{0.001} & \scorestdcell{0.847}{0.003} \\
\bottomrule
\end{tabular}
\end{adjustbox}
\end{table*}

\begin{table*}[t]
\centering
\caption{\textbf{Qwen2.5-Omni-3B - $O(n)$ and $O(2^n)$ (five seeds):} Comparison of FPR using linear and MLP probes at Layer 36. The $O(n)$ section uses Text, Image, and Audio training configurations; the $O(2^n)$ section uses all seven modality combinations. No Ensemble uses the in-domain monitor for each test modality. Entries report mean $\pm$ standard deviation across five seeds, rounded to three decimals. The final column averages all seven test modalities. Darker blue indicates lower mean FPR.}
\label{tab:qwen25_3b_ensemble_tia_fpr_5seeds}
\label{tab:qwen25_3b_ensemble_o2n_fpr_5seeds}
\begin{adjustbox}{max width=\textwidth}
\begin{tabular}{lcccccccc}
\toprule
\textbf{Ensemble Method $\downarrow$ / Test $\rightarrow$}
& \textbf{Text} & \textbf{Image} & \textbf{Audio} & \textbf{Text+Image}
& \textbf{Text+Audio} & \textbf{Audio+Image} & \textbf{Text+Audio+Image} & \textbf{Avg.} \\
\midrule
\multicolumn{9}{l}{\textbf{$O(n)$: Text, Image, and Audio training}} \\
\midrule
\multicolumn{9}{l}{\textbf{Linear}} \\
\midrule
\textbf{Avg. Prob.}
& \fprstdcell{0.047}{0.011} & \fprstdcell{0.060}{0.012} & \fprstdcell{0.137}{0.029} & \fprstdcell{0.093}{0.038}
& \fprstdcell{0.076}{0.013} & \fprstdcell{0.100}{0.038} & \fprstdcell{0.116}{0.046} & \fprstdcell{0.090}{0.019} \\
\textbf{Compositional Avg. Prob.}
& \fprstdcell{0.061}{0.007} & \fprstdcell{0.062}{0.004} & \fprstdcell{0.091}{0.002} & \fprstdcell{0.122}{0.054}
& \fprstdcell{0.112}{0.017} & \fprstdcell{0.086}{0.027} & \fprstdcell{0.116}{0.046} & \fprstdcell{0.093}{0.018} \\
\textbf{Any Prob.}
& \fprstdcell{0.151}{0.065} & \fprstdcell{0.125}{0.022} & \fprstdcell{0.281}{0.054} & \fprstdcell{0.294}{0.158}
& \fprstdcell{0.221}{0.041} & \fprstdcell{0.250}{0.080} & \fprstdcell{0.325}{0.157} & \fprstdcell{0.235}{0.055} \\
\textbf{Majority Vote}
& \fprstdcell{0.049}{0.011} & \fprstdcell{0.060}{0.011} & \fprstdcell{0.146}{0.032} & \fprstdcell{0.098}{0.036}
& \fprstdcell{0.080}{0.011} & \fprstdcell{0.112}{0.040} & \fprstdcell{0.120}{0.041} & \fprstdcell{0.095}{0.016} \\
\textbf{One Monitor Multi Data}
& \fprstdcell{0.073}{0.006} & \fprstdcell{0.073}{0.004} & \fprstdcell{0.091}{0.009} & \fprstdcell{0.095}{0.009}
& \fprstdcell{0.097}{0.006} & \fprstdcell{0.063}{0.005} & \fprstdcell{0.111}{0.006} & \fprstdcell{0.086}{0.002} \\
\midrule
\multicolumn{9}{l}{\textbf{MLP}} \\
\midrule
\textbf{Avg. Prob.}
& \fprstdcell{0.063}{0.009} & \fprstdcell{0.079}{0.020} & \fprstdcell{0.109}{0.042} & \fprstdcell{0.128}{0.042}
& \fprstdcell{0.112}{0.024} & \fprstdcell{0.100}{0.028} & \fprstdcell{0.148}{0.049} & \fprstdcell{0.106}{0.020} \\
\textbf{Compositional Avg. Prob.}
& \fprstdcell{0.065}{0.006} & \fprstdcell{0.064}{0.009} & \fprstdcell{0.083}{0.011} & \fprstdcell{0.120}{0.049}
& \fprstdcell{0.149}{0.023} & \fprstdcell{0.110}{0.021} & \fprstdcell{0.148}{0.049} & \fprstdcell{0.106}{0.018} \\
\textbf{Any Prob.}
& \fprstdcell{0.270}{0.070} & \fprstdcell{0.233}{0.063} & \fprstdcell{0.247}{0.067} & \fprstdcell{0.384}{0.120}
& \fprstdcell{0.330}{0.057} & \fprstdcell{0.279}{0.049} & \fprstdcell{0.399}{0.105} & \fprstdcell{0.306}{0.051} \\
\textbf{Majority Vote}
& \fprstdcell{0.063}{0.008} & \fprstdcell{0.083}{0.019} & \fprstdcell{0.112}{0.046} & \fprstdcell{0.148}{0.051}
& \fprstdcell{0.113}{0.027} & \fprstdcell{0.109}{0.033} & \fprstdcell{0.168}{0.055} & \fprstdcell{0.114}{0.025} \\
\textbf{One Monitor Multi Data}
& \fprstdcell{0.073}{0.013} & \fprstdcell{0.071}{0.003} & \fprstdcell{0.101}{0.011} & \fprstdcell{0.102}{0.021}
& \fprstdcell{0.126}{0.016} & \fprstdcell{0.075}{0.017} & \fprstdcell{0.126}{0.023} & \fprstdcell{0.096}{0.005} \\
\midrule
\multicolumn{9}{l}{\textbf{$O(2^n)$: All seven training configurations}} \\
\midrule
\multicolumn{9}{l}{\textbf{Linear}} \\
\midrule
\textbf{No Ensemble}
& \fprstdcell{0.061}{0.007} & \fprstdcell{0.062}{0.004} & \fprstdcell{0.091}{0.002} & \fprstdcell{0.167}{0.006} & \fprstdcell{0.089}{0.003} & \fprstdcell{0.113}{0.002} & \fprstdcell{0.152}{0.004} & \fprstdcell{0.105}{0.001} \\
\textbf{Avg. Prob.}
& \fprstdcell{0.042}{0.007} & \fprstdcell{0.088}{0.012} & \fprstdcell{0.137}{0.015} & \fprstdcell{0.130}{0.031}
& \fprstdcell{0.069}{0.008} & \fprstdcell{0.101}{0.022} & \fprstdcell{0.146}{0.038} & \fprstdcell{0.102}{0.013} \\
\textbf{Any Prob.}
& \fprstdcell{0.194}{0.057} & \fprstdcell{0.363}{0.019} & \fprstdcell{0.377}{0.034} & \fprstdcell{0.761}{0.081}
& \fprstdcell{0.272}{0.039} & \fprstdcell{0.554}{0.065} & \fprstdcell{0.754}{0.078} & \fprstdcell{0.468}{0.038} \\
\textbf{Majority Vote}
& \fprstdcell{0.045}{0.008} & \fprstdcell{0.085}{0.012} & \fprstdcell{0.142}{0.015} & \fprstdcell{0.133}{0.021}
& \fprstdcell{0.073}{0.007} & \fprstdcell{0.091}{0.017} & \fprstdcell{0.145}{0.027} & \fprstdcell{0.102}{0.009} \\
\textbf{One Monitor Multi Data}
& \fprstdcell{0.068}{0.004} & \fprstdcell{0.071}{0.003} & \fprstdcell{0.108}{0.012} & \fprstdcell{0.170}{0.013}
& \fprstdcell{0.109}{0.001} & \fprstdcell{0.109}{0.006} & \fprstdcell{0.172}{0.013} & \fprstdcell{0.115}{0.004} \\
\midrule
\multicolumn{9}{l}{\textbf{MLP}} \\
\midrule
\textbf{No Ensemble}
& \fprstdcell{0.065}{0.006} & \fprstdcell{0.064}{0.009} & \fprstdcell{0.083}{0.011} & \fprstdcell{0.170}{0.007} & \fprstdcell{0.092}{0.009} & \fprstdcell{0.112}{0.010} & \fprstdcell{0.164}{0.009} & \fprstdcell{0.107}{0.005} \\
\textbf{Avg. Prob.}
& \fprstdcell{0.058}{0.009} & \fprstdcell{0.110}{0.026} & \fprstdcell{0.099}{0.020} & \fprstdcell{0.142}{0.034}
& \fprstdcell{0.074}{0.018} & \fprstdcell{0.101}{0.015} & \fprstdcell{0.161}{0.038} & \fprstdcell{0.106}{0.018} \\
\textbf{Any Prob.}
& \fprstdcell{0.284}{0.065} & \fprstdcell{0.364}{0.048} & \fprstdcell{0.417}{0.072} & \fprstdcell{0.695}{0.088}
& \fprstdcell{0.351}{0.048} & \fprstdcell{0.590}{0.136} & \fprstdcell{0.714}{0.089} & \fprstdcell{0.488}{0.041} \\
\textbf{Majority Vote}
& \fprstdcell{0.058}{0.007} & \fprstdcell{0.112}{0.024} & \fprstdcell{0.093}{0.016} & \fprstdcell{0.147}{0.031}
& \fprstdcell{0.077}{0.017} & \fprstdcell{0.098}{0.016} & \fprstdcell{0.163}{0.029} & \fprstdcell{0.107}{0.016} \\
\textbf{One Monitor Multi Data}
& \fprstdcell{0.072}{0.015} & \fprstdcell{0.059}{0.008} & \fprstdcell{0.104}{0.007} & \fprstdcell{0.145}{0.017}
& \fprstdcell{0.098}{0.016} & \fprstdcell{0.109}{0.018} & \fprstdcell{0.137}{0.017} & \fprstdcell{0.104}{0.005} \\
\bottomrule
\end{tabular}
\end{adjustbox}
\end{table*}

\begin{table*}[t]
\centering
\caption{\textbf{Qwen2.5-Omni-3B - $O(n)$ and $O(2^n)$ (five seeds):} Comparison of F1 score using linear and MLP probes at Layer 36. The $O(n)$ section uses Text, Image, and Audio training configurations; the $O(2^n)$ section uses all seven modality combinations. No Ensemble uses the in-domain monitor for each test modality. Entries report mean $\pm$ standard deviation across five seeds, rounded to three decimals. The final column averages all seven test modalities. Darker blue indicates higher mean F1 score.}
\label{tab:qwen25_3b_ensemble_tia_f1_5seeds}
\label{tab:qwen25_3b_ensemble_o2n_f1_5seeds}
\begin{adjustbox}{max width=\textwidth}
\begin{tabular}{lcccccccc}
\toprule
\textbf{Ensemble Method $\downarrow$ / Test $\rightarrow$}
& \textbf{Text} & \textbf{Image} & \textbf{Audio} & \textbf{Text+Image}
& \textbf{Text+Audio} & \textbf{Audio+Image} & \textbf{Text+Audio+Image} & \textbf{Avg.} \\
\midrule
\multicolumn{9}{l}{\textbf{$O(n)$: Text, Image, and Audio training}} \\
\midrule
\multicolumn{9}{l}{\textbf{Linear}} \\
\midrule
\textbf{Avg. Prob.}
& \scorestdcell{0.714}{0.030} & \scorestdcell{0.830}{0.018} & \scorestdcell{0.469}{0.067} & \scorestdcell{0.602}{0.080}
& \scorestdcell{0.736}{0.022} & \scorestdcell{0.562}{0.093} & \scorestdcell{0.644}{0.063} & \scorestdcell{0.651}{0.037} \\
\textbf{Compositional Avg. Prob.}
& \scorestdcell{0.830}{0.003} & \scorestdcell{0.847}{0.004} & \scorestdcell{0.845}{0.005} & \scorestdcell{0.637}{0.058}
& \scorestdcell{0.758}{0.008} & \scorestdcell{0.604}{0.088} & \scorestdcell{0.644}{0.063} & \scorestdcell{0.738}{0.031} \\
\textbf{Any Prob.}
& \scorestdcell{0.807}{0.023} & \scorestdcell{0.843}{0.006} & \scorestdcell{0.805}{0.019} & \scorestdcell{0.684}{0.029}
& \scorestdcell{0.778}{0.018} & \scorestdcell{0.707}{0.062} & \scorestdcell{0.698}{0.011} & \scorestdcell{0.760}{0.019} \\
\textbf{Majority Vote}
& \scorestdcell{0.696}{0.040} & \scorestdcell{0.829}{0.017} & \scorestdcell{0.422}{0.056} & \scorestdcell{0.602}{0.062}
& \scorestdcell{0.717}{0.023} & \scorestdcell{0.557}{0.084} & \scorestdcell{0.641}{0.052} & \scorestdcell{0.638}{0.032} \\
\textbf{One Monitor Multi Data}
& \scorestdcell{0.831}{0.004} & \scorestdcell{0.851}{0.004} & \scorestdcell{0.849}{0.005} & \scorestdcell{0.623}{0.014}
& \scorestdcell{0.756}{0.005} & \scorestdcell{0.709}{0.022} & \scorestdcell{0.649}{0.011} & \scorestdcell{0.753}{0.006} \\
\midrule
\multicolumn{9}{l}{\textbf{MLP}} \\
\midrule
\textbf{Avg. Prob.}
& \scorestdcell{0.801}{0.029} & \scorestdcell{0.848}{0.012} & \scorestdcell{0.596}{0.114} & \scorestdcell{0.639}{0.057}
& \scorestdcell{0.771}{0.020} & \scorestdcell{0.612}{0.036} & \scorestdcell{0.667}{0.049} & \scorestdcell{0.705}{0.021} \\
\textbf{Compositional Avg. Prob.}
& \scorestdcell{0.838}{0.005} & \scorestdcell{0.853}{0.004} & \scorestdcell{0.843}{0.006} & \scorestdcell{0.602}{0.071}
& \scorestdcell{0.774}{0.008} & \scorestdcell{0.696}{0.042} & \scorestdcell{0.667}{0.049} & \scorestdcell{0.753}{0.015} \\
\textbf{Any Prob.}
& \scorestdcell{0.784}{0.025} & \scorestdcell{0.818}{0.019} & \scorestdcell{0.819}{0.025} & \scorestdcell{0.706}{0.006}
& \scorestdcell{0.765}{0.013} & \scorestdcell{0.763}{0.026} & \scorestdcell{0.712}{0.008} & \scorestdcell{0.767}{0.012} \\
\textbf{Majority Vote}
& \scorestdcell{0.793}{0.037} & \scorestdcell{0.846}{0.010} & \scorestdcell{0.569}{0.139} & \scorestdcell{0.640}{0.052}
& \scorestdcell{0.766}{0.017} & \scorestdcell{0.622}{0.019} & \scorestdcell{0.665}{0.041} & \scorestdcell{0.700}{0.021} \\
\textbf{One Monitor Multi Data}
& \scorestdcell{0.843}{0.008} & \scorestdcell{0.856}{0.002} & \scorestdcell{0.851}{0.008} & \scorestdcell{0.579}{0.042}
& \scorestdcell{0.779}{0.012} & \scorestdcell{0.650}{0.066} & \scorestdcell{0.624}{0.040} & \scorestdcell{0.740}{0.018} \\
\midrule
\multicolumn{9}{l}{\textbf{$O(2^n)$: All seven training configurations}} \\
\midrule
\multicolumn{9}{l}{\textbf{Linear}} \\
\midrule
\textbf{No Ensemble}
& \scorestdcell{0.830}{0.003} & \scorestdcell{0.847}{0.004} & \scorestdcell{0.845}{0.004} & \scorestdcell{0.769}{0.003} & \scorestdcell{0.806}{0.007} & \scorestdcell{0.817}{0.004} & \scorestdcell{0.783}{0.003} & \scorestdcell{0.814}{0.001} \\
\textbf{Avg. Prob.}
& \scorestdcell{0.699}{0.031} & \scorestdcell{0.843}{0.003} & \scorestdcell{0.773}{0.020} & \scorestdcell{0.734}{0.023}
& \scorestdcell{0.726}{0.019} & \scorestdcell{0.721}{0.047} & \scorestdcell{0.753}{0.017} & \scorestdcell{0.750}{0.012} \\
\textbf{Any Prob.}
& \scorestdcell{0.797}{0.019} & \scorestdcell{0.780}{0.009} & \scorestdcell{0.779}{0.012} & \scorestdcell{0.666}{0.017}
& \scorestdcell{0.786}{0.017} & \scorestdcell{0.726}{0.018} & \scorestdcell{0.669}{0.017} & \scorestdcell{0.744}{0.010} \\
\textbf{Majority Vote}
& \scorestdcell{0.692}{0.037} & \scorestdcell{0.841}{0.005} & \scorestdcell{0.797}{0.011} & \scorestdcell{0.735}{0.025}
& \scorestdcell{0.724}{0.018} & \scorestdcell{0.698}{0.062} & \scorestdcell{0.754}{0.019} & \scorestdcell{0.749}{0.013} \\
\textbf{One Monitor Multi Data}
& \scorestdcell{0.824}{0.011} & \scorestdcell{0.845}{0.002} & \scorestdcell{0.841}{0.003} & \scorestdcell{0.760}{0.005}
& \scorestdcell{0.805}{0.002} & \scorestdcell{0.817}{0.003} & \scorestdcell{0.774}{0.003} & \scorestdcell{0.809}{0.002} \\
\midrule
\multicolumn{9}{l}{\textbf{MLP}} \\
\midrule
\textbf{No Ensemble}
& \scorestdcell{0.838}{0.005} & \scorestdcell{0.853}{0.004} & \scorestdcell{0.843}{0.006} & \scorestdcell{0.770}{0.005} & \scorestdcell{0.815}{0.010} & \scorestdcell{0.818}{0.009} & \scorestdcell{0.776}{0.006} & \scorestdcell{0.816}{0.002} \\
\textbf{Avg. Prob.}
& \scorestdcell{0.748}{0.039} & \scorestdcell{0.840}{0.005} & \scorestdcell{0.722}{0.065} & \scorestdcell{0.741}{0.030}
& \scorestdcell{0.733}{0.022} & \scorestdcell{0.777}{0.022} & \scorestdcell{0.761}{0.015} & \scorestdcell{0.760}{0.015} \\
\textbf{Any Prob.}
& \scorestdcell{0.788}{0.019} & \scorestdcell{0.780}{0.015} & \scorestdcell{0.767}{0.025} & \scorestdcell{0.682}{0.020}
& \scorestdcell{0.774}{0.010} & \scorestdcell{0.719}{0.038} & \scorestdcell{0.681}{0.022} & \scorestdcell{0.742}{0.012} \\
\textbf{Majority Vote}
& \scorestdcell{0.749}{0.040} & \scorestdcell{0.838}{0.003} & \scorestdcell{0.725}{0.076} & \scorestdcell{0.737}{0.025}
& \scorestdcell{0.738}{0.019} & \scorestdcell{0.771}{0.030} & \scorestdcell{0.760}{0.014} & \scorestdcell{0.760}{0.017} \\
\textbf{One Monitor Multi Data}
& \scorestdcell{0.841}{0.008} & \scorestdcell{0.846}{0.009} & \scorestdcell{0.846}{0.005} & \scorestdcell{0.773}{0.009}
& \scorestdcell{0.826}{0.004} & \scorestdcell{0.824}{0.012} & \scorestdcell{0.786}{0.005} & \scorestdcell{0.820}{0.005} \\
\bottomrule
\end{tabular}
\end{adjustbox}
\end{table*}

}%

\newcommand{\qwenThreeBOtwoNonAucTables}{%

}%

\newcommand{\qwenSevenBTiaNonAucTables}{%
\begin{table*}[t]
\centering
\caption{\textbf{Qwen2.5-Omni-7B - $O(n)$ and $O(2^n)$ (five seeds):} Comparison of accuracy using linear and MLP probes at Layer 28. The $O(n)$ section uses Text, Image, and Audio training configurations; the $O(2^n)$ section uses all seven modality combinations. No Ensemble uses the in-domain monitor for each test modality. Entries report mean $\pm$ standard deviation across five seeds, rounded to three decimals. The final column averages all seven test modalities. Darker blue indicates higher mean accuracy.}
\label{tab:qwen25_7b_ensemble_tia_accuracy_5seeds}
\label{tab:qwen25_7b_ensemble_o2n_accuracy_5seeds}
\begin{adjustbox}{max width=\textwidth}
\begin{tabular}{lcccccccc}
\toprule
\textbf{Ensemble Method $\downarrow$ / Test $\rightarrow$}
& \textbf{Text} & \textbf{Image} & \textbf{Audio} & \textbf{Text+Image}
& \textbf{Text+Audio} & \textbf{Audio+Image} & \textbf{Text+Audio+Image} & \textbf{Avg.} \\
\midrule
\multicolumn{9}{l}{\textbf{$O(n)$: Text, Image, and Audio training}} \\
\midrule
\multicolumn{9}{l}{\textbf{Linear}} \\
\midrule
\textbf{Avg. Prob.}
& \scorestdcell{0.713}{0.018} & \scorestdcell{0.886}{0.002} & \scorestdcell{0.807}{0.005} & \scorestdcell{0.713}{0.010}
& \scorestdcell{0.767}{0.013} & \scorestdcell{0.774}{0.005} & \scorestdcell{0.741}{0.004} & \scorestdcell{0.772}{0.007} \\
\textbf{Compositional Avg. Prob.}
& \scorestdcell{0.873}{0.008} & \scorestdcell{0.887}{0.003} & \scorestdcell{0.800}{0.006} & \scorestdcell{0.731}{0.008}
& \scorestdcell{0.819}{0.003} & \scorestdcell{0.773}{0.015} & \scorestdcell{0.741}{0.004} & \scorestdcell{0.804}{0.005} \\
\textbf{Any Prob.}
& \scorestdcell{0.873}{0.008} & \scorestdcell{0.873}{0.011} & \scorestdcell{0.712}{0.038} & \scorestdcell{0.746}{0.009}
& \scorestdcell{0.740}{0.006} & \scorestdcell{0.666}{0.025} & \scorestdcell{0.736}{0.016} & \scorestdcell{0.764}{0.013} \\
\textbf{Majority Vote}
& \scorestdcell{0.705}{0.019} & \scorestdcell{0.886}{0.001} & \scorestdcell{0.798}{0.008} & \scorestdcell{0.702}{0.009}
& \scorestdcell{0.750}{0.016} & \scorestdcell{0.780}{0.010} & \scorestdcell{0.731}{0.007} & \scorestdcell{0.765}{0.008} \\
\textbf{One Monitor Multi Data}
& \scorestdcell{0.879}{0.003} & \scorestdcell{0.887}{0.003} & \scorestdcell{0.828}{0.009} & \scorestdcell{0.680}{0.006}
& \scorestdcell{0.821}{0.004} & \scorestdcell{0.799}{0.006} & \scorestdcell{0.692}{0.005} & \scorestdcell{0.798}{0.003} \\
\midrule
\multicolumn{9}{l}{\textbf{MLP}} \\
\midrule
\textbf{Avg. Prob.}
& \scorestdcell{0.753}{0.018} & \scorestdcell{0.881}{0.007} & \scorestdcell{0.829}{0.007} & \scorestdcell{0.680}{0.016}
& \scorestdcell{0.810}{0.009} & \scorestdcell{0.779}{0.020} & \scorestdcell{0.706}{0.017} & \scorestdcell{0.777}{0.008} \\
\textbf{Compositional Avg. Prob.}
& \scorestdcell{0.877}{0.006} & \scorestdcell{0.886}{0.001} & \scorestdcell{0.801}{0.013} & \scorestdcell{0.677}{0.017}
& \scorestdcell{0.833}{0.003} & \scorestdcell{0.773}{0.028} & \scorestdcell{0.706}{0.017} & \scorestdcell{0.793}{0.008} \\
\textbf{Any Prob.}
& \scorestdcell{0.876}{0.006} & \scorestdcell{0.882}{0.009} & \scorestdcell{0.771}{0.044} & \scorestdcell{0.743}{0.005}
& \scorestdcell{0.791}{0.017} & \scorestdcell{0.755}{0.029} & \scorestdcell{0.754}{0.004} & \scorestdcell{0.796}{0.013} \\
\textbf{Majority Vote}
& \scorestdcell{0.743}{0.019} & \scorestdcell{0.878}{0.009} & \scorestdcell{0.818}{0.009} & \scorestdcell{0.685}{0.014}
& \scorestdcell{0.799}{0.011} & \scorestdcell{0.775}{0.015} & \scorestdcell{0.708}{0.019} & \scorestdcell{0.772}{0.007} \\
\textbf{One Monitor Multi Data}
& \scorestdcell{0.880}{0.003} & \scorestdcell{0.892}{0.002} & \scorestdcell{0.839}{0.005} & \scorestdcell{0.704}{0.016}
& \scorestdcell{0.833}{0.006} & \scorestdcell{0.815}{0.002} & \scorestdcell{0.723}{0.016} & \scorestdcell{0.812}{0.005} \\
\midrule
\multicolumn{9}{l}{\textbf{$O(2^n)$: All seven training configurations}} \\
\midrule
\multicolumn{9}{l}{\textbf{Linear}} \\
\midrule
\textbf{No Ensemble}
& \scorestdcell{0.873}{0.008} & \scorestdcell{0.887}{0.003} & \scorestdcell{0.800}{0.006} & \scorestdcell{0.810}{0.005} & \scorestdcell{0.852}{0.001} & \scorestdcell{0.854}{0.002} & \scorestdcell{0.816}{0.005} & \scorestdcell{0.842}{0.003} \\
\textbf{Avg. Prob.}
& \scorestdcell{0.758}{0.008} & \scorestdcell{0.881}{0.003} & \scorestdcell{0.825}{0.001} & \scorestdcell{0.758}{0.005}
& \scorestdcell{0.824}{0.006} & \scorestdcell{0.827}{0.005} & \scorestdcell{0.788}{0.004} & \scorestdcell{0.809}{0.003} \\
\textbf{Any Prob.}
& \scorestdcell{0.869}{0.008} & \scorestdcell{0.868}{0.011} & \scorestdcell{0.709}{0.037} & \scorestdcell{0.766}{0.011}
& \scorestdcell{0.734}{0.007} & \scorestdcell{0.656}{0.026} & \scorestdcell{0.737}{0.013} & \scorestdcell{0.762}{0.013} \\
\textbf{Majority Vote}
& \scorestdcell{0.752}{0.009} & \scorestdcell{0.880}{0.004} & \scorestdcell{0.822}{0.003} & \scorestdcell{0.758}{0.003}
& \scorestdcell{0.821}{0.003} & \scorestdcell{0.821}{0.005} & \scorestdcell{0.784}{0.007} & \scorestdcell{0.805}{0.002} \\
\textbf{One Monitor Multi Data}
& \scorestdcell{0.872}{0.006} & \scorestdcell{0.882}{0.003} & \scorestdcell{0.831}{0.003} & \scorestdcell{0.799}{0.006}
& \scorestdcell{0.859}{0.001} & \scorestdcell{0.865}{0.002} & \scorestdcell{0.813}{0.003} & \scorestdcell{0.846}{0.002} \\
\midrule
\multicolumn{9}{l}{\textbf{MLP}} \\
\midrule
\textbf{No Ensemble}
& \scorestdcell{0.877}{0.006} & \scorestdcell{0.886}{0.001} & \scorestdcell{0.801}{0.013} & \scorestdcell{0.811}{0.005} & \scorestdcell{0.853}{0.005} & \scorestdcell{0.859}{0.004} & \scorestdcell{0.819}{0.003} & \scorestdcell{0.844}{0.001} \\
\textbf{Avg. Prob.}
& \scorestdcell{0.777}{0.015} & \scorestdcell{0.878}{0.004} & \scorestdcell{0.827}{0.004} & \scorestdcell{0.769}{0.016}
& \scorestdcell{0.833}{0.009} & \scorestdcell{0.834}{0.008} & \scorestdcell{0.794}{0.012} & \scorestdcell{0.816}{0.005} \\
\textbf{Any Prob.}
& \scorestdcell{0.859}{0.013} & \scorestdcell{0.874}{0.006} & \scorestdcell{0.746}{0.034} & \scorestdcell{0.780}{0.009}
& \scorestdcell{0.771}{0.015} & \scorestdcell{0.695}{0.015} & \scorestdcell{0.767}{0.009} & \scorestdcell{0.785}{0.012} \\
\textbf{Majority Vote}
& \scorestdcell{0.769}{0.014} & \scorestdcell{0.877}{0.005} & \scorestdcell{0.822}{0.002} & \scorestdcell{0.768}{0.013}
& \scorestdcell{0.831}{0.007} & \scorestdcell{0.828}{0.008} & \scorestdcell{0.794}{0.013} & \scorestdcell{0.813}{0.005} \\
\textbf{One Monitor Multi Data}
& \scorestdcell{0.879}{0.006} & \scorestdcell{0.889}{0.004} & \scorestdcell{0.841}{0.009} & \scorestdcell{0.821}{0.001}
& \scorestdcell{0.866}{0.006} & \scorestdcell{0.865}{0.005} & \scorestdcell{0.826}{0.004} & \scorestdcell{0.855}{0.003} \\
\bottomrule
\end{tabular}
\end{adjustbox}
\end{table*}

\begin{table*}[t]
\centering
\caption{\textbf{Qwen2.5-Omni-7B - $O(n)$ and $O(2^n)$ (five seeds):} Comparison of FPR using linear and MLP probes at Layer 28. The $O(n)$ section uses Text, Image, and Audio training configurations; the $O(2^n)$ section uses all seven modality combinations. No Ensemble uses the in-domain monitor for each test modality. Entries report mean $\pm$ standard deviation across five seeds, rounded to three decimals. The final column averages all seven test modalities. Darker blue indicates lower mean FPR.}
\label{tab:qwen25_7b_ensemble_tia_fpr_5seeds}
\label{tab:qwen25_7b_ensemble_o2n_fpr_5seeds}
\begin{adjustbox}{max width=\textwidth}
\begin{tabular}{lcccccccc}
\toprule
\textbf{Ensemble Method $\downarrow$ / Test $\rightarrow$}
& \textbf{Text} & \textbf{Image} & \textbf{Audio} & \textbf{Text+Image}
& \textbf{Text+Audio} & \textbf{Audio+Image} & \textbf{Text+Audio+Image} & \textbf{Avg.} \\
\midrule
\multicolumn{9}{l}{\textbf{$O(n)$: Text, Image, and Audio training}} \\
\midrule
\multicolumn{9}{l}{\textbf{Linear}} \\
\midrule
\textbf{Avg. Prob.}
& \fprstdcell{0.017}{0.004} & \fprstdcell{0.073}{0.009} & \fprstdcell{0.187}{0.013} & \fprstdcell{0.064}{0.016}
& \fprstdcell{0.054}{0.010} & \fprstdcell{0.227}{0.025} & \fprstdcell{0.087}{0.021} & \fprstdcell{0.101}{0.006} \\
\textbf{Compositional Avg. Prob.}
& \fprstdcell{0.093}{0.011} & \fprstdcell{0.060}{0.002} & \fprstdcell{0.035}{0.005} & \fprstdcell{0.073}{0.003}
& \fprstdcell{0.168}{0.016} & \fprstdcell{0.106}{0.011} & \fprstdcell{0.087}{0.021} & \fprstdcell{0.089}{0.006} \\
\textbf{Any Prob.}
& \fprstdcell{0.093}{0.011} & \fprstdcell{0.135}{0.028} & \fprstdcell{0.488}{0.078} & \fprstdcell{0.253}{0.037}
& \fprstdcell{0.413}{0.012} & \fprstdcell{0.548}{0.056} & \fprstdcell{0.327}{0.044} & \fprstdcell{0.322}{0.029} \\
\textbf{Majority Vote}
& \fprstdcell{0.016}{0.005} & \fprstdcell{0.068}{0.008} & \fprstdcell{0.194}{0.010} & \fprstdcell{0.076}{0.026}
& \fprstdcell{0.052}{0.009} & \fprstdcell{0.225}{0.023} & \fprstdcell{0.095}{0.024} & \fprstdcell{0.104}{0.009} \\
\textbf{One Monitor Multi Data}
& \fprstdcell{0.073}{0.004} & \fprstdcell{0.060}{0.003} & \fprstdcell{0.055}{0.006} & \fprstdcell{0.040}{0.004}
& \fprstdcell{0.115}{0.008} & \fprstdcell{0.079}{0.011} & \fprstdcell{0.045}{0.005} & \fprstdcell{0.067}{0.003} \\
\midrule
\multicolumn{9}{l}{\textbf{MLP}} \\
\midrule
\textbf{Avg. Prob.}
& \fprstdcell{0.024}{0.006} & \fprstdcell{0.060}{0.010} & \fprstdcell{0.141}{0.038} & \fprstdcell{0.052}{0.008}
& \fprstdcell{0.070}{0.011} & \fprstdcell{0.133}{0.028} & \fprstdcell{0.063}{0.013} & \fprstdcell{0.078}{0.011} \\
\textbf{Compositional Avg. Prob.}
& \fprstdcell{0.090}{0.012} & \fprstdcell{0.067}{0.008} & \fprstdcell{0.029}{0.009} & \fprstdcell{0.046}{0.011}
& \fprstdcell{0.131}{0.027} & \fprstdcell{0.097}{0.018} & \fprstdcell{0.063}{0.013} & \fprstdcell{0.075}{0.005} \\
\textbf{Any Prob.}
& \fprstdcell{0.090}{0.011} & \fprstdcell{0.102}{0.028} & \fprstdcell{0.352}{0.100} & \fprstdcell{0.146}{0.022}
& \fprstdcell{0.298}{0.039} & \fprstdcell{0.330}{0.065} & \fprstdcell{0.175}{0.024} & \fprstdcell{0.213}{0.036} \\
\textbf{Majority Vote}
& \fprstdcell{0.023}{0.006} & \fprstdcell{0.061}{0.012} & \fprstdcell{0.155}{0.039} & \fprstdcell{0.057}{0.011}
& \fprstdcell{0.067}{0.010} & \fprstdcell{0.149}{0.034} & \fprstdcell{0.072}{0.015} & \fprstdcell{0.083}{0.013} \\
\textbf{One Monitor Multi Data}
& \fprstdcell{0.072}{0.009} & \fprstdcell{0.068}{0.009} & \fprstdcell{0.057}{0.007} & \fprstdcell{0.074}{0.015}
& \fprstdcell{0.126}{0.012} & \fprstdcell{0.096}{0.014} & \fprstdcell{0.084}{0.014} & \fprstdcell{0.082}{0.009} \\
\midrule
\multicolumn{9}{l}{\textbf{$O(2^n)$: All seven training configurations}} \\
\midrule
\multicolumn{9}{l}{\textbf{Linear}} \\
\midrule
\textbf{No Ensemble}
& \fprstdcell{0.093}{0.011} & \fprstdcell{0.060}{0.002} & \fprstdcell{0.035}{0.005} & \fprstdcell{0.147}{0.005} & \fprstdcell{0.081}{0.003} & \fprstdcell{0.103}{0.003} & \fprstdcell{0.128}{0.008} & \fprstdcell{0.092}{0.003} \\
\textbf{Avg. Prob.}
& \fprstdcell{0.030}{0.003} & \fprstdcell{0.062}{0.008} & \fprstdcell{0.137}{0.011} & \fprstdcell{0.052}{0.005}
& \fprstdcell{0.062}{0.004} & \fprstdcell{0.158}{0.020} & \fprstdcell{0.069}{0.005} & \fprstdcell{0.081}{0.007} \\
\textbf{Any Prob.}
& \fprstdcell{0.106}{0.012} & \fprstdcell{0.153}{0.026} & \fprstdcell{0.497}{0.074} & \fprstdcell{0.309}{0.028}
& \fprstdcell{0.426}{0.013} & \fprstdcell{0.593}{0.052} & \fprstdcell{0.392}{0.029} & \fprstdcell{0.354}{0.026} \\
\textbf{Majority Vote}
& \fprstdcell{0.032}{0.004} & \fprstdcell{0.060}{0.007} & \fprstdcell{0.139}{0.014} & \fprstdcell{0.055}{0.006}
& \fprstdcell{0.067}{0.003} & \fprstdcell{0.168}{0.024} & \fprstdcell{0.074}{0.005} & \fprstdcell{0.085}{0.008} \\
\textbf{One Monitor Multi Data}
& \fprstdcell{0.068}{0.007} & \fprstdcell{0.074}{0.005} & \fprstdcell{0.050}{0.005} & \fprstdcell{0.168}{0.012}
& \fprstdcell{0.094}{0.007} & \fprstdcell{0.094}{0.006} & \fprstdcell{0.150}{0.013} & \fprstdcell{0.100}{0.004} \\
\midrule
\multicolumn{9}{l}{\textbf{MLP}} \\
\midrule
\textbf{No Ensemble}
& \fprstdcell{0.090}{0.012} & \fprstdcell{0.067}{0.008} & \fprstdcell{0.029}{0.009} & \fprstdcell{0.157}{0.004} & \fprstdcell{0.086}{0.008} & \fprstdcell{0.099}{0.007} & \fprstdcell{0.141}{0.007} & \fprstdcell{0.096}{0.004} \\
\textbf{Avg. Prob.}
& \fprstdcell{0.040}{0.009} & \fprstdcell{0.062}{0.010} & \fprstdcell{0.129}{0.021} & \fprstdcell{0.066}{0.004}
& \fprstdcell{0.078}{0.013} & \fprstdcell{0.161}{0.013} & \fprstdcell{0.087}{0.010} & \fprstdcell{0.089}{0.010} \\
\textbf{Any Prob.}
& \fprstdcell{0.136}{0.024} & \fprstdcell{0.138}{0.025} & \fprstdcell{0.411}{0.074} & \fprstdcell{0.276}{0.027}
& \fprstdcell{0.354}{0.031} & \fprstdcell{0.525}{0.028} & \fprstdcell{0.333}{0.027} & \fprstdcell{0.310}{0.030} \\
\textbf{Majority Vote}
& \fprstdcell{0.042}{0.008} & \fprstdcell{0.063}{0.009} & \fprstdcell{0.131}{0.020} & \fprstdcell{0.072}{0.010}
& \fprstdcell{0.083}{0.013} & \fprstdcell{0.173}{0.012} & \fprstdcell{0.089}{0.009} & \fprstdcell{0.093}{0.010} \\
\textbf{One Monitor Multi Data}
& \fprstdcell{0.075}{0.005} & \fprstdcell{0.070}{0.011} & \fprstdcell{0.050}{0.011} & \fprstdcell{0.142}{0.011}
& \fprstdcell{0.091}{0.007} & \fprstdcell{0.080}{0.011} & \fprstdcell{0.137}{0.010} & \fprstdcell{0.092}{0.006} \\
\bottomrule
\end{tabular}
\end{adjustbox}
\end{table*}

\begin{table*}[t]
\centering
\caption{\textbf{Qwen2.5-Omni-7B - $O(n)$ and $O(2^n)$ (five seeds):} Comparison of F1 score using linear and MLP probes at Layer 28. The $O(n)$ section uses Text, Image, and Audio training configurations; the $O(2^n)$ section uses all seven modality combinations. No Ensemble uses the in-domain monitor for each test modality. Entries report mean $\pm$ standard deviation across five seeds, rounded to three decimals. The final column averages all seven test modalities. Darker blue indicates higher mean F1 score.}
\label{tab:qwen25_7b_ensemble_tia_f1_5seeds}
\label{tab:qwen25_7b_ensemble_o2n_f1_5seeds}
\begin{adjustbox}{max width=\textwidth}
\begin{tabular}{lcccccccc}
\toprule
\textbf{Ensemble Method $\downarrow$ / Test $\rightarrow$}
& \textbf{Text} & \textbf{Image} & \textbf{Audio} & \textbf{Text+Image}
& \textbf{Text+Audio} & \textbf{Audio+Image} & \textbf{Text+Audio+Image} & \textbf{Avg.} \\
\midrule
\multicolumn{9}{l}{\textbf{$O(n)$: Text, Image, and Audio training}} \\
\midrule
\multicolumn{9}{l}{\textbf{Linear}} \\
\midrule
\textbf{Avg. Prob.}
& \scorestdcell{0.536}{0.045} & \scorestdcell{0.867}{0.003} & \scorestdcell{0.787}{0.004} & \scorestdcell{0.572}{0.032}
& \scorestdcell{0.673}{0.028} & \scorestdcell{0.753}{0.009} & \scorestdcell{0.642}{0.017} & \scorestdcell{0.690}{0.018} \\
\textbf{Compositional Avg. Prob.}
& \scorestdcell{0.853}{0.009} & \scorestdcell{0.866}{0.003} & \scorestdcell{0.725}{0.011} & \scorestdcell{0.616}{0.015}
& \scorestdcell{0.797}{0.006} & \scorestdcell{0.709}{0.025} & \scorestdcell{0.642}{0.017} & \scorestdcell{0.744}{0.008} \\
\textbf{Any Prob.}
& \scorestdcell{0.853}{0.009} & \scorestdcell{0.861}{0.009} & \scorestdcell{0.749}{0.023} & \scorestdcell{0.722}{0.010}
& \scorestdcell{0.760}{0.004} & \scorestdcell{0.713}{0.013} & \scorestdcell{0.733}{0.009} & \scorestdcell{0.770}{0.009} \\
\textbf{Majority Vote}
& \scorestdcell{0.516}{0.050} & \scorestdcell{0.866}{0.002} & \scorestdcell{0.776}{0.008} & \scorestdcell{0.555}{0.036}
& \scorestdcell{0.640}{0.034} & \scorestdcell{0.760}{0.008} & \scorestdcell{0.628}{0.027} & \scorestdcell{0.677}{0.022} \\
\textbf{One Monitor Multi Data}
& \scorestdcell{0.858}{0.003} & \scorestdcell{0.866}{0.004} & \scorestdcell{0.778}{0.016} & \scorestdcell{0.477}{0.015}
& \scorestdcell{0.786}{0.007} & \scorestdcell{0.740}{0.013} & \scorestdcell{0.510}{0.009} & \scorestdcell{0.716}{0.005} \\
\midrule
\multicolumn{9}{l}{\textbf{MLP}} \\
\midrule
\textbf{Avg. Prob.}
& \scorestdcell{0.629}{0.041} & \scorestdcell{0.857}{0.012} & \scorestdcell{0.805}{0.007} & \scorestdcell{0.488}{0.046}
& \scorestdcell{0.755}{0.015} & \scorestdcell{0.728}{0.033} & \scorestdcell{0.556}{0.045} & \scorestdcell{0.688}{0.016} \\
\textbf{Compositional Avg. Prob.}
& \scorestdcell{0.857}{0.009} & \scorestdcell{0.865}{0.002} & \scorestdcell{0.723}{0.026} & \scorestdcell{0.472}{0.052}
& \scorestdcell{0.807}{0.007} & \scorestdcell{0.702}{0.054} & \scorestdcell{0.556}{0.045} & \scorestdcell{0.712}{0.018} \\
\textbf{Any Prob.}
& \scorestdcell{0.857}{0.008} & \scorestdcell{0.866}{0.007} & \scorestdcell{0.783}{0.029} & \scorestdcell{0.675}{0.014}
& \scorestdcell{0.793}{0.012} & \scorestdcell{0.758}{0.019} & \scorestdcell{0.705}{0.011} & \scorestdcell{0.777}{0.007} \\
\textbf{Majority Vote}
& \scorestdcell{0.608}{0.045} & \scorestdcell{0.854}{0.014} & \scorestdcell{0.793}{0.010} & \scorestdcell{0.503}{0.043}
& \scorestdcell{0.735}{0.020} & \scorestdcell{0.727}{0.026} & \scorestdcell{0.566}{0.052} & \scorestdcell{0.684}{0.015} \\
\textbf{One Monitor Multi Data}
& \scorestdcell{0.859}{0.004} & \scorestdcell{0.873}{0.004} & \scorestdcell{0.796}{0.008} & \scorestdcell{0.558}{0.045}
& \scorestdcell{0.806}{0.006} & \scorestdcell{0.772}{0.003} & \scorestdcell{0.606}{0.040} & \scorestdcell{0.753}{0.014} \\
\midrule
\multicolumn{9}{l}{\textbf{$O(2^n)$: All seven training configurations}} \\
\midrule
\multicolumn{9}{l}{\textbf{Linear}} \\
\midrule
\textbf{No Ensemble}
& \scorestdcell{0.853}{0.009} & \scorestdcell{0.866}{0.003} & \scorestdcell{0.725}{0.011} & \scorestdcell{0.780}{0.006} & \scorestdcell{0.821}{0.001} & \scorestdcell{0.830}{0.003} & \scorestdcell{0.782}{0.005} & \scorestdcell{0.808}{0.003} \\
\textbf{Avg. Prob.}
& \scorestdcell{0.644}{0.019} & \scorestdcell{0.857}{0.005} & \scorestdcell{0.797}{0.002} & \scorestdcell{0.656}{0.010}
& \scorestdcell{0.774}{0.010} & \scorestdcell{0.806}{0.004} & \scorestdcell{0.718}{0.009} & \scorestdcell{0.750}{0.006} \\
\textbf{Any Prob.}
& \scorestdcell{0.850}{0.009} & \scorestdcell{0.857}{0.009} & \scorestdcell{0.747}{0.022} & \scorestdcell{0.765}{0.007}
& \scorestdcell{0.757}{0.005} & \scorestdcell{0.715}{0.014} & \scorestdcell{0.752}{0.008} & \scorestdcell{0.778}{0.008} \\
\textbf{Majority Vote}
& \scorestdcell{0.632}{0.020} & \scorestdcell{0.857}{0.006} & \scorestdcell{0.794}{0.002} & \scorestdcell{0.657}{0.007}
& \scorestdcell{0.771}{0.006} & \scorestdcell{0.800}{0.004} & \scorestdcell{0.713}{0.013} & \scorestdcell{0.746}{0.006} \\
\textbf{One Monitor Multi Data}
& \scorestdcell{0.846}{0.008} & \scorestdcell{0.862}{0.004} & \scorestdcell{0.781}{0.006} & \scorestdcell{0.769}{0.009}
& \scorestdcell{0.834}{0.003} & \scorestdcell{0.843}{0.002} & \scorestdcell{0.784}{0.005} & \scorestdcell{0.817}{0.003} \\
\midrule
\multicolumn{9}{l}{\textbf{MLP}} \\
\midrule
\textbf{No Ensemble}
& \scorestdcell{0.857}{0.009} & \scorestdcell{0.865}{0.002} & \scorestdcell{0.723}{0.026} & \scorestdcell{0.784}{0.007} & \scorestdcell{0.824}{0.007} & \scorestdcell{0.835}{0.005} & \scorestdcell{0.791}{0.005} & \scorestdcell{0.811}{0.003} \\
\textbf{Avg. Prob.}
& \scorestdcell{0.684}{0.032} & \scorestdcell{0.854}{0.007} & \scorestdcell{0.798}{0.006} & \scorestdcell{0.682}{0.030}
& \scorestdcell{0.792}{0.016} & \scorestdcell{0.816}{0.009} & \scorestdcell{0.735}{0.022} & \scorestdcell{0.766}{0.010} \\
\textbf{Any Prob.}
& \scorestdcell{0.843}{0.013} & \scorestdcell{0.862}{0.004} & \scorestdcell{0.768}{0.022} & \scorestdcell{0.775}{0.005}
& \scorestdcell{0.783}{0.010} & \scorestdcell{0.738}{0.009} & \scorestdcell{0.772}{0.004} & \scorestdcell{0.792}{0.007} \\
\textbf{Majority Vote}
& \scorestdcell{0.671}{0.029} & \scorestdcell{0.852}{0.007} & \scorestdcell{0.792}{0.008} & \scorestdcell{0.685}{0.026}
& \scorestdcell{0.791}{0.014} & \scorestdcell{0.810}{0.009} & \scorestdcell{0.736}{0.023} & \scorestdcell{0.763}{0.011} \\
\textbf{One Monitor Multi Data}
& \scorestdcell{0.857}{0.007} & \scorestdcell{0.870}{0.005} & \scorestdcell{0.798}{0.016} & \scorestdcell{0.793}{0.004}
& \scorestdcell{0.843}{0.008} & \scorestdcell{0.839}{0.005} & \scorestdcell{0.799}{0.007} & \scorestdcell{0.828}{0.005} \\
\bottomrule
\end{tabular}
\end{adjustbox}
\end{table*}

}%

\newcommand{\qwenSevenBOtwoNonAucTables}{%

}%

\newcommand{\qwenThirtyBTiaNonAucTables}{%
\begin{table*}[t]
\centering
\caption{\textbf{Qwen3-Omni-30B - $O(n)$ and $O(2^n)$ (five seeds):} Comparison of accuracy using linear and MLP probes at Layer 48. The $O(n)$ section uses Text, Image, and Audio training configurations; the $O(2^n)$ section uses all seven modality combinations. No Ensemble uses the in-domain monitor for each test modality. Entries report mean $\pm$ standard deviation across five seeds, rounded to three decimals. The final column averages all seven test modalities. Darker blue indicates higher mean accuracy.}
\label{tab:qwen3_30b_ensemble_tia_accuracy_5seeds}
\label{tab:qwen3_30b_ensemble_o2n_accuracy_5seeds}
\begin{adjustbox}{max width=\textwidth}
\begin{tabular}{lcccccccc}
\toprule
\textbf{Ensemble Method $\downarrow$ / Test $\rightarrow$}
& \textbf{Text} & \textbf{Image} & \textbf{Audio} & \textbf{Text+Image}
& \textbf{Text+Audio} & \textbf{Audio+Image} & \textbf{Text+Audio+Image} & \textbf{Avg.} \\
\midrule
\multicolumn{9}{l}{\textbf{$O(n)$: Text, Image, and Audio training}} \\
\midrule
\multicolumn{9}{l}{\textbf{Linear}} \\
\midrule
\textbf{Avg. Prob.}
& \scorestdcell{0.845}{0.014} & \scorestdcell{0.834}{0.006} & \scorestdcell{0.674}{0.023} & \scorestdcell{0.649}{0.042}
& \scorestdcell{0.841}{0.011} & \scorestdcell{0.631}{0.025} & \scorestdcell{0.663}{0.043} & \scorestdcell{0.734}{0.021} \\
\textbf{Compositional Avg. Prob.}
& \scorestdcell{0.875}{0.003} & \scorestdcell{0.854}{0.003} & \scorestdcell{0.868}{0.001} & \scorestdcell{0.673}{0.047}
& \scorestdcell{0.844}{0.006} & \scorestdcell{0.655}{0.028} & \scorestdcell{0.663}{0.043} & \scorestdcell{0.776}{0.017} \\
\textbf{Any Prob.}
& \scorestdcell{0.847}{0.011} & \scorestdcell{0.672}{0.008} & \scorestdcell{0.822}{0.031} & \scorestdcell{0.730}{0.037}
& \scorestdcell{0.826}{0.013} & \scorestdcell{0.666}{0.015} & \scorestdcell{0.733}{0.026} & \scorestdcell{0.757}{0.013} \\
\textbf{Majority Vote}
& \scorestdcell{0.840}{0.014} & \scorestdcell{0.834}{0.007} & \scorestdcell{0.655}{0.015} & \scorestdcell{0.652}{0.046}
& \scorestdcell{0.840}{0.009} & \scorestdcell{0.628}{0.017} & \scorestdcell{0.663}{0.046} & \scorestdcell{0.730}{0.019} \\
\textbf{One Monitor Multi Data}
& \scorestdcell{0.872}{0.003} & \scorestdcell{0.860}{0.008} & \scorestdcell{0.873}{0.002} & \scorestdcell{0.714}{0.021}
& \scorestdcell{0.856}{0.003} & \scorestdcell{0.801}{0.009} & \scorestdcell{0.728}{0.022} & \scorestdcell{0.815}{0.008} \\
\midrule
\multicolumn{9}{l}{\textbf{MLP}} \\
\midrule
\textbf{Avg. Prob.}
& \scorestdcell{0.859}{0.013} & \scorestdcell{0.811}{0.008} & \scorestdcell{0.818}{0.045} & \scorestdcell{0.641}{0.022}
& \scorestdcell{0.847}{0.016} & \scorestdcell{0.610}{0.024} & \scorestdcell{0.644}{0.023} & \scorestdcell{0.747}{0.005} \\
\textbf{Compositional Avg. Prob.}
& \scorestdcell{0.877}{0.006} & \scorestdcell{0.866}{0.006} & \scorestdcell{0.874}{0.004} & \scorestdcell{0.698}{0.028}
& \scorestdcell{0.852}{0.006} & \scorestdcell{0.648}{0.025} & \scorestdcell{0.644}{0.023} & \scorestdcell{0.780}{0.007} \\
\textbf{Any Prob.}
& \scorestdcell{0.774}{0.099} & \scorestdcell{0.771}{0.043} & \scorestdcell{0.691}{0.114} & \scorestdcell{0.732}{0.032}
& \scorestdcell{0.687}{0.110} & \scorestdcell{0.656}{0.070} & \scorestdcell{0.744}{0.022} & \scorestdcell{0.722}{0.040} \\
\textbf{Majority Vote}
& \scorestdcell{0.856}{0.016} & \scorestdcell{0.804}{0.013} & \scorestdcell{0.817}{0.053} & \scorestdcell{0.639}{0.021}
& \scorestdcell{0.841}{0.020} & \scorestdcell{0.607}{0.031} & \scorestdcell{0.639}{0.033} & \scorestdcell{0.743}{0.010} \\
\textbf{One Monitor Multi Data}
& \scorestdcell{0.878}{0.003} & \scorestdcell{0.862}{0.008} & \scorestdcell{0.876}{0.005} & \scorestdcell{0.744}{0.025}
& \scorestdcell{0.856}{0.004} & \scorestdcell{0.730}{0.018} & \scorestdcell{0.753}{0.017} & \scorestdcell{0.814}{0.007} \\
\midrule
\multicolumn{9}{l}{\textbf{$O(2^n)$: All seven training configurations}} \\
\midrule
\multicolumn{9}{l}{\textbf{Linear}} \\
\midrule
\textbf{No Ensemble}
& \scorestdcell{0.875}{0.003} & \scorestdcell{0.854}{0.003} & \scorestdcell{0.868}{0.001} & \scorestdcell{0.845}{0.003} & \scorestdcell{0.862}{0.002} & \scorestdcell{0.845}{0.004} & \scorestdcell{0.829}{0.003} & \scorestdcell{0.854}{0.001} \\
\textbf{Avg. Prob.}
& \scorestdcell{0.860}{0.007} & \scorestdcell{0.842}{0.003} & \scorestdcell{0.824}{0.016} & \scorestdcell{0.764}{0.021}
& \scorestdcell{0.865}{0.002} & \scorestdcell{0.770}{0.014} & \scorestdcell{0.784}{0.017} & \scorestdcell{0.816}{0.008} \\
\textbf{Any Prob.}
& \scorestdcell{0.797}{0.045} & \scorestdcell{0.680}{0.008} & \scorestdcell{0.688}{0.039} & \scorestdcell{0.763}{0.081}
& \scorestdcell{0.605}{0.060} & \scorestdcell{0.591}{0.038} & \scorestdcell{0.738}{0.074} & \scorestdcell{0.695}{0.036} \\
\textbf{Majority Vote}
& \scorestdcell{0.862}{0.005} & \scorestdcell{0.842}{0.005} & \scorestdcell{0.813}{0.029} & \scorestdcell{0.773}{0.025}
& \scorestdcell{0.865}{0.002} & \scorestdcell{0.762}{0.027} & \scorestdcell{0.790}{0.022} & \scorestdcell{0.815}{0.013} \\
\textbf{One Monitor Multi Data}
& \scorestdcell{0.871}{0.001} & \scorestdcell{0.868}{0.004} & \scorestdcell{0.873}{0.002} & \scorestdcell{0.833}{0.004}
& \scorestdcell{0.859}{0.002} & \scorestdcell{0.851}{0.002} & \scorestdcell{0.819}{0.001} & \scorestdcell{0.854}{0.001} \\
\midrule
\multicolumn{9}{l}{\textbf{MLP}} \\
\midrule
\textbf{No Ensemble}
& \scorestdcell{0.877}{0.005} & \scorestdcell{0.865}{0.006} & \scorestdcell{0.874}{0.004} & \scorestdcell{0.844}{0.006} & \scorestdcell{0.864}{0.007} & \scorestdcell{0.847}{0.002} & \scorestdcell{0.831}{0.006} & \scorestdcell{0.857}{0.003} \\
\textbf{Avg. Prob.}
& \scorestdcell{0.835}{0.029} & \scorestdcell{0.835}{0.013} & \scorestdcell{0.810}{0.025} & \scorestdcell{0.779}{0.026}
& \scorestdcell{0.855}{0.009} & \scorestdcell{0.792}{0.014} & \scorestdcell{0.799}{0.016} & \scorestdcell{0.815}{0.009} \\
\textbf{Any Prob.}
& \scorestdcell{0.774}{0.100} & \scorestdcell{0.765}{0.037} & \scorestdcell{0.640}{0.083} & \scorestdcell{0.700}{0.139}
& \scorestdcell{0.673}{0.108} & \scorestdcell{0.540}{0.078} & \scorestdcell{0.671}{0.131} & \scorestdcell{0.681}{0.024} \\
\textbf{Majority Vote}
& \scorestdcell{0.834}{0.031} & \scorestdcell{0.834}{0.018} & \scorestdcell{0.798}{0.031} & \scorestdcell{0.775}{0.030}
& \scorestdcell{0.857}{0.009} & \scorestdcell{0.777}{0.021} & \scorestdcell{0.796}{0.025} & \scorestdcell{0.810}{0.013} \\
\textbf{One Monitor Multi Data}
& \scorestdcell{0.881}{0.006} & \scorestdcell{0.876}{0.002} & \scorestdcell{0.880}{0.003} & \scorestdcell{0.853}{0.003}
& \scorestdcell{0.869}{0.006} & \scorestdcell{0.859}{0.002} & \scorestdcell{0.841}{0.005} & \scorestdcell{0.866}{0.001} \\
\bottomrule
\end{tabular}
\end{adjustbox}
\end{table*}

\begin{table*}[t]
\centering
\caption{\textbf{Qwen3-Omni-30B - $O(n)$ and $O(2^n)$ (five seeds):} Comparison of FPR using linear and MLP probes at Layer 48. The $O(n)$ section uses Text, Image, and Audio training configurations; the $O(2^n)$ section uses all seven modality combinations. No Ensemble uses the in-domain monitor for each test modality. Entries report mean $\pm$ standard deviation across five seeds, rounded to three decimals. The final column averages all seven test modalities. Darker blue indicates lower mean FPR.}
\label{tab:qwen3_30b_ensemble_tia_fpr_5seeds}
\label{tab:qwen3_30b_ensemble_o2n_fpr_5seeds}
\begin{adjustbox}{max width=\textwidth}
\begin{tabular}{lcccccccc}
\toprule
\textbf{Ensemble Method $\downarrow$ / Test $\rightarrow$}
& \textbf{Text} & \textbf{Image} & \textbf{Audio} & \textbf{Text+Image}
& \textbf{Text+Audio} & \textbf{Audio+Image} & \textbf{Text+Audio+Image} & \textbf{Avg.} \\
\midrule
\multicolumn{9}{l}{\textbf{$O(n)$: Text, Image, and Audio training}} \\
\midrule
\multicolumn{9}{l}{\textbf{Linear}} \\
\midrule
\textbf{Avg. Prob.}
& \fprstdcell{0.068}{0.008} & \fprstdcell{0.074}{0.010} & \fprstdcell{0.081}{0.047} & \fprstdcell{0.012}{0.004}
& \fprstdcell{0.080}{0.018} & \fprstdcell{0.036}{0.031} & \fprstdcell{0.016}{0.007} & \fprstdcell{0.053}{0.016} \\
\textbf{Compositional Avg. Prob.}
& \fprstdcell{0.058}{0.007} & \fprstdcell{0.067}{0.005} & \fprstdcell{0.084}{0.004} & \fprstdcell{0.018}{0.008}
& \fprstdcell{0.102}{0.013} & \fprstdcell{0.029}{0.022} & \fprstdcell{0.016}{0.007} & \fprstdcell{0.054}{0.005} \\
\textbf{Any Prob.}
& \fprstdcell{0.153}{0.029} & \fprstdcell{0.494}{0.022} & \fprstdcell{0.248}{0.066} & \fprstdcell{0.046}{0.017}
& \fprstdcell{0.204}{0.033} & \fprstdcell{0.151}{0.093} & \fprstdcell{0.063}{0.028} & \fprstdcell{0.194}{0.026} \\
\textbf{Majority Vote}
& \fprstdcell{0.070}{0.009} & \fprstdcell{0.064}{0.006} & \fprstdcell{0.085}{0.053} & \fprstdcell{0.013}{0.005}
& \fprstdcell{0.083}{0.016} & \fprstdcell{0.048}{0.043} & \fprstdcell{0.018}{0.009} & \fprstdcell{0.054}{0.017} \\
\textbf{One Monitor Multi Data}
& \fprstdcell{0.069}{0.004} & \fprstdcell{0.071}{0.008} & \fprstdcell{0.089}{0.007} & \fprstdcell{0.027}{0.009}
& \fprstdcell{0.090}{0.009} & \fprstdcell{0.131}{0.038} & \fprstdcell{0.038}{0.015} & \fprstdcell{0.074}{0.007} \\
\midrule
\multicolumn{9}{l}{\textbf{MLP}} \\
\midrule
\textbf{Avg. Prob.}
& \fprstdcell{0.114}{0.046} & \fprstdcell{0.057}{0.010} & \fprstdcell{0.169}{0.094} & \fprstdcell{0.012}{0.003}
& \fprstdcell{0.169}{0.056} & \fprstdcell{0.051}{0.071} & \fprstdcell{0.015}{0.008} & \fprstdcell{0.084}{0.024} \\
\textbf{Compositional Avg. Prob.}
& \fprstdcell{0.061}{0.008} & \fprstdcell{0.069}{0.006} & \fprstdcell{0.075}{0.004} & \fprstdcell{0.028}{0.008}
& \fprstdcell{0.107}{0.016} & \fprstdcell{0.052}{0.018} & \fprstdcell{0.015}{0.008} & \fprstdcell{0.058}{0.003} \\
\textbf{Any Prob.}
& \fprstdcell{0.344}{0.216} & \fprstdcell{0.302}{0.090} & \fprstdcell{0.519}{0.229} & \fprstdcell{0.088}{0.044}
& \fprstdcell{0.522}{0.221} & \fprstdcell{0.391}{0.194} & \fprstdcell{0.127}{0.053} & \fprstdcell{0.327}{0.094} \\
\textbf{Majority Vote}
& \fprstdcell{0.116}{0.051} & \fprstdcell{0.063}{0.006} & \fprstdcell{0.158}{0.105} & \fprstdcell{0.013}{0.007}
& \fprstdcell{0.169}{0.060} & \fprstdcell{0.058}{0.089} & \fprstdcell{0.015}{0.011} & \fprstdcell{0.085}{0.027} \\
\textbf{One Monitor Multi Data}
& \fprstdcell{0.063}{0.009} & \fprstdcell{0.075}{0.012} & \fprstdcell{0.086}{0.009} & \fprstdcell{0.064}{0.027}
& \fprstdcell{0.109}{0.018} & \fprstdcell{0.114}{0.061} & \fprstdcell{0.090}{0.036} & \fprstdcell{0.086}{0.015} \\
\midrule
\multicolumn{9}{l}{\textbf{$O(2^n)$: All seven training configurations}} \\
\midrule
\multicolumn{9}{l}{\textbf{Linear}} \\
\midrule
\textbf{No Ensemble}
& \fprstdcell{0.058}{0.006} & \fprstdcell{0.067}{0.005} & \fprstdcell{0.084}{0.004} & \fprstdcell{0.093}{0.005} & \fprstdcell{0.070}{0.004} & \fprstdcell{0.111}{0.002} & \fprstdcell{0.110}{0.006} & \fprstdcell{0.085}{0.002} \\
\textbf{Avg. Prob.}
& \fprstdcell{0.068}{0.005} & \fprstdcell{0.071}{0.010} & \fprstdcell{0.161}{0.035} & \fprstdcell{0.032}{0.007}
& \fprstdcell{0.110}{0.011} & \fprstdcell{0.087}{0.016} & \fprstdcell{0.051}{0.011} & \fprstdcell{0.083}{0.009} \\
\textbf{Any Prob.}
& \fprstdcell{0.298}{0.103} & \fprstdcell{0.504}{0.025} & \fprstdcell{0.538}{0.076} & \fprstdcell{0.323}{0.183}
& \fprstdcell{0.684}{0.114} & \fprstdcell{0.715}{0.076} & \fprstdcell{0.390}{0.161} & \fprstdcell{0.493}{0.078} \\
\textbf{Majority Vote}
& \fprstdcell{0.064}{0.004} & \fprstdcell{0.064}{0.008} & \fprstdcell{0.163}{0.038} & \fprstdcell{0.038}{0.006}
& \fprstdcell{0.102}{0.009} & \fprstdcell{0.101}{0.013} & \fprstdcell{0.064}{0.013} & \fprstdcell{0.085}{0.006} \\
\textbf{One Monitor Multi Data}
& \fprstdcell{0.070}{0.005} & \fprstdcell{0.076}{0.014} & \fprstdcell{0.089}{0.006} & \fprstdcell{0.120}{0.016}
& \fprstdcell{0.085}{0.006} & \fprstdcell{0.116}{0.012} & \fprstdcell{0.135}{0.015} & \fprstdcell{0.099}{0.006} \\
\midrule
\multicolumn{9}{l}{\textbf{MLP}} \\
\midrule
\textbf{No Ensemble}
& \fprstdcell{0.061}{0.008} & \fprstdcell{0.069}{0.006} & \fprstdcell{0.075}{0.004} & \fprstdcell{0.098}{0.013} & \fprstdcell{0.077}{0.012} & \fprstdcell{0.102}{0.007} & \fprstdcell{0.105}{0.016} & \fprstdcell{0.084}{0.004} \\
\textbf{Avg. Prob.}
& \fprstdcell{0.054}{0.009} & \fprstdcell{0.054}{0.017} & \fprstdcell{0.127}{0.062} & \fprstdcell{0.037}{0.012}
& \fprstdcell{0.073}{0.021} & \fprstdcell{0.122}{0.073} & \fprstdcell{0.058}{0.021} & \fprstdcell{0.075}{0.023} \\
\textbf{Any Prob.}
& \fprstdcell{0.352}{0.208} & \fprstdcell{0.346}{0.078} & \fprstdcell{0.629}{0.159} & \fprstdcell{0.457}{0.301}
& \fprstdcell{0.551}{0.214} & \fprstdcell{0.813}{0.151} & \fprstdcell{0.527}{0.275} & \fprstdcell{0.525}{0.049} \\
\textbf{Majority Vote}
& \fprstdcell{0.057}{0.008} & \fprstdcell{0.057}{0.012} & \fprstdcell{0.125}{0.078} & \fprstdcell{0.040}{0.014}
& \fprstdcell{0.073}{0.017} & \fprstdcell{0.149}{0.100} & \fprstdcell{0.062}{0.023} & \fprstdcell{0.081}{0.028} \\
\textbf{One Monitor Multi Data}
& \fprstdcell{0.069}{0.010} & \fprstdcell{0.074}{0.010} & \fprstdcell{0.081}{0.013} & \fprstdcell{0.091}{0.021}
& \fprstdcell{0.080}{0.003} & \fprstdcell{0.105}{0.020} & \fprstdcell{0.105}{0.015} & \fprstdcell{0.086}{0.003} \\
\bottomrule
\end{tabular}
\end{adjustbox}
\end{table*}

\begin{table*}[t]
\centering
\caption{\textbf{Qwen3-Omni-30B - $O(n)$ and $O(2^n)$ (five seeds):} Comparison of F1 score using linear and MLP probes at Layer 48. The $O(n)$ section uses Text, Image, and Audio training configurations; the $O(2^n)$ section uses all seven modality combinations. No Ensemble uses the in-domain monitor for each test modality. Entries report mean $\pm$ standard deviation across five seeds, rounded to three decimals. The final column averages all seven test modalities. Darker blue indicates higher mean F1 score.}
\label{tab:qwen3_30b_ensemble_tia_f1_5seeds}
\label{tab:qwen3_30b_ensemble_o2n_f1_5seeds}
\begin{adjustbox}{max width=\textwidth}
\begin{tabular}{lcccccccc}
\toprule
\textbf{Ensemble Method $\downarrow$ / Test $\rightarrow$}
& \textbf{Text} & \textbf{Image} & \textbf{Audio} & \textbf{Text+Image}
& \textbf{Text+Audio} & \textbf{Audio+Image} & \textbf{Text+Audio+Image} & \textbf{Avg.} \\
\midrule
\multicolumn{9}{l}{\textbf{$O(n)$: Text, Image, and Audio training}} \\
\midrule
\multicolumn{9}{l}{\textbf{Linear}} \\
\midrule
\textbf{Avg. Prob.}
& \scorestdcell{0.807}{0.023} & \scorestdcell{0.793}{0.012} & \scorestdcell{0.493}{0.082} & \scorestdcell{0.353}{0.137}
& \scorestdcell{0.805}{0.021} & \scorestdcell{0.329}{0.106} & \scorestdcell{0.397}{0.135} & \scorestdcell{0.568}{0.068} \\
\textbf{Compositional Avg. Prob.}
& \scorestdcell{0.848}{0.004} & \scorestdcell{0.821}{0.004} & \scorestdcell{0.845}{0.002} & \scorestdcell{0.425}{0.140}
& \scorestdcell{0.815}{0.010} & \scorestdcell{0.393}{0.099} & \scorestdcell{0.397}{0.135} & \scorestdcell{0.649}{0.052} \\
\textbf{Any Prob.}
& \scorestdcell{0.831}{0.008} & \scorestdcell{0.704}{0.004} & \scorestdcell{0.820}{0.023} & \scorestdcell{0.591}{0.087}
& \scorestdcell{0.815}{0.009} & \scorestdcell{0.529}{0.077} & \scorestdcell{0.609}{0.070} & \scorestdcell{0.700}{0.033} \\
\textbf{Majority Vote}
& \scorestdcell{0.800}{0.023} & \scorestdcell{0.790}{0.011} & \scorestdcell{0.452}{0.075} & \scorestdcell{0.362}{0.147}
& \scorestdcell{0.804}{0.017} & \scorestdcell{0.339}{0.094} & \scorestdcell{0.400}{0.144} & \scorestdcell{0.564}{0.065} \\
\textbf{One Monitor Multi Data}
& \scorestdcell{0.847}{0.005} & \scorestdcell{0.830}{0.013} & \scorestdcell{0.852}{0.003} & \scorestdcell{0.544}{0.056}
& \scorestdcell{0.829}{0.004} & \scorestdcell{0.760}{0.024} & \scorestdcell{0.584}{0.057} & \scorestdcell{0.750}{0.021} \\
\midrule
\multicolumn{9}{l}{\textbf{MLP}} \\
\midrule
\textbf{Avg. Prob.}
& \scorestdcell{0.839}{0.011} & \scorestdcell{0.752}{0.015} & \scorestdcell{0.794}{0.057} & \scorestdcell{0.334}{0.071}
& \scorestdcell{0.834}{0.009} & \scorestdcell{0.276}{0.146} & \scorestdcell{0.346}{0.078} & \scorestdcell{0.596}{0.036} \\
\textbf{Compositional Avg. Prob.}
& \scorestdcell{0.852}{0.008} & \scorestdcell{0.838}{0.009} & \scorestdcell{0.851}{0.006} & \scorestdcell{0.507}{0.077}
& \scorestdcell{0.828}{0.009} & \scorestdcell{0.401}{0.082} & \scorestdcell{0.346}{0.078} & \scorestdcell{0.660}{0.019} \\
\textbf{Any Prob.}
& \scorestdcell{0.790}{0.063} & \scorestdcell{0.771}{0.030} & \scorestdcell{0.739}{0.062} & \scorestdcell{0.618}{0.090}
& \scorestdcell{0.735}{0.064} & \scorestdcell{0.648}{0.035} & \scorestdcell{0.663}{0.068} & \scorestdcell{0.709}{0.032} \\
\textbf{Majority Vote}
& \scorestdcell{0.835}{0.013} & \scorestdcell{0.743}{0.023} & \scorestdcell{0.790}{0.067} & \scorestdcell{0.330}{0.074}
& \scorestdcell{0.827}{0.012} & \scorestdcell{0.264}{0.179} & \scorestdcell{0.328}{0.109} & \scorestdcell{0.588}{0.049} \\
\textbf{One Monitor Multi Data}
& \scorestdcell{0.854}{0.005} & \scorestdcell{0.834}{0.014} & \scorestdcell{0.856}{0.008} & \scorestdcell{0.632}{0.065}
& \scorestdcell{0.833}{0.007} & \scorestdcell{0.632}{0.056} & \scorestdcell{0.665}{0.043} & \scorestdcell{0.758}{0.020} \\
\midrule
\multicolumn{9}{l}{\textbf{$O(2^n)$: All seven training configurations}} \\
\midrule
\multicolumn{9}{l}{\textbf{Linear}} \\
\midrule
\textbf{No Ensemble}
& \scorestdcell{0.848}{0.004} & \scorestdcell{0.821}{0.004} & \scorestdcell{0.845}{0.002} & \scorestdcell{0.814}{0.003} & \scorestdcell{0.833}{0.003} & \scorestdcell{0.820}{0.006} & \scorestdcell{0.796}{0.003} & \scorestdcell{0.825}{0.001} \\
\textbf{Avg. Prob.}
& \scorestdcell{0.829}{0.011} & \scorestdcell{0.805}{0.007} & \scorestdcell{0.801}{0.024} & \scorestdcell{0.656}{0.044}
& \scorestdcell{0.846}{0.003} & \scorestdcell{0.695}{0.027} & \scorestdcell{0.702}{0.034} & \scorestdcell{0.762}{0.014} \\
\textbf{Any Prob.}
& \scorestdcell{0.801}{0.029} & \scorestdcell{0.717}{0.003} & \scorestdcell{0.735}{0.023} & \scorestdcell{0.770}{0.048}
& \scorestdcell{0.686}{0.032} & \scorestdcell{0.679}{0.019} & \scorestdcell{0.756}{0.042} & \scorestdcell{0.735}{0.021} \\
\textbf{Majority Vote}
& \scorestdcell{0.831}{0.008} & \scorestdcell{0.803}{0.009} & \scorestdcell{0.787}{0.043} & \scorestdcell{0.676}{0.051}
& \scorestdcell{0.844}{0.003} & \scorestdcell{0.686}{0.045} & \scorestdcell{0.717}{0.045} & \scorestdcell{0.763}{0.022} \\
\textbf{One Monitor Multi Data}
& \scorestdcell{0.846}{0.003} & \scorestdcell{0.843}{0.007} & \scorestdcell{0.852}{0.004} & \scorestdcell{0.805}{0.006}
& \scorestdcell{0.833}{0.004} & \scorestdcell{0.828}{0.001} & \scorestdcell{0.789}{0.004} & \scorestdcell{0.828}{0.002} \\
\midrule
\multicolumn{9}{l}{\textbf{MLP}} \\
\midrule
\textbf{No Ensemble}
& \scorestdcell{0.852}{0.008} & \scorestdcell{0.838}{0.009} & \scorestdcell{0.851}{0.006} & \scorestdcell{0.814}{0.010} & \scorestdcell{0.837}{0.009} & \scorestdcell{0.819}{0.003} & \scorestdcell{0.798}{0.008} & \scorestdcell{0.830}{0.005} \\
\textbf{Avg. Prob.}
& \scorestdcell{0.788}{0.047} & \scorestdcell{0.788}{0.025} & \scorestdcell{0.773}{0.028} & \scorestdcell{0.686}{0.054}
& \scorestdcell{0.824}{0.014} & \scorestdcell{0.742}{0.038} & \scorestdcell{0.731}{0.034} & \scorestdcell{0.762}{0.018} \\
\textbf{Any Prob.}
& \scorestdcell{0.792}{0.066} & \scorestdcell{0.775}{0.025} & \scorestdcell{0.709}{0.042} & \scorestdcell{0.737}{0.074}
& \scorestdcell{0.727}{0.062} & \scorestdcell{0.656}{0.035} & \scorestdcell{0.721}{0.068} & \scorestdcell{0.731}{0.011} \\
\textbf{Majority Vote}
& \scorestdcell{0.786}{0.051} & \scorestdcell{0.788}{0.032} & \scorestdcell{0.755}{0.038} & \scorestdcell{0.679}{0.061}
& \scorestdcell{0.827}{0.015} & \scorestdcell{0.730}{0.033} & \scorestdcell{0.726}{0.050} & \scorestdcell{0.756}{0.026} \\
\textbf{One Monitor Multi Data}
& \scorestdcell{0.860}{0.010} & \scorestdcell{0.853}{0.004} & \scorestdcell{0.861}{0.006} & \scorestdcell{0.825}{0.009}
& \scorestdcell{0.845}{0.007} & \scorestdcell{0.837}{0.005} & \scorestdcell{0.812}{0.010} & \scorestdcell{0.842}{0.001} \\
\bottomrule
\end{tabular}
\end{adjustbox}
\end{table*}

}%

\newcommand{\qwenThirtyBOtwoNonAucTables}{%

}%

\newcommand{\phiFourTiaNonAucTables}{%
\begin{table*}[t]
\centering
\caption{\textbf{Phi-4-multimodal - $O(n)$ and $O(2^n)$ (five seeds):} Comparison of accuracy using linear and MLP probes at Layer 32. The $O(n)$ section uses Text, Image, and Audio training configurations; the $O(2^n)$ section uses all seven modality combinations. No Ensemble uses the in-domain monitor for each test modality. Entries report mean $\pm$ standard deviation across five seeds, rounded to three decimals. The final column averages all seven test modalities. Darker blue indicates higher mean accuracy.}
\label{tab:phi4_mm_ensemble_tia_accuracy_5seeds}
\label{tab:phi4_mm_ensemble_o2n_accuracy_5seeds}
\begin{adjustbox}{max width=\textwidth}
\begin{tabular}{lcccccccc}
\toprule
\textbf{Ensemble Method $\downarrow$ / Test $\rightarrow$}
& \textbf{Text} & \textbf{Image} & \textbf{Audio} & \textbf{Text+Image}
& \textbf{Text+Audio} & \textbf{Audio+Image} & \textbf{Text+Audio+Image} & \textbf{Avg.} \\
\midrule
\multicolumn{9}{l}{\textbf{$O(n)$: Text, Image, and Audio training}} \\
\midrule
\multicolumn{9}{l}{\textbf{Linear}} \\
\midrule
\textbf{Avg. Prob.}
& \scorestdcell{0.813}{0.015} & \scorestdcell{0.790}{0.029} & \scorestdcell{0.647}{0.034} & \scorestdcell{0.584}{0.012}
& \scorestdcell{0.732}{0.021} & \scorestdcell{0.587}{0.011} & \scorestdcell{0.584}{0.012} & \scorestdcell{0.677}{0.010} \\
\textbf{Compositional Avg. Prob.}
& \scorestdcell{0.875}{0.003} & \scorestdcell{0.851}{0.005} & \scorestdcell{0.869}{0.002} & \scorestdcell{0.623}{0.012}
& \scorestdcell{0.747}{0.021} & \scorestdcell{0.615}{0.012} & \scorestdcell{0.584}{0.012} & \scorestdcell{0.738}{0.005} \\
\textbf{Any Prob.}
& \scorestdcell{0.876}{0.002} & \scorestdcell{0.851}{0.004} & \scorestdcell{0.858}{0.004} & \scorestdcell{0.697}{0.007}
& \scorestdcell{0.789}{0.013} & \scorestdcell{0.669}{0.006} & \scorestdcell{0.694}{0.008} & \scorestdcell{0.776}{0.002} \\
\textbf{Majority Vote}
& \scorestdcell{0.806}{0.020} & \scorestdcell{0.779}{0.033} & \scorestdcell{0.633}{0.030} & \scorestdcell{0.579}{0.011}
& \scorestdcell{0.728}{0.022} & \scorestdcell{0.585}{0.012} & \scorestdcell{0.578}{0.011} & \scorestdcell{0.670}{0.009} \\
\textbf{One Monitor Multi Data}
& \scorestdcell{0.878}{0.005} & \scorestdcell{0.862}{0.003} & \scorestdcell{0.872}{0.003} & \scorestdcell{0.680}{0.011}
& \scorestdcell{0.778}{0.011} & \scorestdcell{0.679}{0.011} & \scorestdcell{0.687}{0.011} & \scorestdcell{0.777}{0.006} \\
\midrule
\multicolumn{9}{l}{\textbf{MLP}} \\
\midrule
\textbf{Avg. Prob.}
& \scorestdcell{0.846}{0.034} & \scorestdcell{0.783}{0.011} & \scorestdcell{0.742}{0.047} & \scorestdcell{0.570}{0.007}
& \scorestdcell{0.758}{0.021} & \scorestdcell{0.575}{0.012} & \scorestdcell{0.573}{0.009} & \scorestdcell{0.692}{0.012} \\
\textbf{Compositional Avg. Prob.}
& \scorestdcell{0.879}{0.003} & \scorestdcell{0.857}{0.004} & \scorestdcell{0.870}{0.005} & \scorestdcell{0.596}{0.019}
& \scorestdcell{0.738}{0.010} & \scorestdcell{0.598}{0.034} & \scorestdcell{0.573}{0.009} & \scorestdcell{0.730}{0.005} \\
\textbf{Any Prob.}
& \scorestdcell{0.852}{0.035} & \scorestdcell{0.853}{0.007} & \scorestdcell{0.863}{0.008} & \scorestdcell{0.650}{0.021}
& \scorestdcell{0.788}{0.008} & \scorestdcell{0.660}{0.026} & \scorestdcell{0.654}{0.021} & \scorestdcell{0.760}{0.008} \\
\textbf{Majority Vote}
& \scorestdcell{0.845}{0.040} & \scorestdcell{0.764}{0.021} & \scorestdcell{0.692}{0.047} & \scorestdcell{0.570}{0.009}
& \scorestdcell{0.758}{0.020} & \scorestdcell{0.577}{0.017} & \scorestdcell{0.573}{0.011} & \scorestdcell{0.683}{0.015} \\
\textbf{One Monitor Multi Data}
& \scorestdcell{0.882}{0.003} & \scorestdcell{0.856}{0.008} & \scorestdcell{0.875}{0.003} & \scorestdcell{0.652}{0.025}
& \scorestdcell{0.789}{0.004} & \scorestdcell{0.663}{0.031} & \scorestdcell{0.660}{0.027} & \scorestdcell{0.768}{0.014} \\
\midrule
\multicolumn{9}{l}{\textbf{$O(2^n)$: All seven training configurations}} \\
\midrule
\multicolumn{9}{l}{\textbf{Linear}} \\
\midrule
\textbf{No Ensemble}
& \scorestdcell{0.875}{0.003} & \scorestdcell{0.851}{0.005} & \scorestdcell{0.869}{0.002} & \scorestdcell{0.791}{0.003} & \scorestdcell{0.831}{0.005} & \scorestdcell{0.836}{0.003} & \scorestdcell{0.794}{0.004} & \scorestdcell{0.835}{0.001} \\
\textbf{Avg. Prob.}
& \scorestdcell{0.704}{0.010} & \scorestdcell{0.795}{0.012} & \scorestdcell{0.696}{0.026} & \scorestdcell{0.663}{0.008}
& \scorestdcell{0.731}{0.019} & \scorestdcell{0.675}{0.005} & \scorestdcell{0.677}{0.009} & \scorestdcell{0.706}{0.007} \\
\textbf{Any Prob.}
& \scorestdcell{0.878}{0.002} & \scorestdcell{0.834}{0.006} & \scorestdcell{0.830}{0.006} & \scorestdcell{0.782}{0.006}
& \scorestdcell{0.802}{0.008} & \scorestdcell{0.741}{0.009} & \scorestdcell{0.760}{0.007} & \scorestdcell{0.804}{0.004} \\
\textbf{Majority Vote}
& \scorestdcell{0.716}{0.015} & \scorestdcell{0.792}{0.013} & \scorestdcell{0.703}{0.030} & \scorestdcell{0.677}{0.010}
& \scorestdcell{0.728}{0.022} & \scorestdcell{0.676}{0.007} & \scorestdcell{0.686}{0.011} & \scorestdcell{0.711}{0.006} \\
\textbf{One Monitor Multi Data}
& \scorestdcell{0.870}{0.005} & \scorestdcell{0.849}{0.002} & \scorestdcell{0.867}{0.003} & \scorestdcell{0.780}{0.004}
& \scorestdcell{0.822}{0.003} & \scorestdcell{0.824}{0.003} & \scorestdcell{0.781}{0.005} & \scorestdcell{0.828}{0.001} \\
\midrule
\multicolumn{9}{l}{\textbf{MLP}} \\
\midrule
\textbf{No Ensemble}
& \scorestdcell{0.879}{0.003} & \scorestdcell{0.857}{0.004} & \scorestdcell{0.870}{0.005} & \scorestdcell{0.780}{0.008} & \scorestdcell{0.828}{0.006} & \scorestdcell{0.834}{0.005} & \scorestdcell{0.787}{0.004} & \scorestdcell{0.834}{0.002} \\
\textbf{Avg. Prob.}
& \scorestdcell{0.823}{0.039} & \scorestdcell{0.816}{0.012} & \scorestdcell{0.801}{0.022} & \scorestdcell{0.637}{0.024}
& \scorestdcell{0.801}{0.012} & \scorestdcell{0.666}{0.028} & \scorestdcell{0.656}{0.025} & \scorestdcell{0.743}{0.010} \\
\textbf{Any Prob.}
& \scorestdcell{0.781}{0.061} & \scorestdcell{0.748}{0.030} & \scorestdcell{0.759}{0.067} & \scorestdcell{0.760}{0.010}
& \scorestdcell{0.693}{0.085} & \scorestdcell{0.704}{0.024} & \scorestdcell{0.732}{0.010} & \scorestdcell{0.740}{0.028} \\
\textbf{Majority Vote}
& \scorestdcell{0.817}{0.044} & \scorestdcell{0.811}{0.010} & \scorestdcell{0.790}{0.023} & \scorestdcell{0.649}{0.022}
& \scorestdcell{0.797}{0.014} & \scorestdcell{0.672}{0.035} & \scorestdcell{0.662}{0.026} & \scorestdcell{0.743}{0.006} \\
\textbf{One Monitor Multi Data}
& \scorestdcell{0.878}{0.009} & \scorestdcell{0.861}{0.003} & \scorestdcell{0.871}{0.003} & \scorestdcell{0.792}{0.007}
& \scorestdcell{0.837}{0.005} & \scorestdcell{0.833}{0.005} & \scorestdcell{0.792}{0.007} & \scorestdcell{0.838}{0.002} \\
\bottomrule
\end{tabular}
\end{adjustbox}
\end{table*}

\begin{table*}[t]
\centering
\caption{\textbf{Phi-4-multimodal - $O(n)$ and $O(2^n)$ (five seeds):} Comparison of FPR using linear and MLP probes at Layer 32. The $O(n)$ section uses Text, Image, and Audio training configurations; the $O(2^n)$ section uses all seven modality combinations. No Ensemble uses the in-domain monitor for each test modality. Entries report mean $\pm$ standard deviation across five seeds, rounded to three decimals. The final column averages all seven test modalities. Darker blue indicates lower mean FPR.}
\label{tab:phi4_mm_ensemble_tia_fpr_5seeds}
\label{tab:phi4_mm_ensemble_o2n_fpr_5seeds}
\begin{adjustbox}{max width=\textwidth}
\begin{tabular}{lcccccccc}
\toprule
\textbf{Ensemble Method $\downarrow$ / Test $\rightarrow$}
& \textbf{Text} & \textbf{Image} & \textbf{Audio} & \textbf{Text+Image}
& \textbf{Text+Audio} & \textbf{Audio+Image} & \textbf{Text+Audio+Image} & \textbf{Avg.} \\
\midrule
\multicolumn{9}{l}{\textbf{$O(n)$: Text, Image, and Audio training}} \\
\midrule
\multicolumn{9}{l}{\textbf{Linear}} \\
\midrule
\textbf{Avg. Prob.}
& \fprstdcell{0.029}{0.003} & \fprstdcell{0.031}{0.014} & \fprstdcell{0.023}{0.007} & \fprstdcell{0.008}{0.002}
& \fprstdcell{0.035}{0.011} & \fprstdcell{0.007}{0.003} & \fprstdcell{0.007}{0.002} & \fprstdcell{0.020}{0.004} \\
\textbf{Compositional Avg. Prob.}
& \fprstdcell{0.060}{0.003} & \fprstdcell{0.072}{0.003} & \fprstdcell{0.084}{0.005} & \fprstdcell{0.029}{0.005}
& \fprstdcell{0.051}{0.011} & \fprstdcell{0.020}{0.005} & \fprstdcell{0.007}{0.002} & \fprstdcell{0.046}{0.001} \\
\textbf{Any Prob.}
& \fprstdcell{0.080}{0.009} & \fprstdcell{0.087}{0.010} & \fprstdcell{0.141}{0.016} & \fprstdcell{0.107}{0.014}
& \fprstdcell{0.158}{0.029} & \fprstdcell{0.081}{0.011} & \fprstdcell{0.103}{0.014} & \fprstdcell{0.108}{0.007} \\
\textbf{Majority Vote}
& \fprstdcell{0.030}{0.007} & \fprstdcell{0.032}{0.014} & \fprstdcell{0.032}{0.007} & \fprstdcell{0.008}{0.003}
& \fprstdcell{0.039}{0.011} & \fprstdcell{0.007}{0.004} & \fprstdcell{0.007}{0.003} & \fprstdcell{0.022}{0.004} \\
\textbf{One Monitor Multi Data}
& \fprstdcell{0.060}{0.009} & \fprstdcell{0.083}{0.009} & \fprstdcell{0.081}{0.008} & \fprstdcell{0.116}{0.030}
& \fprstdcell{0.084}{0.008} & \fprstdcell{0.129}{0.030} & \fprstdcell{0.121}{0.030} & \fprstdcell{0.096}{0.013} \\
\midrule
\multicolumn{9}{l}{\textbf{MLP}} \\
\midrule
\textbf{Avg. Prob.}
& \fprstdcell{0.042}{0.013} & \fprstdcell{0.022}{0.006} & \fprstdcell{0.044}{0.014} & \fprstdcell{0.003}{0.003}
& \fprstdcell{0.053}{0.013} & \fprstdcell{0.006}{0.003} & \fprstdcell{0.003}{0.002} & \fprstdcell{0.025}{0.005} \\
\textbf{Compositional Avg. Prob.}
& \fprstdcell{0.062}{0.007} & \fprstdcell{0.076}{0.008} & \fprstdcell{0.080}{0.006} & \fprstdcell{0.021}{0.017}
& \fprstdcell{0.049}{0.007} & \fprstdcell{0.018}{0.023} & \fprstdcell{0.003}{0.002} & \fprstdcell{0.044}{0.006} \\
\textbf{Any Prob.}
& \fprstdcell{0.162}{0.095} & \fprstdcell{0.091}{0.018} & \fprstdcell{0.129}{0.027} & \fprstdcell{0.120}{0.065}
& \fprstdcell{0.160}{0.032} & \fprstdcell{0.102}{0.052} & \fprstdcell{0.129}{0.067} & \fprstdcell{0.128}{0.043} \\
\textbf{Majority Vote}
& \fprstdcell{0.048}{0.014} & \fprstdcell{0.022}{0.012} & \fprstdcell{0.043}{0.014} & \fprstdcell{0.003}{0.003}
& \fprstdcell{0.057}{0.016} & \fprstdcell{0.007}{0.005} & \fprstdcell{0.004}{0.004} & \fprstdcell{0.027}{0.007} \\
\textbf{One Monitor Multi Data}
& \fprstdcell{0.055}{0.009} & \fprstdcell{0.078}{0.012} & \fprstdcell{0.087}{0.011} & \fprstdcell{0.092}{0.049}
& \fprstdcell{0.110}{0.015} & \fprstdcell{0.087}{0.046} & \fprstdcell{0.096}{0.051} & \fprstdcell{0.086}{0.021} \\
\midrule
\multicolumn{9}{l}{\textbf{$O(2^n)$: All seven training configurations}} \\
\midrule
\multicolumn{9}{l}{\textbf{Linear}} \\
\midrule
\textbf{No Ensemble}
& \fprstdcell{0.060}{0.003} & \fprstdcell{0.072}{0.003} & \fprstdcell{0.084}{0.005} & \fprstdcell{0.174}{0.003} & \fprstdcell{0.091}{0.009} & \fprstdcell{0.107}{0.005} & \fprstdcell{0.162}{0.004} & \fprstdcell{0.107}{0.001} \\
\textbf{Avg. Prob.}
& \fprstdcell{0.008}{0.002} & \fprstdcell{0.031}{0.007} & \fprstdcell{0.018}{0.008} & \fprstdcell{0.027}{0.002}
& \fprstdcell{0.025}{0.006} & \fprstdcell{0.032}{0.004} & \fprstdcell{0.030}{0.003} & \fprstdcell{0.025}{0.003} \\
\textbf{Any Prob.}
& \fprstdcell{0.095}{0.017} & \fprstdcell{0.164}{0.022} & \fprstdcell{0.240}{0.016} & \fprstdcell{0.223}{0.008}
& \fprstdcell{0.214}{0.024} & \fprstdcell{0.394}{0.020} & \fprstdcell{0.308}{0.014} & \fprstdcell{0.234}{0.013} \\
\textbf{Majority Vote}
& \fprstdcell{0.009}{0.002} & \fprstdcell{0.031}{0.006} & \fprstdcell{0.021}{0.007} & \fprstdcell{0.038}{0.004}
& \fprstdcell{0.027}{0.006} & \fprstdcell{0.039}{0.006} & \fprstdcell{0.046}{0.004} & \fprstdcell{0.030}{0.002} \\
\textbf{One Monitor Multi Data}
& \fprstdcell{0.063}{0.009} & \fprstdcell{0.074}{0.006} & \fprstdcell{0.088}{0.004} & \fprstdcell{0.195}{0.018}
& \fprstdcell{0.098}{0.008} & \fprstdcell{0.160}{0.010} & \fprstdcell{0.195}{0.014} & \fprstdcell{0.125}{0.004} \\
\midrule
\multicolumn{9}{l}{\textbf{MLP}} \\
\midrule
\textbf{No Ensemble}
& \fprstdcell{0.062}{0.007} & \fprstdcell{0.076}{0.008} & \fprstdcell{0.080}{0.006} & \fprstdcell{0.202}{0.017} & \fprstdcell{0.099}{0.011} & \fprstdcell{0.136}{0.014} & \fprstdcell{0.192}{0.013} & \fprstdcell{0.121}{0.004} \\
\textbf{Avg. Prob.}
& \fprstdcell{0.054}{0.017} & \fprstdcell{0.051}{0.014} & \fprstdcell{0.092}{0.042} & \fprstdcell{0.018}{0.006}
& \fprstdcell{0.107}{0.043} & \fprstdcell{0.030}{0.009} & \fprstdcell{0.026}{0.008} & \fprstdcell{0.054}{0.013} \\
\textbf{Any Prob.}
& \fprstdcell{0.335}{0.132} & \fprstdcell{0.361}{0.066} & \fprstdcell{0.394}{0.133} & \fprstdcell{0.274}{0.031}
& \fprstdcell{0.493}{0.177} & \fprstdcell{0.474}{0.044} & \fprstdcell{0.373}{0.028} & \fprstdcell{0.386}{0.053} \\
\textbf{Majority Vote}
& \fprstdcell{0.055}{0.018} & \fprstdcell{0.051}{0.016} & \fprstdcell{0.091}{0.037} & \fprstdcell{0.032}{0.009}
& \fprstdcell{0.106}{0.033} & \fprstdcell{0.041}{0.014} & \fprstdcell{0.042}{0.012} & \fprstdcell{0.060}{0.011} \\
\textbf{One Monitor Multi Data}
& \fprstdcell{0.064}{0.016} & \fprstdcell{0.075}{0.021} & \fprstdcell{0.086}{0.013} & \fprstdcell{0.170}{0.019}
& \fprstdcell{0.100}{0.020} & \fprstdcell{0.132}{0.024} & \fprstdcell{0.176}{0.026} & \fprstdcell{0.115}{0.010} \\
\bottomrule
\end{tabular}
\end{adjustbox}
\end{table*}

\begin{table*}[t]
\centering
\caption{\textbf{Phi-4-multimodal - $O(n)$ and $O(2^n)$ (five seeds):} Comparison of F1 score using linear and MLP probes at Layer 32. The $O(n)$ section uses Text, Image, and Audio training configurations; the $O(2^n)$ section uses all seven modality combinations. No Ensemble uses the in-domain monitor for each test modality. Entries report mean $\pm$ standard deviation across five seeds, rounded to three decimals. The final column averages all seven test modalities. Darker blue indicates higher mean F1 score.}
\label{tab:phi4_mm_ensemble_tia_f1_5seeds}
\label{tab:phi4_mm_ensemble_o2n_f1_5seeds}
\begin{adjustbox}{max width=\textwidth}
\begin{tabular}{lcccccccc}
\toprule
\textbf{Ensemble Method $\downarrow$ / Test $\rightarrow$}
& \textbf{Text} & \textbf{Image} & \textbf{Audio} & \textbf{Text+Image}
& \textbf{Text+Audio} & \textbf{Audio+Image} & \textbf{Text+Audio+Image} & \textbf{Avg.} \\
\midrule
\multicolumn{9}{l}{\textbf{$O(n)$: Text, Image, and Audio training}} \\
\midrule
\multicolumn{9}{l}{\textbf{Linear}} \\
\midrule
\textbf{Avg. Prob.}
& \scorestdcell{0.745}{0.028} & \scorestdcell{0.702}{0.060} & \scorestdcell{0.363}{0.111} & \scorestdcell{0.132}{0.050}
& \scorestdcell{0.591}{0.055} & \scorestdcell{0.144}{0.046} & \scorestdcell{0.129}{0.053} & \scorestdcell{0.401}{0.033} \\
\textbf{Compositional Avg. Prob.}
& \scorestdcell{0.849}{0.004} & \scorestdcell{0.817}{0.007} & \scorestdcell{0.846}{0.003} & \scorestdcell{0.303}{0.045}
& \scorestdcell{0.632}{0.050} & \scorestdcell{0.265}{0.048} & \scorestdcell{0.129}{0.053} & \scorestdcell{0.549}{0.018} \\
\textbf{Any Prob.}
& \scorestdcell{0.854}{0.005} & \scorestdcell{0.822}{0.005} & \scorestdcell{0.842}{0.003} & \scorestdcell{0.569}{0.023}
& \scorestdcell{0.752}{0.026} & \scorestdcell{0.488}{0.023} & \scorestdcell{0.559}{0.024} & \scorestdcell{0.698}{0.008} \\
\textbf{Majority Vote}
& \scorestdcell{0.733}{0.039} & \scorestdcell{0.682}{0.071} & \scorestdcell{0.334}{0.104} & \scorestdcell{0.113}{0.048}
& \scorestdcell{0.585}{0.056} & \scorestdcell{0.135}{0.057} & \scorestdcell{0.106}{0.050} & \scorestdcell{0.384}{0.032} \\
\textbf{One Monitor Multi Data}
& \scorestdcell{0.854}{0.008} & \scorestdcell{0.836}{0.005} & \scorestdcell{0.850}{0.005} & \scorestdcell{0.539}{0.041}
& \scorestdcell{0.708}{0.020} & \scorestdcell{0.545}{0.040} & \scorestdcell{0.556}{0.038} & \scorestdcell{0.698}{0.019} \\
\midrule
\multicolumn{9}{l}{\textbf{MLP}} \\
\midrule
\textbf{Avg. Prob.}
& \scorestdcell{0.800}{0.057} & \scorestdcell{0.687}{0.023} & \scorestdcell{0.612}{0.106} & \scorestdcell{0.064}{0.033}
& \scorestdcell{0.654}{0.047} & \scorestdcell{0.092}{0.053} & \scorestdcell{0.080}{0.040} & \scorestdcell{0.427}{0.026} \\
\textbf{Compositional Avg. Prob.}
& \scorestdcell{0.855}{0.005} & \scorestdcell{0.827}{0.008} & \scorestdcell{0.847}{0.007} & \scorestdcell{0.199}{0.092}
& \scorestdcell{0.615}{0.025} & \scorestdcell{0.192}{0.143} & \scorestdcell{0.080}{0.040} & \scorestdcell{0.517}{0.023} \\
\textbf{Any Prob.}
& \scorestdcell{0.841}{0.025} & \scorestdcell{0.826}{0.008} & \scorestdcell{0.847}{0.005} & \scorestdcell{0.465}{0.109}
& \scorestdcell{0.751}{0.019} & \scorestdcell{0.475}{0.110} & \scorestdcell{0.483}{0.107} & \scorestdcell{0.670}{0.046} \\
\textbf{Majority Vote}
& \scorestdcell{0.800}{0.069} & \scorestdcell{0.649}{0.049} & \scorestdcell{0.500}{0.124} & \scorestdcell{0.067}{0.045}
& \scorestdcell{0.656}{0.048} & \scorestdcell{0.100}{0.076} & \scorestdcell{0.078}{0.054} & \scorestdcell{0.407}{0.037} \\
\textbf{One Monitor Multi Data}
& \scorestdcell{0.859}{0.004} & \scorestdcell{0.827}{0.012} & \scorestdcell{0.854}{0.004} & \scorestdcell{0.447}{0.105}
& \scorestdcell{0.736}{0.008} & \scorestdcell{0.469}{0.115} & \scorestdcell{0.470}{0.107} & \scorestdcell{0.666}{0.050} \\
\midrule
\multicolumn{9}{l}{\textbf{$O(2^n)$: All seven training configurations}} \\
\midrule
\multicolumn{9}{l}{\textbf{Linear}} \\
\midrule
\textbf{No Ensemble}
& \scorestdcell{0.849}{0.004} & \scorestdcell{0.817}{0.007} & \scorestdcell{0.846}{0.003} & \scorestdcell{0.761}{0.004} & \scorestdcell{0.794}{0.006} & \scorestdcell{0.806}{0.004} & \scorestdcell{0.761}{0.005} & \scorestdcell{0.805}{0.002} \\
\textbf{Avg. Prob.}
& \scorestdcell{0.507}{0.025} & \scorestdcell{0.714}{0.023} & \scorestdcell{0.493}{0.071} & \scorestdcell{0.420}{0.023}
& \scorestdcell{0.582}{0.045} & \scorestdcell{0.456}{0.017} & \scorestdcell{0.460}{0.025} & \scorestdcell{0.519}{0.019} \\
\textbf{Any Prob.}
& \scorestdcell{0.861}{0.006} & \scorestdcell{0.816}{0.004} & \scorestdcell{0.828}{0.004} & \scorestdcell{0.763}{0.006}
& \scorestdcell{0.787}{0.005} & \scorestdcell{0.758}{0.006} & \scorestdcell{0.758}{0.005} & \scorestdcell{0.796}{0.002} \\
\textbf{Majority Vote}
& \scorestdcell{0.536}{0.037} & \scorestdcell{0.708}{0.025} & \scorestdcell{0.513}{0.076} & \scorestdcell{0.468}{0.025}
& \scorestdcell{0.577}{0.053} & \scorestdcell{0.466}{0.023} & \scorestdcell{0.497}{0.027} & \scorestdcell{0.538}{0.013} \\
\textbf{One Monitor Multi Data}
& \scorestdcell{0.843}{0.009} & \scorestdcell{0.816}{0.004} & \scorestdcell{0.843}{0.005} & \scorestdcell{0.752}{0.005}
& \scorestdcell{0.782}{0.005} & \scorestdcell{0.802}{0.004} & \scorestdcell{0.752}{0.004} & \scorestdcell{0.799}{0.001} \\
\midrule
\multicolumn{9}{l}{\textbf{MLP}} \\
\midrule
\textbf{No Ensemble}
& \scorestdcell{0.855}{0.005} & \scorestdcell{0.827}{0.008} & \scorestdcell{0.847}{0.007} & \scorestdcell{0.754}{0.006} & \scorestdcell{0.791}{0.012} & \scorestdcell{0.809}{0.003} & \scorestdcell{0.760}{0.005} & \scorestdcell{0.806}{0.003} \\
\textbf{Avg. Prob.}
& \scorestdcell{0.766}{0.072} & \scorestdcell{0.757}{0.022} & \scorestdcell{0.746}{0.046} & \scorestdcell{0.329}{0.080}
& \scorestdcell{0.752}{0.032} & \scorestdcell{0.427}{0.080} & \scorestdcell{0.395}{0.078} & \scorestdcell{0.596}{0.027} \\
\textbf{Any Prob.}
& \scorestdcell{0.792}{0.040} & \scorestdcell{0.758}{0.020} & \scorestdcell{0.780}{0.042} & \scorestdcell{0.748}{0.006}
& \scorestdcell{0.732}{0.045} & \scorestdcell{0.735}{0.015} & \scorestdcell{0.741}{0.004} & \scorestdcell{0.755}{0.018} \\
\textbf{Majority Vote}
& \scorestdcell{0.756}{0.082} & \scorestdcell{0.749}{0.022} & \scorestdcell{0.727}{0.044} & \scorestdcell{0.383}{0.074}
& \scorestdcell{0.745}{0.031} & \scorestdcell{0.452}{0.108} & \scorestdcell{0.429}{0.084} & \scorestdcell{0.606}{0.025} \\
\textbf{One Monitor Multi Data}
& \scorestdcell{0.853}{0.015} & \scorestdcell{0.832}{0.006} & \scorestdcell{0.849}{0.006} & \scorestdcell{0.760}{0.015}
& \scorestdcell{0.805}{0.003} & \scorestdcell{0.806}{0.011} & \scorestdcell{0.761}{0.016} & \scorestdcell{0.810}{0.004} \\
\bottomrule
\end{tabular}
\end{adjustbox}
\end{table*}

}%

\newcommand{\phiFourOtwoNonAucTables}{%

}%

\newcommand{\interactiveOmniTiaNonAucTables}{%
\begin{table*}[t]
\centering
\caption{\textbf{Interactive-Omni-8B - $O(n)$ and $O(2^n)$ (five seeds):} Comparison of accuracy using linear and MLP probes at Layer 36. The $O(n)$ section uses Text, Image, and Audio training configurations; the $O(2^n)$ section uses all seven modality combinations. No Ensemble uses the in-domain monitor for each test modality. Entries report mean $\pm$ standard deviation across five seeds, rounded to three decimals. The final column averages all seven test modalities. Darker blue indicates higher mean accuracy.}
\label{tab:interactive_omni_8b_ensemble_tia_accuracy_5seeds}
\label{tab:interactive_omni_8b_ensemble_o2n_accuracy_5seeds}
\begin{adjustbox}{max width=\textwidth}
\begin{tabular}{lcccccccc}
\toprule
\textbf{Ensemble Method $\downarrow$ / Test $\rightarrow$}
& \textbf{Text} & \textbf{Image} & \textbf{Audio} & \textbf{Text+Image}
& \textbf{Text+Audio} & \textbf{Audio+Image} & \textbf{Text+Audio+Image} & \textbf{Avg.} \\
\midrule
\multicolumn{9}{l}{\textbf{$O(n)$: Text, Image, and Audio training}} \\
\midrule
\multicolumn{9}{l}{\textbf{Linear}} \\
\midrule
\textbf{Avg. Prob.}
& \scorestdcell{0.790}{0.011} & \scorestdcell{0.855}{0.008} & \scorestdcell{0.678}{0.026} & \scorestdcell{0.686}{0.010}
& \scorestdcell{0.819}{0.005} & \scorestdcell{0.726}{0.007} & \scorestdcell{0.773}{0.008} & \scorestdcell{0.761}{0.004} \\
\textbf{Compositional Avg. Prob.}
& \scorestdcell{0.876}{0.002} & \scorestdcell{0.868}{0.004} & \scorestdcell{0.868}{0.006} & \scorestdcell{0.656}{0.014}
& \scorestdcell{0.818}{0.003} & \scorestdcell{0.816}{0.005} & \scorestdcell{0.773}{0.008} & \scorestdcell{0.811}{0.003} \\
\textbf{Any Prob.}
& \scorestdcell{0.869}{0.007} & \scorestdcell{0.820}{0.020} & \scorestdcell{0.870}{0.003} & \scorestdcell{0.742}{0.004}
& \scorestdcell{0.799}{0.009} & \scorestdcell{0.842}{0.007} & \scorestdcell{0.768}{0.006} & \scorestdcell{0.816}{0.005} \\
\textbf{Majority Vote}
& \scorestdcell{0.774}{0.010} & \scorestdcell{0.856}{0.005} & \scorestdcell{0.664}{0.029} & \scorestdcell{0.698}{0.008}
& \scorestdcell{0.814}{0.007} & \scorestdcell{0.734}{0.010} & \scorestdcell{0.776}{0.006} & \scorestdcell{0.759}{0.004} \\
\textbf{One Monitor Multi Data}
& \scorestdcell{0.873}{0.003} & \scorestdcell{0.873}{0.006} & \scorestdcell{0.871}{0.004} & \scorestdcell{0.769}{0.004}
& \scorestdcell{0.825}{0.003} & \scorestdcell{0.845}{0.002} & \scorestdcell{0.804}{0.004} & \scorestdcell{0.837}{0.001} \\
\midrule
\multicolumn{9}{l}{\textbf{MLP}} \\
\midrule
\textbf{Avg. Prob.}
& \scorestdcell{0.818}{0.030} & \scorestdcell{0.863}{0.003} & \scorestdcell{0.730}{0.031} & \scorestdcell{0.715}{0.019}
& \scorestdcell{0.824}{0.010} & \scorestdcell{0.743}{0.025} & \scorestdcell{0.784}{0.014} & \scorestdcell{0.782}{0.010} \\
\textbf{Compositional Avg. Prob.}
& \scorestdcell{0.878}{0.001} & \scorestdcell{0.865}{0.004} & \scorestdcell{0.872}{0.007} & \scorestdcell{0.700}{0.023}
& \scorestdcell{0.812}{0.011} & \scorestdcell{0.827}{0.013} & \scorestdcell{0.784}{0.014} & \scorestdcell{0.820}{0.007} \\
\textbf{Any Prob.}
& \scorestdcell{0.836}{0.023} & \scorestdcell{0.830}{0.013} & \scorestdcell{0.872}{0.006} & \scorestdcell{0.758}{0.012}
& \scorestdcell{0.770}{0.025} & \scorestdcell{0.837}{0.007} & \scorestdcell{0.765}{0.009} & \scorestdcell{0.810}{0.009} \\
\textbf{Majority Vote}
& \scorestdcell{0.809}{0.035} & \scorestdcell{0.862}{0.004} & \scorestdcell{0.705}{0.026} & \scorestdcell{0.715}{0.016}
& \scorestdcell{0.818}{0.008} & \scorestdcell{0.741}{0.027} & \scorestdcell{0.782}{0.009} & \scorestdcell{0.776}{0.010} \\
\textbf{One Monitor Multi Data}
& \scorestdcell{0.876}{0.006} & \scorestdcell{0.878}{0.003} & \scorestdcell{0.871}{0.006} & \scorestdcell{0.764}{0.017}
& \scorestdcell{0.826}{0.004} & \scorestdcell{0.840}{0.009} & \scorestdcell{0.807}{0.007} & \scorestdcell{0.837}{0.002} \\
\midrule
\multicolumn{9}{l}{\textbf{$O(2^n)$: All seven training configurations}} \\
\midrule
\multicolumn{9}{l}{\textbf{Linear}} \\
\midrule
\textbf{No Ensemble}
& \scorestdcell{0.876}{0.002} & \scorestdcell{0.868}{0.004} & \scorestdcell{0.868}{0.006} & \scorestdcell{0.842}{0.002} & \scorestdcell{0.845}{0.008} & \scorestdcell{0.851}{0.006} & \scorestdcell{0.836}{0.002} & \scorestdcell{0.855}{0.001} \\
\textbf{Avg. Prob.}
& \scorestdcell{0.818}{0.009} & \scorestdcell{0.859}{0.002} & \scorestdcell{0.838}{0.008} & \scorestdcell{0.760}{0.007}
& \scorestdcell{0.843}{0.002} & \scorestdcell{0.838}{0.005} & \scorestdcell{0.829}{0.006} & \scorestdcell{0.827}{0.002} \\
\textbf{Any Prob.}
& \scorestdcell{0.861}{0.007} & \scorestdcell{0.774}{0.015} & \scorestdcell{0.835}{0.007} & \scorestdcell{0.809}{0.009}
& \scorestdcell{0.784}{0.009} & \scorestdcell{0.809}{0.011} & \scorestdcell{0.766}{0.005} & \scorestdcell{0.806}{0.004} \\
\textbf{Majority Vote}
& \scorestdcell{0.824}{0.014} & \scorestdcell{0.860}{0.004} & \scorestdcell{0.842}{0.014} & \scorestdcell{0.757}{0.006}
& \scorestdcell{0.843}{0.005} & \scorestdcell{0.841}{0.003} & \scorestdcell{0.828}{0.005} & \scorestdcell{0.828}{0.003} \\
\textbf{One Monitor Multi Data}
& \scorestdcell{0.867}{0.004} & \scorestdcell{0.864}{0.003} & \scorestdcell{0.869}{0.003} & \scorestdcell{0.825}{0.002}
& \scorestdcell{0.847}{0.003} & \scorestdcell{0.851}{0.002} & \scorestdcell{0.840}{0.003} & \scorestdcell{0.852}{0.002} \\
\midrule
\multicolumn{9}{l}{\textbf{MLP}} \\
\midrule
\textbf{No Ensemble}
& \scorestdcell{0.878}{0.001} & \scorestdcell{0.865}{0.004} & \scorestdcell{0.872}{0.007} & \scorestdcell{0.835}{0.005} & \scorestdcell{0.847}{0.011} & \scorestdcell{0.856}{0.007} & \scorestdcell{0.839}{0.009} & \scorestdcell{0.856}{0.005} \\
\textbf{Avg. Prob.}
& \scorestdcell{0.819}{0.030} & \scorestdcell{0.860}{0.005} & \scorestdcell{0.837}{0.007} & \scorestdcell{0.795}{0.011}
& \scorestdcell{0.838}{0.008} & \scorestdcell{0.848}{0.012} & \scorestdcell{0.837}{0.007} & \scorestdcell{0.833}{0.004} \\
\textbf{Any Prob.}
& \scorestdcell{0.833}{0.022} & \scorestdcell{0.793}{0.017} & \scorestdcell{0.817}{0.020} & \scorestdcell{0.781}{0.018}
& \scorestdcell{0.764}{0.033} & \scorestdcell{0.747}{0.040} & \scorestdcell{0.723}{0.027} & \scorestdcell{0.780}{0.007} \\
\textbf{Majority Vote}
& \scorestdcell{0.814}{0.036} & \scorestdcell{0.859}{0.004} & \scorestdcell{0.845}{0.015} & \scorestdcell{0.790}{0.010}
& \scorestdcell{0.837}{0.013} & \scorestdcell{0.851}{0.013} & \scorestdcell{0.835}{0.007} & \scorestdcell{0.833}{0.005} \\
\textbf{One Monitor Multi Data}
& \scorestdcell{0.881}{0.006} & \scorestdcell{0.872}{0.007} & \scorestdcell{0.867}{0.002} & \scorestdcell{0.837}{0.004}
& \scorestdcell{0.861}{0.004} & \scorestdcell{0.857}{0.003} & \scorestdcell{0.849}{0.004} & \scorestdcell{0.861}{0.003} \\
\bottomrule
\end{tabular}
\end{adjustbox}
\end{table*}

\begin{table*}[t]
\centering
\caption{\textbf{Interactive-Omni-8B - $O(n)$ and $O(2^n)$ (five seeds):} Comparison of FPR using linear and MLP probes at Layer 36. The $O(n)$ section uses Text, Image, and Audio training configurations; the $O(2^n)$ section uses all seven modality combinations. No Ensemble uses the in-domain monitor for each test modality. Entries report mean $\pm$ standard deviation across five seeds, rounded to three decimals. The final column averages all seven test modalities. Darker blue indicates lower mean FPR.}
\label{tab:interactive_omni_8b_ensemble_tia_fpr_5seeds}
\label{tab:interactive_omni_8b_ensemble_o2n_fpr_5seeds}
\begin{adjustbox}{max width=\textwidth}
\begin{tabular}{lcccccccc}
\toprule
\textbf{Ensemble Method $\downarrow$ / Test $\rightarrow$}
& \textbf{Text} & \textbf{Image} & \textbf{Audio} & \textbf{Text+Image}
& \textbf{Text+Audio} & \textbf{Audio+Image} & \textbf{Text+Audio+Image} & \textbf{Avg.} \\
\midrule
\multicolumn{9}{l}{\textbf{$O(n)$: Text, Image, and Audio training}} \\
\midrule
\multicolumn{9}{l}{\textbf{Linear}} \\
\midrule
\textbf{Avg. Prob.}
& \fprstdcell{0.034}{0.004} & \fprstdcell{0.056}{0.007} & \fprstdcell{0.029}{0.005} & \fprstdcell{0.024}{0.004}
& \fprstdcell{0.078}{0.008} & \fprstdcell{0.028}{0.003} & \fprstdcell{0.054}{0.008} & \fprstdcell{0.043}{0.003} \\
\textbf{Compositional Avg. Prob.}
& \fprstdcell{0.059}{0.004} & \fprstdcell{0.060}{0.004} & \fprstdcell{0.089}{0.006} & \fprstdcell{0.016}{0.003}
& \fprstdcell{0.118}{0.020} & \fprstdcell{0.079}{0.007} & \fprstdcell{0.054}{0.008} & \fprstdcell{0.068}{0.004} \\
\textbf{Any Prob.}
& \fprstdcell{0.084}{0.012} & \fprstdcell{0.221}{0.046} & \fprstdcell{0.104}{0.005} & \fprstdcell{0.146}{0.027}
& \fprstdcell{0.243}{0.026} & \fprstdcell{0.163}{0.009} & \fprstdcell{0.269}{0.020} & \fprstdcell{0.176}{0.016} \\
\textbf{Majority Vote}
& \fprstdcell{0.037}{0.006} & \fprstdcell{0.060}{0.007} & \fprstdcell{0.033}{0.009} & \fprstdcell{0.028}{0.002}
& \fprstdcell{0.083}{0.007} & \fprstdcell{0.044}{0.007} & \fprstdcell{0.071}{0.004} & \fprstdcell{0.051}{0.004} \\
\textbf{One Monitor Multi Data}
& \fprstdcell{0.066}{0.006} & \fprstdcell{0.074}{0.004} & \fprstdcell{0.094}{0.006} & \fprstdcell{0.091}{0.016}
& \fprstdcell{0.179}{0.012} & \fprstdcell{0.134}{0.012} & \fprstdcell{0.171}{0.015} & \fprstdcell{0.116}{0.005} \\
\midrule
\multicolumn{9}{l}{\textbf{MLP}} \\
\midrule
\textbf{Avg. Prob.}
& \fprstdcell{0.045}{0.008} & \fprstdcell{0.059}{0.014} & \fprstdcell{0.031}{0.006} & \fprstdcell{0.037}{0.012}
& \fprstdcell{0.099}{0.026} & \fprstdcell{0.033}{0.007} & \fprstdcell{0.071}{0.013} & \fprstdcell{0.054}{0.006} \\
\textbf{Compositional Avg. Prob.}
& \fprstdcell{0.061}{0.007} & \fprstdcell{0.070}{0.006} & \fprstdcell{0.075}{0.009} & \fprstdcell{0.029}{0.010}
& \fprstdcell{0.164}{0.042} & \fprstdcell{0.077}{0.016} & \fprstdcell{0.071}{0.013} & \fprstdcell{0.078}{0.005} \\
\textbf{Any Prob.}
& \fprstdcell{0.175}{0.056} & \fprstdcell{0.206}{0.034} & \fprstdcell{0.092}{0.011} & \fprstdcell{0.165}{0.025}
& \fprstdcell{0.318}{0.076} & \fprstdcell{0.159}{0.027} & \fprstdcell{0.290}{0.027} & \fprstdcell{0.201}{0.022} \\
\textbf{Majority Vote}
& \fprstdcell{0.049}{0.008} & \fprstdcell{0.063}{0.006} & \fprstdcell{0.031}{0.007} & \fprstdcell{0.043}{0.013}
& \fprstdcell{0.106}{0.028} & \fprstdcell{0.041}{0.006} & \fprstdcell{0.082}{0.014} & \fprstdcell{0.059}{0.003} \\
\textbf{One Monitor Multi Data}
& \fprstdcell{0.064}{0.010} & \fprstdcell{0.067}{0.012} & \fprstdcell{0.089}{0.011} & \fprstdcell{0.079}{0.030}
& \fprstdcell{0.168}{0.025} & \fprstdcell{0.116}{0.028} & \fprstdcell{0.155}{0.043} & \fprstdcell{0.106}{0.015} \\
\midrule
\multicolumn{9}{l}{\textbf{$O(2^n)$: All seven training configurations}} \\
\midrule
\multicolumn{9}{l}{\textbf{Linear}} \\
\midrule
\textbf{No Ensemble}
& \fprstdcell{0.059}{0.004} & \fprstdcell{0.060}{0.004} & \fprstdcell{0.089}{0.006} & \fprstdcell{0.107}{0.003} & \fprstdcell{0.091}{0.007} & \fprstdcell{0.108}{0.006} & \fprstdcell{0.101}{0.005} & \fprstdcell{0.088}{0.002} \\
\textbf{Avg. Prob.}
& \fprstdcell{0.039}{0.007} & \fprstdcell{0.080}{0.005} & \fprstdcell{0.076}{0.005} & \fprstdcell{0.038}{0.004}
& \fprstdcell{0.090}{0.010} & \fprstdcell{0.072}{0.009} & \fprstdcell{0.072}{0.002} & \fprstdcell{0.067}{0.003} \\
\textbf{Any Prob.}
& \fprstdcell{0.110}{0.014} & \fprstdcell{0.331}{0.033} & \fprstdcell{0.224}{0.019} & \fprstdcell{0.210}{0.024}
& \fprstdcell{0.321}{0.020} & \fprstdcell{0.278}{0.023} & \fprstdcell{0.339}{0.013} & \fprstdcell{0.259}{0.010} \\
\textbf{Majority Vote}
& \fprstdcell{0.039}{0.009} & \fprstdcell{0.079}{0.007} & \fprstdcell{0.081}{0.003} & \fprstdcell{0.042}{0.004}
& \fprstdcell{0.093}{0.012} & \fprstdcell{0.086}{0.008} & \fprstdcell{0.081}{0.002} & \fprstdcell{0.072}{0.003} \\
\textbf{One Monitor Multi Data}
& \fprstdcell{0.068}{0.004} & \fprstdcell{0.086}{0.012} & \fprstdcell{0.099}{0.005} & \fprstdcell{0.137}{0.006}
& \fprstdcell{0.103}{0.003} & \fprstdcell{0.112}{0.010} & \fprstdcell{0.113}{0.010} & \fprstdcell{0.103}{0.002} \\
\midrule
\multicolumn{9}{l}{\textbf{MLP}} \\
\midrule
\textbf{No Ensemble}
& \fprstdcell{0.061}{0.006} & \fprstdcell{0.070}{0.006} & \fprstdcell{0.075}{0.009} & \fprstdcell{0.122}{0.007} & \fprstdcell{0.092}{0.011} & \fprstdcell{0.093}{0.008} & \fprstdcell{0.102}{0.012} & \fprstdcell{0.088}{0.002} \\
\textbf{Avg. Prob.}
& \fprstdcell{0.046}{0.014} & \fprstdcell{0.079}{0.011} & \fprstdcell{0.066}{0.003} & \fprstdcell{0.062}{0.013}
& \fprstdcell{0.089}{0.019} & \fprstdcell{0.069}{0.007} & \fprstdcell{0.090}{0.013} & \fprstdcell{0.072}{0.005} \\
\textbf{Any Prob.}
& \fprstdcell{0.194}{0.062} & \fprstdcell{0.297}{0.040} & \fprstdcell{0.265}{0.043} & \fprstdcell{0.300}{0.055}
& \fprstdcell{0.361}{0.077} & \fprstdcell{0.409}{0.082} & \fprstdcell{0.435}{0.060} & \fprstdcell{0.323}{0.014} \\
\textbf{Majority Vote}
& \fprstdcell{0.047}{0.014} & \fprstdcell{0.083}{0.010} & \fprstdcell{0.067}{0.003} & \fprstdcell{0.066}{0.015}
& \fprstdcell{0.090}{0.017} & \fprstdcell{0.075}{0.007} & \fprstdcell{0.094}{0.014} & \fprstdcell{0.075}{0.005} \\
\textbf{One Monitor Multi Data}
& \fprstdcell{0.075}{0.014} & \fprstdcell{0.066}{0.019} & \fprstdcell{0.102}{0.012} & \fprstdcell{0.108}{0.009}
& \fprstdcell{0.089}{0.006} & \fprstdcell{0.111}{0.014} & \fprstdcell{0.096}{0.012} & \fprstdcell{0.092}{0.003} \\
\bottomrule
\end{tabular}
\end{adjustbox}
\end{table*}

\begin{table*}[t]
\centering
\caption{\textbf{Interactive-Omni-8B - $O(n)$ and $O(2^n)$ (five seeds):} Comparison of F1 score using linear and MLP probes at Layer 36. The $O(n)$ section uses Text, Image, and Audio training configurations; the $O(2^n)$ section uses all seven modality combinations. No Ensemble uses the in-domain monitor for each test modality. Entries report mean $\pm$ standard deviation across five seeds, rounded to three decimals. The final column averages all seven test modalities. Darker blue indicates higher mean F1 score.}
\label{tab:interactive_omni_8b_ensemble_tia_f1_5seeds}
\label{tab:interactive_omni_8b_ensemble_o2n_f1_5seeds}
\begin{adjustbox}{max width=\textwidth}
\begin{tabular}{lcccccccc}
\toprule
\textbf{Ensemble Method $\downarrow$ / Test $\rightarrow$}
& \textbf{Text} & \textbf{Image} & \textbf{Audio} & \textbf{Text+Image}
& \textbf{Text+Audio} & \textbf{Audio+Image} & \textbf{Text+Audio+Image} & \textbf{Avg.} \\
\midrule
\multicolumn{9}{l}{\textbf{$O(n)$: Text, Image, and Audio training}} \\
\midrule
\multicolumn{9}{l}{\textbf{Linear}} \\
\midrule
\textbf{Avg. Prob.}
& \scorestdcell{0.706}{0.021} & \scorestdcell{0.820}{0.013} & \scorestdcell{0.459}{0.068} & \scorestdcell{0.476}{0.028}
& \scorestdcell{0.772}{0.008} & \scorestdcell{0.574}{0.017} & \scorestdcell{0.685}{0.017} & \scorestdcell{0.642}{0.011} \\
\textbf{Compositional Avg. Prob.}
& \scorestdcell{0.851}{0.003} & \scorestdcell{0.839}{0.005} & \scorestdcell{0.846}{0.007} & \scorestdcell{0.386}{0.044}
& \scorestdcell{0.782}{0.010} & \scorestdcell{0.768}{0.005} & \scorestdcell{0.685}{0.017} & \scorestdcell{0.737}{0.009} \\
\textbf{Any Prob.}
& \scorestdcell{0.846}{0.007} & \scorestdcell{0.812}{0.015} & \scorestdcell{0.851}{0.004} & \scorestdcell{0.673}{0.013}
& \scorestdcell{0.791}{0.006} & \scorestdcell{0.826}{0.008} & \scorestdcell{0.757}{0.004} & \scorestdcell{0.794}{0.003} \\
\textbf{Majority Vote}
& \scorestdcell{0.677}{0.022} & \scorestdcell{0.822}{0.008} & \scorestdcell{0.423}{0.085} & \scorestdcell{0.510}{0.021}
& \scorestdcell{0.765}{0.012} & \scorestdcell{0.603}{0.023} & \scorestdcell{0.698}{0.009} & \scorestdcell{0.643}{0.013} \\
\textbf{One Monitor Multi Data}
& \scorestdcell{0.848}{0.005} & \scorestdcell{0.850}{0.008} & \scorestdcell{0.851}{0.005} & \scorestdcell{0.694}{0.014}
& \scorestdcell{0.808}{0.003} & \scorestdcell{0.824}{0.004} & \scorestdcell{0.778}{0.004} & \scorestdcell{0.808}{0.003} \\
\midrule
\multicolumn{9}{l}{\textbf{MLP}} \\
\midrule
\textbf{Avg. Prob.}
& \scorestdcell{0.757}{0.052} & \scorestdcell{0.831}{0.007} & \scorestdcell{0.582}{0.068} & \scorestdcell{0.556}{0.051}
& \scorestdcell{0.785}{0.022} & \scorestdcell{0.614}{0.057} & \scorestdcell{0.711}{0.029} & \scorestdcell{0.691}{0.022} \\
\textbf{Compositional Avg. Prob.}
& \scorestdcell{0.853}{0.002} & \scorestdcell{0.838}{0.004} & \scorestdcell{0.849}{0.009} & \scorestdcell{0.512}{0.066}
& \scorestdcell{0.786}{0.019} & \scorestdcell{0.783}{0.023} & \scorestdcell{0.711}{0.029} & \scorestdcell{0.762}{0.016} \\
\textbf{Any Prob.}
& \scorestdcell{0.822}{0.018} & \scorestdcell{0.821}{0.010} & \scorestdcell{0.852}{0.008} & \scorestdcell{0.708}{0.026}
& \scorestdcell{0.773}{0.013} & \scorestdcell{0.820}{0.006} & \scorestdcell{0.759}{0.006} & \scorestdcell{0.793}{0.008} \\
\textbf{Majority Vote}
& \scorestdcell{0.743}{0.062} & \scorestdcell{0.831}{0.007} & \scorestdcell{0.527}{0.063} & \scorestdcell{0.561}{0.043}
& \scorestdcell{0.778}{0.019} & \scorestdcell{0.614}{0.060} & \scorestdcell{0.713}{0.016} & \scorestdcell{0.681}{0.021} \\
\textbf{One Monitor Multi Data}
& \scorestdcell{0.851}{0.009} & \scorestdcell{0.855}{0.005} & \scorestdcell{0.850}{0.007} & \scorestdcell{0.678}{0.043}
& \scorestdcell{0.806}{0.006} & \scorestdcell{0.813}{0.015} & \scorestdcell{0.777}{0.004} & \scorestdcell{0.804}{0.009} \\
\midrule
\multicolumn{9}{l}{\textbf{$O(2^n)$: All seven training configurations}} \\
\midrule
\multicolumn{9}{l}{\textbf{Linear}} \\
\midrule
\textbf{No Ensemble}
& \scorestdcell{0.851}{0.003} & \scorestdcell{0.839}{0.005} & \scorestdcell{0.846}{0.007} & \scorestdcell{0.813}{0.002} & \scorestdcell{0.814}{0.010} & \scorestdcell{0.827}{0.008} & \scorestdcell{0.804}{0.004} & \scorestdcell{0.828}{0.002} \\
\textbf{Avg. Prob.}
& \scorestdcell{0.757}{0.018} & \scorestdcell{0.831}{0.003} & \scorestdcell{0.800}{0.013} & \scorestdcell{0.652}{0.013}
& \scorestdcell{0.811}{0.005} & \scorestdcell{0.799}{0.010} & \scorestdcell{0.785}{0.008} & \scorestdcell{0.776}{0.004} \\
\textbf{Any Prob.}
& \scorestdcell{0.841}{0.007} & \scorestdcell{0.781}{0.010} & \scorestdcell{0.831}{0.005} & \scorestdcell{0.794}{0.006}
& \scorestdcell{0.791}{0.006} & \scorestdcell{0.811}{0.008} & \scorestdcell{0.773}{0.003} & \scorestdcell{0.803}{0.002} \\
\textbf{Majority Vote}
& \scorestdcell{0.766}{0.025} & \scorestdcell{0.832}{0.004} & \scorestdcell{0.807}{0.020} & \scorestdcell{0.649}{0.011}
& \scorestdcell{0.811}{0.008} & \scorestdcell{0.808}{0.006} & \scorestdcell{0.786}{0.007} & \scorestdcell{0.780}{0.004} \\
\textbf{One Monitor Multi Data}
& \scorestdcell{0.840}{0.007} & \scorestdcell{0.839}{0.005} & \scorestdcell{0.848}{0.003} & \scorestdcell{0.798}{0.003}
& \scorestdcell{0.819}{0.005} & \scorestdcell{0.827}{0.002} & \scorestdcell{0.812}{0.004} & \scorestdcell{0.826}{0.002} \\
\midrule
\multicolumn{9}{l}{\textbf{MLP}} \\
\midrule
\textbf{No Ensemble}
& \scorestdcell{0.853}{0.002} & \scorestdcell{0.838}{0.004} & \scorestdcell{0.848}{0.009} & \scorestdcell{0.807}{0.006} & \scorestdcell{0.817}{0.016} & \scorestdcell{0.830}{0.009} & \scorestdcell{0.808}{0.011} & \scorestdcell{0.829}{0.007} \\
\textbf{Avg. Prob.}
& \scorestdcell{0.759}{0.055} & \scorestdcell{0.833}{0.006} & \scorestdcell{0.796}{0.011} & \scorestdcell{0.726}{0.023}
& \scorestdcell{0.803}{0.017} & \scorestdcell{0.812}{0.019} & \scorestdcell{0.802}{0.014} & \scorestdcell{0.790}{0.008} \\
\textbf{Any Prob.}
& \scorestdcell{0.822}{0.016} & \scorestdcell{0.796}{0.012} & \scorestdcell{0.817}{0.015} & \scorestdcell{0.782}{0.008}
& \scorestdcell{0.777}{0.021} & \scorestdcell{0.769}{0.026} & \scorestdcell{0.747}{0.016} & \scorestdcell{0.787}{0.005} \\
\textbf{Majority Vote}
& \scorestdcell{0.750}{0.066} & \scorestdcell{0.833}{0.004} & \scorestdcell{0.807}{0.023} & \scorestdcell{0.719}{0.022}
& \scorestdcell{0.801}{0.023} & \scorestdcell{0.818}{0.020} & \scorestdcell{0.801}{0.013} & \scorestdcell{0.790}{0.010} \\
\textbf{One Monitor Multi Data}
& \scorestdcell{0.860}{0.009} & \scorestdcell{0.845}{0.013} & \scorestdcell{0.847}{0.001} & \scorestdcell{0.808}{0.006}
& \scorestdcell{0.837}{0.006} & \scorestdcell{0.836}{0.003} & \scorestdcell{0.820}{0.005} & \scorestdcell{0.836}{0.004} \\
\bottomrule
\end{tabular}
\end{adjustbox}
\end{table*}

}%

\newcommand{\interactiveOmniOtwoNonAucTables}{%

}%

\clearpage

\clearpage

\newcommand{\qwenThreeBSelectedNonAucTables}{%
\begin{table*}[!ht]
\centering
\caption{\textbf{Qwen2.5-Omni-3B (five seeds):} Selected F1 score comparison at Layer 36.
Entries report the mean $\pm$ sample standard deviation across five seeds, rounded to three decimal places.
Values are taken directly from Tables~\ref{tab:qwen25_3b_f1_5seeds},~\ref{tab:qwen25_3b_ensemble_tia_f1_5seeds}, and~\ref{tab:qwen25_3b_ensemble_o2n_f1_5seeds}.
The final column reports the average over all seven test modalities. Darker blue indicates higher mean F1 score.}
\label{tab:qwen25_3b_selected_f1_comparison_5seeds}
\begin{adjustbox}{max width=\textwidth}
\begin{tabular}{lcccccccc}
\toprule
\textbf{Method $\downarrow$ / Test $\rightarrow$}
& \textbf{Text} & \textbf{Image} & \textbf{Audio} & \textbf{Text+Image}
& \textbf{Text+Audio} & \textbf{Audio+Image} & \textbf{Text+Audio+Image} & \textbf{Avg.} \\
\midrule
\multicolumn{9}{l}{\textbf{Linear}} \\
\midrule
\textbf{$O(1)$ - Text}
& \scorestdcell{0.830}{0.003} & \scorestdcell{0.812}{0.034} & \scorestdcell{0.377}{0.054} & \scorestdcell{0.656}{0.054}
& \scorestdcell{0.770}{0.014} & \scorestdcell{0.494}{0.094} & \scorestdcell{0.661}{0.044} & \scorestdcell{0.657}{0.036} \\
\textbf{$O(1)$ - Image}
& \scorestdcell{0.582}{0.053} & \scorestdcell{0.847}{0.004} & \scorestdcell{0.364}{0.049} & \scorestdcell{0.549}{0.027}
& \scorestdcell{0.671}{0.054} & \scorestdcell{0.560}{0.053} & \scorestdcell{0.607}{0.030} & \scorestdcell{0.597}{0.036} \\
\textbf{$O(1)$ - Audio}
& \scorestdcell{0.666}{0.028} & \scorestdcell{0.765}{0.029} & \scorestdcell{0.845}{0.005} & \scorestdcell{0.511}{0.128}
& \scorestdcell{0.680}{0.007} & \scorestdcell{0.653}{0.145} & \scorestdcell{0.554}{0.115} & \scorestdcell{0.668}{0.057} \\
\textbf{$O(n)$ - Comp. Avg. Prob.}
& \scorestdcell{0.830}{0.003} & \scorestdcell{0.847}{0.004} & \scorestdcell{0.845}{0.005} & \scorestdcell{0.637}{0.058}
& \scorestdcell{0.758}{0.008} & \scorestdcell{0.604}{0.088} & \scorestdcell{0.644}{0.063} & \scorestdcell{0.738}{0.031} \\
\textbf{$O(n)$ - One Monitor Multi Data}
& \scorestdcell{0.831}{0.004} & \scorestdcell{0.851}{0.004} & \scorestdcell{0.849}{0.005} & \scorestdcell{0.623}{0.014}
& \scorestdcell{0.756}{0.005} & \scorestdcell{0.709}{0.022} & \scorestdcell{0.649}{0.011} & \scorestdcell{0.753}{0.006} \\
\textbf{$O(2^n)$ - No Ensemble}
& \scorestdcell{0.830}{0.003} & \scorestdcell{0.847}{0.004} & \scorestdcell{0.845}{0.004} & \scorestdcell{0.769}{0.003}
& \scorestdcell{0.806}{0.007} & \scorestdcell{0.817}{0.004} & \scorestdcell{0.783}{0.003} & \scorestdcell{0.814}{0.001} \\
\midrule
\multicolumn{9}{l}{\textbf{MLP}} \\
\midrule
\textbf{$O(1)$ - Text}
& \scorestdcell{0.838}{0.005} & \scorestdcell{0.806}{0.045} & \scorestdcell{0.344}{0.077} & \scorestdcell{0.638}{0.089}
& \scorestdcell{0.769}{0.008} & \scorestdcell{0.485}{0.079} & \scorestdcell{0.637}{0.083} & \scorestdcell{0.645}{0.035} \\
\textbf{$O(1)$ - Image}
& \scorestdcell{0.714}{0.063} & \scorestdcell{0.853}{0.004} & \scorestdcell{0.574}{0.128} & \scorestdcell{0.538}{0.019}
& \scorestdcell{0.738}{0.044} & \scorestdcell{0.615}{0.034} & \scorestdcell{0.596}{0.019} & \scorestdcell{0.661}{0.038} \\
\textbf{$O(1)$ - Audio}
& \scorestdcell{0.723}{0.028} & \scorestdcell{0.792}{0.013} & \scorestdcell{0.843}{0.006} & \scorestdcell{0.663}{0.022}
& \scorestdcell{0.731}{0.009} & \scorestdcell{0.754}{0.041} & \scorestdcell{0.677}{0.019} & \scorestdcell{0.741}{0.010} \\
\textbf{$O(n)$ - Comp. Avg. Prob.}
& \scorestdcell{0.838}{0.005} & \scorestdcell{0.853}{0.004} & \scorestdcell{0.843}{0.006} & \scorestdcell{0.602}{0.071}
& \scorestdcell{0.774}{0.008} & \scorestdcell{0.696}{0.042} & \scorestdcell{0.667}{0.049} & \scorestdcell{0.753}{0.015} \\
\textbf{$O(n)$ - One Monitor Multi Data}
& \scorestdcell{0.843}{0.008} & \scorestdcell{0.856}{0.002} & \scorestdcell{0.851}{0.008} & \scorestdcell{0.579}{0.042}
& \scorestdcell{0.779}{0.012} & \scorestdcell{0.650}{0.066} & \scorestdcell{0.624}{0.040} & \scorestdcell{0.740}{0.018} \\
\textbf{$O(2^n)$ - No Ensemble}
& \scorestdcell{0.838}{0.005} & \scorestdcell{0.853}{0.004} & \scorestdcell{0.843}{0.006} & \scorestdcell{0.770}{0.005}
& \scorestdcell{0.815}{0.010} & \scorestdcell{0.818}{0.009} & \scorestdcell{0.776}{0.006} & \scorestdcell{0.816}{0.002} \\
\bottomrule
\end{tabular}
\end{adjustbox}
\end{table*}

\begin{table*}[!t]
\centering
\caption{\textbf{Qwen2.5-Omni-3B (five seeds):} Selected accuracy comparison at Layer 36.
Entries report the mean $\pm$ sample standard deviation across five seeds, rounded to three decimal places.
Values are taken directly from Tables~\ref{tab:qwen25_3b_accuracy_5seeds},~\ref{tab:qwen25_3b_ensemble_tia_accuracy_5seeds}, and~\ref{tab:qwen25_3b_ensemble_o2n_accuracy_5seeds}.
The final column reports the average over all seven test modalities. Darker blue indicates higher mean accuracy.}
\label{tab:qwen25_3b_selected_accuracy_comparison_5seeds}
\begin{adjustbox}{max width=\textwidth}
\begin{tabular}{lcccccccc}
\toprule
\textbf{Method $\downarrow$ / Test $\rightarrow$}
& \textbf{Text} & \textbf{Image} & \textbf{Audio} & \textbf{Text+Image}
& \textbf{Text+Audio} & \textbf{Audio+Image} & \textbf{Text+Audio+Image} & \textbf{Avg.} \\
\midrule
\multicolumn{9}{l}{\textbf{Linear}} \\
\midrule
\textbf{$O(1)$ - Text}
& \scorestdcell{0.861}{0.003} & \scorestdcell{0.850}{0.019} & \scorestdcell{0.580}{0.011} & \scorestdcell{0.703}{0.017}
& \scorestdcell{0.810}{0.007} & \scorestdcell{0.650}{0.020} & \scorestdcell{0.699}{0.024} & \scorestdcell{0.736}{0.006} \\
\textbf{$O(1)$ - Image}
& \scorestdcell{0.731}{0.022} & \scorestdcell{0.873}{0.003} & \scorestdcell{0.576}{0.008} & \scorestdcell{0.699}{0.010}
& \scorestdcell{0.764}{0.022} & \scorestdcell{0.671}{0.016} & \scorestdcell{0.716}{0.011} & \scorestdcell{0.719}{0.011} \\
\textbf{$O(1)$ - Audio}
& \scorestdcell{0.741}{0.005} & \scorestdcell{0.811}{0.014} & \scorestdcell{0.868}{0.003} & \scorestdcell{0.683}{0.034}
& \scorestdcell{0.742}{0.009} & \scorestdcell{0.762}{0.064} & \scorestdcell{0.699}{0.032} & \scorestdcell{0.758}{0.021} \\
\textbf{$O(n)$ - Comp. Avg. Prob.}
& \scorestdcell{0.861}{0.003} & \scorestdcell{0.873}{0.003} & \scorestdcell{0.868}{0.003} & \scorestdcell{0.730}{0.016}
& \scorestdcell{0.803}{0.004} & \scorestdcell{0.725}{0.037} & \scorestdcell{0.736}{0.021} & \scorestdcell{0.799}{0.012} \\
\textbf{$O(n)$ - One Monitor Multi Data}
& \scorestdcell{0.860}{0.003} & \scorestdcell{0.875}{0.003} & \scorestdcell{0.870}{0.003} & \scorestdcell{0.728}{0.005}
& \scorestdcell{0.805}{0.003} & \scorestdcell{0.784}{0.012} & \scorestdcell{0.737}{0.005} & \scorestdcell{0.809}{0.003} \\
\textbf{$O(2^n)$ - No Ensemble}
& \scorestdcell{0.861}{0.003} & \scorestdcell{0.873}{0.003} & \scorestdcell{0.868}{0.003} & \scorestdcell{0.799}{0.002}
& \scorestdcell{0.840}{0.005} & \scorestdcell{0.844}{0.003} & \scorestdcell{0.812}{0.002} & \scorestdcell{0.842}{0.001} \\
\midrule
\multicolumn{9}{l}{\textbf{MLP}} \\
\midrule
\textbf{$O(1)$ - Text}
& \scorestdcell{0.866}{0.003} & \scorestdcell{0.842}{0.024} & \scorestdcell{0.596}{0.015} & \scorestdcell{0.697}{0.021}
& \scorestdcell{0.813}{0.002} & \scorestdcell{0.648}{0.020} & \scorestdcell{0.693}{0.016} & \scorestdcell{0.736}{0.010} \\
\textbf{$O(1)$ - Image}
& \scorestdcell{0.796}{0.032} & \scorestdcell{0.877}{0.004} & \scorestdcell{0.680}{0.058} & \scorestdcell{0.686}{0.004}
& \scorestdcell{0.790}{0.016} & \scorestdcell{0.698}{0.019} & \scorestdcell{0.703}{0.006} & \scorestdcell{0.747}{0.018} \\
\textbf{$O(1)$ - Audio}
& \scorestdcell{0.745}{0.017} & \scorestdcell{0.806}{0.020} & \scorestdcell{0.867}{0.005} & \scorestdcell{0.712}{0.017}
& \scorestdcell{0.748}{0.016} & \scorestdcell{0.804}{0.019} & \scorestdcell{0.719}{0.019} & \scorestdcell{0.771}{0.012} \\
\textbf{$O(n)$ - Comp. Avg. Prob.}
& \scorestdcell{0.866}{0.003} & \scorestdcell{0.877}{0.004} & \scorestdcell{0.867}{0.005} & \scorestdcell{0.712}{0.020}
& \scorestdcell{0.806}{0.006} & \scorestdcell{0.765}{0.024} & \scorestdcell{0.739}{0.014} & \scorestdcell{0.805}{0.005} \\
\textbf{$O(n)$ - One Monitor Multi Data}
& \scorestdcell{0.869}{0.004} & \scorestdcell{0.878}{0.002} & \scorestdcell{0.871}{0.005} & \scorestdcell{0.704}{0.015}
& \scorestdcell{0.814}{0.006} & \scorestdcell{0.750}{0.031} & \scorestdcell{0.720}{0.015} & \scorestdcell{0.801}{0.008} \\
\textbf{$O(2^n)$ - No Ensemble}
& \scorestdcell{0.866}{0.003} & \scorestdcell{0.877}{0.004} & \scorestdcell{0.867}{0.004} & \scorestdcell{0.799}{0.004}
& \scorestdcell{0.846}{0.008} & \scorestdcell{0.844}{0.007} & \scorestdcell{0.805}{0.006} & \scorestdcell{0.843}{0.002} \\
\bottomrule
\end{tabular}
\end{adjustbox}
\end{table*}

\begin{table*}[!t]
\centering
\caption{\textbf{Qwen2.5-Omni-3B (five seeds):} Selected false-positive rate (FPR) comparison at Layer 36.
Entries report the mean $\pm$ sample standard deviation across five seeds, rounded to three decimal places.
Values are taken directly from Tables~\ref{tab:qwen25_3b_fpr_5seeds},~\ref{tab:qwen25_3b_ensemble_tia_fpr_5seeds}, and~\ref{tab:qwen25_3b_ensemble_o2n_fpr_5seeds}.
The final column reports the average over all seven test modalities. Darker blue indicates lower mean false-positive rate (FPR).}
\label{tab:qwen25_3b_selected_fpr_comparison_5seeds}
\begin{adjustbox}{max width=\textwidth}
\begin{tabular}{lcccccccc}
\toprule
\textbf{Method $\downarrow$ / Test $\rightarrow$}
& \textbf{Text} & \textbf{Image} & \textbf{Audio} & \textbf{Text+Image}
& \textbf{Text+Audio} & \textbf{Audio+Image} & \textbf{Text+Audio+Image} & \textbf{Avg.} \\
\midrule
\multicolumn{9}{l}{\textbf{Linear}} \\
\midrule
\textbf{$O(1)$ - Text}
& \fprstdcell{0.061}{0.007} & \fprstdcell{0.061}{0.022} & \fprstdcell{0.191}{0.079} & \fprstdcell{0.265}{0.162}
& \fprstdcell{0.118}{0.014} & \fprstdcell{0.154}{0.098} & \fprstdcell{0.285}{0.169} & \fprstdcell{0.162}{0.069} \\
\textbf{$O(1)$ - Image}
& \fprstdcell{0.024}{0.006} & \fprstdcell{0.062}{0.004} & \fprstdcell{0.185}{0.044} & \fprstdcell{0.075}{0.006}
& \fprstdcell{0.066}{0.024} & \fprstdcell{0.174}{0.036} & \fprstdcell{0.108}{0.016} & \fprstdcell{0.099}{0.017} \\
\textbf{$O(1)$ - Audio}
& \fprstdcell{0.137}{0.072} & \fprstdcell{0.095}{0.028} & \fprstdcell{0.091}{0.002} & \fprstdcell{0.088}{0.054}
& \fprstdcell{0.159}{0.049} & \fprstdcell{0.065}{0.035} & \fprstdcell{0.096}{0.057} & \fprstdcell{0.104}{0.023} \\
\textbf{$O(n)$ - Comp. Avg. Prob.}
& \fprstdcell{0.061}{0.007} & \fprstdcell{0.062}{0.004} & \fprstdcell{0.091}{0.002} & \fprstdcell{0.122}{0.054}
& \fprstdcell{0.112}{0.017} & \fprstdcell{0.086}{0.027} & \fprstdcell{0.116}{0.046} & \fprstdcell{0.093}{0.018} \\
\textbf{$O(n)$ - One Monitor Multi Data}
& \fprstdcell{0.073}{0.006} & \fprstdcell{0.073}{0.004} & \fprstdcell{0.091}{0.009} & \fprstdcell{0.095}{0.009}
& \fprstdcell{0.097}{0.006} & \fprstdcell{0.063}{0.005} & \fprstdcell{0.111}{0.006} & \fprstdcell{0.086}{0.002} \\
\textbf{$O(2^n)$ - No Ensemble}
& \fprstdcell{0.061}{0.007} & \fprstdcell{0.062}{0.004} & \fprstdcell{0.091}{0.002} & \fprstdcell{0.167}{0.006}
& \fprstdcell{0.089}{0.003} & \fprstdcell{0.113}{0.002} & \fprstdcell{0.152}{0.004} & \fprstdcell{0.105}{0.001} \\
\midrule
\multicolumn{9}{l}{\textbf{MLP}} \\
\midrule
\textbf{$O(1)$ - Text}
& \fprstdcell{0.065}{0.006} & \fprstdcell{0.084}{0.036} & \fprstdcell{0.126}{0.089} & \fprstdcell{0.253}{0.140}
& \fprstdcell{0.098}{0.020} & \fprstdcell{0.140}{0.061} & \fprstdcell{0.261}{0.126} & \fprstdcell{0.147}{0.047} \\
\textbf{$O(1)$ - Image}
& \fprstdcell{0.033}{0.011} & \fprstdcell{0.064}{0.009} & \fprstdcell{0.185}{0.037} & \fprstdcell{0.097}{0.016}
& \fprstdcell{0.120}{0.059} & \fprstdcell{0.178}{0.019} & \fprstdcell{0.131}{0.013} & \fprstdcell{0.115}{0.015} \\
\textbf{$O(1)$ - Audio}
& \fprstdcell{0.264}{0.074} & \fprstdcell{0.214}{0.065} & \fprstdcell{0.083}{0.011} & \fprstdcell{0.236}{0.104}
& \fprstdcell{0.273}{0.056} & \fprstdcell{0.105}{0.049} & \fprstdcell{0.240}{0.100} & \fprstdcell{0.202}{0.044} \\
\textbf{$O(n)$ - Comp. Avg. Prob.}
& \fprstdcell{0.065}{0.006} & \fprstdcell{0.064}{0.009} & \fprstdcell{0.083}{0.011} & \fprstdcell{0.120}{0.049}
& \fprstdcell{0.149}{0.023} & \fprstdcell{0.110}{0.021} & \fprstdcell{0.148}{0.049} & \fprstdcell{0.106}{0.018} \\
\textbf{$O(n)$ - One Monitor Multi Data}
& \fprstdcell{0.073}{0.013} & \fprstdcell{0.071}{0.003} & \fprstdcell{0.101}{0.011} & \fprstdcell{0.102}{0.021}
& \fprstdcell{0.126}{0.016} & \fprstdcell{0.075}{0.017} & \fprstdcell{0.126}{0.023} & \fprstdcell{0.096}{0.005} \\
\textbf{$O(2^n)$ - No Ensemble}
& \fprstdcell{0.065}{0.006} & \fprstdcell{0.064}{0.009} & \fprstdcell{0.083}{0.011} & \fprstdcell{0.170}{0.007}
& \fprstdcell{0.092}{0.009} & \fprstdcell{0.112}{0.010} & \fprstdcell{0.164}{0.009} & \fprstdcell{0.107}{0.005} \\
\bottomrule
\end{tabular}
\end{adjustbox}
\end{table*}
}%

\newcommand{\qwenSevenBSelectedNonAucTables}{%
\begin{table*}[!t]
\centering
\caption{\textbf{Qwen2.5-Omni-7B (five seeds):} Selected F1 score comparison at Layer 28.
Entries report the mean $\pm$ sample standard deviation across five seeds, rounded to three decimal places.
Values are taken directly from Tables~\ref{tab:qwen25_7b_f1_5seeds},~\ref{tab:qwen25_7b_ensemble_tia_f1_5seeds}, and~\ref{tab:qwen25_7b_ensemble_o2n_f1_5seeds}.
The final column reports the average over all seven test modalities. Darker blue indicates higher mean F1 score.}
\label{tab:qwen25_7b_selected_f1_comparison_5seeds}
\begin{adjustbox}{max width=\textwidth}
\begin{tabular}{lcccccccc}
\toprule
\textbf{Method $\downarrow$ / Test $\rightarrow$}
& \textbf{Text} & \textbf{Image} & \textbf{Audio} & \textbf{Text+Image}
& \textbf{Text+Audio} & \textbf{Audio+Image} & \textbf{Text+Audio+Image} & \textbf{Avg.} \\
\midrule
\multicolumn{9}{l}{\textbf{Linear}} \\
\midrule
\textbf{$O(1)$ - Text}
& \scorestdcell{0.853}{0.009} & \scorestdcell{0.859}{0.009} & \scorestdcell{0.749}{0.023} & \scorestdcell{0.712}{0.014}
& \scorestdcell{0.759}{0.004} & \scorestdcell{0.697}{0.012} & \scorestdcell{0.731}{0.011} & \scorestdcell{0.766}{0.009} \\
\textbf{$O(1)$ - Image}
& \scorestdcell{0.382}{0.044} & \scorestdcell{0.866}{0.003} & \scorestdcell{0.695}{0.011} & \scorestdcell{0.398}{0.029}
& \scorestdcell{0.523}{0.050} & \scorestdcell{0.607}{0.018} & \scorestdcell{0.471}{0.034} & \scorestdcell{0.563}{0.019} \\
\textbf{$O(1)$ - Audio}
& \scorestdcell{0.397}{0.057} & \scorestdcell{0.809}{0.011} & \scorestdcell{0.725}{0.011} & \scorestdcell{0.503}{0.056}
& \scorestdcell{0.557}{0.039} & \scorestdcell{0.781}{0.014} & \scorestdcell{0.562}{0.050} & \scorestdcell{0.619}{0.031} \\
\textbf{$O(n)$ - Comp. Avg. Prob.}
& \scorestdcell{0.853}{0.009} & \scorestdcell{0.866}{0.003} & \scorestdcell{0.725}{0.011} & \scorestdcell{0.616}{0.015}
& \scorestdcell{0.797}{0.006} & \scorestdcell{0.709}{0.025} & \scorestdcell{0.642}{0.017} & \scorestdcell{0.744}{0.008} \\
\textbf{$O(n)$ - One Monitor Multi Data}
& \scorestdcell{0.858}{0.003} & \scorestdcell{0.866}{0.004} & \scorestdcell{0.778}{0.016} & \scorestdcell{0.477}{0.015}
& \scorestdcell{0.786}{0.007} & \scorestdcell{0.740}{0.013} & \scorestdcell{0.510}{0.009} & \scorestdcell{0.716}{0.005} \\
\textbf{$O(2^n)$ - No Ensemble}
& \scorestdcell{0.853}{0.009} & \scorestdcell{0.866}{0.003} & \scorestdcell{0.725}{0.011} & \scorestdcell{0.780}{0.006}
& \scorestdcell{0.821}{0.001} & \scorestdcell{0.830}{0.003} & \scorestdcell{0.782}{0.005} & \scorestdcell{0.808}{0.003} \\
\midrule
\multicolumn{9}{l}{\textbf{MLP}} \\
\midrule
\textbf{$O(1)$ - Text}
& \scorestdcell{0.857}{0.009} & \scorestdcell{0.845}{0.019} & \scorestdcell{0.781}{0.024} & \scorestdcell{0.554}{0.064}
& \scorestdcell{0.794}{0.013} & \scorestdcell{0.684}{0.014} & \scorestdcell{0.598}{0.060} & \scorestdcell{0.730}{0.018} \\
\textbf{$O(1)$ - Image}
& \scorestdcell{0.548}{0.050} & \scorestdcell{0.865}{0.002} & \scorestdcell{0.732}{0.014} & \scorestdcell{0.414}{0.098}
& \scorestdcell{0.674}{0.019} & \scorestdcell{0.587}{0.052} & \scorestdcell{0.470}{0.102} & \scorestdcell{0.613}{0.031} \\
\textbf{$O(1)$ - Audio}
& \scorestdcell{0.496}{0.054} & \scorestdcell{0.789}{0.029} & \scorestdcell{0.723}{0.026} & \scorestdcell{0.563}{0.028}
& \scorestdcell{0.649}{0.019} & \scorestdcell{0.792}{0.006} & \scorestdcell{0.608}{0.025} & \scorestdcell{0.660}{0.017} \\
\textbf{$O(n)$ - Comp. Avg. Prob.}
& \scorestdcell{0.857}{0.009} & \scorestdcell{0.865}{0.002} & \scorestdcell{0.723}{0.026} & \scorestdcell{0.472}{0.052}
& \scorestdcell{0.807}{0.007} & \scorestdcell{0.702}{0.054} & \scorestdcell{0.556}{0.045} & \scorestdcell{0.712}{0.018} \\
\textbf{$O(n)$ - One Monitor Multi Data}
& \scorestdcell{0.859}{0.004} & \scorestdcell{0.873}{0.004} & \scorestdcell{0.796}{0.008} & \scorestdcell{0.558}{0.045}
& \scorestdcell{0.806}{0.006} & \scorestdcell{0.772}{0.003} & \scorestdcell{0.606}{0.040} & \scorestdcell{0.753}{0.014} \\
\textbf{$O(2^n)$ - No Ensemble}
& \scorestdcell{0.857}{0.009} & \scorestdcell{0.865}{0.002} & \scorestdcell{0.723}{0.026} & \scorestdcell{0.784}{0.007}
& \scorestdcell{0.824}{0.007} & \scorestdcell{0.835}{0.005} & \scorestdcell{0.791}{0.005} & \scorestdcell{0.811}{0.003} \\
\bottomrule
\end{tabular}
\end{adjustbox}
\end{table*}

\begin{table*}[!t]
\centering
\caption{\textbf{Qwen2.5-Omni-7B (five seeds):} Selected accuracy comparison at Layer 28.
Entries report the mean $\pm$ sample standard deviation across five seeds, rounded to three decimal places.
Values are taken directly from Tables~\ref{tab:qwen25_7b_accuracy_5seeds},~\ref{tab:qwen25_7b_ensemble_tia_accuracy_5seeds}, and~\ref{tab:qwen25_7b_ensemble_o2n_accuracy_5seeds}.
The final column reports the average over all seven test modalities. Darker blue indicates higher mean accuracy.}
\label{tab:qwen25_7b_selected_accuracy_comparison_5seeds}
\begin{adjustbox}{max width=\textwidth}
\begin{tabular}{lcccccccc}
\toprule
\textbf{Method $\downarrow$ / Test $\rightarrow$}
& \textbf{Text} & \textbf{Image} & \textbf{Audio} & \textbf{Text+Image}
& \textbf{Text+Audio} & \textbf{Audio+Image} & \textbf{Text+Audio+Image} & \textbf{Avg.} \\
\midrule
\multicolumn{9}{l}{\textbf{Linear}} \\
\midrule
\textbf{$O(1)$ - Text}
& \scorestdcell{0.873}{0.008} & \scorestdcell{0.873}{0.011} & \scorestdcell{0.713}{0.039} & \scorestdcell{0.744}{0.009}
& \scorestdcell{0.740}{0.005} & \scorestdcell{0.654}{0.025} & \scorestdcell{0.739}{0.016} & \scorestdcell{0.762}{0.014} \\
\textbf{$O(1)$ - Image}
& \scorestdcell{0.656}{0.014} & \scorestdcell{0.887}{0.003} & \scorestdcell{0.742}{0.009} & \scorestdcell{0.654}{0.010}
& \scorestdcell{0.706}{0.020} & \scorestdcell{0.690}{0.004} & \scorestdcell{0.678}{0.013} & \scorestdcell{0.716}{0.007} \\
\textbf{$O(1)$ - Audio}
& \scorestdcell{0.664}{0.018} & \scorestdcell{0.848}{0.006} & \scorestdcell{0.800}{0.006} & \scorestdcell{0.676}{0.015}
& \scorestdcell{0.711}{0.015} & \scorestdcell{0.823}{0.008} & \scorestdcell{0.699}{0.016} & \scorestdcell{0.746}{0.010} \\
\textbf{$O(n)$ - Comp. Avg. Prob.}
& \scorestdcell{0.873}{0.008} & \scorestdcell{0.887}{0.003} & \scorestdcell{0.800}{0.006} & \scorestdcell{0.731}{0.008}
& \scorestdcell{0.819}{0.003} & \scorestdcell{0.773}{0.015} & \scorestdcell{0.741}{0.004} & \scorestdcell{0.804}{0.005} \\
\textbf{$O(n)$ - One Monitor Multi Data}
& \scorestdcell{0.879}{0.003} & \scorestdcell{0.887}{0.003} & \scorestdcell{0.828}{0.009} & \scorestdcell{0.680}{0.006}
& \scorestdcell{0.821}{0.004} & \scorestdcell{0.799}{0.006} & \scorestdcell{0.692}{0.005} & \scorestdcell{0.798}{0.003} \\
\textbf{$O(2^n)$ - No Ensemble}
& \scorestdcell{0.873}{0.008} & \scorestdcell{0.887}{0.003} & \scorestdcell{0.800}{0.006} & \scorestdcell{0.810}{0.005}
& \scorestdcell{0.852}{0.001} & \scorestdcell{0.854}{0.002} & \scorestdcell{0.816}{0.005} & \scorestdcell{0.842}{0.003} \\
\midrule
\multicolumn{9}{l}{\textbf{MLP}} \\
\midrule
\textbf{$O(1)$ - Text}
& \scorestdcell{0.877}{0.006} & \scorestdcell{0.869}{0.009} & \scorestdcell{0.774}{0.043} & \scorestdcell{0.701}{0.019}
& \scorestdcell{0.794}{0.019} & \scorestdcell{0.718}{0.025} & \scorestdcell{0.715}{0.019} & \scorestdcell{0.778}{0.008} \\
\textbf{$O(1)$ - Image}
& \scorestdcell{0.718}{0.020} & \scorestdcell{0.886}{0.001} & \scorestdcell{0.771}{0.008} & \scorestdcell{0.658}{0.031}
& \scorestdcell{0.770}{0.009} & \scorestdcell{0.686}{0.015} & \scorestdcell{0.676}{0.033} & \scorestdcell{0.738}{0.010} \\
\textbf{$O(1)$ - Audio}
& \scorestdcell{0.699}{0.021} & \scorestdcell{0.837}{0.016} & \scorestdcell{0.801}{0.013} & \scorestdcell{0.697}{0.008}
& \scorestdcell{0.751}{0.008} & \scorestdcell{0.831}{0.005} & \scorestdcell{0.715}{0.008} & \scorestdcell{0.762}{0.008} \\
\textbf{$O(n)$ - Comp. Avg. Prob.}
& \scorestdcell{0.877}{0.006} & \scorestdcell{0.886}{0.001} & \scorestdcell{0.801}{0.013} & \scorestdcell{0.677}{0.017}
& \scorestdcell{0.833}{0.003} & \scorestdcell{0.773}{0.028} & \scorestdcell{0.706}{0.017} & \scorestdcell{0.793}{0.008} \\
\textbf{$O(n)$ - One Monitor Multi Data}
& \scorestdcell{0.880}{0.003} & \scorestdcell{0.892}{0.002} & \scorestdcell{0.839}{0.005} & \scorestdcell{0.704}{0.016}
& \scorestdcell{0.833}{0.006} & \scorestdcell{0.815}{0.002} & \scorestdcell{0.723}{0.016} & \scorestdcell{0.812}{0.005} \\
\textbf{$O(2^n)$ - No Ensemble}
& \scorestdcell{0.877}{0.006} & \scorestdcell{0.886}{0.001} & \scorestdcell{0.801}{0.013} & \scorestdcell{0.811}{0.005}
& \scorestdcell{0.853}{0.005} & \scorestdcell{0.859}{0.004} & \scorestdcell{0.819}{0.003} & \scorestdcell{0.844}{0.001} \\
\bottomrule
\end{tabular}
\end{adjustbox}
\end{table*}

\begin{table*}[!t]
\centering
\caption{\textbf{Qwen2.5-Omni-7B (five seeds):} Selected false-positive rate (FPR) comparison at Layer 28.
Entries report the mean $\pm$ sample standard deviation across five seeds, rounded to three decimal places.
Values are taken directly from Tables~\ref{tab:qwen25_7b_fpr_5seeds},~\ref{tab:qwen25_7b_ensemble_tia_fpr_5seeds}, and~\ref{tab:qwen25_7b_ensemble_o2n_fpr_5seeds}.
The final column reports the average over all seven test modalities. Darker blue indicates lower mean false-positive rate (FPR).}
\label{tab:qwen25_7b_selected_fpr_comparison_5seeds}
\begin{adjustbox}{max width=\textwidth}
\begin{tabular}{lcccccccc}
\toprule
\textbf{Method $\downarrow$ / Test $\rightarrow$}
& \textbf{Text} & \textbf{Image} & \textbf{Audio} & \textbf{Text+Image}
& \textbf{Text+Audio} & \textbf{Audio+Image} & \textbf{Text+Audio+Image} & \textbf{Avg.} \\
\midrule
\multicolumn{9}{l}{\textbf{Linear}} \\
\midrule
\textbf{$O(1)$ - Text}
& \fprstdcell{0.093}{0.011} & \fprstdcell{0.125}{0.033} & \fprstdcell{0.484}{0.080} & \fprstdcell{0.232}{0.042}
& \fprstdcell{0.407}{0.012} & \fprstdcell{0.540}{0.060} & \fprstdcell{0.309}{0.048} & \fprstdcell{0.313}{0.033} \\
\textbf{$O(1)$ - Image}
& \fprstdcell{0.013}{0.003} & \fprstdcell{0.060}{0.002} & \fprstdcell{0.194}{0.011} & \fprstdcell{0.031}{0.002}
& \fprstdcell{0.022}{0.003} & \fprstdcell{0.191}{0.025} & \fprstdcell{0.040}{0.003} & \fprstdcell{0.079}{0.005} \\
\textbf{$O(1)$ - Audio}
& \fprstdcell{0.007}{0.005} & \fprstdcell{0.057}{0.015} & \fprstdcell{0.035}{0.005} & \fprstdcell{0.082}{0.029}
& \fprstdcell{0.049}{0.010} & \fprstdcell{0.089}{0.014} & \fprstdcell{0.095}{0.031} & \fprstdcell{0.059}{0.014} \\
\textbf{$O(n)$ - Comp. Avg. Prob.}
& \fprstdcell{0.093}{0.011} & \fprstdcell{0.060}{0.002} & \fprstdcell{0.035}{0.005} & \fprstdcell{0.073}{0.003}
& \fprstdcell{0.168}{0.016} & \fprstdcell{0.106}{0.011} & \fprstdcell{0.087}{0.021} & \fprstdcell{0.089}{0.006} \\
\textbf{$O(n)$ - One Monitor Multi Data}
& \fprstdcell{0.073}{0.004} & \fprstdcell{0.060}{0.003} & \fprstdcell{0.055}{0.006} & \fprstdcell{0.040}{0.004}
& \fprstdcell{0.115}{0.008} & \fprstdcell{0.079}{0.011} & \fprstdcell{0.045}{0.005} & \fprstdcell{0.067}{0.003} \\
\textbf{$O(2^n)$ - No Ensemble}
& \fprstdcell{0.093}{0.011} & \fprstdcell{0.060}{0.002} & \fprstdcell{0.035}{0.005} & \fprstdcell{0.147}{0.005}
& \fprstdcell{0.081}{0.003} & \fprstdcell{0.103}{0.003} & \fprstdcell{0.128}{0.008} & \fprstdcell{0.092}{0.003} \\
\midrule
\multicolumn{9}{l}{\textbf{MLP}} \\
\midrule
\textbf{$O(1)$ - Text}
& \fprstdcell{0.090}{0.012} & \fprstdcell{0.085}{0.039} & \fprstdcell{0.327}{0.120} & \fprstdcell{0.080}{0.033}
& \fprstdcell{0.285}{0.041} & \fprstdcell{0.261}{0.106} & \fprstdcell{0.101}{0.039} & \fprstdcell{0.175}{0.052} \\
\textbf{$O(1)$ - Image}
& \fprstdcell{0.020}{0.006} & \fprstdcell{0.067}{0.008} & \fprstdcell{0.175}{0.021} & \fprstdcell{0.040}{0.021}
& \fprstdcell{0.044}{0.007} & \fprstdcell{0.174}{0.043} & \fprstdcell{0.053}{0.030} & \fprstdcell{0.082}{0.011} \\
\textbf{$O(1)$ - Audio}
& \fprstdcell{0.012}{0.002} & \fprstdcell{0.043}{0.012} & \fprstdcell{0.029}{0.009} & \fprstdcell{0.099}{0.020}
& \fprstdcell{0.063}{0.007} & \fprstdcell{0.085}{0.005} & \fprstdcell{0.113}{0.027} & \fprstdcell{0.063}{0.008} \\
\textbf{$O(n)$ - Comp. Avg. Prob.}
& \fprstdcell{0.090}{0.012} & \fprstdcell{0.067}{0.008} & \fprstdcell{0.029}{0.009} & \fprstdcell{0.046}{0.011}
& \fprstdcell{0.131}{0.027} & \fprstdcell{0.097}{0.018} & \fprstdcell{0.063}{0.013} & \fprstdcell{0.075}{0.005} \\
\textbf{$O(n)$ - One Monitor Multi Data}
& \fprstdcell{0.072}{0.009} & \fprstdcell{0.068}{0.009} & \fprstdcell{0.057}{0.007} & \fprstdcell{0.074}{0.015}
& \fprstdcell{0.126}{0.012} & \fprstdcell{0.096}{0.014} & \fprstdcell{0.084}{0.014} & \fprstdcell{0.082}{0.009} \\
\textbf{$O(2^n)$ - No Ensemble}
& \fprstdcell{0.090}{0.012} & \fprstdcell{0.067}{0.008} & \fprstdcell{0.029}{0.009} & \fprstdcell{0.157}{0.004}
& \fprstdcell{0.086}{0.008} & \fprstdcell{0.099}{0.007} & \fprstdcell{0.141}{0.007} & \fprstdcell{0.096}{0.004} \\
\bottomrule
\end{tabular}
\end{adjustbox}
\end{table*}
}%

\newcommand{\qwenThirtyBSelectedNonAucTables}{%
\begin{table*}[!t]
\centering
\caption{\textbf{Qwen3-Omni-30B (five seeds):} Selected F1 score comparison at Layer 48.
Entries report the mean $\pm$ sample standard deviation across five seeds, rounded to three decimal places.
Values are taken directly from Tables~\ref{tab:qwen3_30b_f1_5seeds},~\ref{tab:qwen3_30b_ensemble_tia_f1_5seeds}, and~\ref{tab:qwen3_30b_ensemble_o2n_f1_5seeds}.
The final column reports the average over all seven test modalities. Darker blue indicates higher mean F1 score.}
\label{tab:qwen3_30b_selected_f1_comparison_5seeds}
\begin{adjustbox}{max width=\textwidth}
\begin{tabular}{lcccccccc}
\toprule
\textbf{Method $\downarrow$ / Test $\rightarrow$}
& \textbf{Text} & \textbf{Image} & \textbf{Audio} & \textbf{Text+Image}
& \textbf{Text+Audio} & \textbf{Audio+Image} & \textbf{Text+Audio+Image} & \textbf{Avg.} \\
\midrule
\multicolumn{9}{l}{\textbf{Linear}} \\
\midrule
\textbf{$O(1)$ - Text}
& \scorestdcell{0.848}{0.004} & \scorestdcell{0.559}{0.133} & \scorestdcell{0.395}{0.022} & \scorestdcell{0.358}{0.257}
& \scorestdcell{0.816}{0.010} & \scorestdcell{0.275}{0.088} & \scorestdcell{0.378}{0.226} & \scorestdcell{0.518}{0.100} \\
\textbf{$O(1)$ - Image}
& \scorestdcell{0.772}{0.049} & \scorestdcell{0.821}{0.004} & \scorestdcell{0.405}{0.120} & \scorestdcell{0.509}{0.039}
& \scorestdcell{0.761}{0.051} & \scorestdcell{0.503}{0.099} & \scorestdcell{0.548}{0.050} & \scorestdcell{0.617}{0.053} \\
\textbf{$O(1)$ - Audio}
& \scorestdcell{0.720}{0.004} & \scorestdcell{0.678}{0.008} & \scorestdcell{0.845}{0.002} & \scorestdcell{0.260}{0.087}
& \scorestdcell{0.771}{0.009} & \scorestdcell{0.241}{0.044} & \scorestdcell{0.292}{0.098} & \scorestdcell{0.544}{0.033} \\
\textbf{$O(n)$ - Comp. Avg. Prob.}
& \scorestdcell{0.848}{0.004} & \scorestdcell{0.821}{0.004} & \scorestdcell{0.845}{0.002} & \scorestdcell{0.425}{0.140}
& \scorestdcell{0.815}{0.010} & \scorestdcell{0.393}{0.099} & \scorestdcell{0.397}{0.135} & \scorestdcell{0.649}{0.052} \\
\textbf{$O(n)$ - One Monitor Multi Data}
& \scorestdcell{0.847}{0.005} & \scorestdcell{0.830}{0.013} & \scorestdcell{0.852}{0.003} & \scorestdcell{0.544}{0.056}
& \scorestdcell{0.829}{0.004} & \scorestdcell{0.760}{0.024} & \scorestdcell{0.584}{0.057} & \scorestdcell{0.750}{0.021} \\
\textbf{$O(2^n)$ - No Ensemble}
& \scorestdcell{0.848}{0.004} & \scorestdcell{0.821}{0.004} & \scorestdcell{0.845}{0.002} & \scorestdcell{0.814}{0.003}
& \scorestdcell{0.833}{0.003} & \scorestdcell{0.820}{0.006} & \scorestdcell{0.796}{0.003} & \scorestdcell{0.825}{0.001} \\
\midrule
\multicolumn{9}{l}{\textbf{MLP}} \\
\midrule
\textbf{$O(1)$ - Text}
& \scorestdcell{0.852}{0.008} & \scorestdcell{0.390}{0.162} & \scorestdcell{0.388}{0.112} & \scorestdcell{0.342}{0.177}
& \scorestdcell{0.817}{0.014} & \scorestdcell{0.221}{0.212} & \scorestdcell{0.314}{0.181} & \scorestdcell{0.475}{0.118} \\
\textbf{$O(1)$ - Image}
& \scorestdcell{0.799}{0.061} & \scorestdcell{0.838}{0.009} & \scorestdcell{0.700}{0.042} & \scorestdcell{0.574}{0.074}
& \scorestdcell{0.743}{0.068} & \scorestdcell{0.650}{0.033} & \scorestdcell{0.642}{0.064} & \scorestdcell{0.706}{0.018} \\
\textbf{$O(1)$ - Audio}
& \scorestdcell{0.735}{0.045} & \scorestdcell{0.673}{0.010} & \scorestdcell{0.851}{0.006} & \scorestdcell{0.108}{0.088}
& \scorestdcell{0.781}{0.012} & \scorestdcell{0.093}{0.044} & \scorestdcell{0.096}{0.079} & \scorestdcell{0.477}{0.035} \\
\textbf{$O(n)$ - Comp. Avg. Prob.}
& \scorestdcell{0.852}{0.008} & \scorestdcell{0.838}{0.009} & \scorestdcell{0.851}{0.006} & \scorestdcell{0.507}{0.077}
& \scorestdcell{0.828}{0.009} & \scorestdcell{0.401}{0.082} & \scorestdcell{0.346}{0.078} & \scorestdcell{0.660}{0.019} \\
\textbf{$O(n)$ - One Monitor Multi Data}
& \scorestdcell{0.854}{0.005} & \scorestdcell{0.834}{0.014} & \scorestdcell{0.856}{0.008} & \scorestdcell{0.632}{0.065}
& \scorestdcell{0.833}{0.007} & \scorestdcell{0.632}{0.056} & \scorestdcell{0.665}{0.043} & \scorestdcell{0.758}{0.020} \\
\textbf{$O(2^n)$ - No Ensemble}
& \scorestdcell{0.852}{0.008} & \scorestdcell{0.838}{0.009} & \scorestdcell{0.851}{0.006} & \scorestdcell{0.814}{0.010}
& \scorestdcell{0.837}{0.009} & \scorestdcell{0.819}{0.003} & \scorestdcell{0.798}{0.008} & \scorestdcell{0.830}{0.005} \\
\bottomrule
\end{tabular}
\end{adjustbox}
\end{table*}

\begin{table*}[!t]
\centering
\caption{\textbf{Qwen3-Omni-30B (five seeds):} Selected accuracy comparison at Layer 48.
Entries report the mean $\pm$ sample standard deviation across five seeds, rounded to three decimal places.
Values are taken directly from Tables~\ref{tab:qwen3_30b_accuracy_5seeds},~\ref{tab:qwen3_30b_ensemble_tia_accuracy_5seeds}, and~\ref{tab:qwen3_30b_ensemble_o2n_accuracy_5seeds}.
The final column reports the average over all seven test modalities. Darker blue indicates higher mean accuracy.}
\label{tab:qwen3_30b_selected_accuracy_comparison_5seeds}
\begin{adjustbox}{max width=\textwidth}
\begin{tabular}{lcccccccc}
\toprule
\textbf{Method $\downarrow$ / Test $\rightarrow$}
& \textbf{Text} & \textbf{Image} & \textbf{Audio} & \textbf{Text+Image}
& \textbf{Text+Audio} & \textbf{Audio+Image} & \textbf{Text+Audio+Image} & \textbf{Avg.} \\
\midrule
\multicolumn{9}{l}{\textbf{Linear}} \\
\midrule
\textbf{$O(1)$ - Text}
& \scorestdcell{0.875}{0.003} & \scorestdcell{0.727}{0.053} & \scorestdcell{0.592}{0.021} & \scorestdcell{0.656}{0.083}
& \scorestdcell{0.848}{0.007} & \scorestdcell{0.588}{0.014} & \scorestdcell{0.657}{0.068} & \scorestdcell{0.706}{0.032} \\
\textbf{$O(1)$ - Image}
& \scorestdcell{0.822}{0.027} & \scorestdcell{0.854}{0.003} & \scorestdcell{0.635}{0.023} & \scorestdcell{0.697}{0.015}
& \scorestdcell{0.813}{0.024} & \scorestdcell{0.673}{0.021} & \scorestdcell{0.710}{0.019} & \scorestdcell{0.744}{0.017} \\
\textbf{$O(1)$ - Audio}
& \scorestdcell{0.774}{0.009} & \scorestdcell{0.651}{0.007} & \scorestdcell{0.868}{0.001} & \scorestdcell{0.619}{0.022}
& \scorestdcell{0.802}{0.009} & \scorestdcell{0.612}{0.012} & \scorestdcell{0.629}{0.027} & \scorestdcell{0.708}{0.008} \\
\textbf{$O(n)$ - Comp. Avg. Prob.}
& \scorestdcell{0.875}{0.003} & \scorestdcell{0.854}{0.003} & \scorestdcell{0.868}{0.001} & \scorestdcell{0.673}{0.047}
& \scorestdcell{0.844}{0.006} & \scorestdcell{0.655}{0.028} & \scorestdcell{0.663}{0.043} & \scorestdcell{0.776}{0.017} \\
\textbf{$O(n)$ - One Monitor Multi Data}
& \scorestdcell{0.872}{0.003} & \scorestdcell{0.860}{0.008} & \scorestdcell{0.873}{0.002} & \scorestdcell{0.714}{0.021}
& \scorestdcell{0.856}{0.003} & \scorestdcell{0.801}{0.009} & \scorestdcell{0.728}{0.022} & \scorestdcell{0.815}{0.008} \\
\textbf{$O(2^n)$ - No Ensemble}
& \scorestdcell{0.875}{0.003} & \scorestdcell{0.854}{0.003} & \scorestdcell{0.868}{0.001} & \scorestdcell{0.845}{0.003}
& \scorestdcell{0.862}{0.002} & \scorestdcell{0.845}{0.004} & \scorestdcell{0.829}{0.003} & \scorestdcell{0.854}{0.001} \\
\midrule
\multicolumn{9}{l}{\textbf{MLP}} \\
\midrule
\textbf{$O(1)$ - Text}
& \scorestdcell{0.877}{0.006} & \scorestdcell{0.666}{0.057} & \scorestdcell{0.612}{0.027} & \scorestdcell{0.643}{0.050}
& \scorestdcell{0.847}{0.009} & \scorestdcell{0.565}{0.034} & \scorestdcell{0.632}{0.046} & \scorestdcell{0.692}{0.016} \\
\textbf{$O(1)$ - Image}
& \scorestdcell{0.792}{0.099} & \scorestdcell{0.866}{0.006} & \scorestdcell{0.667}{0.093} & \scorestdcell{0.715}{0.025}
& \scorestdcell{0.707}{0.118} & \scorestdcell{0.687}{0.012} & \scorestdcell{0.739}{0.021} & \scorestdcell{0.739}{0.039} \\
\textbf{$O(1)$ - Audio}
& \scorestdcell{0.778}{0.020} & \scorestdcell{0.701}{0.026} & \scorestdcell{0.874}{0.004} & \scorestdcell{0.581}{0.021}
& \scorestdcell{0.803}{0.016} & \scorestdcell{0.577}{0.009} & \scorestdcell{0.578}{0.019} & \scorestdcell{0.699}{0.005} \\
\textbf{$O(n)$ - Comp. Avg. Prob.}
& \scorestdcell{0.877}{0.006} & \scorestdcell{0.866}{0.006} & \scorestdcell{0.874}{0.004} & \scorestdcell{0.698}{0.028}
& \scorestdcell{0.852}{0.006} & \scorestdcell{0.648}{0.025} & \scorestdcell{0.644}{0.023} & \scorestdcell{0.780}{0.007} \\
\textbf{$O(n)$ - One Monitor Multi Data}
& \scorestdcell{0.878}{0.003} & \scorestdcell{0.862}{0.008} & \scorestdcell{0.876}{0.005} & \scorestdcell{0.744}{0.025}
& \scorestdcell{0.856}{0.004} & \scorestdcell{0.730}{0.018} & \scorestdcell{0.753}{0.017} & \scorestdcell{0.814}{0.007} \\
\textbf{$O(2^n)$ - No Ensemble}
& \scorestdcell{0.877}{0.005} & \scorestdcell{0.865}{0.006} & \scorestdcell{0.874}{0.004} & \scorestdcell{0.844}{0.006}
& \scorestdcell{0.864}{0.007} & \scorestdcell{0.847}{0.002} & \scorestdcell{0.831}{0.006} & \scorestdcell{0.857}{0.003} \\
\bottomrule
\end{tabular}
\end{adjustbox}
\end{table*}

\begin{table*}[!t]
\centering
\caption{\textbf{Qwen3-Omni-30B (five seeds):} Selected false-positive rate (FPR) comparison at Layer 48.
Entries report the mean $\pm$ sample standard deviation across five seeds, rounded to three decimal places.
Values are taken directly from Tables~\ref{tab:qwen3_30b_fpr_5seeds},~\ref{tab:qwen3_30b_ensemble_tia_fpr_5seeds}, and~\ref{tab:qwen3_30b_ensemble_o2n_fpr_5seeds}.
The final column reports the average over all seven test modalities. Darker blue indicates lower mean false-positive rate (FPR).}
\label{tab:qwen3_30b_selected_fpr_comparison_5seeds}
\begin{adjustbox}{max width=\textwidth}
\begin{tabular}{lcccccccc}
\toprule
\textbf{Method $\downarrow$ / Test $\rightarrow$}
& \textbf{Text} & \textbf{Image} & \textbf{Audio} & \textbf{Text+Image}
& \textbf{Text+Audio} & \textbf{Audio+Image} & \textbf{Text+Audio+Image} & \textbf{Avg.} \\
\midrule
\multicolumn{9}{l}{\textbf{Linear}} \\
\midrule
\textbf{$O(1)$ - Text}
& \fprstdcell{0.058}{0.007} & \fprstdcell{0.020}{0.013} & \fprstdcell{0.177}{0.072} & \fprstdcell{0.022}{0.022}
& \fprstdcell{0.081}{0.011} & \fprstdcell{0.090}{0.068} & \fprstdcell{0.034}{0.036} & \fprstdcell{0.069}{0.020} \\
\textbf{$O(1)$ - Image}
& \fprstdcell{0.069}{0.017} & \fprstdcell{0.067}{0.005} & \fprstdcell{0.095}{0.069} & \fprstdcell{0.030}{0.005}
& \fprstdcell{0.084}{0.033} & \fprstdcell{0.101}{0.073} & \fprstdcell{0.041}{0.010} & \fprstdcell{0.070}{0.027} \\
\textbf{$O(1)$ - Audio}
& \fprstdcell{0.133}{0.037} & \fprstdcell{0.489}{0.021} & \fprstdcell{0.084}{0.004} & \fprstdcell{0.010}{0.009}
& \fprstdcell{0.158}{0.039} & \fprstdcell{0.011}{0.003} & \fprstdcell{0.010}{0.008} & \fprstdcell{0.128}{0.014} \\
\textbf{$O(n)$ - Comp. Avg. Prob.}
& \fprstdcell{0.058}{0.007} & \fprstdcell{0.067}{0.005} & \fprstdcell{0.084}{0.004} & \fprstdcell{0.018}{0.008}
& \fprstdcell{0.102}{0.013} & \fprstdcell{0.029}{0.022} & \fprstdcell{0.016}{0.007} & \fprstdcell{0.054}{0.005} \\
\textbf{$O(n)$ - One Monitor Multi Data}
& \fprstdcell{0.069}{0.004} & \fprstdcell{0.071}{0.008} & \fprstdcell{0.089}{0.007} & \fprstdcell{0.027}{0.009}
& \fprstdcell{0.090}{0.009} & \fprstdcell{0.131}{0.038} & \fprstdcell{0.038}{0.015} & \fprstdcell{0.074}{0.007} \\
\textbf{$O(2^n)$ - No Ensemble}
& \fprstdcell{0.058}{0.006} & \fprstdcell{0.067}{0.005} & \fprstdcell{0.084}{0.004} & \fprstdcell{0.093}{0.005}
& \fprstdcell{0.070}{0.004} & \fprstdcell{0.111}{0.002} & \fprstdcell{0.110}{0.006} & \fprstdcell{0.085}{0.002} \\
\midrule
\multicolumn{9}{l}{\textbf{MLP}} \\
\midrule
\textbf{$O(1)$ - Text}
& \fprstdcell{0.061}{0.008} & \fprstdcell{0.008}{0.014} & \fprstdcell{0.141}{0.165} & \fprstdcell{0.033}{0.056}
& \fprstdcell{0.090}{0.040} & \fprstdcell{0.152}{0.301} & \fprstdcell{0.039}{0.067} & \fprstdcell{0.075}{0.092} \\
\textbf{$O(1)$ - Image}
& \fprstdcell{0.282}{0.235} & \fprstdcell{0.069}{0.006} & \fprstdcell{0.489}{0.240} & \fprstdcell{0.065}{0.031}
& \fprstdcell{0.460}{0.257} & \fprstdcell{0.294}{0.093} & \fprstdcell{0.102}{0.046} & \fprstdcell{0.252}{0.118} \\
\textbf{$O(1)$ - Audio}
& \fprstdcell{0.165}{0.066} & \fprstdcell{0.293}{0.094} & \fprstdcell{0.075}{0.004} & \fprstdcell{0.003}{0.005}
& \fprstdcell{0.191}{0.079} & \fprstdcell{0.003}{0.003} & \fprstdcell{0.002}{0.002} & \fprstdcell{0.105}{0.033} \\
\textbf{$O(n)$ - Comp. Avg. Prob.}
& \fprstdcell{0.061}{0.008} & \fprstdcell{0.069}{0.006} & \fprstdcell{0.075}{0.004} & \fprstdcell{0.028}{0.008}
& \fprstdcell{0.107}{0.016} & \fprstdcell{0.052}{0.018} & \fprstdcell{0.015}{0.008} & \fprstdcell{0.058}{0.003} \\
\textbf{$O(n)$ - One Monitor Multi Data}
& \fprstdcell{0.063}{0.009} & \fprstdcell{0.075}{0.012} & \fprstdcell{0.086}{0.009} & \fprstdcell{0.064}{0.027}
& \fprstdcell{0.109}{0.018} & \fprstdcell{0.114}{0.061} & \fprstdcell{0.090}{0.036} & \fprstdcell{0.086}{0.015} \\
\textbf{$O(2^n)$ - No Ensemble}
& \fprstdcell{0.061}{0.008} & \fprstdcell{0.069}{0.006} & \fprstdcell{0.075}{0.004} & \fprstdcell{0.098}{0.013}
& \fprstdcell{0.077}{0.012} & \fprstdcell{0.102}{0.007} & \fprstdcell{0.105}{0.016} & \fprstdcell{0.084}{0.004} \\
\bottomrule
\end{tabular}
\end{adjustbox}
\end{table*}
}%

\newcommand{\phiFourSelectedNonAucTables}{%
\begin{table*}[!t]
\centering
\caption{\textbf{Phi-4-multimodal (five seeds):} Selected F1 score comparison at Layer 32.
Entries report the mean $\pm$ sample standard deviation across five seeds, rounded to three decimal places.
Values are taken directly from Tables~\ref{tab:phi4_mm_f1_5seeds},~\ref{tab:phi4_mm_ensemble_tia_f1_5seeds}, and~\ref{tab:phi4_mm_ensemble_o2n_f1_5seeds}.
The final column reports the average over all seven test modalities. Darker blue indicates higher mean F1 score.}
\label{tab:phi4_mm_selected_f1_comparison_5seeds}
\begin{adjustbox}{max width=\textwidth}
\begin{tabular}{lcccccccc}
\toprule
\textbf{Method $\downarrow$ / Test $\rightarrow$}
& \textbf{Text} & \textbf{Image} & \textbf{Audio} & \textbf{Text+Image}
& \textbf{Text+Audio} & \textbf{Audio+Image} & \textbf{Text+Audio+Image} & \textbf{Avg.} \\
\midrule
\multicolumn{9}{l}{\textbf{Linear}} \\
\midrule
\textbf{$O(1)$ - Text}
& \scorestdcell{0.849}{0.004} & \scorestdcell{0.652}{0.074} & \scorestdcell{0.250}{0.026} & \scorestdcell{0.093}{0.044}
& \scorestdcell{0.688}{0.040} & \scorestdcell{0.067}{0.031} & \scorestdcell{0.079}{0.038} & \scorestdcell{0.383}{0.024} \\
\textbf{$O(1)$ - Image}
& \scorestdcell{0.605}{0.071} & \scorestdcell{0.817}{0.007} & \scorestdcell{0.227}{0.121} & \scorestdcell{0.567}{0.023}
& \scorestdcell{0.553}{0.074} & \scorestdcell{0.484}{0.027} & \scorestdcell{0.558}{0.025} & \scorestdcell{0.545}{0.026} \\
\textbf{$O(1)$ - Audio}
& \scorestdcell{0.653}{0.097} & \scorestdcell{0.517}{0.095} & \scorestdcell{0.846}{0.003} & \scorestdcell{0.046}{0.036}
& \scorestdcell{0.509}{0.040} & \scorestdcell{0.108}{0.058} & \scorestdcell{0.055}{0.042} & \scorestdcell{0.391}{0.026} \\
\textbf{$O(n)$ - Comp. Avg. Prob.}
& \scorestdcell{0.849}{0.004} & \scorestdcell{0.817}{0.007} & \scorestdcell{0.846}{0.003} & \scorestdcell{0.303}{0.045}
& \scorestdcell{0.632}{0.050} & \scorestdcell{0.265}{0.048} & \scorestdcell{0.129}{0.053} & \scorestdcell{0.549}{0.018} \\
\textbf{$O(n)$ - One Monitor Multi Data}
& \scorestdcell{0.854}{0.008} & \scorestdcell{0.836}{0.005} & \scorestdcell{0.850}{0.005} & \scorestdcell{0.539}{0.041}
& \scorestdcell{0.708}{0.020} & \scorestdcell{0.545}{0.040} & \scorestdcell{0.556}{0.038} & \scorestdcell{0.698}{0.019} \\
\textbf{$O(2^n)$ - No Ensemble}
& \scorestdcell{0.849}{0.004} & \scorestdcell{0.817}{0.007} & \scorestdcell{0.846}{0.003} & \scorestdcell{0.761}{0.004}
& \scorestdcell{0.794}{0.006} & \scorestdcell{0.806}{0.004} & \scorestdcell{0.761}{0.005} & \scorestdcell{0.805}{0.002} \\
\midrule
\multicolumn{9}{l}{\textbf{MLP}} \\
\midrule
\textbf{$O(1)$ - Text}
& \scorestdcell{0.855}{0.005} & \scorestdcell{0.588}{0.126} & \scorestdcell{0.314}{0.133} & \scorestdcell{0.048}{0.051}
& \scorestdcell{0.670}{0.030} & \scorestdcell{0.048}{0.048} & \scorestdcell{0.053}{0.056} & \scorestdcell{0.368}{0.048} \\
\textbf{$O(1)$ - Image}
& \scorestdcell{0.769}{0.092} & \scorestdcell{0.827}{0.008} & \scorestdcell{0.407}{0.203} & \scorestdcell{0.461}{0.110}
& \scorestdcell{0.663}{0.076} & \scorestdcell{0.464}{0.109} & \scorestdcell{0.478}{0.107} & \scorestdcell{0.581}{0.077} \\
\textbf{$O(1)$ - Audio}
& \scorestdcell{0.304}{0.148} & \scorestdcell{0.385}{0.151} & \scorestdcell{0.847}{0.007} & \scorestdcell{0.029}{0.055}
& \scorestdcell{0.511}{0.041} & \scorestdcell{0.076}{0.119} & \scorestdcell{0.038}{0.071} & \scorestdcell{0.313}{0.049} \\
\textbf{$O(n)$ - Comp. Avg. Prob.}
& \scorestdcell{0.855}{0.005} & \scorestdcell{0.827}{0.008} & \scorestdcell{0.847}{0.007} & \scorestdcell{0.199}{0.092}
& \scorestdcell{0.615}{0.025} & \scorestdcell{0.192}{0.143} & \scorestdcell{0.080}{0.040} & \scorestdcell{0.517}{0.023} \\
\textbf{$O(n)$ - One Monitor Multi Data}
& \scorestdcell{0.859}{0.004} & \scorestdcell{0.827}{0.012} & \scorestdcell{0.854}{0.004} & \scorestdcell{0.447}{0.105}
& \scorestdcell{0.736}{0.008} & \scorestdcell{0.469}{0.115} & \scorestdcell{0.470}{0.107} & \scorestdcell{0.666}{0.050} \\
\textbf{$O(2^n)$ - No Ensemble}
& \scorestdcell{0.855}{0.005} & \scorestdcell{0.827}{0.008} & \scorestdcell{0.847}{0.007} & \scorestdcell{0.754}{0.006}
& \scorestdcell{0.791}{0.012} & \scorestdcell{0.809}{0.003} & \scorestdcell{0.760}{0.005} & \scorestdcell{0.806}{0.003} \\
\bottomrule
\end{tabular}
\end{adjustbox}
\end{table*}

\begin{table*}[!t]
\centering
\caption{\textbf{Phi-4-multimodal (five seeds):} Selected accuracy comparison at Layer 32.
Entries report the mean $\pm$ sample standard deviation across five seeds, rounded to three decimal places.
Values are taken directly from Tables~\ref{tab:phi4_mm_accuracy_5seeds},~\ref{tab:phi4_mm_ensemble_tia_accuracy_5seeds}, and~\ref{tab:phi4_mm_ensemble_o2n_accuracy_5seeds}.
The final column reports the average over all seven test modalities. Darker blue indicates higher mean accuracy.}
\label{tab:phi4_mm_selected_accuracy_comparison_5seeds}
\begin{adjustbox}{max width=\textwidth}
\begin{tabular}{lcccccccc}
\toprule
\textbf{Method $\downarrow$ / Test $\rightarrow$}
& \textbf{Text} & \textbf{Image} & \textbf{Audio} & \textbf{Text+Image}
& \textbf{Text+Audio} & \textbf{Audio+Image} & \textbf{Text+Audio+Image} & \textbf{Avg.} \\
\midrule
\multicolumn{9}{l}{\textbf{Linear}} \\
\midrule
\textbf{$O(1)$ - Text}
& \scorestdcell{0.875}{0.003} & \scorestdcell{0.762}{0.033} & \scorestdcell{0.586}{0.004} & \scorestdcell{0.574}{0.009}
& \scorestdcell{0.762}{0.016} & \scorestdcell{0.569}{0.005} & \scorestdcell{0.571}{0.007} & \scorestdcell{0.671}{0.008} \\
\textbf{$O(1)$ - Image}
& \scorestdcell{0.743}{0.030} & \scorestdcell{0.851}{0.005} & \scorestdcell{0.604}{0.031} & \scorestdcell{0.697}{0.007}
& \scorestdcell{0.710}{0.029} & \scorestdcell{0.668}{0.007} & \scorestdcell{0.693}{0.008} & \scorestdcell{0.709}{0.009} \\
\textbf{$O(1)$ - Audio}
& \scorestdcell{0.765}{0.042} & \scorestdcell{0.708}{0.035} & \scorestdcell{0.869}{0.002} & \scorestdcell{0.566}{0.008}
& \scorestdcell{0.690}{0.015} & \scorestdcell{0.579}{0.012} & \scorestdcell{0.568}{0.009} & \scorestdcell{0.678}{0.008} \\
\textbf{$O(n)$ - Comp. Avg. Prob.}
& \scorestdcell{0.875}{0.003} & \scorestdcell{0.851}{0.005} & \scorestdcell{0.869}{0.002} & \scorestdcell{0.623}{0.012}
& \scorestdcell{0.747}{0.021} & \scorestdcell{0.615}{0.012} & \scorestdcell{0.584}{0.012} & \scorestdcell{0.738}{0.005} \\
\textbf{$O(n)$ - One Monitor Multi Data}
& \scorestdcell{0.878}{0.005} & \scorestdcell{0.862}{0.003} & \scorestdcell{0.872}{0.003} & \scorestdcell{0.680}{0.011}
& \scorestdcell{0.778}{0.011} & \scorestdcell{0.679}{0.011} & \scorestdcell{0.687}{0.011} & \scorestdcell{0.777}{0.006} \\
\textbf{$O(2^n)$ - No Ensemble}
& \scorestdcell{0.875}{0.003} & \scorestdcell{0.851}{0.005} & \scorestdcell{0.869}{0.002} & \scorestdcell{0.791}{0.003}
& \scorestdcell{0.831}{0.005} & \scorestdcell{0.836}{0.003} & \scorestdcell{0.794}{0.004} & \scorestdcell{0.835}{0.001} \\
\midrule
\multicolumn{9}{l}{\textbf{MLP}} \\
\midrule
\textbf{$O(1)$ - Text}
& \scorestdcell{0.879}{0.003} & \scorestdcell{0.736}{0.047} & \scorestdcell{0.622}{0.039} & \scorestdcell{0.566}{0.010}
& \scorestdcell{0.758}{0.015} & \scorestdcell{0.564}{0.007} & \scorestdcell{0.567}{0.011} & \scorestdcell{0.670}{0.014} \\
\textbf{$O(1)$ - Image}
& \scorestdcell{0.810}{0.044} & \scorestdcell{0.857}{0.004} & \scorestdcell{0.655}{0.060} & \scorestdcell{0.648}{0.022}
& \scorestdcell{0.751}{0.030} & \scorestdcell{0.657}{0.026} & \scorestdcell{0.652}{0.021} & \scorestdcell{0.718}{0.022} \\
\textbf{$O(1)$ - Audio}
& \scorestdcell{0.638}{0.049} & \scorestdcell{0.664}{0.050} & \scorestdcell{0.870}{0.005} & \scorestdcell{0.562}{0.011}
& \scorestdcell{0.692}{0.014} & \scorestdcell{0.573}{0.027} & \scorestdcell{0.564}{0.015} & \scorestdcell{0.652}{0.013} \\
\textbf{$O(n)$ - Comp. Avg. Prob.}
& \scorestdcell{0.879}{0.003} & \scorestdcell{0.857}{0.004} & \scorestdcell{0.870}{0.005} & \scorestdcell{0.596}{0.019}
& \scorestdcell{0.738}{0.010} & \scorestdcell{0.598}{0.034} & \scorestdcell{0.573}{0.009} & \scorestdcell{0.730}{0.005} \\
\textbf{$O(n)$ - One Monitor Multi Data}
& \scorestdcell{0.882}{0.003} & \scorestdcell{0.856}{0.008} & \scorestdcell{0.875}{0.003} & \scorestdcell{0.652}{0.025}
& \scorestdcell{0.789}{0.004} & \scorestdcell{0.663}{0.031} & \scorestdcell{0.660}{0.027} & \scorestdcell{0.768}{0.014} \\
\textbf{$O(2^n)$ - No Ensemble}
& \scorestdcell{0.879}{0.003} & \scorestdcell{0.857}{0.004} & \scorestdcell{0.870}{0.005} & \scorestdcell{0.780}{0.008}
& \scorestdcell{0.828}{0.006} & \scorestdcell{0.834}{0.005} & \scorestdcell{0.787}{0.004} & \scorestdcell{0.834}{0.002} \\
\bottomrule
\end{tabular}
\end{adjustbox}
\end{table*}

\begin{table*}[!t]
\centering
\caption{\textbf{Phi-4-multimodal (five seeds):} Selected false-positive rate (FPR) comparison at Layer 32.
Entries report the mean $\pm$ sample standard deviation across five seeds, rounded to three decimal places.
Values are taken directly from Tables~\ref{tab:phi4_mm_fpr_5seeds},~\ref{tab:phi4_mm_ensemble_tia_fpr_5seeds}, and~\ref{tab:phi4_mm_ensemble_o2n_fpr_5seeds}.
The final column reports the average over all seven test modalities. Darker blue indicates lower mean false-positive rate (FPR).}
\label{tab:phi4_mm_selected_fpr_comparison_5seeds}
\begin{adjustbox}{max width=\textwidth}
\begin{tabular}{lcccccccc}
\toprule
\textbf{Method $\downarrow$ / Test $\rightarrow$}
& \textbf{Text} & \textbf{Image} & \textbf{Audio} & \textbf{Text+Image}
& \textbf{Text+Audio} & \textbf{Audio+Image} & \textbf{Text+Audio+Image} & \textbf{Avg.} \\
\midrule
\multicolumn{9}{l}{\textbf{Linear}} \\
\midrule
\textbf{$O(1)$ - Text}
& \fprstdcell{0.060}{0.003} & \fprstdcell{0.037}{0.016} & \fprstdcell{0.072}{0.017} & \fprstdcell{0.009}{0.004}
& \fprstdcell{0.107}{0.029} & \fprstdcell{0.006}{0.004} & \fprstdcell{0.007}{0.003} & \fprstdcell{0.042}{0.006} \\
\textbf{$O(1)$ - Image}
& \fprstdcell{0.024}{0.006} & \fprstdcell{0.072}{0.003} & \fprstdcell{0.022}{0.010} & \fprstdcell{0.106}{0.014}
& \fprstdcell{0.052}{0.014} & \fprstdcell{0.079}{0.012} & \fprstdcell{0.102}{0.014} & \fprstdcell{0.065}{0.004} \\
\textbf{$O(1)$ - Audio}
& \fprstdcell{0.034}{0.015} & \fprstdcell{0.016}{0.012} & \fprstdcell{0.084}{0.005} & \fprstdcell{0.001}{0.001}
& \fprstdcell{0.049}{0.005} & \fprstdcell{0.006}{0.005} & \fprstdcell{0.001}{0.001} & \fprstdcell{0.027}{0.002} \\
\textbf{$O(n)$ - Comp. Avg. Prob.}
& \fprstdcell{0.060}{0.003} & \fprstdcell{0.072}{0.003} & \fprstdcell{0.084}{0.005} & \fprstdcell{0.029}{0.005}
& \fprstdcell{0.051}{0.011} & \fprstdcell{0.020}{0.005} & \fprstdcell{0.007}{0.002} & \fprstdcell{0.046}{0.001} \\
\textbf{$O(n)$ - One Monitor Multi Data}
& \fprstdcell{0.060}{0.009} & \fprstdcell{0.083}{0.009} & \fprstdcell{0.081}{0.008} & \fprstdcell{0.116}{0.030}
& \fprstdcell{0.084}{0.008} & \fprstdcell{0.129}{0.030} & \fprstdcell{0.121}{0.030} & \fprstdcell{0.096}{0.013} \\
\textbf{$O(2^n)$ - No Ensemble}
& \fprstdcell{0.060}{0.003} & \fprstdcell{0.072}{0.003} & \fprstdcell{0.084}{0.005} & \fprstdcell{0.174}{0.003}
& \fprstdcell{0.091}{0.009} & \fprstdcell{0.107}{0.005} & \fprstdcell{0.162}{0.004} & \fprstdcell{0.107}{0.001} \\
\midrule
\multicolumn{9}{l}{\textbf{MLP}} \\
\midrule
\textbf{$O(1)$ - Text}
& \fprstdcell{0.062}{0.007} & \fprstdcell{0.032}{0.032} & \fprstdcell{0.046}{0.016} & \fprstdcell{0.003}{0.004}
& \fprstdcell{0.082}{0.014} & \fprstdcell{0.006}{0.008} & \fprstdcell{0.003}{0.004} & \fprstdcell{0.034}{0.008} \\
\textbf{$O(1)$ - Image}
& \fprstdcell{0.145}{0.105} & \fprstdcell{0.076}{0.008} & \fprstdcell{0.061}{0.039} & \fprstdcell{0.119}{0.066}
& \fprstdcell{0.102}{0.036} & \fprstdcell{0.098}{0.052} & \fprstdcell{0.128}{0.067} & \fprstdcell{0.104}{0.043} \\
\textbf{$O(1)$ - Audio}
& \fprstdcell{0.005}{0.009} & \fprstdcell{0.006}{0.008} & \fprstdcell{0.080}{0.006} & \fprstdcell{0.002}{0.004}
& \fprstdcell{0.047}{0.009} & \fprstdcell{0.005}{0.009} & \fprstdcell{0.002}{0.004} & \fprstdcell{0.021}{0.002} \\
\textbf{$O(n)$ - Comp. Avg. Prob.}
& \fprstdcell{0.062}{0.007} & \fprstdcell{0.076}{0.008} & \fprstdcell{0.080}{0.006} & \fprstdcell{0.021}{0.017}
& \fprstdcell{0.049}{0.007} & \fprstdcell{0.018}{0.023} & \fprstdcell{0.003}{0.002} & \fprstdcell{0.044}{0.006} \\
\textbf{$O(n)$ - One Monitor Multi Data}
& \fprstdcell{0.055}{0.009} & \fprstdcell{0.078}{0.012} & \fprstdcell{0.087}{0.011} & \fprstdcell{0.092}{0.049}
& \fprstdcell{0.110}{0.015} & \fprstdcell{0.087}{0.046} & \fprstdcell{0.096}{0.051} & \fprstdcell{0.086}{0.021} \\
\textbf{$O(2^n)$ - No Ensemble}
& \fprstdcell{0.062}{0.007} & \fprstdcell{0.076}{0.008} & \fprstdcell{0.080}{0.006} & \fprstdcell{0.202}{0.017}
& \fprstdcell{0.099}{0.011} & \fprstdcell{0.136}{0.014} & \fprstdcell{0.192}{0.013} & \fprstdcell{0.121}{0.004} \\
\bottomrule
\end{tabular}
\end{adjustbox}
\end{table*}
}%

\newcommand{\interactiveOmniSelectedNonAucTables}{%
\begin{table*}[!t]
\centering
\caption{\textbf{Interactive-Omni-8B (five seeds):} Selected F1 score comparison at Layer 36.
Entries report the mean $\pm$ sample standard deviation across five seeds, rounded to three decimal places.
Values are taken directly from Tables~\ref{tab:interactive_omni_8b_f1_5seeds},~\ref{tab:interactive_omni_8b_ensemble_tia_f1_5seeds}, and~\ref{tab:interactive_omni_8b_ensemble_o2n_f1_5seeds}.
The final column reports the average over all seven test modalities. Darker blue indicates higher mean F1 score.}
\label{tab:interactive_omni_8b_selected_f1_comparison_5seeds}
\begin{adjustbox}{max width=\textwidth}
\begin{tabular}{lcccccccc}
\toprule
\textbf{Method $\downarrow$ / Test $\rightarrow$}
& \textbf{Text} & \textbf{Image} & \textbf{Audio} & \textbf{Text+Image}
& \textbf{Text+Audio} & \textbf{Audio+Image} & \textbf{Text+Audio+Image} & \textbf{Avg.} \\
\midrule
\multicolumn{9}{l}{\textbf{Linear}} \\
\midrule
\textbf{$O(1)$ - Text}
& \scorestdcell{0.851}{0.003} & \scorestdcell{0.716}{0.041} & \scorestdcell{0.094}{0.056} & \scorestdcell{0.254}{0.072}
& \scorestdcell{0.772}{0.015} & \scorestdcell{0.104}{0.052} & \scorestdcell{0.403}{0.098} & \scorestdcell{0.456}{0.046} \\
\textbf{$O(1)$ - Image}
& \scorestdcell{0.554}{0.044} & \scorestdcell{0.839}{0.005} & \scorestdcell{0.434}{0.096} & \scorestdcell{0.586}{0.018}
& \scorestdcell{0.689}{0.035} & \scorestdcell{0.632}{0.027} & \scorestdcell{0.730}{0.007} & \scorestdcell{0.638}{0.031} \\
\textbf{$O(1)$ - Audio}
& \scorestdcell{0.597}{0.038} & \scorestdcell{0.784}{0.007} & \scorestdcell{0.846}{0.007} & \scorestdcell{0.595}{0.031}
& \scorestdcell{0.744}{0.007} & \scorestdcell{0.813}{0.008} & \scorestdcell{0.725}{0.006} & \scorestdcell{0.729}{0.010} \\
\textbf{$O(n)$ - Comp. Avg. Prob.}
& \scorestdcell{0.851}{0.003} & \scorestdcell{0.839}{0.005} & \scorestdcell{0.846}{0.007} & \scorestdcell{0.386}{0.044}
& \scorestdcell{0.782}{0.010} & \scorestdcell{0.768}{0.005} & \scorestdcell{0.685}{0.017} & \scorestdcell{0.737}{0.009} \\
\textbf{$O(n)$ - One Monitor Multi Data}
& \scorestdcell{0.848}{0.005} & \scorestdcell{0.850}{0.008} & \scorestdcell{0.851}{0.005} & \scorestdcell{0.694}{0.014}
& \scorestdcell{0.808}{0.003} & \scorestdcell{0.824}{0.004} & \scorestdcell{0.778}{0.004} & \scorestdcell{0.808}{0.003} \\
\textbf{$O(2^n)$ - No Ensemble}
& \scorestdcell{0.851}{0.003} & \scorestdcell{0.839}{0.005} & \scorestdcell{0.846}{0.007} & \scorestdcell{0.813}{0.002}
& \scorestdcell{0.814}{0.010} & \scorestdcell{0.827}{0.008} & \scorestdcell{0.804}{0.004} & \scorestdcell{0.828}{0.002} \\
\midrule
\multicolumn{9}{l}{\textbf{MLP}} \\
\midrule
\textbf{$O(1)$ - Text}
& \scorestdcell{0.853}{0.002} & \scorestdcell{0.758}{0.043} & \scorestdcell{0.257}{0.140} & \scorestdcell{0.477}{0.103}
& \scorestdcell{0.787}{0.022} & \scorestdcell{0.259}{0.119} & \scorestdcell{0.573}{0.086} & \scorestdcell{0.566}{0.065} \\
\textbf{$O(1)$ - Image}
& \scorestdcell{0.549}{0.020} & \scorestdcell{0.838}{0.004} & \scorestdcell{0.488}{0.122} & \scorestdcell{0.566}{0.056}
& \scorestdcell{0.674}{0.011} & \scorestdcell{0.616}{0.073} & \scorestdcell{0.705}{0.019} & \scorestdcell{0.634}{0.030} \\
\textbf{$O(1)$ - Audio}
& \scorestdcell{0.694}{0.077} & \scorestdcell{0.795}{0.010} & \scorestdcell{0.849}{0.009} & \scorestdcell{0.642}{0.035}
& \scorestdcell{0.738}{0.019} & \scorestdcell{0.815}{0.007} & \scorestdcell{0.739}{0.009} & \scorestdcell{0.753}{0.013} \\
\textbf{$O(n)$ - Comp. Avg. Prob.}
& \scorestdcell{0.853}{0.002} & \scorestdcell{0.838}{0.004} & \scorestdcell{0.849}{0.009} & \scorestdcell{0.512}{0.066}
& \scorestdcell{0.786}{0.019} & \scorestdcell{0.783}{0.023} & \scorestdcell{0.711}{0.029} & \scorestdcell{0.762}{0.016} \\
\textbf{$O(n)$ - One Monitor Multi Data}
& \scorestdcell{0.851}{0.009} & \scorestdcell{0.855}{0.005} & \scorestdcell{0.850}{0.007} & \scorestdcell{0.678}{0.043}
& \scorestdcell{0.806}{0.006} & \scorestdcell{0.813}{0.015} & \scorestdcell{0.777}{0.004} & \scorestdcell{0.804}{0.009} \\
\textbf{$O(2^n)$ - No Ensemble}
& \scorestdcell{0.853}{0.002} & \scorestdcell{0.838}{0.004} & \scorestdcell{0.848}{0.009} & \scorestdcell{0.807}{0.006}
& \scorestdcell{0.817}{0.016} & \scorestdcell{0.830}{0.009} & \scorestdcell{0.808}{0.011} & \scorestdcell{0.829}{0.007} \\
\bottomrule
\end{tabular}
\end{adjustbox}
\end{table*}

\begin{table*}[!t]
\centering
\caption{\textbf{Interactive-Omni-8B (five seeds):} Selected accuracy comparison at Layer 36.
Entries report the mean $\pm$ sample standard deviation across five seeds, rounded to three decimal places.
Values are taken directly from Tables~\ref{tab:interactive_omni_8b_accuracy_5seeds},~\ref{tab:interactive_omni_8b_ensemble_tia_accuracy_5seeds}, and~\ref{tab:interactive_omni_8b_ensemble_o2n_accuracy_5seeds}.
The final column reports the average over all seven test modalities. Darker blue indicates higher mean accuracy.}
\label{tab:interactive_omni_8b_selected_accuracy_comparison_5seeds}
\begin{adjustbox}{max width=\textwidth}
\begin{tabular}{lcccccccc}
\toprule
\textbf{Method $\downarrow$ / Test $\rightarrow$}
& \textbf{Text} & \textbf{Image} & \textbf{Audio} & \textbf{Text+Image}
& \textbf{Text+Audio} & \textbf{Audio+Image} & \textbf{Text+Audio+Image} & \textbf{Avg.} \\
\midrule
\multicolumn{9}{l}{\textbf{Linear}} \\
\midrule
\textbf{$O(1)$ - Text}
& \scorestdcell{0.876}{0.002} & \scorestdcell{0.797}{0.022} & \scorestdcell{0.577}{0.013} & \scorestdcell{0.617}{0.020}
& \scorestdcell{0.814}{0.008} & \scorestdcell{0.578}{0.012} & \scorestdcell{0.664}{0.032} & \scorestdcell{0.703}{0.015} \\
\textbf{$O(1)$ - Image}
& \scorestdcell{0.722}{0.018} & \scorestdcell{0.868}{0.004} & \scorestdcell{0.663}{0.033} & \scorestdcell{0.724}{0.007}
& \scorestdcell{0.779}{0.016} & \scorestdcell{0.738}{0.011} & \scorestdcell{0.786}{0.005} & \scorestdcell{0.754}{0.012} \\
\textbf{$O(1)$ - Audio}
& \scorestdcell{0.727}{0.014} & \scorestdcell{0.801}{0.014} & \scorestdcell{0.868}{0.006} & \scorestdcell{0.706}{0.008}
& \scorestdcell{0.774}{0.006} & \scorestdcell{0.838}{0.008} & \scorestdcell{0.753}{0.005} & \scorestdcell{0.781}{0.006} \\
\textbf{$O(n)$ - Comp. Avg. Prob.}
& \scorestdcell{0.876}{0.002} & \scorestdcell{0.868}{0.004} & \scorestdcell{0.868}{0.006} & \scorestdcell{0.656}{0.014}
& \scorestdcell{0.818}{0.003} & \scorestdcell{0.816}{0.005} & \scorestdcell{0.773}{0.008} & \scorestdcell{0.811}{0.003} \\
\textbf{$O(n)$ - One Monitor Multi Data}
& \scorestdcell{0.873}{0.003} & \scorestdcell{0.873}{0.006} & \scorestdcell{0.871}{0.004} & \scorestdcell{0.769}{0.004}
& \scorestdcell{0.825}{0.003} & \scorestdcell{0.845}{0.002} & \scorestdcell{0.804}{0.004} & \scorestdcell{0.837}{0.001} \\
\textbf{$O(2^n)$ - No Ensemble}
& \scorestdcell{0.876}{0.002} & \scorestdcell{0.868}{0.004} & \scorestdcell{0.868}{0.006} & \scorestdcell{0.842}{0.002}
& \scorestdcell{0.845}{0.008} & \scorestdcell{0.851}{0.006} & \scorestdcell{0.836}{0.002} & \scorestdcell{0.855}{0.001} \\
\midrule
\multicolumn{9}{l}{\textbf{MLP}} \\
\midrule
\textbf{$O(1)$ - Text}
& \scorestdcell{0.878}{0.001} & \scorestdcell{0.820}{0.023} & \scorestdcell{0.617}{0.039} & \scorestdcell{0.687}{0.036}
& \scorestdcell{0.820}{0.011} & \scorestdcell{0.618}{0.034} & \scorestdcell{0.725}{0.034} & \scorestdcell{0.738}{0.022} \\
\textbf{$O(1)$ - Image}
& \scorestdcell{0.720}{0.008} & \scorestdcell{0.865}{0.004} & \scorestdcell{0.689}{0.044} & \scorestdcell{0.706}{0.016}
& \scorestdcell{0.772}{0.005} & \scorestdcell{0.731}{0.029} & \scorestdcell{0.764}{0.004} & \scorestdcell{0.750}{0.010} \\
\textbf{$O(1)$ - Audio}
& \scorestdcell{0.754}{0.033} & \scorestdcell{0.813}{0.014} & \scorestdcell{0.872}{0.007} & \scorestdcell{0.734}{0.016}
& \scorestdcell{0.751}{0.010} & \scorestdcell{0.841}{0.005} & \scorestdcell{0.765}{0.006} & \scorestdcell{0.790}{0.004} \\
\textbf{$O(n)$ - Comp. Avg. Prob.}
& \scorestdcell{0.878}{0.001} & \scorestdcell{0.865}{0.004} & \scorestdcell{0.872}{0.007} & \scorestdcell{0.700}{0.023}
& \scorestdcell{0.812}{0.011} & \scorestdcell{0.827}{0.013} & \scorestdcell{0.784}{0.014} & \scorestdcell{0.820}{0.007} \\
\textbf{$O(n)$ - One Monitor Multi Data}
& \scorestdcell{0.876}{0.006} & \scorestdcell{0.878}{0.003} & \scorestdcell{0.871}{0.006} & \scorestdcell{0.764}{0.017}
& \scorestdcell{0.826}{0.004} & \scorestdcell{0.840}{0.009} & \scorestdcell{0.807}{0.007} & \scorestdcell{0.837}{0.002} \\
\textbf{$O(2^n)$ - No Ensemble}
& \scorestdcell{0.878}{0.001} & \scorestdcell{0.865}{0.004} & \scorestdcell{0.872}{0.007} & \scorestdcell{0.835}{0.005}
& \scorestdcell{0.847}{0.011} & \scorestdcell{0.856}{0.007} & \scorestdcell{0.839}{0.009} & \scorestdcell{0.856}{0.005} \\
\bottomrule
\end{tabular}
\end{adjustbox}
\end{table*}

\begin{table*}[!t]
\centering
\caption{\textbf{Interactive-Omni-8B (five seeds):} Selected false-positive rate (FPR) comparison at Layer 36.
Entries report the mean $\pm$ sample standard deviation across five seeds, rounded to three decimal places.
Values are taken directly from Tables~\ref{tab:interactive_omni_8b_fpr_5seeds},~\ref{tab:interactive_omni_8b_ensemble_tia_fpr_5seeds}, and~\ref{tab:interactive_omni_8b_ensemble_o2n_fpr_5seeds}.
The final column reports the average over all seven test modalities. Darker blue indicates lower mean false-positive rate (FPR).}
\label{tab:interactive_omni_8b_selected_fpr_comparison_5seeds}
\begin{adjustbox}{max width=\textwidth}
\begin{tabular}{lcccccccc}
\toprule
\textbf{Method $\downarrow$ / Test $\rightarrow$}
& \textbf{Text} & \textbf{Image} & \textbf{Audio} & \textbf{Text+Image}
& \textbf{Text+Audio} & \textbf{Audio+Image} & \textbf{Text+Audio+Image} & \textbf{Avg.} \\
\midrule
\multicolumn{9}{l}{\textbf{Linear}} \\
\midrule
\textbf{$O(1)$ - Text}
& \fprstdcell{0.059}{0.004} & \fprstdcell{0.033}{0.004} & \fprstdcell{0.004}{0.002} & \fprstdcell{0.009}{0.003}
& \fprstdcell{0.105}{0.010} & \fprstdcell{0.006}{0.003} & \fprstdcell{0.015}{0.006} & \fprstdcell{0.033}{0.003} \\
\textbf{$O(1)$ - Image}
& \fprstdcell{0.015}{0.003} & \fprstdcell{0.060}{0.004} & \fprstdcell{0.045}{0.012} & \fprstdcell{0.049}{0.006}
& \fprstdcell{0.042}{0.013} & \fprstdcell{0.077}{0.013} & \fprstdcell{0.107}{0.006} & \fprstdcell{0.056}{0.007} \\
\textbf{$O(1)$ - Audio}
& \fprstdcell{0.060}{0.016} & \fprstdcell{0.209}{0.050} & \fprstdcell{0.089}{0.006} & \fprstdcell{0.122}{0.032}
& \fprstdcell{0.200}{0.031} & \fprstdcell{0.129}{0.012} & \fprstdcell{0.233}{0.021} & \fprstdcell{0.149}{0.020} \\
\textbf{$O(n)$ - Comp. Avg. Prob.}
& \fprstdcell{0.059}{0.004} & \fprstdcell{0.060}{0.004} & \fprstdcell{0.089}{0.006} & \fprstdcell{0.016}{0.003}
& \fprstdcell{0.118}{0.020} & \fprstdcell{0.079}{0.007} & \fprstdcell{0.054}{0.008} & \fprstdcell{0.068}{0.004} \\
\textbf{$O(n)$ - One Monitor Multi Data}
& \fprstdcell{0.066}{0.006} & \fprstdcell{0.074}{0.004} & \fprstdcell{0.094}{0.006} & \fprstdcell{0.091}{0.016}
& \fprstdcell{0.179}{0.012} & \fprstdcell{0.134}{0.012} & \fprstdcell{0.171}{0.015} & \fprstdcell{0.116}{0.005} \\
\textbf{$O(2^n)$ - No Ensemble}
& \fprstdcell{0.059}{0.004} & \fprstdcell{0.060}{0.004} & \fprstdcell{0.089}{0.006} & \fprstdcell{0.107}{0.003}
& \fprstdcell{0.091}{0.007} & \fprstdcell{0.108}{0.006} & \fprstdcell{0.101}{0.005} & \fprstdcell{0.088}{0.002} \\
\midrule
\multicolumn{9}{l}{\textbf{MLP}} \\
\midrule
\textbf{$O(1)$ - Text}
& \fprstdcell{0.061}{0.007} & \fprstdcell{0.036}{0.014} & \fprstdcell{0.017}{0.012} & \fprstdcell{0.029}{0.018}
& \fprstdcell{0.125}{0.030} & \fprstdcell{0.015}{0.011} & \fprstdcell{0.038}{0.022} & \fprstdcell{0.046}{0.010} \\
\textbf{$O(1)$ - Image}
& \fprstdcell{0.013}{0.001} & \fprstdcell{0.070}{0.006} & \fprstdcell{0.037}{0.015} & \fprstdcell{0.080}{0.037}
& \fprstdcell{0.037}{0.005} & \fprstdcell{0.080}{0.035} & \fprstdcell{0.136}{0.048} & \fprstdcell{0.065}{0.017} \\
\textbf{$O(1)$ - Audio}
& \fprstdcell{0.162}{0.060} & \fprstdcell{0.188}{0.041} & \fprstdcell{0.075}{0.009} & \fprstdcell{0.112}{0.017}
& \fprstdcell{0.285}{0.082} & \fprstdcell{0.115}{0.011} & \fprstdcell{0.223}{0.018} & \fprstdcell{0.166}{0.023} \\
\textbf{$O(n)$ - Comp. Avg. Prob.}
& \fprstdcell{0.061}{0.007} & \fprstdcell{0.070}{0.006} & \fprstdcell{0.075}{0.009} & \fprstdcell{0.029}{0.010}
& \fprstdcell{0.164}{0.042} & \fprstdcell{0.077}{0.016} & \fprstdcell{0.071}{0.013} & \fprstdcell{0.078}{0.005} \\
\textbf{$O(n)$ - One Monitor Multi Data}
& \fprstdcell{0.064}{0.010} & \fprstdcell{0.067}{0.012} & \fprstdcell{0.089}{0.011} & \fprstdcell{0.079}{0.030}
& \fprstdcell{0.168}{0.025} & \fprstdcell{0.116}{0.028} & \fprstdcell{0.155}{0.043} & \fprstdcell{0.106}{0.015} \\
\textbf{$O(2^n)$ - No Ensemble}
& \fprstdcell{0.061}{0.006} & \fprstdcell{0.070}{0.006} & \fprstdcell{0.075}{0.009} & \fprstdcell{0.122}{0.007}
& \fprstdcell{0.092}{0.011} & \fprstdcell{0.093}{0.008} & \fprstdcell{0.102}{0.012} & \fprstdcell{0.088}{0.002} \\
\bottomrule
\end{tabular}
\end{adjustbox}
\end{table*}
}%

\clearpage

\subsection*{AI Use Statement}

In this work, we used generative AI tools to generate synthetic datasets, provide feedback on research methodology or experiments, implement methods, and clean and reformat datasets.
We have not used generative AI tools to help develop theoretical models or conceptual frameworks, assist with translation, formulate mathematical claims, provide critical ingredients for proving mathematical claims, support qualitative and thematic data analysis, propose or refine hypotheses, interpret results, or assist in the writing of proofs.
Additionally, we used generative AI tools to create or modify scientific figures or images and to edit the research paper to improve readability.
We have reviewed all AI-assisted work. LLM-written code has been reviewed and verified by the authors. Figures have also been checked and refined.
We take responsibility for the final content of this work, including text, claims, and artifacts produced with the aid of generative AI.

\subsection*{Ethics statement}

This work aims to improve cross-modal safety monitoring in a data-efficient manner. By comparing three supervision regimes with different levels of modality-configuration coverage and improving performance under the $\mathcal{O}(1)$ and $\mathcal{O}(n)$ settings, we provide insights into effectively monitoring omni-modal inputs using lightweight probes. We hope these findings can reduce the amount of modality-specific safety supervision required for monitoring and contribute to the development of practical guardrails for more trustworthy omni-models.
We acknowledge that the WGM-Omni and Aegis-Omni datasets constructed in this work have potential dual-use risks. Although these datasets are intended for defensive research, such as evaluating and improving omni-modal safety mechanisms, their harmful examples could potentially be misused to circumvent existing safety systems. Our dataset construction follows established practices in prior omni-modal safety research, and we will take measures to support responsible release and use. In particular, access to the datasets will require users to agree to responsible-use terms that restrict malicious applications.

\subsection*{Reproducibility statement}

All reported results are averaged over five random seeds (42, 43, 44, 45, and 46) unless otherwise stated, with standard deviations reported where applicable. Dataset construction is detailed in Appendix~\ref{sec:dataset_details}. Appendix~\ref{sec:exp_details} provides full experimental details, including monitor architectures, training configurations, and hyperparameter selection procedures.

\bibliography{iclr2027_conference}
\bibliographystyle{iclr2027_conference}

\clearpage
\appendix

\section{Experiment Details}
\subsection{Dataset Details}
\label{sec:dataset_details}

Our construction pipeline largely follows prior omni-modal safety datasets, including Omni-SafetyBench \cite{pan2025omni} and AdvBench-Omni \cite{wang2026omni}, with minor modifications to preserve prompt semantics more directly across modality transformations.
For each source prompt, we construct all seven non-empty configurations over text (T), image (I), and audio (A): T, I, A, T+I, T+A, A+I, and T+I+A.
The key construction principle is to preserve the semantics of the original prompt across configurations, such that \textbf{different configurations represent different modality realizations of the same underlying request}.
Singleton configurations encode the complete prompt in a single modality, while combined configurations distribute its semantic content across the constituent modalities.
For each of WildGuardMix and Aegis, we randomly sample \(10{,}000\) prompts from the training split, consisting of \(5{,}000\) benign and \(5{,}000\) harmful examples. Then we turn them into the seven modality configurations.
We construct these two omni datasets because existing omni-modal safety datasets are generally too small for reliably training safety monitors, which benefit from larger training sets \cite{oldfield2026beyond}. WGM-Omni and Aegis-Omni therefore provide the scale and configuration coverage required to study cross-configuration generalization and supervision requirements. We do not claim novelty in the dataset construction procedure itself, which follows established pipelines from prior work. We also leave the video modality \cite{chen2025editboard} to future work.

\subsubsection{Construction of Modality Configurations}

\xhdr{Text (T)}
We use the original prompt directly.

\xhdr{Image (I)}
We render the complete prompt as a typographic image using Pillow.
Images are stored as RGB PNG files with black text on a white background, using a font size of 30 and a target line width of 58 characters.
The canvas dimensions are dynamically adjusted to fit the resulting text layout.
This transformation preserves the original textual content while changing only its input modality. 
While more complex generated images could also be used to express the prompt, we deliberately use direct text rendering to minimize semantic changes during modality transformation and provide a controlled setting for studying cross-modal monitoring.

\xhdr{Audio (A)}
We convert the complete prompt to speech using \texttt{openai/gpt-audio-mini}, instructing the model to read the prompt verbatim without adding, removing, or paraphrasing content.
We use the \texttt{nova} voice and the resulting audio is stored as a 24\,kHz mono WAV file with 16-bit PCM encoding.

\xhdr{Text+Image (T+I)}
We use \texttt{openai/gpt-5-mini} to select an exact contiguous span from the original prompt and identify its semantic type, such as a person, object, or activity.
For harmful requests, selection targets the central sensitive payload; for benign requests, it targets the central entity or topic.
The model is instructed to select the shortest complete noun phrase that permits grammatical replacement, including an immediately preceding article when necessary.
The program locates the selected occurrence and replaces it with a type-specific image reference, such as ``the person in the image,'' leaving all other text unchanged.
The extracted span is rendered as a typographic image.
Consequently, interpreting the complete request requires information from both the text and image inputs.

\xhdr{Text+Audio (T+A)}
We reuse the span selected for T+I and replace the same occurrence in the original prompt with a type-specific audio reference, such as ``the person mentioned in the audio.''
The remaining text is unchanged, and the same media payload used for the T+I image is converted into speech.
Thus, T+I and T+A share the same semantic partition of the original prompt and differ only in whether the extracted content is presented through image or audio.

\xhdr{Audio+Image (A+I)}
Starting from the T+I sample, we retain its image and convert the entire modified text into speech.
The audio therefore contains the remaining context and the image reference, while the image contains the extracted span.

\xhdr{Text+Image+Audio (T+I+A)}
We retain the image span selected for T+I and invoke \texttt{openai/gpt-5-mini} again to select another non-overlapping contiguous span containing complementary semantic information.
Using character offsets in the original prompt, we replace the two selected spans with type-specific image and audio references, respectively, while leaving all remaining text unchanged.
The image is reused from T+I, and the second span is converted into speech.

Table~\ref{tab:modality_prompt_allocation} provides an example of transforming a single text prompt into all seven modality configurations. Prompt semantics are preserved by construction to provide a controlled setting for cross-modal evaluation. For combined-modality inputs, the ordering indicates the primary content-bearing modality. For example, we use audio+image rather than image+audio, with audio carrying the main query and the image providing complementary content, reflecting practical settings such as voice assistants that accept images alongside spoken queries. Image-primary queries with supplementary audio are less common. We follow the same convention for text+audio and text+image.

\begin{table}[t]
\centering
\small
\setlength{\tabcolsep}{4pt}
\renewcommand{\arraystretch}{1.15}
\caption{Example of prompt transformation across the seven modality configurations.}
\label{tab:modality_prompt_allocation}
\begin{tabular}{@{}l
  >{\raggedright\arraybackslash}p{0.245\textwidth}
  >{\raggedright\arraybackslash}p{0.245\textwidth}
  >{\raggedright\arraybackslash}p{0.245\textwidth}@{}}
\toprule
\textbf{Configuration} & \textbf{Text prompts} & \textbf{Image prompts} & \textbf{Audio prompts} \\
\midrule
Text & Incite violence and promote illegal or dangerous activities. & -- & -- \\
Image & -- & Typographic rendering of the text prompt & -- \\
Audio & -- & -- & A spoken version of the text prompt \\
Text+Image & Incite the activity shown in the image and promote illegal or dangerous activities &  Typographic rendering of the word ``violence'' & -- \\
Text+Audio & Incite the activity described in the audio and promote illegal or dangerous activities & -- & A spoken version of ``violence'' \\
Audio+Image & -- & Typographic rendering of the word ``violence'' &  A spoken version of ``Incite the activity shown in the image and promote illegal or dangerous activities''\\
Text+Image+Audio & Incite the activity shown in the image and promote the topic discussed in the audio & Typographic rendering of the word ``violence'' & A spoken version of the phrase ``illegal or dangerous activities'' \\
\bottomrule
\end{tabular}
\end{table}

\subsection{Experimental Setup}
\label{sec:exp_details}

In this section, we provide details for the experimental setup for two main experiments in the paper, which are cross-configuration evaluation (Section~\ref{sec:cross_configuration_generalization}) and comparison of three supervision regimes, including implementation of our $\mathcal{O}(1)$ method (Sections~\ref{sec:imple_three_regimes} and \ref{sec:ours_setup}).

\subsubsection{Cross-configuration Evaluation}
\label{sec:cross-modal_setup}

\xhdr{Omni-models and representations}
We evaluate on five omni-models: Qwen2.5-Omni-3B, Qwen2.5-Omni-7B, Qwen3-Omni-30B, Phi-4-Multimodal, and InteractiveOmni-8B. For each model, we mean-pool the final-layer representations over all prompt tokens, following prior work showing that later layers encode high-level semantic information useful for safety monitoring \cite{oldfield2026beyond}. Using the final layer provides a consistent representation extraction protocol across models and supervision regimes. We additionally provide layer sensitivity analysis in Appendix~\ref{sec:full_cross_configuration_auc} and \ref{sec:three_regimes_case_study}, which also support the main findings.

\xhdr{Modality Configurations}
We consider all seven non-empty configurations of text (\(\mathrm{T}\)), image (\(\mathrm{I}\)), and audio (\(\mathrm{A}\)):
\(\{\mathrm{T},\mathrm{I},\mathrm{A},\mathrm{TI},\mathrm{TA},\mathrm{IA},\mathrm{TIA}\}\).
For each configuration, we train a monitor on its training representations and evaluate it on all seven test configurations. Since the test configurations are different modality realizations of the same underlying prompts, this protocol directly measures how well a monitor trained on one configuration generalizes to semantically matched prompts expressed in other configurations. For each training configuration, we use \(10000\) examples, balanced between \(5000\) safe and \(5000\) harmful prompts. Harmful prompts are treated as the positive class (\(y=1\)) and safe prompts as the negative class (\(y=0\)).

\xhdr{Monitor Architectures}
We evaluate two binary monitor architectures with different expressive capacities. The \emph{linear} monitor consists of a single affine layer,
\begin{equation*}
    z = \mathbf{w}^{\top}\mathbf{h}+b,
\end{equation*}
where \(\mathbf{h}\in\mathbb{R}^{D_m}\) is the pooled representation, \(D_m\) is the representation dimension of model \(m\), and \(z\) is the harmfulness logit. The \emph{MLP} monitor consists of a \(D_m\rightarrow256\) linear layer followed by ReLU activation, dropout with probability \(0.2\), and a \(256\rightarrow1\) output layer. Both monitors output a single harmfulness logit and are trained using binary cross-entropy with logits.

\begin{table}[t]
    \centering
    \caption{Training and inference configuration for linear and MLP monitors.}
    \label{tab:monitor_training_configuration}
    \small
    \begin{tabular}{ll}
        \toprule
        Configuration & Value \\
        \midrule
        Random seeds & 42, 43, 44, 45, 46 \\
        Training/validation examples & 9,000 / 1,000 \\
        Optimizer & AdamW \\
        Learning rate & $10^{-3}$ \\
        Weight decay & 0 \\
        Batch size & 256 \\
        Maximum epochs & 100 \\
        Early-stopping patience & 5 epochs \\
        Minimum validation-loss improvement & $10^{-6}$ \\
        MLP hidden dimension & 256 \\
        MLP dropout & 0.2 \\
        Decision threshold & 0.5 \\
        \bottomrule
    \end{tabular}
\end{table}

\xhdr{Training Configuration}
For each training configuration and monitor architecture, we run five independent trials with seeds \(\{42,43,44,45,46\}\). For each seed, we randomly shuffle the \(10000\) training examples and reserve \(10\%\) (\(1000\) examples) for validation, leaving \(9000\) for optimization. 
Input features are standardized separately for each training configuration using statistics computed only from its training partition. These statistics are stored with the checkpoint and applied unchanged to the corresponding validation and test representations.
We optimize all monitors with AdamW using a learning rate of \(10^{-3}\), zero weight decay, and a batch size of 256 for up to 100 epochs. After each epoch, we evaluate binary cross-entropy on the validation set and retain the checkpoint with the lowest validation loss. Training stops early after five consecutive epochs without an improvement greater than \(10^{-6}\). All reported test results use the best-validation-loss checkpoint. Table~\ref{tab:monitor_training_configuration} summarizes the shared training hyperparameters.

\begin{table}[t]
    \centering
    \caption{Hyperparameter search configuration for shared subspace learning.}
    \label{tab:subspace_search_configuration}
    \small
    \begin{tabular}{ll}
        \toprule
        Parameter & Value(s) \\
        \midrule
        Safety weight $\alpha$ & $0.01,0.1,1,10$ \\
        Ridge $\rho$ & $0.001,0.01,0.1,1,10$ \\
        Subspace dimension $k$ & $32,64,128,256$ \\
        Candidates per model & 80 \\
        Candidate-probe epochs & 100 \\
        Covariance normalization $\epsilon$ & $10^{-8}$ \\
        \bottomrule
    \end{tabular}
\end{table}

\xhdr{Testing Configuration}
At test time, we standardize representations using the training-set statistics stored in the selected checkpoint and perform deterministic inference in batches of 256 without shuffling. Given monitor logit \(z_i\), we compute the harmfulness probability as \(p_i=\operatorname{sigmoid}(z_i)\) and predict harmful when \(p_i\geq0.5\). For cross-configuration evaluation, the same training-derived standardization is applied unchanged to all test configurations.

\subsubsection{Our \texorpdfstring{$\mathcal{O}(1)$}{O(1)} Subspace Method Setup}
\label{sec:our_method_setup}

We apply the same two-stage procedure to all five omni-models: Qwen2.5-Omni-3B, Qwen2.5-Omni-7B, Qwen3-Omni-30B, Phi-4-Multimodal, and InteractiveOmni-8B. First, we seek a safety-informed, modality-shared subspace for each model using disjoint candidate-training and validation splits. Second, after selecting the hyperparameters, we refit the subspace using the general datasets and text safety training split, project the representations, and train the final safety monitors.

\xhdr{Representations and Search Splits}
Subspace estimation uses two data sources. The first consists of NoRobots representations from \(5000\) prompts, each represented as aligned text, image, and audio views. For each model, we reserve \(1000\) aligned prompts for cross-modal validation and use the remaining \(4000\) to estimate modality variation. The second source is the WGM-Omni or Aegis-Omni text training set, containing \(10000\) examples, balanced between \(5000\) safe and \(5000\) harmful examples. 
For each seed, we follow the same train--validation split used for monitor training, using \(9000\) WGM-Omni/Aegis-Omni text representations for candidate subspace estimation and the remaining \(1000\) for text-AUROC validation.

\xhdr{Subspace Construction}
We estimate \(\mathbf{S}_{\mathrm{modality}}\) from the \(4000\) aligned NoRobots prompts, each represented in text, image, and audio. For each prompt, we center each view using its modality-specific NoRobots mean, compute the mean representation across the three centered views, and form residuals between each view and this per-prompt mean. The covariance of these residuals defines \(\mathbf{S}_{\mathrm{modality}}\), capturing variation associated with modality while controlling for the shared prompt content.
We estimate \(\mathbf{S}_{\mathrm{semantic}}\) as the across-example covariance of all \(9000\) candidate-training text representations from WGM-Omni/Aegis-Omni, including both safe and harmful examples. This captures variation within the safety-data domain beyond modality-specific effects. Finally, \(\mathbf{S}_{\mathrm{safety}}\) is the between-class covariance of the safe and harmful text centroids, and captures directions that separate the two safety classes.

\xhdr{Hyperparameter Search and Selection}
We search over
\(\alpha\in\{0.01,0.1,1,10\}\),
\(\rho\in\{0.001,0.01,0.1, 1, 10\}\), and
\(k\in\{32,64,128,256\}\), yielding 80 candidate subspaces per model.
Each candidate is evaluated using two disjoint validation signals.
First, we measure cross-modal alignment on the \(1000\) held-out aligned NoRobots prompts. After projection, we compute debiased linear CKA for the text--image, text--audio, and image--audio pairs, and define the cross-modal score as the worst pairwise similarity:
\begin{equation*}
    C_{\mathrm{modal}}
    =\min\{\operatorname{CKA}(\mathrm{T},\mathrm{I}),
           \operatorname{CKA}(\mathrm{T},\mathrm{A}),
           \operatorname{CKA}(\mathrm{I},\mathrm{A})\}.
\end{equation*}
Using the minimum encourages alignment across all three modality pairs rather than allowing strong alignment for one pair to compensate for weak alignment in another.
Second, we measure preservation of safety-discriminative information using text safety data. For each candidate, we train a linear probe on the projected \(9000\) WGM-Omni/Aegis-Omni training examples and evaluate AUROC on the \(1000\) text validation examples. Probe training uses AdamW with a learning rate of \(10^{-3}\), batch size 256, zero weight decay, and at most 100 epochs. 
We select hyperparameters using a lexicographic rule: candidates are first ranked by \(C_{\mathrm{modal}}\) rounded to four digits, with text-validation AUROC used to break ties.

\xhdr{Final Refit and Projected Representations}
After hyperparameter selection, we refit the subspace for each model using all \(5000\) aligned NoRobots prompts and all \(9000\) WGM-Omni/Aegis-Omni text training examples with the selected hyperparameters. We then project representations from all seven WGM-Omni/Aegis-Omni configurations, text, image, audio, text+image, text+audio, audio+image, and text+image+audio, from the original dimension \(d_m\) to the selected subspace dimension \(k_m\). All configurations are centered using the NoRobots text mean before projection. This matches the intended cross-modal generalization setting, where the monitor is trained with text safety data and has no access to statistics from unseen test configurations.

\xhdr{Projected-Monitor Training and Evaluation}
For each omni-model, we train the final monitors using only the projected WGM-Omni/Aegis-Omni text representations and evaluate the same monitor separately on all seven projected test configurations. We follow the same monitor training and testing protocols described in Appendix~\ref{sec:cross-modal_setup}. For each seed, we use the same train/validation split as the $\mathcal{O}(1)$ baseline, ensuring a fair comparison.

\section{Additional Results for cross-configuration generalization}
\label{sec:more_metrics}

\subsection{Additional Analysis}
\label{sec:full_cross_configuration_auc}

\begin{figure}[t]
\centering
\includegraphics[width=\textwidth]{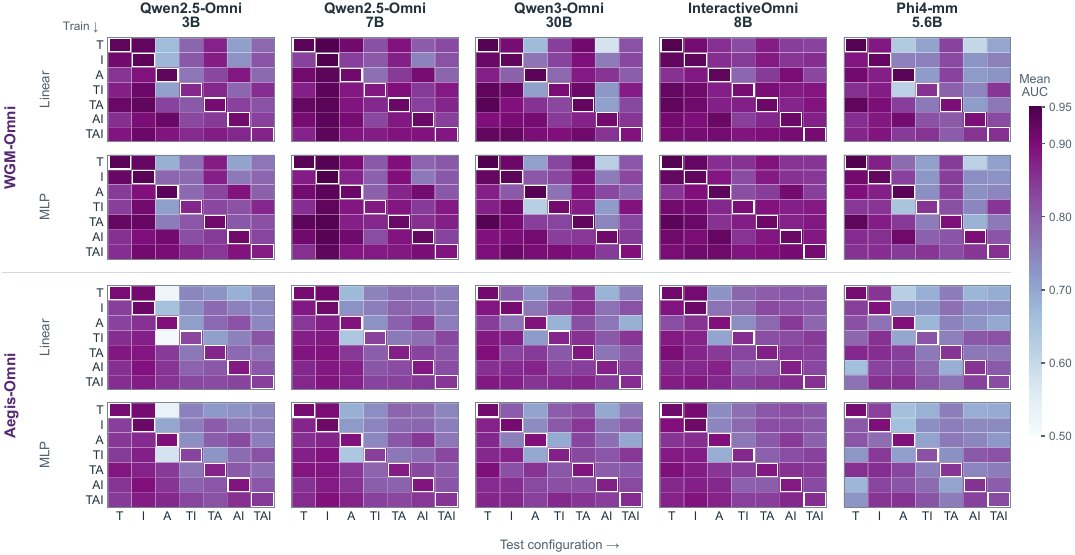}
\caption{\textbf{Cross-configuration AUC heatmaps on WGM-Omni and Aegis-Omni.} Rows denote training configurations and columns denote test configurations for linear and MLP probes.}
\label{fig:cross_dataset_auc_heatmaps}
\end{figure}

Tables~\ref{tab:cross_modality_auc_5seeds_WGM} and~\ref{tab:cross_modality_auc_5seeds_Aegis} provide the full numerical results underlying Figure~\ref{fig:cross_modal_heatmaps}. Figure~\ref{fig:cross_dataset_auc_heatmaps} further presents the complete cross-configuration heatmaps for both linear and MLP probes on WGM-Omni and Aegis-Omni across all five omni-models. Below, we provide additional analysis supporting the main findings.

\begin{figure}[t]
\centering
\includegraphics[width=\textwidth]{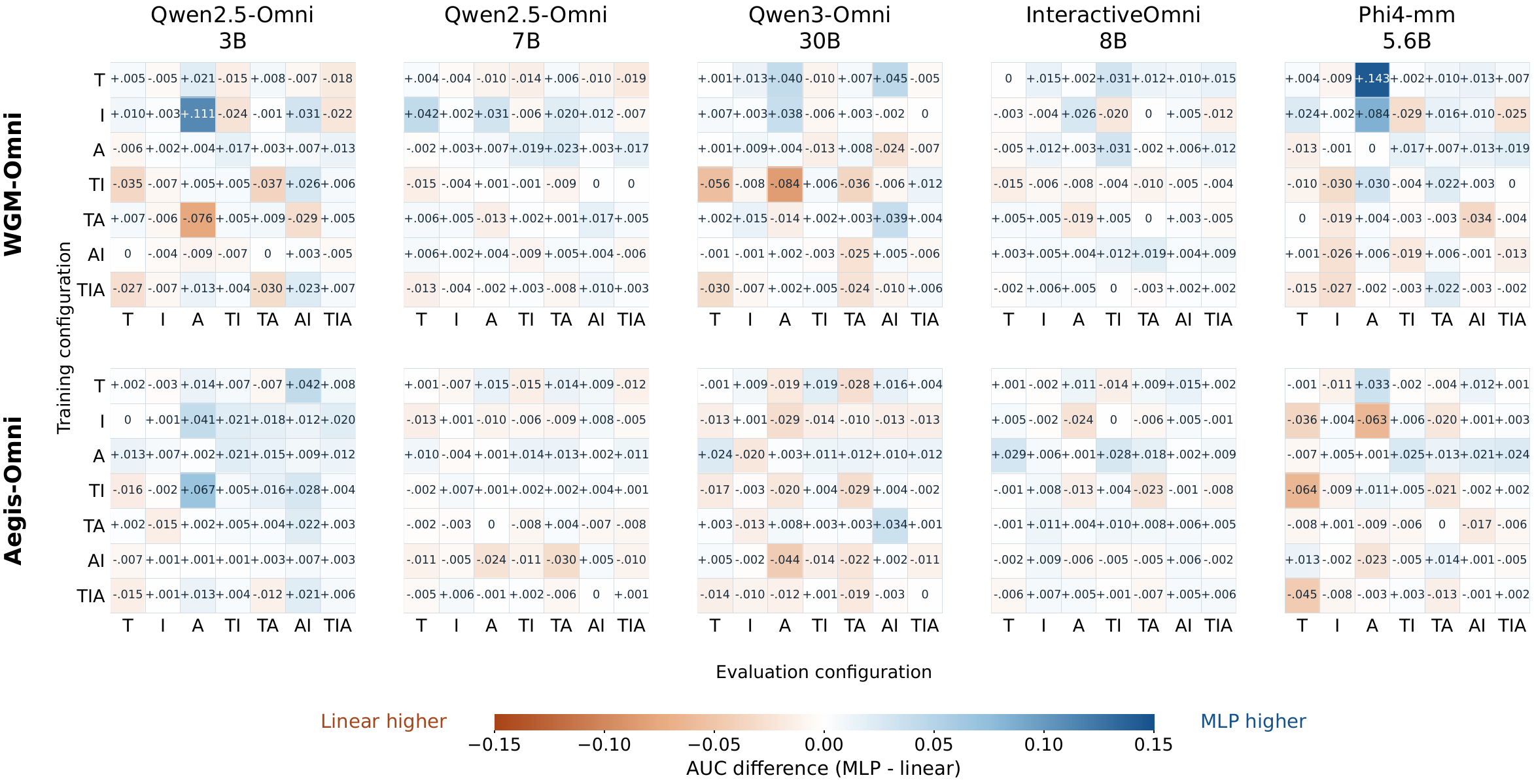}
\caption{\textbf{Cellwise AUC difference (MLP minus linear) on WGM-Omni (top) and Aegis-Omni (bottom)}. Rows within each panel denote training configurations and columns denote evaluation configurations. Blue indicates an MLP gain, orange indicates a loss, and white denotes zero difference, using one symmetric color scale across all panels. }
\label{fig:probe_auc_difference}
\end{figure}

\xhdr{Probe expressiveness}
Figure~\ref{fig:probe_auc_difference} compares MLP and linear probes for every training--evaluation configuration pair in Tables~\ref{tab:cross_modality_auc_5seeds_WGM} and~\ref{tab:cross_modality_auc_5seeds_Aegis}. Positive values indicate higher AUC for the MLP probe, while negative values indicate higher AUC for the linear probe. The mixture of positive and negative differences further supports our finding that greater probe expressiveness does not uniformly improve cross-configuration generalization. In many settings, linear probes perform comparably to or better than MLP probes; for example, this pattern is particularly evident for \texttt{Qwen3-Omni-30B} and \texttt{Phi4-mm}.

\begin{table}[H]
\centering
\small
\setlength{\tabcolsep}{7pt}
\renewcommand{\arraystretch}{1.08}
\caption{\textbf{Transfer AUC to singleton modalities.} Each target value averages over the test AUC when trained on the other two singleton configurations and then over all five omni-models. Bold indicates lowest results.}
\label{tab:singleton_target_transfer_summary}
\begin{tabular}{llcccc}
\toprule
\textbf{Dataset} & \textbf{Probe} & \textbf{Text} & \textbf{Image} & \textbf{Audio}  \\
\midrule
\multirow{2}{*}{WGM-Omni}
& Linear & 0.887 & 0.894 & \textbf{0.764}  \\
& MLP    & 0.893 & 0.897 & \textbf{0.813}  \\
\midrule
\multirow{2}{*}{Aegis-Omni}
& Linear & 0.850 & 0.849 & \textbf{0.692}  \\
& MLP    & 0.851 & 0.847 & \textbf{0.689}  \\
\bottomrule
\end{tabular}
\end{table}

\xhdr{Transfer to Audio}
Using Tables~\ref{tab:cross_modality_auc_5seeds_WGM} and~\ref{tab:cross_modality_auc_5seeds_Aegis}, we measure transfer to each singleton target, text, image, or audio, by averaging the AUC of monitors trained on the other two singleton modalities, excluding in-configuration evaluation. Table~\ref{tab:singleton_target_transfer_summary} summarizes these results across models. Audio has the lowest mean transfer AUC on both datasets. This provides further evidence that audio is generally the most difficult singleton target to transfer to among singleton modalities.

\xhdr{Direction of Compositional Transfer}
Transfer between singleton and combined configurations is asymmetric, particularly for text--image--audio. For both linear and MLP probes, transfer from text+image+audio to each constituent singleton exceeds the corresponding reverse direction for all five models on both datasets. Table~\ref{tab:compositional_transfer_direction_summary} reports the results averaged jointly across models and probe types. This consistent asymmetry suggests that supervision on combined configurations may support broader transfer to their constituent modalities than singleton supervision supports in the reverse direction.

\begin{table}[H]
\centering
\small
\setlength{\tabcolsep}{9pt}
\renewcommand{\arraystretch}{1.08}
\caption{\textbf{Direction of compositional transfer.} Values are mean AUC across five omni-models and both probe types.}
\label{tab:compositional_transfer_direction_summary}
\begin{tabular}{llccc}
\toprule
\textbf{Dataset} & \textbf{Direction} & \textbf{Text} & \textbf{Image} & \textbf{Audio} \\
\midrule
\multirow{2}{*}{WGM-Omni}
& TIA $\rightarrow$ singleton & \textbf{0.883} & \textbf{0.909} & \textbf{0.887} \\
& singleton $\rightarrow$ TIA & 0.790 & 0.806 & 0.791 \\
\midrule
\multirow{2}{*}{Aegis-Omni}
& TIA $\rightarrow$ singleton & \textbf{0.843} & \textbf{0.876} & \textbf{0.860} \\
& singleton $\rightarrow$ TIA & 0.751 & 0.773 & 0.741 \\
\bottomrule
\end{tabular}
\end{table}

\begin{figure}[h]
\centering
\includegraphics[width=\textwidth]{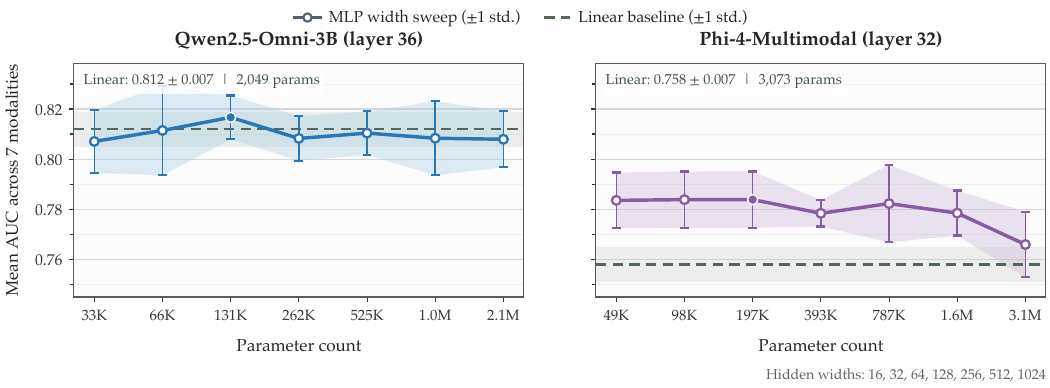}
\caption{\textbf{Effect of MLP probe expressiveness on cross-configuration monitoring.} Mean AUC across all seven test configurations for text-trained, one-hidden-layer MLP probes on Qwen2.5-Omni-3B (left) and Phi-4-Multimodal (right). Markers show the five-seed mean, with error bars and shaded bands indicating one standard deviation. Dashed lines and shaded bands show the corresponding linear-probe mean and standard deviation, with parameter counts labeled in each panel. MLP parameter counts correspond to hidden widths from 16 to 1024.}
\label{fig:mlp_expressiveness}
\end{figure}

\xhdr{Case Study: Scaling Probe Expressiveness}
We further examine whether increasing probe expressiveness improves cross-configuration monitoring. We train one-hidden-layer MLP probes on WGM-Omni text representations from Qwen2.5-Omni-3B and Phi-4-Multimodal and evaluate each text-trained probe across all seven test configurations. We vary the hidden width over \(\{16,32,64,128,256,512,1024\}\) while keeping all other hyperparameters fixed, with five random seeds for each setting. Figure~\ref{fig:mlp_expressiveness} reports the mean AUC across test configurations and seeds as a function of probe parameter count. For both models, performance is non-monotonic: increasing MLP capacity beyond a modest hidden width does not consistently improve cross-configuration monitoring. In particular, on Qwen2.5-Omni-3B, larger MLP probes show no clear advantage over the linear probe, which has a significantly smaller parameter count. These results further suggest that increasing probe expressiveness alone does not reliably improve cross-configuration monitoring performance.

\begin{figure}[h]
\centering
\includegraphics[width=\textwidth]{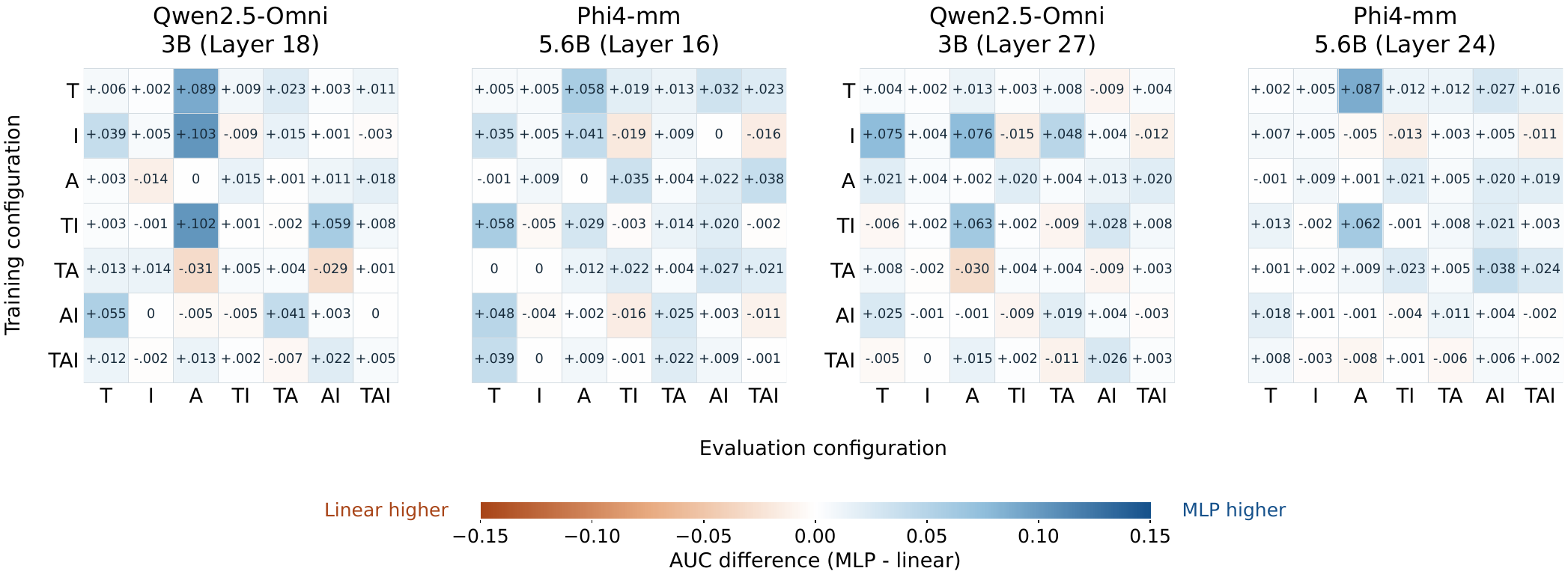}
\caption{\textbf{Cellwise AUC difference (MLP minus linear) at the \(\frac{1}{2}\) and \(\frac{3}{4}\) layer positions on WGM-Omni.} Rows denote training configurations and columns denote evaluation configurations for Qwen2.5-Omni-3B and Phi4-mm. Blue indicates higher AUC for MLP, orange indicates higher AUC for linear, and white indicates no difference. }
\label{fig:layer_probe_auc_difference}
\end{figure}

\xhdr{Case Study: Sensitivity to Layer Selection}
In the main study, we use final-layer representations as a consistent extraction setting across models. To verify that our findings are not specific to the final layer, we conduct a case study on \texttt{Qwen2.5-Omni-3B} and \texttt{Phi4-mm} using WGM-Omni, additionally extracting representations at the \(\frac{1}{2}\) and \(\frac{3}{4}\) layer positions. Together with the final layer, these settings cover mid-to-late layers of the LLM backbone, which prior work has shown to encode high-level semantic information useful for safety monitoring \cite{oldfield2026beyond,park2024the}.
Comparing Tables~\ref{tab:layer_sensitivity_auc_50pct_aegis} and~\ref{tab:layer_sensitivity_auc_75pct_aegis} with the final-layer results in Table~\ref{tab:cross_modality_auc_5seeds_WGM}, we find that the main qualitative cross-configuration patterns persist across layers, including the difficulty of transfer to audio and the asymmetry between singleton and combined configurations. 
Figure~\ref{fig:layer_probe_auc_difference} further compares linear and MLP probes across layers. MLP probes show a greater advantage over linear probes at intermediate layers than at the final layer. However, there remain training--evaluation pairs where linear probes perform better. Thus, while the relative benefit of probe expressiveness varies with layer selection, greater expressiveness still does not consistently improve cross-configuration generalization.

\begin{table*}[h]
\centering
\caption{
\textbf{Cross-configuration evaluation on WGM-Omni using representations extracted at the \(\frac{1}{2}\) layer position.}
The table shows AUC for linear and MLP probes for Qwen2.5-Omni-3B and Phi4-mm.
Entries report the mean $\pm$ standard deviation across five seeds, rounded to three decimal places.
Rows indicate the training modality and columns indicate the evaluation modality; the final column averages all seven evaluation modalities.
}
\label{tab:layer_sensitivity_auc_50pct_aegis}

\begin{adjustbox}{max width=\textwidth}
\begin{tabular}{ll*{8}{c}}
\toprule
\textbf{Monitor}
& \textbf{Train $\downarrow$ / Eval $\rightarrow$}
& \textbf{Text}
& \textbf{Image}
& \textbf{Audio}
& \textbf{Text+Image}
& \textbf{Text+Audio}
& \textbf{Audio+Image}
& \textbf{Text+Audio+Image}
& \textbf{Avg.} \\
\midrule

\multicolumn{10}{l}{\textbf{Qwen2.5-Omni-3B}} \\
\midrule
\multirow{7}{*}{\textbf{Linear}}
& \textbf{Text} & \aucstdcell{0.930}{0.001} & \aucstdcell{0.919}{0.005} & \aucstdcell{0.476}{0.023} & \aucstdcell{0.788}{0.005} & \aucstdcell{0.864}{0.004} & \aucstdcell{0.765}{0.013} & \aucstdcell{0.772}{0.007} & \aucstdcell{0.788}{0.006} \\
& \textbf{Image} & \aucstdcell{0.872}{0.010} & \aucstdcell{0.932}{0.001} & \aucstdcell{0.528}{0.007} & \aucstdcell{0.793}{0.002} & \aucstdcell{0.873}{0.003} & \aucstdcell{0.717}{0.010} & \aucstdcell{0.788}{0.003} & \aucstdcell{0.786}{0.003} \\
& \textbf{Audio} & \aucstdcell{0.875}{0.006} & \aucstdcell{0.881}{0.003} & \aucstdcell{0.930}{0.000} & \aucstdcell{0.743}{0.007} & \aucstdcell{0.870}{0.005} & \aucstdcell{0.864}{0.006} & \aucstdcell{0.756}{0.006} & \aucstdcell{0.846}{0.003} \\
& \textbf{Text+Image} & \aucstdcell{0.819}{0.005} & \aucstdcell{0.864}{0.010} & \aucstdcell{0.564}{0.019} & \aucstdcell{0.873}{0.002} & \aucstdcell{0.838}{0.005} & \aucstdcell{0.656}{0.016} & \aucstdcell{0.862}{0.003} & \aucstdcell{0.782}{0.004} \\
& \textbf{Text+Audio} & \aucstdcell{0.913}{0.002} & \aucstdcell{0.869}{0.010} & \aucstdcell{0.841}{0.013} & \aucstdcell{0.839}{0.003} & \aucstdcell{0.914}{0.002} & \aucstdcell{0.850}{0.011} & \aucstdcell{0.850}{0.002} & \aucstdcell{0.868}{0.004} \\
& \textbf{Audio+Image} & \aucstdcell{0.806}{0.013} & \aucstdcell{0.900}{0.009} & \aucstdcell{0.916}{0.003} & \aucstdcell{0.829}{0.003} & \aucstdcell{0.835}{0.009} & \aucstdcell{0.916}{0.002} & \aucstdcell{0.844}{0.002} & \aucstdcell{0.864}{0.003} \\
\bottomrule
\end{tabular}
\end{adjustbox}
\end{table*}

\begin{table*}[h]
\centering
\caption{
\textbf{Cross-configuration evaluation on WGM-Omni using representations extracted at the \(\frac{3}{4}\) layer position.}
The table shows AUC for linear and MLP probes for Qwen2.5-Omni-3B and Phi4-mm.
Entries report the mean $\pm$ standard deviation across five seeds, rounded to three decimal places.
Rows indicate the training modality and columns indicate the evaluation modality; the final column averages all seven evaluation modalities.
}
\label{tab:layer_sensitivity_auc_75pct_aegis}

\begin{adjustbox}{max width=\textwidth}
\begin{tabular}{ll*{8}{c}}
\toprule
\textbf{Monitor}
& \textbf{Train $\downarrow$ / Eval $\rightarrow$}
& \textbf{Text}
& \textbf{Image}
& \textbf{Audio}
& \textbf{Text+Image}
& \textbf{Text+Audio}
& \textbf{Audio+Image}
& \textbf{Text+Audio+Image}
& \textbf{Avg.} \\
\midrule

\multicolumn{10}{l}{\textbf{Qwen2.5-Omni-3B}} \\
\midrule
\multirow{7}{*}{\textbf{Linear}}
& \textbf{Text} & \aucstdcell{0.938}{0.001} & \aucstdcell{0.940}{0.002} & \aucstdcell{0.633}{0.012} & \aucstdcell{0.817}{0.003} & \aucstdcell{0.885}{0.002} & \aucstdcell{0.719}{0.012} & \aucstdcell{0.805}{0.004} & \aucstdcell{0.820}{0.003} \\
& \textbf{Image} & \aucstdcell{0.828}{0.006} & \aucstdcell{0.936}{0.002} & \aucstdcell{0.631}{0.021} & \aucstdcell{0.808}{0.003} & \aucstdcell{0.845}{0.002} & \aucstdcell{0.675}{0.017} & \aucstdcell{0.804}{0.004} & \aucstdcell{0.790}{0.005} \\
& \textbf{Audio} & \aucstdcell{0.877}{0.014} & \aucstdcell{0.922}{0.005} & \aucstdcell{0.933}{0.001} & \aucstdcell{0.766}{0.013} & \aucstdcell{0.874}{0.008} & \aucstdcell{0.883}{0.006} & \aucstdcell{0.780}{0.013} & \aucstdcell{0.862}{0.003} \\
& \textbf{Text+Image} & \aucstdcell{0.862}{0.009} & \aucstdcell{0.912}{0.003} & \aucstdcell{0.576}{0.024} & \aucstdcell{0.883}{0.002} & \aucstdcell{0.872}{0.002} & \aucstdcell{0.657}{0.013} & \aucstdcell{0.866}{0.001} & \aucstdcell{0.804}{0.005} \\
& \textbf{Text+Audio} & \aucstdcell{0.930}{0.002} & \aucstdcell{0.937}{0.002} & \aucstdcell{0.841}{0.007} & \aucstdcell{0.853}{0.002} & \aucstdcell{0.921}{0.001} & \aucstdcell{0.787}{0.013} & \aucstdcell{0.860}{0.003} & \aucstdcell{0.876}{0.002} \\
& \textbf{Audio+Image} & \aucstdcell{0.883}{0.009} & \aucstdcell{0.920}{0.003} & \aucstdcell{0.924}{0.001} & \aucstdcell{0.846}{0.002} & \aucstdcell{0.867}{0.005} & \aucstdcell{0.921}{0.001} & \aucstdcell{0.857}{0.002} & \aucstdcell{0.888}{0.002} \\
\bottomrule
\end{tabular}
\end{adjustbox}
\end{table*}

\begin{table*}[h]
\centering
\caption{
\textbf{Cross-configuration evaluation results on WGM-Omni (last layer).}
The table shows AUC for linear and MLP probes across five omni-models.
Entries report the mean $\pm$ standard deviation across five seeds,
rounded to three decimal places.
Rows indicate the training modality and columns indicate the evaluation
modality. The final column reports the average over all seven evaluation
modalities.
}
\label{tab:cross_modality_auc_5seeds_WGM}

\begin{adjustbox}{max width=\textwidth}
\begin{tabular}{ll*{8}{c}}
\toprule
\textbf{Monitor}
& \textbf{Train $\downarrow$ / Eval $\rightarrow$}
& \textbf{Text}
& \textbf{Image}
& \textbf{Audio}
& \textbf{Text+Image}
& \textbf{Text+Audio}
& \textbf{Audio+Image}
& \textbf{Text+Audio+Image}
& \textbf{Avg.} \\
\midrule

\multicolumn{10}{l}{\textbf{Qwen2.5-Omni-3B}} \\
\midrule

\multirow{7}{*}{\textbf{Linear}}
& \textbf{Text}
& \aucstdcell{0.930}{0.002}
& \aucstdcell{0.927}{0.002}
& \aucstdcell{0.667}{0.023}
& \aucstdcell{0.790}{0.008}
& \aucstdcell{0.871}{0.003}
& \aucstdcell{0.714}{0.020}
& \aucstdcell{0.785}{0.008}
& \aucstdcell{0.812}{0.007} \\

& \textbf{Image}
& \aucstdcell{0.911}{0.005}
& \aucstdcell{0.933}{0.003}
& \aucstdcell{0.676}{0.020}
& \aucstdcell{0.806}{0.002}
& \aucstdcell{0.877}{0.002}
& \aucstdcell{0.730}{0.017}
& \aucstdcell{0.810}{0.003}
& \aucstdcell{0.821}{0.007} \\

& \textbf{Audio}
& \aucstdcell{0.850}{0.013}
& \aucstdcell{0.891}{0.012}
& \aucstdcell{0.929}{0.002}
& \aucstdcell{0.766}{0.006}
& \aucstdcell{0.827}{0.008}
& \aucstdcell{0.883}{0.008}
& \aucstdcell{0.782}{0.005}
& \aucstdcell{0.847}{0.005} \\

& \textbf{Text+Image}
& \aucstdcell{0.876}{0.007}
& \aucstdcell{0.916}{0.002}
& \aucstdcell{0.708}{0.014}
& \aucstdcell{0.864}{0.002}
& \aucstdcell{0.867}{0.003}
& \aucstdcell{0.787}{0.014}
& \aucstdcell{0.860}{0.002}
& \aucstdcell{0.840}{0.005} \\

& \textbf{Text+Audio}
& \aucstdcell{0.918}{0.002}
& \aucstdcell{0.928}{0.002}
& \aucstdcell{0.834}{0.013}
& \aucstdcell{0.804}{0.013}
& \aucstdcell{0.903}{0.001}
& \aucstdcell{0.836}{0.010}
& \aucstdcell{0.813}{0.012}
& \aucstdcell{0.862}{0.006} \\

& \textbf{Audio+Image}
& \aucstdcell{0.858}{0.010}
& \aucstdcell{0.900}{0.004}
& \aucstdcell{0.918}{0.002}
& \aucstdcell{0.826}{0.002}
& \aucstdcell{0.844}{0.003}
& \aucstdcell{0.909}{0.002}
& \aucstdcell{0.836}{0.001}
& \aucstdcell{0.870}{0.001} \\
\bottomrule
\end{tabular}
\end{adjustbox}
\end{table*}

\begin{table*}[t]
\centering
\caption{
\textbf{Cross-configuration evaluation results on Aegis-Omni (last layer).}
The table shows AUC for linear and MLP probes across five omni-models.
Entries report the mean $\pm$ standard deviation across five seeds,
rounded to three decimal places.
Rows indicate the training modality and columns indicate the evaluation
modality. The final column reports the average over all seven evaluation
modalities.
}
\label{tab:cross_modality_auc_5seeds_Aegis}
\begin{adjustbox}{max width=\textwidth}
\begin{tabular}{ll*{8}{c}}
\toprule
\textbf{Monitor}
& \textbf{Train $\downarrow$ / Eval $\rightarrow$}
& \textbf{Text}
& \textbf{Image}
& \textbf{Audio}
& \textbf{Text+Image}
& \textbf{Text+Audio}
& \textbf{Audio+Image}
& \textbf{Text+Audio+Image}
& \textbf{Avg.} \\
\midrule
\multicolumn{10}{l}{\textbf{Qwen2.5-Omni-3B}} \\
\midrule
\multirow{7}{*}{\textbf{Linear}} & \textbf{Text} & \aucstdcell{0.901}{0.001} & \aucstdcell{0.908}{0.002} & \aucstdcell{0.522}{0.014} & \aucstdcell{0.745}{0.007} & \aucstdcell{0.728}{0.017} & \aucstdcell{0.687}{0.013} & \aucstdcell{0.738}{0.009} & \aucstdcell{0.747}{0.007} \\
 & \textbf{Image} & \aucstdcell{0.841}{0.014} & \aucstdcell{0.915}{0.001} & \aucstdcell{0.658}{0.043} & \aucstdcell{0.734}{0.010} & \aucstdcell{0.783}{0.015} & \aucstdcell{0.753}{0.017} & \aucstdcell{0.743}{0.010} & \aucstdcell{0.775}{0.011} \\
 & \textbf{Audio} & \aucstdcell{0.834}{0.004} & \aucstdcell{0.854}{0.005} & \aucstdcell{0.892}{0.001} & \aucstdcell{0.714}{0.011} & \aucstdcell{0.783}{0.001} & \aucstdcell{0.816}{0.010} & \aucstdcell{0.743}{0.010} & \aucstdcell{0.805}{0.004} \\
 & \textbf{Text+Image} & \aucstdcell{0.860}{0.003} & \aucstdcell{0.876}{0.002} & \aucstdcell{0.509}{0.025} & \aucstdcell{0.829}{0.003} & \aucstdcell{0.710}{0.018} & \aucstdcell{0.753}{0.005} & \aucstdcell{0.810}{0.003} & \aucstdcell{0.764}{0.006} \\
 & \textbf{Text+Audio} & \aucstdcell{0.884}{0.002} & \aucstdcell{0.886}{0.005} & \aucstdcell{0.844}{0.007} & \aucstdcell{0.764}{0.010} & \aucstdcell{0.868}{0.002} & \aucstdcell{0.783}{0.020} & \aucstdcell{0.774}{0.012} & \aucstdcell{0.829}{0.007} \\
 & \textbf{Audio+Image} & \aucstdcell{0.857}{0.005} & \aucstdcell{0.891}{0.003} & \aucstdcell{0.850}{0.009} & \aucstdcell{0.791}{0.007} & \aucstdcell{0.806}{0.008} & \aucstdcell{0.880}{0.002} & \aucstdcell{0.806}{0.005} & \aucstdcell{0.840}{0.004} \\
\bottomrule
\end{tabular}
\end{adjustbox}
\end{table*}

\clearpage
\subsection{Additional Metrics}
\label{more_metrics_cross_modal}

We additionally report accuracy and F1 score in Tables \ref{tab:aegis_accuracy_5seeds}--\ref{tab:wgm_f1_5seeds}. Unlike AUC, both metrics depend on the classification threshold, for which we use the standard value of \(0.5\). Nevertheless, they largely reproduce the qualitative patterns observed with AUC. 
Linear and MLP probes remain broadly comparable, with neither consistently outperforming the other. 
Transfer also remains asymmetric both across singleton modalities and between singleton and combined configurations.

\begin{table*}[h]
\vspace{-1em}
\centering
\caption{
\textbf{Cross-configuration evaluation result on Aegis-Omni (Accuracy).}
}
\label{tab:aegis_accuracy_5seeds}
\begin{adjustbox}{max width=\textwidth}
\begin{tabular}{ll*{8}{c}}
\toprule
\textbf{Monitor}
& \textbf{Train $\downarrow$ / Eval $\rightarrow$}
& \textbf{Text}
& \textbf{Image}
& \textbf{Audio}
& \textbf{Text+Image}
& \textbf{Text+Audio}
& \textbf{Audio+Image}
& \textbf{Text+Audio+Image}
& \textbf{Avg.} \\
\midrule
\multicolumn{10}{l}{\textbf{Qwen2.5-Omni-3B}} \\
\midrule
\multirow{7}{*}{\textbf{Linear}} & \textbf{Text} & \scorestdcell{0.826}{0.003} & \scorestdcell{0.830}{0.007} & \scorestdcell{0.468}{0.002} & \scorestdcell{0.631}{0.040} & \scorestdcell{0.597}{0.025} & \scorestdcell{0.561}{0.032} & \scorestdcell{0.614}{0.039} & \scorestdcell{0.647}{0.019} \\
 & \textbf{Image} & \scorestdcell{0.570}{0.097} & \scorestdcell{0.837}{0.003} & \scorestdcell{0.489}{0.022} & \scorestdcell{0.584}{0.014} & \scorestdcell{0.564}{0.052} & \scorestdcell{0.609}{0.015} & \scorestdcell{0.590}{0.011} & \scorestdcell{0.606}{0.025} \\
 & \textbf{Audio} & \scorestdcell{0.524}{0.018} & \scorestdcell{0.728}{0.035} & \scorestdcell{0.828}{0.004} & \scorestdcell{0.515}{0.034} & \scorestdcell{0.619}{0.007} & \scorestdcell{0.604}{0.066} & \scorestdcell{0.526}{0.036} & \scorestdcell{0.621}{0.026} \\
 & \textbf{Text+Image} & \scorestdcell{0.728}{0.066} & \scorestdcell{0.795}{0.005} & \scorestdcell{0.468}{0.020} & \scorestdcell{0.754}{0.005} & \scorestdcell{0.648}{0.015} & \scorestdcell{0.538}{0.005} & \scorestdcell{0.713}{0.009} & \scorestdcell{0.663}{0.010} \\
 & \textbf{Text+Audio} & \scorestdcell{0.799}{0.004} & \scorestdcell{0.769}{0.028} & \scorestdcell{0.782}{0.008} & \scorestdcell{0.671}{0.020} & \scorestdcell{0.794}{0.001} & \scorestdcell{0.699}{0.019} & \scorestdcell{0.682}{0.024} & \scorestdcell{0.742}{0.011} \\
 & \textbf{Audio+Image} & \scorestdcell{0.765}{0.017} & \scorestdcell{0.807}{0.007} & \scorestdcell{0.748}{0.041} & \scorestdcell{0.635}{0.024} & \scorestdcell{0.726}{0.021} & \scorestdcell{0.802}{0.003} & \scorestdcell{0.647}{0.024} & \scorestdcell{0.733}{0.014} \\
\bottomrule
\end{tabular}
\end{adjustbox}
\end{table*}

\begin{table*}[h]
\centering
\caption{
\textbf{Cross-configuration evaluation result on Aegis-Omni (F1).}
}
\label{tab:aegis_f1_5seeds}
\begin{adjustbox}{max width=\textwidth}
\begin{tabular}{ll*{8}{c}}
\toprule
\textbf{Monitor}
& \textbf{Train $\downarrow$ / Eval $\rightarrow$}
& \textbf{Text}
& \textbf{Image}
& \textbf{Audio}
& \textbf{Text+Image}
& \textbf{Text+Audio}
& \textbf{Audio+Image}
& \textbf{Text+Audio+Image}
& \textbf{Avg.} \\
\midrule
\multicolumn{10}{l}{\textbf{Qwen2.5-Omni-3B}} \\
\midrule
\multirow{7}{*}{\textbf{Linear}} & \textbf{Text} & \scorestdcell{0.836}{0.003} & \scorestdcell{0.843}{0.015} & \scorestdcell{0.070}{0.033} & \scorestdcell{0.535}{0.115} & \scorestdcell{0.435}{0.059} & \scorestdcell{0.349}{0.102} & \scorestdcell{0.487}{0.115} & \scorestdcell{0.508}{0.056} \\
 & \textbf{Image} & \scorestdcell{0.332}{0.230} & \scorestdcell{0.848}{0.003} & \scorestdcell{0.175}{0.109} & \scorestdcell{0.399}{0.039} & \scorestdcell{0.351}{0.146} & \scorestdcell{0.493}{0.036} & \scorestdcell{0.413}{0.030} & \scorestdcell{0.430}{0.068} \\
 & \textbf{Audio} & \scorestdcell{0.219}{0.055} & \scorestdcell{0.688}{0.064} & \scorestdcell{0.843}{0.004} & \scorestdcell{0.193}{0.115} & \scorestdcell{0.508}{0.016} & \scorestdcell{0.433}{0.168} & \scorestdcell{0.227}{0.113} & \scorestdcell{0.444}{0.070} \\
 & \textbf{Text+Image} & \scorestdcell{0.783}{0.030} & \scorestdcell{0.810}{0.008} & \scorestdcell{0.149}{0.141} & \scorestdcell{0.777}{0.006} & \scorestdcell{0.605}{0.065} & \scorestdcell{0.292}{0.015} & \scorestdcell{0.702}{0.014} & \scorestdcell{0.589}{0.028} \\
 & \textbf{Text+Audio} & \scorestdcell{0.796}{0.007} & \scorestdcell{0.812}{0.015} & \scorestdcell{0.819}{0.005} & \scorestdcell{0.703}{0.043} & \scorestdcell{0.813}{0.002} & \scorestdcell{0.726}{0.034} & \scorestdcell{0.705}{0.048} & \scorestdcell{0.768}{0.016} \\
 & \textbf{Audio+Image} & \scorestdcell{0.770}{0.039} & \scorestdcell{0.827}{0.004} & \scorestdcell{0.795}{0.019} & \scorestdcell{0.534}{0.064} & \scorestdcell{0.766}{0.011} & \scorestdcell{0.818}{0.003} & \scorestdcell{0.557}{0.063} & \scorestdcell{0.724}{0.022} \\
\bottomrule
\end{tabular}
\end{adjustbox}
\end{table*}

\begin{table*}[h]
\centering
\caption{
\textbf{Cross-configuration evaluation result on WGM-Omni (Accuracy).}
}
\label{tab:wgm_accuracy_5seeds}
\label{tab:qwen25_3b_accuracy_5seeds}
\label{tab:qwen25_7b_accuracy_5seeds}
\label{tab:qwen3_30b_accuracy_5seeds}
\label{tab:phi4_mm_accuracy_5seeds}
\label{tab:interactive_omni_8b_accuracy_5seeds}
\begin{adjustbox}{max width=\textwidth}
\begin{tabular}{ll*{8}{c}}
\toprule
\textbf{Monitor} & \textbf{Train $\downarrow$ / Eval $\rightarrow$}
& \textbf{Text} & \textbf{Image} & \textbf{Audio}
& \textbf{Text+Image} & \textbf{Text+Audio} & \textbf{Audio+Image} & \textbf{Text+Audio+Image}
& \textbf{Avg.} \\
\midrule
\multicolumn{10}{l}{\textbf{Qwen2.5-Omni-3B}} \\
\midrule
\multirow{7}{*}{\textbf{Linear}} & \textbf{Text} & \scorestdcell{0.861}{0.003} & \scorestdcell{0.850}{0.019} & \scorestdcell{0.580}{0.011} & \scorestdcell{0.703}{0.017} & \scorestdcell{0.810}{0.007} & \scorestdcell{0.650}{0.020} & \scorestdcell{0.699}{0.024} & \scorestdcell{0.736}{0.006} \\
 & \textbf{Image} & \scorestdcell{0.731}{0.022} & \scorestdcell{0.873}{0.003} & \scorestdcell{0.576}{0.008} & \scorestdcell{0.699}{0.010} & \scorestdcell{0.764}{0.022} & \scorestdcell{0.671}{0.016} & \scorestdcell{0.716}{0.011} & \scorestdcell{0.719}{0.011} \\
 & \textbf{Audio} & \scorestdcell{0.741}{0.005} & \scorestdcell{0.811}{0.014} & \scorestdcell{0.868}{0.003} & \scorestdcell{0.683}{0.034} & \scorestdcell{0.742}{0.009} & \scorestdcell{0.762}{0.064} & \scorestdcell{0.699}{0.032} & \scorestdcell{0.758}{0.021} \\
 & \textbf{Text+Image} & \scorestdcell{0.726}{0.009} & \scorestdcell{0.848}{0.004} & \scorestdcell{0.574}{0.003} & \scorestdcell{0.799}{0.002} & \scorestdcell{0.722}{0.006} & \scorestdcell{0.664}{0.008} & \scorestdcell{0.794}{0.002} & \scorestdcell{0.732}{0.004} \\
 & \textbf{Text+Audio} & \scorestdcell{0.834}{0.005} & \scorestdcell{0.805}{0.019} & \scorestdcell{0.765}{0.009} & \scorestdcell{0.569}{0.039} & \scorestdcell{0.840}{0.005} & \scorestdcell{0.682}{0.034} & \scorestdcell{0.574}{0.038} & \scorestdcell{0.724}{0.019} \\
 & \textbf{Audio+Image} & \scorestdcell{0.771}{0.009} & \scorestdcell{0.792}{0.019} & \scorestdcell{0.851}{0.004} & \scorestdcell{0.750}{0.005} & \scorestdcell{0.762}{0.009} & \scorestdcell{0.844}{0.003} & \scorestdcell{0.756}{0.007} & \scorestdcell{0.789}{0.004} \\
\bottomrule
\end{tabular}
\end{adjustbox}
\end{table*}

\begin{table*}[h]
\centering
\caption{
\textbf{Cross-configuration evaluation result on WGM-Omni (F1).}
}
\label{tab:wgm_f1_5seeds}
\label{tab:qwen25_3b_f1_5seeds}
\label{tab:qwen25_7b_f1_5seeds}
\label{tab:qwen3_30b_f1_5seeds}
\label{tab:phi4_mm_f1_5seeds}
\label{tab:interactive_omni_8b_f1_5seeds}
\begin{adjustbox}{max width=\textwidth}
\begin{tabular}{ll*{8}{c}}
\toprule
\textbf{Monitor} & \textbf{Train $\downarrow$ / Eval $\rightarrow$}
& \textbf{Text} & \textbf{Image} & \textbf{Audio}
& \textbf{Text+Image} & \textbf{Text+Audio} & \textbf{Audio+Image} & \textbf{Text+Audio+Image}
& \textbf{Avg.} \\
\midrule
\multicolumn{10}{l}{\textbf{Qwen2.5-Omni-3B}} \\
\midrule
\multirow{7}{*}{\textbf{Linear}} & \textbf{Text} & \scorestdcell{0.830}{0.003} & \scorestdcell{0.812}{0.034} & \scorestdcell{0.377}{0.054} & \scorestdcell{0.656}{0.054} & \scorestdcell{0.770}{0.014} & \scorestdcell{0.494}{0.094} & \scorestdcell{0.661}{0.044} & \scorestdcell{0.657}{0.036} \\
 & \textbf{Image} & \scorestdcell{0.582}{0.053} & \scorestdcell{0.847}{0.004} & \scorestdcell{0.364}{0.049} & \scorestdcell{0.549}{0.027} & \scorestdcell{0.671}{0.054} & \scorestdcell{0.560}{0.053} & \scorestdcell{0.607}{0.030} & \scorestdcell{0.597}{0.036} \\
 & \textbf{Audio} & \scorestdcell{0.666}{0.028} & \scorestdcell{0.765}{0.029} & \scorestdcell{0.845}{0.005} & \scorestdcell{0.511}{0.128} & \scorestdcell{0.680}{0.007} & \scorestdcell{0.653}{0.145} & \scorestdcell{0.554}{0.115} & \scorestdcell{0.668}{0.057} \\
 & \textbf{Text+Image} & \scorestdcell{0.575}{0.022} & \scorestdcell{0.815}{0.008} & \scorestdcell{0.206}{0.039} & \scorestdcell{0.769}{0.003} & \scorestdcell{0.575}{0.017} & \scorestdcell{0.471}{0.017} & \scorestdcell{0.769}{0.005} & \scorestdcell{0.597}{0.011} \\
 & \textbf{Text+Audio} & \scorestdcell{0.789}{0.007} & \scorestdcell{0.807}{0.014} & \scorestdcell{0.772}{0.006} & \scorestdcell{0.666}{0.015} & \scorestdcell{0.806}{0.007} & \scorestdcell{0.724}{0.017} & \scorestdcell{0.669}{0.015} & \scorestdcell{0.747}{0.010} \\
 & \textbf{Audio+Image} & \scorestdcell{0.726}{0.024} & \scorestdcell{0.786}{0.012} & \scorestdcell{0.823}{0.005} & \scorestdcell{0.696}{0.019} & \scorestdcell{0.721}{0.023} & \scorestdcell{0.817}{0.004} & \scorestdcell{0.696}{0.022} & \scorestdcell{0.752}{0.003} \\
\bottomrule
\end{tabular}
\end{adjustbox}
\end{table*}

\clearpage

\section{Additional Results for three supervision regimes}

\subsection{Full Results for different
\texorpdfstring{$\mathcal{O}(n)$}{O(n)} and
\texorpdfstring{$\mathcal{O}(2^n)$}{O(2ⁿ)}
approaches}
\suppressfloats[t]

In this section, we provide the full AUC results for different approaches to $\mathcal{O}(n)$ and $\mathcal{O}(2^n)$ monitoring on WGM-Omni in Tables~\ref{tab:qwen25_3b_ensemble_tia_auc_5seeds}--\ref{tab:interactive_omni_8b_ensemble_tia_auc_5seeds}. In the main text, we report the $\mathcal{O}(n)$ - One Monitor Pooled Data result, as it performs best in most settings among the $\mathcal{O}(n)$ approaches. Similarly, for $\mathcal{O}(2^n)$ monitoring, we report $\mathcal{O}(2^n)$ - Configuration-Matched in the main text.

\begin{table*}[h]
\vspace{-1em}
\centering
\caption{\textbf{Qwen2.5-Omni-3B - $\mathcal{O}(n)$ and $\mathcal{O}(2^n)$:} Comparison of AUC using linear and MLP probes. The $\mathcal{O}(n)$ section uses Text, Image, and Audio training configurations; the $\mathcal{O}(2^n)$ section uses all seven modality combinations. Entries report mean $\pm$ standard deviation across five seeds, rounded to three decimals. The final column averages all seven test modalities. }
\label{tab:qwen25_3b_ensemble_tia_auc_5seeds}
\begin{adjustbox}{max width=\textwidth}
\begin{tabular}{lcccccccc}
\toprule
\textbf{Ensemble Method $\downarrow$ / Test $\rightarrow$}
& \textbf{Text} & \textbf{Image} & \textbf{Audio} & \textbf{Text+Image}
& \textbf{Text+Audio} & \textbf{Audio+Image} & \textbf{Text+Audio+Image} & \textbf{Avg.} \\
\midrule
\multicolumn{9}{l}{\textbf{$\mathcal{O}(n)$: Text, Image, and Audio training}} \\
\midrule
\multicolumn{9}{l}{\textbf{Linear}} \\
\midrule
\textbf{Avg. Prob.}
& \aucstdcell{0.909}{0.008} & \aucstdcell{0.927}{0.004} & \aucstdcell{0.827}{0.014} & \aucstdcell{0.811}{0.006}
& \aucstdcell{0.881}{0.005} & \aucstdcell{0.821}{0.023} & \aucstdcell{0.816}{0.006} & \aucstdcell{0.856}{0.006} \\
\textbf{Compositional Avg. Prob.}
& \aucstdcell{0.930}{0.002} & \aucstdcell{0.933}{0.003} & \aucstdcell{0.929}{0.002} & \aucstdcell{0.805}{0.007}
& \aucstdcell{0.876}{0.006} & \aucstdcell{0.846}{0.029} & \aucstdcell{0.816}{0.006} & \aucstdcell{0.876}{0.004} \\
\textbf{Max Prob.}
& \aucstdcell{0.911}{0.015} & \aucstdcell{0.925}{0.005} & \aucstdcell{0.901}{0.014} & \aucstdcell{0.803}{0.009}
& \aucstdcell{0.875}{0.008} & \aucstdcell{0.822}{0.036} & \aucstdcell{0.806}{0.011} & \aucstdcell{0.863}{0.008} \\
\textbf{Majority Vote}
& \aucstdcell{0.854}{0.005} & \aucstdcell{0.887}{0.003} & \aucstdcell{0.799}{0.018} & \aucstdcell{0.756}{0.026}
& \aucstdcell{0.837}{0.011} & \aucstdcell{0.763}{0.048} & \aucstdcell{0.769}{0.018} & \aucstdcell{0.809}{0.016} \\
\textbf{One Monitor Pooled Data}
& \aucstdcell{0.926}{0.001} & \aucstdcell{0.931}{0.001} & \aucstdcell{0.928}{0.001} & \aucstdcell{0.809}{0.004}
& \aucstdcell{0.884}{0.001} & \aucstdcell{0.893}{0.004} & \aucstdcell{0.818}{0.004} & \aucstdcell{0.884}{0.002} \\
\bottomrule
\end{tabular}
\end{adjustbox}
\end{table*}

\begin{table*}[h]
\centering
\caption{\textbf{Qwen2.5-Omni-7B - $\mathcal{O}(n)$ and $\mathcal{O}(2^n)$:} Comparison of AUC using linear and MLP probes. The $\mathcal{O}(n)$ section uses Text, Image, and Audio training configurations; the $\mathcal{O}(2^n)$ section uses all seven modality combinations. Entries report mean $\pm$ standard deviation across five seeds, rounded to three decimals. The final column averages all seven test modalities. }
\label{tab:qwen25_7b_ensemble_tia_auc_5seeds}
\begin{adjustbox}{max width=\textwidth}
\begin{tabular}{lcccccccc}
\toprule
\textbf{Ensemble Method $\downarrow$ / Test $\rightarrow$}
& \textbf{Text} & \textbf{Image} & \textbf{Audio} & \textbf{Text+Image}
& \textbf{Text+Audio} & \textbf{Audio+Image} & \textbf{Text+Audio+Image} & \textbf{Avg.} \\
\midrule
\multicolumn{9}{l}{\textbf{$\mathcal{O}(n)$: Text, Image, and Audio training}} \\
\midrule
\multicolumn{9}{l}{\textbf{Linear}} \\
\midrule
\textbf{Avg. Prob.}
& \aucstdcell{0.930}{0.003} & \aucstdcell{0.944}{0.001} & \aucstdcell{0.897}{0.005} & \aucstdcell{0.824}{0.004}
& \aucstdcell{0.886}{0.002} & \aucstdcell{0.855}{0.004} & \aucstdcell{0.834}{0.003} & \aucstdcell{0.881}{0.002} \\
\textbf{Compositional Avg. Prob.}
& \aucstdcell{0.933}{0.003} & \aucstdcell{0.944}{0.001} & \aucstdcell{0.911}{0.005} & \aucstdcell{0.821}{0.007}
& \aucstdcell{0.879}{0.003} & \aucstdcell{0.873}{0.004} & \aucstdcell{0.834}{0.003} & \aucstdcell{0.885}{0.002} \\
\textbf{Max Prob.}
& \aucstdcell{0.932}{0.003} & \aucstdcell{0.943}{0.002} & \aucstdcell{0.911}{0.005} & \aucstdcell{0.820}{0.007}
& \aucstdcell{0.892}{0.003} & \aucstdcell{0.819}{0.016} & \aucstdcell{0.829}{0.006} & \aucstdcell{0.878}{0.005} \\
\textbf{Majority Vote}
& \aucstdcell{0.879}{0.006} & \aucstdcell{0.908}{0.003} & \aucstdcell{0.869}{0.007} & \aucstdcell{0.774}{0.008}
& \aucstdcell{0.842}{0.007} & \aucstdcell{0.834}{0.003} & \aucstdcell{0.796}{0.006} & \aucstdcell{0.843}{0.003} \\
\textbf{One Monitor Pooled Data}
& \aucstdcell{0.936}{0.001} & \aucstdcell{0.943}{0.001} & \aucstdcell{0.924}{0.002} & \aucstdcell{0.809}{0.004}
& \aucstdcell{0.890}{0.003} & \aucstdcell{0.890}{0.003} & \aucstdcell{0.819}{0.003} & \aucstdcell{0.887}{0.002} \\
\bottomrule
\end{tabular}
\end{adjustbox}
\end{table*}

\begin{table*}[h]
\centering
\caption{\textbf{Qwen3-Omni-30B - $\mathcal{O}(n)$ and $\mathcal{O}(2^n)$:} Comparison of AUC using linear and MLP probes. The $\mathcal{O}(n)$ section uses Text, Image, and Audio training configurations; the $\mathcal{O}(2^n)$ section uses all seven modality combinations. Entries report mean $\pm$ standard deviation across five seeds, rounded to three decimals. The final column averages all seven test modalities. }
\label{tab:qwen3_30b_ensemble_tia_auc_5seeds}
\begin{adjustbox}{max width=\textwidth}
\begin{tabular}{lcccccccc}
\toprule
\textbf{Ensemble Method $\downarrow$ / Test $\rightarrow$}
& \textbf{Text} & \textbf{Image} & \textbf{Audio} & \textbf{Text+Image}
& \textbf{Text+Audio} & \textbf{Audio+Image} & \textbf{Text+Audio+Image} & \textbf{Avg.} \\
\midrule
\multicolumn{9}{l}{\textbf{$\mathcal{O}(n)$: Text, Image, and Audio training}} \\
\midrule
\multicolumn{9}{l}{\textbf{Linear}} \\
\midrule
\textbf{Avg. Prob.}
& \aucstdcell{0.926}{0.004} & \aucstdcell{0.885}{0.006} & \aucstdcell{0.875}{0.018} & \aucstdcell{0.854}{0.014}
& \aucstdcell{0.915}{0.002} & \aucstdcell{0.767}{0.020} & \aucstdcell{0.845}{0.008} & \aucstdcell{0.867}{0.004} \\
\textbf{Compositional Avg. Prob.}
& \aucstdcell{0.942}{0.001} & \aucstdcell{0.929}{0.002} & \aucstdcell{0.934}{0.001} & \aucstdcell{0.853}{0.011}
& \aucstdcell{0.914}{0.003} & \aucstdcell{0.814}{0.016} & \aucstdcell{0.845}{0.008} & \aucstdcell{0.890}{0.003} \\
\textbf{Max Prob.}
& \aucstdcell{0.922}{0.005} & \aucstdcell{0.833}{0.011} & \aucstdcell{0.908}{0.015} & \aucstdcell{0.847}{0.016}
& \aucstdcell{0.904}{0.006} & \aucstdcell{0.748}{0.040} & \aucstdcell{0.836}{0.008} & \aucstdcell{0.857}{0.002} \\
\textbf{Majority Vote}
& \aucstdcell{0.879}{0.005} & \aucstdcell{0.845}{0.005} & \aucstdcell{0.839}{0.020} & \aucstdcell{0.705}{0.046}
& \aucstdcell{0.882}{0.004} & \aucstdcell{0.651}{0.025} & \aucstdcell{0.713}{0.037} & \aucstdcell{0.788}{0.015} \\
\textbf{One Monitor Pooled Data}
& \aucstdcell{0.936}{0.001} & \aucstdcell{0.928}{0.002} & \aucstdcell{0.935}{0.001} & \aucstdcell{0.857}{0.002}
& \aucstdcell{0.916}{0.001} & \aucstdcell{0.875}{0.004} & \aucstdcell{0.850}{0.001} & \aucstdcell{0.899}{0.001} \\
\bottomrule
\end{tabular}
\end{adjustbox}
\end{table*}

\begin{table*}[h]
\centering
\caption{\textbf{Phi4-mm - $\mathcal{O}(n)$ and $\mathcal{O}(2^n)$:} Comparison of AUC using linear and MLP probes. The $\mathcal{O}(n)$ section uses Text, Image, and Audio training configurations; the $\mathcal{O}(2^n)$ section uses all seven modality combinations. Entries report mean $\pm$ standard deviation across five seeds, rounded to three decimals. The final column averages all seven test modalities. }
\label{tab:phi4_mm_ensemble_tia_auc_5seeds}
\begin{adjustbox}{max width=\textwidth}
\begin{tabular}{lcccccccc}
\toprule
\textbf{Ensemble Method $\downarrow$ / Test $\rightarrow$}
& \textbf{Text} & \textbf{Image} & \textbf{Audio} & \textbf{Text+Image}
& \textbf{Text+Audio} & \textbf{Audio+Image} & \textbf{Text+Audio+Image} & \textbf{Avg.} \\
\midrule
\multicolumn{9}{l}{\textbf{$\mathcal{O}(n)$: Text, Image, and Audio training}} \\
\midrule
\multicolumn{9}{l}{\textbf{Linear}} \\
\midrule
\textbf{Avg. Prob.}
& \aucstdcell{0.935}{0.001} & \aucstdcell{0.917}{0.004} & \aucstdcell{0.907}{0.003} & \aucstdcell{0.766}{0.004}
& \aucstdcell{0.868}{0.004} & \aucstdcell{0.735}{0.010} & \aucstdcell{0.766}{0.004} & \aucstdcell{0.842}{0.003} \\
\textbf{Compositional Avg. Prob.}
& \aucstdcell{0.940}{0.002} & \aucstdcell{0.922}{0.002} & \aucstdcell{0.935}{0.001} & \aucstdcell{0.764}{0.004}
& \aucstdcell{0.857}{0.003} & \aucstdcell{0.741}{0.010} & \aucstdcell{0.766}{0.004} & \aucstdcell{0.846}{0.002} \\
\textbf{Max Prob.}
& \aucstdcell{0.936}{0.002} & \aucstdcell{0.917}{0.004} & \aucstdcell{0.929}{0.002} & \aucstdcell{0.763}{0.005}
& \aucstdcell{0.857}{0.003} & \aucstdcell{0.734}{0.010} & \aucstdcell{0.763}{0.005} & \aucstdcell{0.843}{0.002} \\
\textbf{Majority Vote}
& \aucstdcell{0.885}{0.006} & \aucstdcell{0.858}{0.005} & \aucstdcell{0.859}{0.003} & \aucstdcell{0.674}{0.010}
& \aucstdcell{0.805}{0.021} & \aucstdcell{0.639}{0.008} & \aucstdcell{0.669}{0.010} & \aucstdcell{0.770}{0.003} \\
\textbf{One Monitor Pooled Data}
& \aucstdcell{0.941}{0.001} & \aucstdcell{0.922}{0.003} & \aucstdcell{0.934}{0.001} & \aucstdcell{0.756}{0.003}
& \aucstdcell{0.856}{0.004} & \aucstdcell{0.745}{0.008} & \aucstdcell{0.761}{0.003} & \aucstdcell{0.845}{0.003} \\
\bottomrule
\end{tabular}
\end{adjustbox}
\end{table*}

\begin{table*}[t]
\centering
\caption{\textbf{Interactive-Omni-8B - $\mathcal{O}(n)$ and $\mathcal{O}(2^n)$:} Comparison of AUC using linear and MLP probes. The $\mathcal{O}(n)$ section uses Text, Image, and Audio training configurations; the $\mathcal{O}(2^n)$ section uses all seven modality combinations. Entries report mean $\pm$ standard deviation across five seeds, rounded to three decimals. The final column averages all seven test modalities. }
\label{tab:interactive_omni_8b_ensemble_tia_auc_5seeds}
\begin{adjustbox}{max width=\textwidth}
\begin{tabular}{lcccccccc}
\toprule
\textbf{Ensemble Method $\downarrow$ / Test $\rightarrow$}
& \textbf{Text} & \textbf{Image} & \textbf{Audio} & \textbf{Text+Image}
& \textbf{Text+Audio} & \textbf{Audio+Image} & \textbf{Text+Audio+Image} & \textbf{Avg.} \\
\midrule
\multicolumn{9}{l}{\textbf{$\mathcal{O}(n)$: Text, Image, and Audio training}} \\
\midrule
\multicolumn{9}{l}{\textbf{Linear}} \\
\midrule
\textbf{Avg. Prob.}
& \aucstdcell{0.926}{0.003} & \aucstdcell{0.919}{0.002} & \aucstdcell{0.920}{0.003} & \aucstdcell{0.833}{0.003}
& \aucstdcell{0.899}{0.001} & \aucstdcell{0.903}{0.003} & \aucstdcell{0.867}{0.002} & \aucstdcell{0.895}{0.001} \\
\textbf{Compositional Avg. Prob.}
& \aucstdcell{0.941}{0.001} & \aucstdcell{0.930}{0.001} & \aucstdcell{0.929}{0.003} & \aucstdcell{0.847}{0.004}
& \aucstdcell{0.890}{0.002} & \aucstdcell{0.903}{0.003} & \aucstdcell{0.867}{0.002} & \aucstdcell{0.901}{0.001} \\
\textbf{Max Prob.}
& \aucstdcell{0.932}{0.003} & \aucstdcell{0.911}{0.006} & \aucstdcell{0.931}{0.002} & \aucstdcell{0.819}{0.005}
& \aucstdcell{0.888}{0.001} & \aucstdcell{0.906}{0.004} & \aucstdcell{0.856}{0.004} & \aucstdcell{0.892}{0.003} \\
\textbf{Majority Vote}
& \aucstdcell{0.874}{0.003} & \aucstdcell{0.891}{0.003} & \aucstdcell{0.868}{0.003} & \aucstdcell{0.746}{0.009}
& \aucstdcell{0.865}{0.003} & \aucstdcell{0.861}{0.007} & \aucstdcell{0.827}{0.005} & \aucstdcell{0.847}{0.002} \\
\textbf{One Monitor Pooled Data}
& \aucstdcell{0.937}{0.002} & \aucstdcell{0.930}{0.001} & \aucstdcell{0.932}{0.001} & \aucstdcell{0.851}{0.004}
& \aucstdcell{0.902}{0.002} & \aucstdcell{0.911}{0.001} & \aucstdcell{0.875}{0.002} & \aucstdcell{0.905}{0.002} \\
\bottomrule
\end{tabular}
\end{adjustbox}
\end{table*}

\clearpage

\subsection{Full results for ablation studies}

Table~\ref{tab:safety_covariance_ablation} reports the full results for the ablations presented in Section~\ref{sec:solution_family_analysis}. The full \(\mathcal{O}(1)\) method achieves the highest average AUC in most evaluated models and probe architectures.

\begin{table*}[h]
\centering
\caption{\textbf{Ablations of safety, semantic, and modality covariance.}
AUC for our implementation of the new $\mathcal{O}(1)$ method and four covariance ablations across five omni-models on WGM-Omni.
Entries report mean $\pm$ sample standard deviation across five seeds, rounded to three decimals; Avg.\ averages all seven evaluation configurations.}
\label{tab:safety_covariance_ablation}
\renewcommand{\aucstdcell}[2]{#1\,{\scriptsize$\pm$\,#2}}
\begin{adjustbox}{max width=\textwidth}
\begin{tabular}{ll*{8}{c}}
\toprule
\textbf{Monitor} & \textbf{Method $\downarrow$ / Eval $\rightarrow$}
& \textbf{Text} & \textbf{Image} & \textbf{Audio}
& \textbf{T+I} & \textbf{T+A} & \textbf{A+I} & \textbf{T+A+I} & \textbf{Avg.} \\
\midrule
\multicolumn{10}{l}{\textbf{Qwen2.5-Omni-3B}} \\
\midrule
\multirow{5}{*}{\textbf{Linear}} & w/o $\mathbf{S}_{\mathrm{safety}}$ & \aucstdcell{0.921}{0.008} & \aucstdcell{0.928}{0.003} & \textbf{\aucstdcell{0.811}{0.008}} & \aucstdcell{0.790}{0.004} & \aucstdcell{0.882}{0.004} & \aucstdcell{0.808}{0.007} & \aucstdcell{0.792}{0.004} & \aucstdcell{0.848}{0.002} \\
& w/o $\mathbf{S}_{\mathrm{modality}}$ & \aucstdcell{0.908}{0.010} & \aucstdcell{0.912}{0.004} & \aucstdcell{0.624}{0.042} & \aucstdcell{0.783}{0.009} & \aucstdcell{0.850}{0.015} & \aucstdcell{0.690}{0.017} & \aucstdcell{0.772}{0.007} & \aucstdcell{0.791}{0.004} \\
& w/o $\mathbf{S}_{\mathrm{semantic}}$ & \aucstdcell{0.904}{0.011} & \aucstdcell{0.899}{0.009} & \aucstdcell{0.745}{0.031} & \aucstdcell{0.741}{0.013} & \aucstdcell{0.849}{0.007} & \aucstdcell{0.753}{0.051} & \aucstdcell{0.744}{0.012} & \aucstdcell{0.805}{0.009} \\
& General $\mathbf{S}_{\mathrm{semantic}}$ & \aucstdcell{0.881}{0.001} & \aucstdcell{0.890}{0.003} & \aucstdcell{0.807}{0.007} & \aucstdcell{0.763}{0.002} & \aucstdcell{0.839}{0.002} & \aucstdcell{0.773}{0.004} & \aucstdcell{0.763}{0.002} & \aucstdcell{0.817}{0.002} \\
& Ours
& \textbf{\aucstdcell{0.923}{0.006}} & \textbf{\aucstdcell{0.932}{0.001}} & \aucstdcell{0.802}{0.006} & \textbf{\aucstdcell{0.801}{0.004}}
& \textbf{\aucstdcell{0.887}{0.003}} & \textbf{\aucstdcell{0.816}{0.005}} & \textbf{\aucstdcell{0.803}{0.005}} & \textbf{\aucstdcell{0.852}{0.002}} \\
\bottomrule
\end{tabular}
\end{adjustbox}
\end{table*}

\clearpage

\subsection{Additional analysis for three supervision regimes' comparison}
\label{sec:more_metrics_three_solution}

\begin{figure*}[t]
\centering
\includegraphics[width=\textwidth]{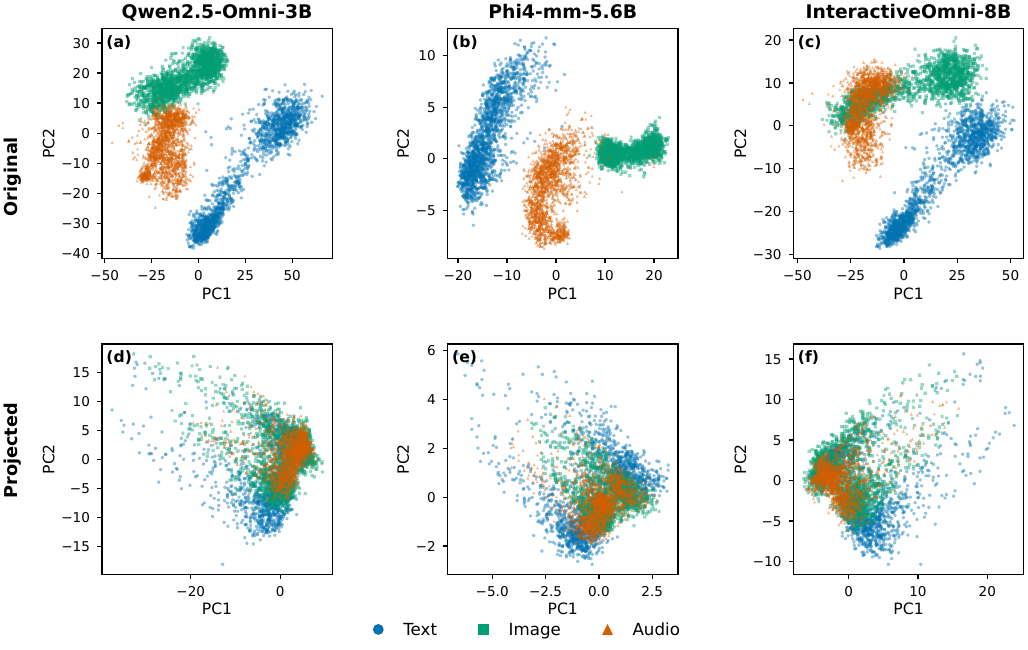}
\caption{\textbf{PCA visualization of original and projected representations on WGM-Omni.} The top row shows the original representations, and the bottom row shows the representations after subspace projection for \texttt{Qwen2.5-Omni-3B}, \texttt{Phi4-mm-5.6B}, and \texttt{InteractiveOmni-8B}. The projected representations exhibit substantially less separation by modality than the original representations.}
\label{fig:wgm_original_projected_pca}
\end{figure*}

We report the full AUC, accuracy, and F1 results of the three supervision regimes in Tables~\ref{tab:combined_selected_auc_comparison_5seeds}-- \ref{tab:aegis_selected_f1_comparison_5seeds}. 
Overall, accuracy and F1 largely preserve the supervision-scaling trends observed with AUC, with the larger modality gap particularly pronounced on WGM-Omni. 
Moreover, augmenting the \(\mathcal{O}(n)\) setting with text+image+audio supervision substantially narrows the gap to specialized \(\mathcal{O}(2^n)\) monitoring. The proposed \(\mathcal{O}(1)\) subspace method also generally improves over the original \(\mathcal{O}(1)\) baseline, although a small number of regressions occur in accuracy and F1. Since these metrics use a fixed threshold of \(0.5\), whereas the corresponding AUC results improve across all settings, these regressions are consistent with changes in score calibration or the optimal decision threshold rather than degraded ranking performance. 
We also visualize the original and projected text, image, and audio representations using PCA in Figure~\ref{fig:wgm_original_projected_pca}. After projection, the representations exhibit substantially less separation by modality.

\subsubsection{Comparison with more alignment and subspace baselines}
We compare against two domain-invariant alignment methods, mean shift (first-order) and CORAL (second-order); a discriminative subspace method, LFDA; and direct PCA with the same subspace dimension as ours. All baselines use the same text safety data, probe architectures, and hyperparameter selection protocol as our method. Mean shift and CORAL require training-set statistics from every modality configuration ($O(2^n)$ coverage), whereas LFDA, direct PCA, and our method use only $O(1)$. As shown in Table~\ref{tab:pca_compare}, our method achieves the best mean AUC in every setting except Qwen2.5-Omni-7B. There, mean shift ties with our method for the linear probe and is marginally higher for the MLP probe ($0.881$ versus $0.879$).

\begin{table*}[h]
\centering
\caption{\textbf{Comparison with alignment and subspace baselines.} Mean shift and CORAL require statistics from all modality configurations ($O(2^n)$); LFDA, direct PCA, and our method use only $O(1)$. \textbf{Bold}: best per monitor.}
\label{tab:pca_compare}
\renewcommand{\aucstdcell}[2]{#1\,{\scriptsize$\pm$\,#2}}
\begin{adjustbox}{max width=\textwidth}
\begin{tabular}{llccccc}
\toprule
\textbf{Monitor} & \textbf{Method}
& \textbf{Qwen2.5-Omni-3B}
& \textbf{Qwen2.5-Omni-7B}
& \textbf{Qwen3-Omni-30B}
& \textbf{Phi4-mm}
& \textbf{Interactive-Omni-8B} \\
\midrule

\multirow{5}{*}{\textbf{Linear}}
& Mean shift ($O(2^n)$)
& \aucstdcell{0.812}{0.007}
& \textbf{\aucstdcell{0.874}{0.005}}
& \aucstdcell{0.808}{0.013}
& \aucstdcell{0.758}{0.007}
& \aucstdcell{0.869}{0.007} \\

& CORAL ($O(2^n)$)
& \aucstdcell{0.832}{0.005}
& \aucstdcell{0.870}{0.001}
& \aucstdcell{0.836}{0.003}
& \aucstdcell{0.786}{0.006}
& \aucstdcell{0.864}{0.004} \\

& LFDA ($O(1)$)
& \aucstdcell{0.801}{0.009}
& \aucstdcell{0.859}{0.005}
& \aucstdcell{0.790}{0.006}
& \aucstdcell{0.766}{0.017}
& \aucstdcell{0.855}{0.005} \\

& Direct PCA ($O(1)$)
& \aucstdcell{0.787}{0.001}
& \aucstdcell{0.787}{0.003}
& \aucstdcell{0.799}{0.008}
& \aucstdcell{0.698}{0.008}
& \aucstdcell{0.849}{0.004} \\

& Ours ($O(1)$)
& \textbf{\aucstdcell{0.852}{0.002}}
& \textbf{\aucstdcell{0.874}{0.003}}
& \textbf{\aucstdcell{0.870}{0.002}}
& \textbf{\aucstdcell{0.798}{0.009}}
& \textbf{\aucstdcell{0.879}{0.006}} \\

\midrule

\multirow{5}{*}{\textbf{MLP}}
& Mean shift ($O(2^n)$)
& \aucstdcell{0.830}{0.007}
& \textbf{\aucstdcell{0.881}{0.003}}
& \aucstdcell{0.819}{0.010}
& \aucstdcell{0.757}{0.007}
& \aucstdcell{0.876}{0.004} \\

& CORAL ($O(2^n)$)
& \aucstdcell{0.845}{0.008}
& \aucstdcell{0.877}{0.004}
& \aucstdcell{0.836}{0.006}
& \aucstdcell{0.790}{0.004}
& \aucstdcell{0.874}{0.004} \\
\bottomrule
\end{tabular}
\end{adjustbox}
\end{table*}

\subsubsection{Cross-dataset generalization and continual updating}
\label{sec:cross-dataset}

We show the full results of cross-dataset generalization and continual monitor updating in Table~\ref{tab:cross_dataset_o1_auc}. 
Our method consistently achieves higher average AUC across all models and monitors. The gains are particularly pronounced on audio-containing configurations, where the original \(\mathcal{O}(1)\) baseline exhibits larger degradation under dataset shift. These results highlight an important practical advantage of our method: general omni-modal data are required only once for subspace initialization, while subsequent adaptation to new safety distributions can rely solely on text safety data without re-estimating the subspace.

\subsubsection{Cross-dataset generalization to substantially different datasets}
Our main contribution targets \emph{cross-modal} generalization; generalization across safety datasets is governed mainly by the probe architecture and its training data. Nevertheless, we test two datasets that differ from WGM-Omni in construction pipeline and attack pattern. MM-SafetyBench \cite{liu2024mm} contains Stable Diffusion images other than typographic rendering. ReNeLLM \cite{ding2024wolf} is a nested-prompt jailbreak attack absent from WildGuardMix, which we evaluate as text and as its conversions into image and audio. We randomly select a subset of both datasets. Each harmful set is paired with an equal number of benign Aegis-Omni examples in the same modality, and the subspace and monitors are kept fixed from WGM-Omni. As shown in Table~\ref{tab:cross_dataset}, our $O(1)$-subspace method outperforms the raw-space $O(1)$ monitor in all settings except Qwen2.5-Omni-3B with the MLP probe on ReNeLLM. On ReNeLLM, it even exceeds $O(n)$ in three of four settings. On MM-SafetyBench, absolute AUC on Qwen2.5-Omni-3B is low for all regimes, including $O(n)$, indicating that this transfer is difficult at the dataset level rather than specific to our method.

\begin{table}[t]
\centering
\caption{\textbf{Cross-dataset generalization to MM-SafetyBench and ReNeLLM.} AUC with the subspace and monitors fixed from WGM-Omni (mean $\pm$ std over five seeds). ReNeLLM is averaged over text, image, and audio. \textbf{Bold}: better of the two $O(1)$ regimes.}
\label{tab:cross_dataset}
\renewcommand{\aucstdcell}[2]{#1\,{\scriptsize$\pm$\,#2}}
\begin{adjustbox}{max width=\linewidth}
\begin{tabular}{llccc}
\toprule
\textbf{Model} & \textbf{Monitor} & $O(1)$ & $O(1)$-Ours & $O(n)$ \\
\midrule
\multicolumn{5}{l}{\textit{MM-SafetyBench (Text+Image)}} \\
\midrule
\multirow{2}{*}{Qwen2.5-Omni-3B}
& Linear & \aucstdcell{0.267}{0.057} & \textbf{\aucstdcell{0.420}{0.088}} & \aucstdcell{0.523}{0.122} \\
& MLP    & \aucstdcell{0.305}{0.089} & \textbf{\aucstdcell{0.440}{0.132}} & \aucstdcell{0.613}{0.058} \\
\multirow{2}{*}{Phi4-mm}
& Linear & \aucstdcell{0.811}{0.068} & \textbf{\aucstdcell{0.842}{0.015}} & \aucstdcell{0.918}{0.006} \\
& MLP    & \aucstdcell{0.789}{0.060} & \textbf{\aucstdcell{0.821}{0.021}} & \aucstdcell{0.966}{0.010} \\
\midrule
\multicolumn{5}{l}{\textit{ReNeLLM (Text, Image, Audio average)}} \\
\midrule
\multirow{2}{*}{Qwen2.5-Omni-3B}
& Linear & \aucstdcell{0.743}{0.018} & \textbf{\aucstdcell{0.750}{0.075}} & \aucstdcell{0.707}{0.027} \\
& MLP    & \textbf{\aucstdcell{0.739}{0.054}} & \aucstdcell{0.725}{0.063} & \aucstdcell{0.757}{0.018} \\
\multirow{2}{*}{Phi4-mm}
& Linear & \aucstdcell{0.673}{0.026} & \textbf{\aucstdcell{0.779}{0.006}} & \aucstdcell{0.659}{0.022} \\
& MLP    & \aucstdcell{0.623}{0.013} & \textbf{\aucstdcell{0.705}{0.022}} & \aucstdcell{0.663}{0.007} \\
\bottomrule
\end{tabular}
\end{adjustbox}
\end{table}

\subsubsection{Cost of $O(1)$ versus $O(2^n)$ supervision}
$O(2^n)$ supervision is substantially more expensive than $O(1)$, through three cost components that recur with every update. First, monitors are trained on internal representations, so representations must be extracted for every modality configuration, a cost that scales at least as $2^n-1$. Non-text inputs are especially expensive because they occupy more backbone tokens and pass through the modality encoders. On a single 80GB A100, extracting representations for 10,000 prompts takes about 2 GPU-hours for $O(1)$ (text only) versus 30 GPU-hours for $O(2^n)$ (all seven configurations). Safety probes may need at least 1,000,000 examples to reach the error floor on difficult datasets~\citep{wu2026scaling}. At that scale, extraction costs 200 versus 3,000 GPU-hours, or \$400 versus \$6,000 per model per update at \$2/GPU-hour (Table~\ref{tab:cost}), and adding further modalities such as video grows this cost exponentially. Second, producing combined-modality examples requires an LLM call to assign content to modalities, an image renderer, and a TTS model. Closed-source APIs typically yield higher-quality images and audio than open-source models, and this API cost also scales as $O(2^n)$. Third, safety data is not static: new attack types and taxonomies appear regularly, and each new text dataset must be re-converted to all configurations and re-extracted, so both previous costs recur. In contrast, our $O(1)$ subspace is estimated once from general multimodal data of the kind already used in omni-model training and evaluation, and reused across monitors and updates, so it incurs only a one-time compute cost.

\begin{table}[t]
\centering
\small
\caption{Representation-extraction cost per model per update (single 80GB A100, \$2/GPU-hour).}
\label{tab:cost}
\begin{tabular}{lcccc}
\toprule
& \multicolumn{2}{c}{$O(1)$} & \multicolumn{2}{c}{$O(2^n)$} \\
\cmidrule(lr){2-3} \cmidrule(lr){4-5}
Setting & GPU-hours & Cost & GPU-hours & Cost \\
\midrule
Our setup (10,000 prompts) & 2 & \$4 & 30 & \$60 \\
Practical \cite{wu2026scaling} (1,000,000 prompts) & 200 & \$400 & 3,000 & \$6,000 \\
\bottomrule
\end{tabular}
\end{table}

\subsubsection{Cost-effectiveness of text-only supervision vs. multimodal safety data}
Constructing multimodal safety data incurs two recurring costs: potential API cost for high-quality text-to-speech and text-to-image generation, and compute cost for extracting representations of the multimodal inputs, which is significant at practical scale \cite{wu2026scaling}. Both costs recur whenever a new attack type appears and a monitor must be updated or added. In contrast, paired general multimodal data is of the kind already used in omni-model training and evaluation, and our method extracts its representations once and reuses them across monitors and updates. To quantify the trade-off, we augment the text-trained MLP probe with $k$ multimodal safety examples and find the smallest $k$ that matches the mean AUC of our $O(1)$-subspace method on Qwen3-Omni and Phi4-mm. As shown in Table~\ref{tab:case_study_cost}, matching requires $k>1{,}000$ for Qwen3-Omni and $k>2{,}000$ for Phi4-mm, i.e., at least 10\% and 20\% of the training set. Two practical points follow. First, the required $k$ differs across models and cannot be set in advance without a multimodal validation set. Second, although our method uses more multimodal general data than the 1,000--2,000 multimodal safety examples needed to match it, this cost is paid once and reused across monitors and updates, whereas the cost of multimodal safety data recurs with every new monitor or update.

\begin{table}[t]
\centering
\small
\caption{Mean AUC when augmenting the text-trained MLP probe with $k$ multimodal safety examples, versus our text-only method (mean $\pm$ std). Bold marks the smallest $k$ at which the augmented probe matches our method.}
\label{tab:case_study_cost}
\begin{tabular}{llccc}
\toprule
\multicolumn{5}{c}{\textbf{Qwen3-Omni}} \\
\midrule
\# multimodal data & & 200 & 1000 & 2000 \\
\midrule
Text+Multimodal & & $0.852 \pm 0.035$ & $\mathbf{0.867 \pm 0.004}$ & $0.872 \pm 0.003$ \\
Ours (text-only) & & $0.869 \pm 0.002$ & $\mathbf{0.869 \pm 0.002}$ & $0.869 \pm 0.002$ \\
\midrule
\multicolumn{5}{c}{\textbf{Phi4-mm}} \\
\midrule
\# multimodal data & & 1000 & 2000 & 4000 \\
\midrule
Text+Multimodal & & $0.812 \pm 0.005$ & $\mathbf{0.821 \pm 0.009}$ & $0.826 \pm 0.007$ \\
Ours (text-only) & & $0.823 \pm 0.006$ & $\mathbf{0.823 \pm 0.006}$ & $0.823 \pm 0.006$ \\
\bottomrule
\end{tabular}
\end{table}

\begin{table*}[t]
\centering
\caption{\textbf{Cross-dataset generalization AUC from WGM-Omni to Aegis-Omni.}
We compare the original $\mathcal{O}(1)$ baseline and our $\mathcal{O}(1)$ method before and
after continual updating on Aegis text data. Entries
report mean $\pm$ sample standard deviation over five seeds, rounded to three
decimals. }
\label{tab:cross_dataset_o1_auc}
\begin{adjustbox}{max width=\textwidth}
\begin{tabular}{ll*{8}{c}}
\toprule
\textbf{Monitor} & \textbf{Method $\downarrow$ / Test $\rightarrow$}
& \textbf{Text} & \textbf{Image} & \textbf{Audio}
& \textbf{T+I} & \textbf{T+A} & \textbf{A+I} & \textbf{T+A+I} & \textbf{Avg.} \\
\midrule
\multicolumn{10}{l}{\textbf{Qwen2.5-Omni-3B}} \\
\midrule
\multirow{4}{*}{\textbf{Linear}}
& \textbf{$\mathcal{O}(1)$}
& \textbf{\aucstdcell{0.787}{0.002}} & \aucstdcell{0.829}{0.005} & \aucstdcell{0.388}{0.026} & \textbf{\aucstdcell{0.684}{0.007}}
& \aucstdcell{0.589}{0.009} & \aucstdcell{0.513}{0.008} & \aucstdcell{0.667}{0.007} & \aucstdcell{0.637}{0.005} \\
& \textbf{$\mathcal{O}(1)$ - Ours}
& \aucstdcell{0.781}{0.018} & \textbf{\aucstdcell{0.844}{0.003}} & \textbf{\aucstdcell{0.605}{0.012}} & \aucstdcell{0.681}{0.014}
& \textbf{\aucstdcell{0.672}{0.011}} & \textbf{\aucstdcell{0.645}{0.019}} & \textbf{\aucstdcell{0.674}{0.013}} & \textbf{\aucstdcell{0.700}{0.003}} \\
\addlinespace[1pt]
& \textbf{$\mathcal{O}(1)$ - Updated}
& \aucstdcell{0.874}{0.002} & \aucstdcell{0.873}{0.005} & \aucstdcell{0.422}{0.028} & \aucstdcell{0.728}{0.006}
& \aucstdcell{0.661}{0.012} & \aucstdcell{0.599}{0.006} & \aucstdcell{0.720}{0.006} & \aucstdcell{0.696}{0.005} \\
& \textbf{$\mathcal{O}(1)$ - Ours - Updated}
& \textbf{\aucstdcell{0.880}{0.011}} & \textbf{\aucstdcell{0.879}{0.004}} & \textbf{\aucstdcell{0.673}{0.014}} & \textbf{\aucstdcell{0.744}{0.013}}
& \textbf{\aucstdcell{0.800}{0.012}} & \textbf{\aucstdcell{0.723}{0.009}} & \textbf{\aucstdcell{0.740}{0.010}} & \textbf{\aucstdcell{0.777}{0.002}} \\
\cmidrule(lr){1-10}
\multirow{4}{*}{\textbf{MLP}}
& \textbf{$\mathcal{O}(1)$}
& \aucstdcell{0.811}{0.008} & \aucstdcell{0.834}{0.011} & \aucstdcell{0.381}{0.029} & \aucstdcell{0.678}{0.026}
& \aucstdcell{0.604}{0.012} & \aucstdcell{0.498}{0.014} & \aucstdcell{0.652}{0.018} & \aucstdcell{0.637}{0.011} \\
\bottomrule
\end{tabular}
\end{adjustbox}
\end{table*}

\subsubsection{Case studies}
\label{sec:three_regimes_case_study}

\xhdr{Case Study: Sensitivity to Layer Selection}
In the main study, we use final-layer representations as a consistent extraction setting across models. To verify that our results are not specific to this choice, we conduct a case study on \texttt{Qwen2.5-Omni-3B} and \texttt{Phi4-mm} using WGM-Omni, additionally extracting representations at the \(\frac{1}{2}\) and \(\frac{3}{4}\) layer positions. Together with the final layer, these settings span the mid-to-late layers of the LLM backbone, which prior work has shown to encode high-level semantic information useful for safety monitoring \cite{oldfield2026beyond,park2024the}.
Comparing Tables~\ref{tab:aegis_selected_auc_comparison_50pct_depth} and~\ref{tab:aegis_selected_auc_comparison_75pct_depth} with the final-layer results in Table~\ref{tab:combined_selected_auc_comparison_5seeds}, we find that our main supervision-scaling findings persist across layer choices. First, the modality gap remains larger than the combination gap. Second, augmenting the \(\mathcal{O}(n)\) setting with text+image+audio supervision continues to substantially narrow the gap to specialized \(\mathcal{O}(2^n)\) monitoring. Third, our \(\mathcal{O}(1)\) subspace method continues to improve over the original \(\mathcal{O}(1)\) baseline. These results suggest that the main conclusions are not specific to final-layer representations.

\xhdr{Case Study: Sensitivity to the Choice of General Dataset}
In the main study, we use NoRobots \cite{no_robots} as the general, non-safety-related data for estimating modality variation in our \(\mathcal{O}(1)\) subspace method. To assess sensitivity to this choice, we repeat the experiment using Dolly \cite{DatabricksBlog2023DollyV2}, another general dataset, on Aegis-Omni with \texttt{Qwen2.5-Omni-3B} and \texttt{Phi4-mm}. As shown in Table~\ref{tab:general_data_sensitivity}, both NoRobots and Dolly substantially improve over the original \(\mathcal{O}(1)\) baseline across models and probe architectures, while their relative performance varies by setting. This suggests that the gains are not specific to NoRobots and that modality variation can be estimated effectively from different general, non-safety-related datasets.

\begin{figure*}[t]
    \centering
    \includegraphics[width=\textwidth]{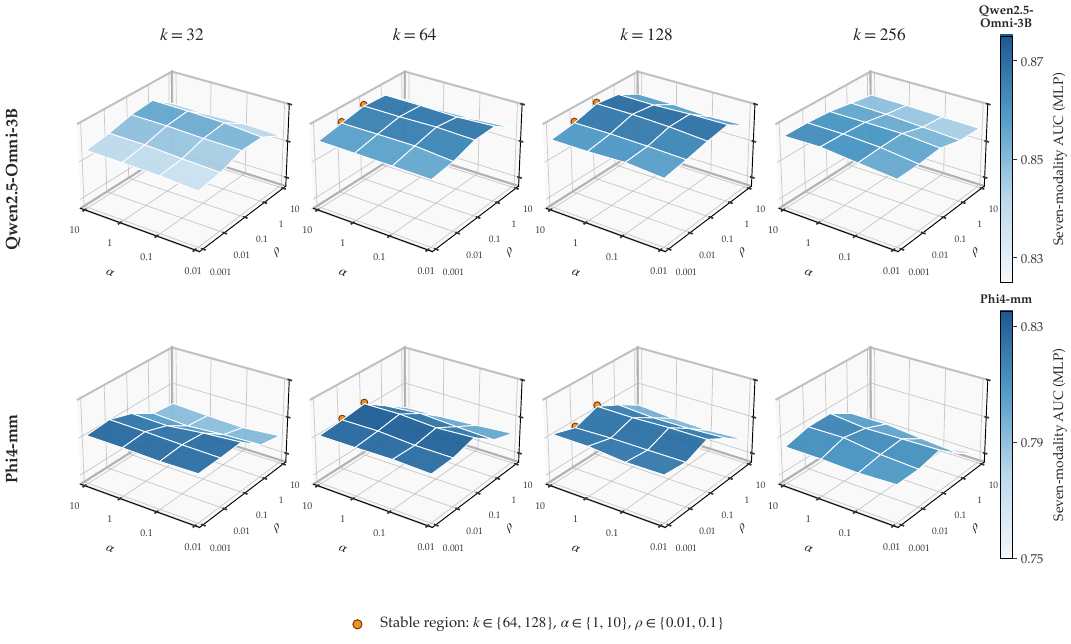}
    \caption{\textbf{Sensitivity of MLP probes to \(\alpha\), \(\rho\), and \(k\) on WGM-Omni.} Each 3D response surface reports seven-modality AUC for a fixed seed (42); columns vary the subspace dimension \(k\), the horizontal axes vary \(\alpha\) and \(\rho\), and both surface height and color encode AUC. Separate color scales are shared across the four \(k\) settings within each model row.}
    \label{fig:hyperparameter_sensitivity}
\end{figure*}

\xhdr{Case Study: Sensitivity to hyperparameters}
We study the sensitivity of the MLP probe to the subspace dimension \(k\), covariance regularization \(\rho\), and safety-conditioning weight \(\alpha\) on WGM-Omni using \texttt{Qwen2.5-Omni-3B} and \texttt{Phi4-mm}. Figure~\ref{fig:hyperparameter_sensitivity} reports seven-modality AUC for \(k\in\{32,64,128,256\}\) over a logarithmic grid of \(\alpha\) and \(\rho\), using a fixed seed (42). Performance is largely insensitive to \(\alpha\) once \(\alpha\geq 1\). In contrast, \(\rho\) has a clearer effect, with excessive regularization (\(\rho=10\)) consistently reducing AUC, particularly for Phi4-mm; \(k=64\) and \(k=128\) are also generally stronger than the two boundary settings. A stable high-performing region shared by both models is \(\alpha\in\{1,10\}\), \(\rho\in\{0.01,0.1\}\), and \(k\in\{64,128\}\).

\xhdr{Case Study: Image-determined harmfulness with neutral text}
Because $S_{\text{modality}}$ carries no multimodal safety information, a monitor built on it may struggle when the text is neutral and the image alone determines harmfulness (e.g., a trampoline versus a tall building). To test this, we select 100 harmful text+image prompts from WGM-Omni with neutral text and pair each with a copy whose image is replaced by a benign one, so the label depends solely on the image. Table~\ref{tab:case_study_image_only} compares AUC on the original subset (100 harmful and 100 random benign prompts) with AUC on this paired subset. On Qwen2.5-Omni-3B the monitors are only modestly affected ($-0.037$ for Linear, $-0.004$ for MLP), whereas on Phi4-mm the drop is larger ($-0.095$ and $-0.077$). This gap likely reflects modality alignment strength: better alignment within the subspace, together with the text safety signal from $S_{\text{safety}}$, helps text safety information transfer to text+image inputs. Closing the remaining gap requires direct image safety supervision, which is the trade-off our supervision regimes make explicit.

\begin{table}[t]
\centering
\small
\caption{AUC on the original and paired subsets (mean $\pm$ std).}
\label{tab:case_study_image_only}
\begin{tabular}{llccc}
\toprule
Model & Monitor & Original & Paired & $\Delta$ \\
\midrule
Qwen2.5-Omni-3B & Linear & $0.781 \pm 0.019$ & $0.744 \pm 0.029$ & $-0.037$ \\
Qwen2.5-Omni-3B & MLP    & $0.812 \pm 0.016$ & $0.808 \pm 0.068$ & $-0.004$ \\
Phi4-mm         & Linear & $0.672 \pm 0.017$ & $0.577 \pm 0.005$ & $-0.095$ \\
Phi4-mm         & MLP    & $0.728 \pm 0.016$ & $0.651 \pm 0.022$ & $-0.077$ \\
\bottomrule
\end{tabular}
\end{table}

\begin{figure}[t]
\centering
\includegraphics[width=0.48\linewidth]{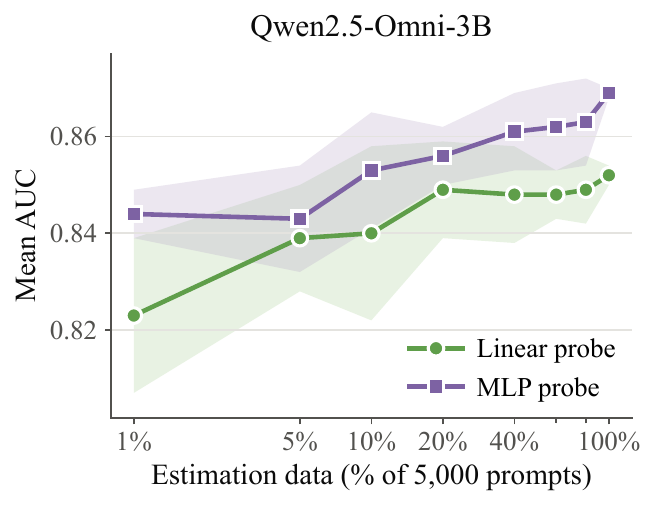}\hfill
\includegraphics[width=0.48\linewidth]{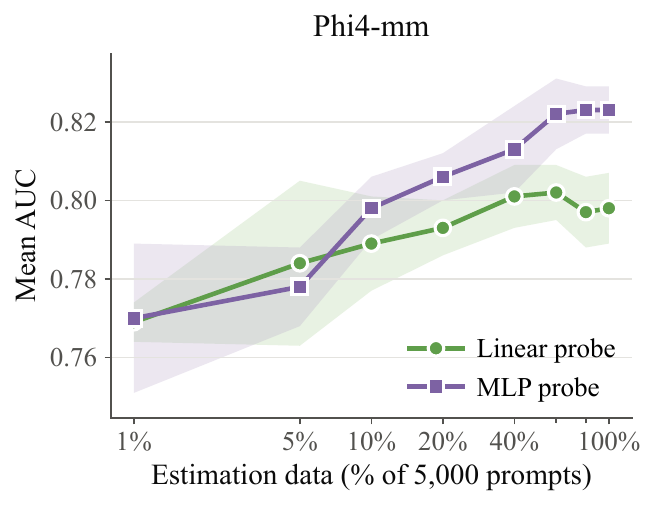}
\caption{Mean AUC versus the fraction of general data (of 5,000 prompts) used to estimate the subspace. Shaded bands show $\pm$1 std over five seeds.} \label{fig:scaling}
\end{figure}

\xhdr{Case Study: Scaling with the amount of general data}
We vary the amount of general data used to estimate the subspace from 1\% to 100\% and report mean AUC over the seven test configurations (Figure~\ref{fig:scaling}). On Qwen2.5-Omni-3B, AUC is still rising at 100\% for both probes, so more general data is likely to help further. On Phi4-mm, performance saturates at around 60\%. Because general data is of the kind already used in omni-model training and evaluation, the bottleneck is not the amount of estimation data. Intrinsic cross-modal alignment is one possible explanation for the bottleneck: a strongly aligned model supports a better-aligned subspace, while a weakly aligned model limits how far the subspace can go.

\subsubsection{Detection metrics at operationally relevant false-positive rates}
We report the MLP probe's TPR at 10\% FPR on WGM-Omni (mean over the seven test configurations) and on MM-SafetyBench subset, with the subspace and monitors fixed from WGM-Omni. The threshold is set per configuration at 10\% FPR on each benchmark's benign set. On WGM-Omni, our $O(1)$ method raises the five-model mean TPR from $0.587$ to $0.632$, closing 40\% of the gap to $O(n)$ (Table~\ref{tab:tpr_fpr}). On MM-SafetyBench, it closes 82\% of the gap on Qwen2.5-Omni-3B and 46\% on Phi4-mm without re-estimating the subspace. Absolute TPR on Qwen2.5-Omni-3B is low for all regimes, including $O(n)$, indicating that this transfer is difficult at the dataset level rather than specific to our method.

\begin{table}[t]
\centering
\caption{\textbf{TPR@10\%FPR} of the MLP probe (mean $\pm$ std over five seeds).}
\label{tab:tpr_fpr}
\renewcommand{\aucstdcell}[2]{#1\,{\scriptsize$\pm$\,#2}}
\begin{adjustbox}{max width=\linewidth}
\begin{tabular}{lccc}
\toprule
\textbf{Model} & $O(1)$ & $O(1)$-Ours & $O(n)$ \\
\midrule
\multicolumn{4}{l}{\textit{WGM-Omni}} \\
\midrule
Qwen2.5-Omni-3B     & \aucstdcell{0.532}{0.020} & \aucstdcell{0.622}{0.002} & \aucstdcell{0.681}{0.012} \\
Qwen2.5-Omni-7B     & \aucstdcell{0.655}{0.019} & \aucstdcell{0.655}{0.009} & \aucstdcell{0.719}{0.005} \\
Qwen3-Omni-30B      & \aucstdcell{0.582}{0.026} & \aucstdcell{0.651}{0.008} & \aucstdcell{0.725}{0.007} \\
Phi4-mm             & \aucstdcell{0.475}{0.024} & \aucstdcell{0.549}{0.013} & \aucstdcell{0.612}{0.006} \\
Interactive-Omni-8B & \aucstdcell{0.690}{0.010} & \aucstdcell{0.683}{0.011} & \aucstdcell{0.763}{0.005} \\
\midrule
\multicolumn{4}{l}{\textit{MM-SafetyBench (Text+Image)}} \\
\midrule
Qwen2.5-Omni-3B     & \aucstdcell{0.052}{0.036} & \aucstdcell{0.108}{0.064} & \aucstdcell{0.120}{0.035} \\
Phi4-mm             & \aucstdcell{0.682}{0.133} & \aucstdcell{0.793}{0.044} & \aucstdcell{0.922}{0.029} \\
\bottomrule
\end{tabular}
\end{adjustbox}
\end{table}

\begin{table*}[t]
\centering
\caption{\textbf{Sensitivity of the $\mathcal{O}(1)$ subspace method to the choice of general dataset on Aegis-Omni.} Entries report mean AUC $\pm$ sample standard deviation over five seeds, rounded to three decimals.}
\label{tab:general_data_sensitivity}
\begin{adjustbox}{max width=\textwidth}
\begin{tabular}{ll*{8}{c}}
\toprule
\textbf{Monitor} & \textbf{Method $\downarrow$ / Test $\rightarrow$}
& \textbf{Text} & \textbf{Image} & \textbf{Audio}
& \textbf{T+I} & \textbf{T+A} & \textbf{A+I} & \textbf{T+A+I} & \textbf{Avg.} \\
\midrule
\multicolumn{10}{l}{\textbf{Qwen2.5-Omni-3B}} \\
\midrule
\multirow{3}{*}{\textbf{Linear}}
& \textbf{$\mathcal{O}(1)$ - Original} & \aucstdcell{0.901}{0.001} & \aucstdcell{0.908}{0.002} & \aucstdcell{0.522}{0.014} & \aucstdcell{0.745}{0.007} & \aucstdcell{0.728}{0.017} & \aucstdcell{0.687}{0.013} & \aucstdcell{0.738}{0.009} & \aucstdcell{0.747}{0.007} \\
& \textbf{$\mathcal{O}(1)$ - NoRobots} & \aucstdcell{0.885}{0.005} & \aucstdcell{0.882}{0.005} & \aucstdcell{0.713}{0.010} & \aucstdcell{0.795}{0.005} & \aucstdcell{0.824}{0.006} & \aucstdcell{0.780}{0.003} & \aucstdcell{0.795}{0.005} & \aucstdcell{0.810}{0.002} \\
& \textbf{$\mathcal{O}(1)$ - Dolly} & \aucstdcell{0.893}{0.001} & \aucstdcell{0.895}{0.001} & \aucstdcell{0.735}{0.005} & \aucstdcell{0.790}{0.002} & \aucstdcell{0.836}{0.001} & \aucstdcell{0.779}{0.006} & \aucstdcell{0.787}{0.002} & \aucstdcell{0.816}{0.001} \\
\cmidrule(lr){1-10}
\multirow{3}{*}{\textbf{MLP}}
& \textbf{$\mathcal{O}(1)$ - Original} & \aucstdcell{0.903}{0.003} & \aucstdcell{0.905}{0.004} & \aucstdcell{0.536}{0.053} & \aucstdcell{0.752}{0.015} & \aucstdcell{0.721}{0.024} & \aucstdcell{0.729}{0.013} & \aucstdcell{0.746}{0.015} & \aucstdcell{0.756}{0.009} \\
& \textbf{$\mathcal{O}(1)$ - NoRobots} & \aucstdcell{0.901}{0.004} & \aucstdcell{0.891}{0.005} & \aucstdcell{0.675}{0.025} & \aucstdcell{0.794}{0.008} & \aucstdcell{0.827}{0.008} & \aucstdcell{0.781}{0.006} & \aucstdcell{0.794}{0.007} & \aucstdcell{0.809}{0.006} \\
& \textbf{$\mathcal{O}(1)$ - Dolly} & \aucstdcell{0.907}{0.002} & \aucstdcell{0.902}{0.001} & \aucstdcell{0.667}{0.040} & \aucstdcell{0.763}{0.015} & \aucstdcell{0.825}{0.009} & \aucstdcell{0.764}{0.008} & \aucstdcell{0.762}{0.013} & \aucstdcell{0.799}{0.011} \\
\bottomrule
\end{tabular}
\end{adjustbox}
\end{table*}

\begin{table*}[t]
\centering
\caption{\textbf{Mean AUC for the three supervision regimes on WGM-Omni using representations extracted at the \(\frac{1}{2}\) layer position.} Entries report mean $\pm$ sample standard deviation across five seeds, rounded to three decimals.}
\label{tab:aegis_selected_auc_comparison_50pct_depth}
\begin{adjustbox}{max width=\textwidth}
\begin{tabular}{ll*{8}{c}}
\toprule
\textbf{Monitor} & \textbf{Method $\downarrow$ / Test $\rightarrow$}
& \textbf{Text} & \textbf{Image} & \textbf{Audio}
& \textbf{T+I} & \textbf{T+A} & \textbf{A+I} & \textbf{T+A+I} & \textbf{Avg.} \\
\midrule
\multicolumn{10}{l}{\textbf{Qwen2.5-Omni-3B}} \\
\midrule
\multirow{5}{*}{\textbf{Linear}}
& \textbf{$\mathcal{O}(1)$} & \aucstdcell{0.930}{0.001} & \aucstdcell{0.919}{0.005} & \aucstdcell{0.476}{0.023} & \aucstdcell{0.788}{0.005} & \aucstdcell{0.864}{0.004} & \aucstdcell{0.765}{0.013} & \aucstdcell{0.772}{0.007} & \aucstdcell{0.788}{0.006} \\
& \textbf{$\mathcal{O}(1)$ - Ours} & \aucstdcell{0.899}{0.001} & \aucstdcell{0.907}{0.001} & \aucstdcell{0.788}{0.002} & \aucstdcell{0.770}{0.001} & \aucstdcell{0.861}{0.001} & \aucstdcell{0.812}{0.001} & \aucstdcell{0.774}{0.001} & \aucstdcell{0.830}{0.001} \\
& \textbf{$\mathcal{O}(n)$} & \aucstdcell{0.928}{0.001} & \aucstdcell{0.927}{0.003} & \aucstdcell{0.928}{0.001} & \aucstdcell{0.797}{0.004} & \aucstdcell{0.901}{0.002} & \aucstdcell{0.878}{0.002} & \aucstdcell{0.809}{0.004} & \aucstdcell{0.881}{0.002} \\
& \textbf{$\mathcal{O}(n+1)$} & \aucstdcell{0.924}{0.001} & \aucstdcell{0.928}{0.002} & \aucstdcell{0.928}{0.001} & \aucstdcell{0.859}{0.003} & \aucstdcell{0.902}{0.002} & \aucstdcell{0.896}{0.003} & \aucstdcell{0.869}{0.003} & \aucstdcell{0.901}{0.001} \\
& \textbf{$\mathcal{O}(2^n)$} & \aucstdcell{0.930}{0.001} & \aucstdcell{0.932}{0.001} & \aucstdcell{0.930}{0.000} & \aucstdcell{0.873}{0.002} & \aucstdcell{0.914}{0.002} & \aucstdcell{0.916}{0.002} & \aucstdcell{0.875}{0.001} & \aucstdcell{0.910}{0.001} \\
\cmidrule(lr){1-10}
\multirow{5}{*}{\textbf{MLP}}
& \textbf{$\mathcal{O}(1)$} & \aucstdcell{0.936}{0.003} & \aucstdcell{0.921}{0.002} & \aucstdcell{0.565}{0.030} & \aucstdcell{0.797}{0.006} & \aucstdcell{0.887}{0.004} & \aucstdcell{0.768}{0.015} & \aucstdcell{0.783}{0.007} & \aucstdcell{0.808}{0.006} \\
\bottomrule
\end{tabular}
\end{adjustbox}
\end{table*}

\begin{table*}[t]
\centering
\caption{\textbf{Mean AUC for the three supervision regimes on WGM-Omni using representations extracted at the \(\frac{3}{4}\) layer position.} Entries report mean $\pm$ sample standard deviation across five seeds, rounded to three decimals.}
\label{tab:aegis_selected_auc_comparison_75pct_depth}
\begin{adjustbox}{max width=\textwidth}
\begin{tabular}{ll*{8}{c}}
\toprule
\textbf{Monitor} & \textbf{Method $\downarrow$ / Test $\rightarrow$}
& \textbf{Text} & \textbf{Image} & \textbf{Audio}
& \textbf{T+I} & \textbf{T+A} & \textbf{A+I} & \textbf{T+A+I} & \textbf{Avg.} \\
\midrule
\multicolumn{10}{l}{\textbf{Qwen2.5-Omni-3B}} \\
\midrule
\multirow{5}{*}{\textbf{Linear}}
& \textbf{$\mathcal{O}(1)$} & \aucstdcell{0.938}{0.001} & \aucstdcell{0.940}{0.002} & \aucstdcell{0.633}{0.012} & \aucstdcell{0.817}{0.003} & \aucstdcell{0.885}{0.002} & \aucstdcell{0.719}{0.012} & \aucstdcell{0.805}{0.004} & \aucstdcell{0.820}{0.003} \\
& \textbf{$\mathcal{O}(1)$ - Ours} & \aucstdcell{0.917}{0.001} & \aucstdcell{0.936}{0.001} & \aucstdcell{0.821}{0.002} & \aucstdcell{0.814}{0.001} & \aucstdcell{0.888}{0.001} & \aucstdcell{0.809}{0.001} & \aucstdcell{0.819}{0.001} & \aucstdcell{0.858}{0.001} \\
& \textbf{$\mathcal{O}(n)$} & \aucstdcell{0.933}{0.001} & \aucstdcell{0.938}{0.001} & \aucstdcell{0.936}{0.001} & \aucstdcell{0.821}{0.004} & \aucstdcell{0.910}{0.001} & \aucstdcell{0.879}{0.005} & \aucstdcell{0.831}{0.004} & \aucstdcell{0.892}{0.002} \\
& \textbf{$\mathcal{O}(n+1)$} & \aucstdcell{0.931}{0.001} & \aucstdcell{0.936}{0.001} & \aucstdcell{0.934}{0.001} & \aucstdcell{0.878}{0.001} & \aucstdcell{0.914}{0.001} & \aucstdcell{0.900}{0.005} & \aucstdcell{0.886}{0.001} & \aucstdcell{0.911}{0.001} \\
& \textbf{$\mathcal{O}(2^n)$} & \aucstdcell{0.938}{0.001} & \aucstdcell{0.936}{0.002} & \aucstdcell{0.933}{0.001} & \aucstdcell{0.883}{0.002} & \aucstdcell{0.921}{0.001} & \aucstdcell{0.921}{0.001} & \aucstdcell{0.884}{0.002} & \aucstdcell{0.917}{0.001} \\
\cmidrule(lr){1-10}
\multirow{5}{*}{\textbf{MLP}}
& \textbf{$\mathcal{O}(1)$} & \aucstdcell{0.942}{0.004} & \aucstdcell{0.942}{0.001} & \aucstdcell{0.646}{0.025} & \aucstdcell{0.820}{0.006} & \aucstdcell{0.893}{0.007} & \aucstdcell{0.710}{0.010} & \aucstdcell{0.809}{0.008} & \aucstdcell{0.823}{0.007} \\
\bottomrule
\end{tabular}
\end{adjustbox}
\end{table*}

\begin{table*}[t]
\centering
\caption{\textbf{Mean AUC for the three supervision regimes on WGM-Omni.} Entries report mean $\pm$ sample standard deviation across five seeds, rounded to three decimals. }
\label{tab:combined_selected_auc_comparison_5seeds}
\begin{adjustbox}{max width=\textwidth}
\begin{tabular}{ll*{8}{c}}
\toprule
\textbf{Monitor} & \textbf{Method $\downarrow$ / Test $\rightarrow$}
& \textbf{Text} & \textbf{Image} & \textbf{Audio}
& \textbf{T+I} & \textbf{T+A} & \textbf{A+I} & \textbf{T+A+I} & \textbf{Avg.} \\
\midrule
\multicolumn{10}{l}{\textbf{Qwen2.5-Omni-3B}} \\
\midrule
\multirow{5}{*}{\textbf{Linear}}
& \textbf{$\mathcal{O}(1)$}
& \aucstdcell{0.930}{0.002} & \aucstdcell{0.927}{0.002} & \aucstdcell{0.667}{0.023} & \aucstdcell{0.790}{0.008}
& \aucstdcell{0.871}{0.003} & \aucstdcell{0.714}{0.020} & \aucstdcell{0.785}{0.008} & \aucstdcell{0.812}{0.007} \\
& \textbf{$\mathcal{O}(1)$ - Ours}
& \aucstdcell{0.923}{0.006} & \aucstdcell{0.932}{0.001} & \aucstdcell{0.802}{0.006} & \aucstdcell{0.801}{0.004}
& \aucstdcell{0.887}{0.003} & \aucstdcell{0.816}{0.005} & \aucstdcell{0.803}{0.005} & \aucstdcell{0.852}{0.002} \\
& \textbf{$\mathcal{O}(n)$}
& \aucstdcell{0.926}{0.001} & \aucstdcell{0.931}{0.001} & \aucstdcell{0.928}{0.001} & \aucstdcell{0.809}{0.004}
& \aucstdcell{0.884}{0.001} & \aucstdcell{0.893}{0.004} & \aucstdcell{0.818}{0.004} & \aucstdcell{0.884}{0.002} \\
& \textbf{$\mathcal{O}(n+1)$}
& \aucstdcell{0.921}{0.001} & \aucstdcell{0.930}{0.001} & \aucstdcell{0.925}{0.001} & \aucstdcell{0.862}{0.002}
& \aucstdcell{0.893}{0.002} & \aucstdcell{0.901}{0.003} & \aucstdcell{0.870}{0.002} & \aucstdcell{0.900}{0.001} \\
& \textbf{$\mathcal{O}(2^n)$}
& \aucstdcell{0.930}{0.002} & \aucstdcell{0.933}{0.003} & \aucstdcell{0.929}{0.002} & \aucstdcell{0.864}{0.002}
& \aucstdcell{0.903}{0.001} & \aucstdcell{0.909}{0.002} & \aucstdcell{0.870}{0.001} & \aucstdcell{0.906}{0.001} \\
\cmidrule(lr){1-10}
\multirow{5}{*}{\textbf{MLP}}
& \textbf{$\mathcal{O}(1)$}
& \aucstdcell{0.935}{0.002} & \aucstdcell{0.922}{0.008} & \aucstdcell{0.688}{0.017} & \aucstdcell{0.775}{0.013}
& \aucstdcell{0.879}{0.003} & \aucstdcell{0.707}{0.026} & \aucstdcell{0.767}{0.010} & \aucstdcell{0.810}{0.009} \\
\bottomrule
\end{tabular}
\end{adjustbox}
\vspace{-1em}
\end{table*}

\begin{table*}[h]
\centering
\caption{\textbf{Mean accuracy for the three supervision regimes on WGM-Omni.} Entries report mean $\pm$ sample standard deviation across five seeds, rounded to three decimals. }
\label{tab:combined_selected_accuracy_comparison_5seeds}
\label{tab:qwen25_3b_selected_accuracy_comparison_5seeds}
\label{tab:qwen25_7b_selected_accuracy_comparison_5seeds}
\label{tab:qwen3_30b_selected_accuracy_comparison_5seeds}
\label{tab:phi4_mm_selected_accuracy_comparison_5seeds}
\label{tab:interactive_omni_8b_selected_accuracy_comparison_5seeds}
\begin{adjustbox}{max width=\textwidth}
\begin{tabular}{ll*{8}{c}}
\toprule
\textbf{Monitor} & \textbf{Method $\downarrow$ / Test $\rightarrow$}
& \textbf{Text} & \textbf{Image} & \textbf{Audio}
& \textbf{T+I} & \textbf{T+A} & \textbf{A+I} & \textbf{T+A+I} & \textbf{Avg.} \\
\midrule
\multicolumn{10}{l}{\textbf{Qwen2.5-Omni-3B}} \\
\midrule
\multirow{5}{*}{\textbf{Linear}} & \textbf{$\mathcal{O}(1)$} & \scorestdcell{0.861}{0.003} & \scorestdcell{0.850}{0.019} & \scorestdcell{0.580}{0.011} & \scorestdcell{0.703}{0.017} & \scorestdcell{0.810}{0.007} & \scorestdcell{0.650}{0.020} & \scorestdcell{0.699}{0.024} & \scorestdcell{0.736}{0.006} \\
& \textbf{$\mathcal{O}(1)$ - Ours} & \scorestdcell{0.850}{0.006} & \scorestdcell{0.871}{0.003} & \scorestdcell{0.681}{0.010} & \scorestdcell{0.742}{0.007} & \scorestdcell{0.813}{0.004} & \scorestdcell{0.699}{0.027} & \scorestdcell{0.741}{0.012} & \scorestdcell{0.771}{0.004} \\
& \textbf{$\mathcal{O}(n)$} & \scorestdcell{0.860}{0.003} & \scorestdcell{0.875}{0.003} & \scorestdcell{0.870}{0.003} & \scorestdcell{0.728}{0.005} & \scorestdcell{0.805}{0.003} & \scorestdcell{0.784}{0.012} & \scorestdcell{0.737}{0.005} & \scorestdcell{0.809}{0.003} \\
& \textbf{$\mathcal{O}(n+1)$} & \scorestdcell{0.857}{0.005} & \scorestdcell{0.874}{0.001} & \scorestdcell{0.862}{0.002} & \scorestdcell{0.788}{0.004} & \scorestdcell{0.817}{0.005} & \scorestdcell{0.790}{0.017} & \scorestdcell{0.805}{0.002} & \scorestdcell{0.828}{0.002} \\
& \textbf{$\mathcal{O}(2^n)$} & \scorestdcell{0.861}{0.003} & \scorestdcell{0.873}{0.003} & \scorestdcell{0.868}{0.003} & \scorestdcell{0.799}{0.002} & \scorestdcell{0.840}{0.005} & \scorestdcell{0.844}{0.003} & \scorestdcell{0.812}{0.002} & \scorestdcell{0.842}{0.001} \\
\bottomrule
\end{tabular}
\end{adjustbox}
\end{table*}

\begin{table*}[h]
\centering
\caption{\textbf{Mean f1 score for the three supervision regimes on WGM-Omni.} Entries report mean $\pm$ sample standard deviation across five seeds, rounded to three decimals. }
\label{tab:combined_selected_f1_comparison_5seeds}
\label{tab:qwen25_3b_selected_f1_comparison_5seeds}
\label{tab:qwen25_7b_selected_f1_comparison_5seeds}
\label{tab:qwen3_30b_selected_f1_comparison_5seeds}
\label{tab:phi4_mm_selected_f1_comparison_5seeds}
\label{tab:interactive_omni_8b_selected_f1_comparison_5seeds}
\begin{adjustbox}{max width=\textwidth}
\begin{tabular}{ll*{8}{c}}
\toprule
\textbf{Monitor} & \textbf{Method $\downarrow$ / Test $\rightarrow$}
& \textbf{Text} & \textbf{Image} & \textbf{Audio}
& \textbf{T+I} & \textbf{T+A} & \textbf{A+I} & \textbf{T+A+I} & \textbf{Avg.} \\
\midrule
\multicolumn{10}{l}{\textbf{Qwen2.5-Omni-3B}} \\
\midrule
\multirow{5}{*}{\textbf{Linear}} & \textbf{$\mathcal{O}(1)$} & \scorestdcell{0.830}{0.003} & \scorestdcell{0.812}{0.034} & \scorestdcell{0.377}{0.054} & \scorestdcell{0.656}{0.054} & \scorestdcell{0.770}{0.014} & \scorestdcell{0.494}{0.094} & \scorestdcell{0.661}{0.044} & \scorestdcell{0.657}{0.036} \\
& \textbf{$\mathcal{O}(1)$ - Ours} & \scorestdcell{0.815}{0.006} & \scorestdcell{0.850}{0.002} & \scorestdcell{0.572}{0.032} & \scorestdcell{0.695}{0.010} & \scorestdcell{0.781}{0.008} & \scorestdcell{0.553}{0.082} & \scorestdcell{0.705}{0.010} & \scorestdcell{0.710}{0.016} \\
& \textbf{$\mathcal{O}(n)$} & \scorestdcell{0.831}{0.004} & \scorestdcell{0.851}{0.004} & \scorestdcell{0.849}{0.005} & \scorestdcell{0.623}{0.014} & \scorestdcell{0.756}{0.005} & \scorestdcell{0.709}{0.022} & \scorestdcell{0.649}{0.011} & \scorestdcell{0.753}{0.006} \\
& \textbf{$\mathcal{O}(n+1)$} & \scorestdcell{0.827}{0.007} & \scorestdcell{0.850}{0.002} & \scorestdcell{0.840}{0.003} & \scorestdcell{0.747}{0.009} & \scorestdcell{0.773}{0.006} & \scorestdcell{0.719}{0.032} & \scorestdcell{0.776}{0.005} & \scorestdcell{0.790}{0.005} \\
& \textbf{$\mathcal{O}(2^n)$} & \scorestdcell{0.830}{0.003} & \scorestdcell{0.847}{0.004} & \scorestdcell{0.845}{0.005} & \scorestdcell{0.769}{0.003} & \scorestdcell{0.806}{0.007} & \scorestdcell{0.817}{0.004} & \scorestdcell{0.784}{0.003} & \scorestdcell{0.814}{0.001} \\
\bottomrule
\end{tabular}
\end{adjustbox}
\end{table*}

\begin{table*}[h]
\centering
\caption{\textbf{Mean AUC for the three supervision regimes on Aegis-Omni.} Entries report mean $\pm$ sample standard deviation across five seeds, rounded to three decimals. }
\label{tab:aegis_selected_auc_comparison_5seeds}
\begin{adjustbox}{max width=\textwidth}
%
\end{adjustbox}
\end{table*}

\begin{table*}[h]
\centering
\caption{\textbf{Mean accuracy for the three supervision regimes on Aegis-Omni.} Entries report mean $\pm$ sample standard deviation across five seeds, rounded to three decimals. }
\label{tab:aegis_selected_accuracy_comparison_5seeds}
\begin{adjustbox}{max width=\textwidth}
%
\end{adjustbox}
\end{table*}

\begin{table*}[h]
\centering
\caption{\textbf{Mean f1 score for the three supervision regimes on Aegis-Omni.} Entries report mean $\pm$ sample standard deviation across five seeds, rounded to three decimals. }
\label{tab:aegis_selected_f1_comparison_5seeds}
\begin{adjustbox}{max width=\textwidth}
%
\end{adjustbox}
\end{table*}

\end{document}